\documentclass[10pt,letterpaper]{article}
\usepackage[T1]{fontenc}
\usepackage{interject}
\definecolor{ijbase}{HTML}{4C78A8}
\definecolor{ijred}{HTML}{C8682C}
\definecolor{ijwash}{HTML}{F3F3F3}
\newcommand{\ijBase}[1]{\textcolor{ijbase}{\emph{#1}}}
\newcommand{\ijActive}[1]{\textcolor{ijred}{\emph{#1}}}
\newcommand{\ijDelta}[1]{\cellcolor{ijwash}#1}
\newcommand{\ijGroup}[2]{\multicolumn{#1}{c}{\sffamily\bfseries #2}\\}
\newcommand{\ijLine}{\specialrule{0.46pt}{1pt}{1pt}}
\newcommand{\ijRule}{\specialrule{0.78pt}{1.5pt}{1.5pt}}

\newcommand{\act}[1]{\textsc{#1}}

\newcommand{\cont}{\act{continue}}

\graphicspath{{figures/}}
\hypersetup{pdftitle={Interject: Measuring the Value of Interrupting a Robot Policy},
 pdfauthor={Ziying Song, Zejian Kang, Lei Yang, Lin Liu, Shaoqing Xu, Mingyu Ma, Helong Huang, Peiliang Wu, Caiyan Jia, Xiangru Huang, Chen Lv}}

\begin{document}
\begin{center}
{\LARGE\bfseries Interject: Measuring the Value of\\[3pt] Interrupting a Robot Policy\par}
\vspace{11pt}
{\normalsize
Ziying Song$^{1,*}$\quad Zejian Kang$^{2,3,*}$\quad Lei Yang$^{1,*}$\quad Lin Liu$^{4}$\quad Shaoqing Xu$^{5}$\quad Mingyu Ma$^{6}$\\[2pt]
Helong Huang$^{1}$\quad Peiliang Wu$^{7}$\quad Caiyan Jia$^{8}$\quad Xiangru Huang$^{3}$\quad Chen Lv$^{1,\dagger}$\par}
\vspace{6pt}
{\small
$^{1}$Nanyang Technological University\quad $^{2}$Zhejiang University\quad $^{3}$Westlake University\quad $^{4}$Dalian University of Technology\\
$^{5}$University of Macau\quad $^{6}$Northwestern Polytechnical University\quad $^{7}$Yanshan University\quad $^{8}$Beijing Jiaotong University\\[2pt]
$^{*}$Equal contribution\quad $^{\dagger}$Corresponding author\par}
\vspace{6pt}
{\small
\href{https://modaxiansheng.github.io/Interject-Project/}{\textbf{Project page}}\quad$\cdot$\quad
\href{https://github.com/modaxiansheng/Interject}{\textbf{GitHub}}\quad$\cdot$\quad
\href{https://www.modelscope.ai/models/songziying/Interject-VLA}{\textbf{ModelScope}}\par}
\end{center}
\vspace{4pt}
\begin{center}
\begin{minipage}{\textwidth}
\includegraphics[width=\textwidth]{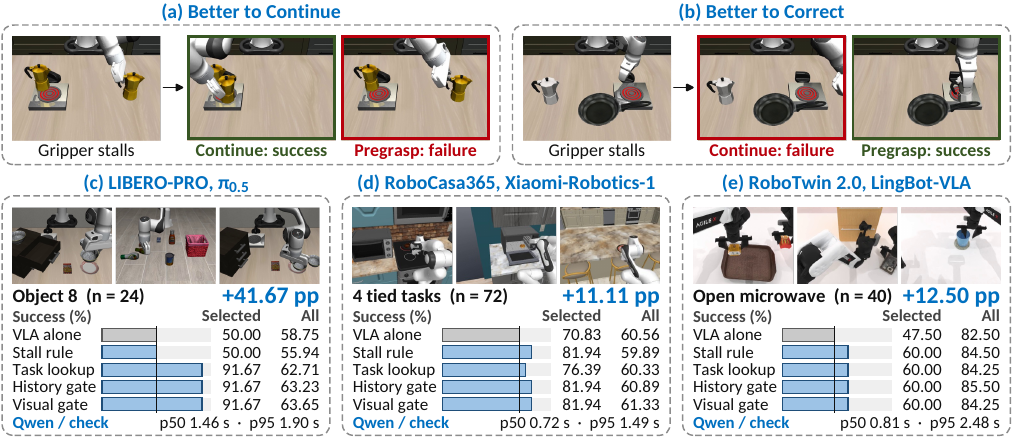}
\captionsetup{type=figure}
\caption{\textbf{The same pregrasp can hurt (a) or help (b).} (c--e) Bars show the largest task gains of the visual gate over VLA alone (line), pooling ties. The history gate matches all 136 outcomes. Photos illustrate each benchmark. Times pool all Qwen checks. On separate LIBERO-PRO task-change sets, the trained supervisor gains $+18.36$ points and the visual gate $+14.58$ (\cref{tab:otflip,tab:rounds}).}
\label{fig:cases}
\end{minipage}
\end{center}
\vspace{2pt}
\begin{abstract}
A language model can correct a vision-language-action (VLA) policy at run time, but an episode that succeeds after a correction does not show that the correction helped. The policy may have recovered on its own, and the supervisor may only know its tasks.
We introduce \textbf{Interject}, a protocol that measures what an interruption adds to a frozen VLA.
From one simulator state it runs every correction and an uninterrupted continuation under the same deadline, and credits only the margin over a second, fresh continuation. In closed loop it pairs whole episodes from the same start and adds a task lookup and held-out tasks as controls.
For three policies on LIBERO-PRO, RoboCasa365 and RoboTwin~2.0, these controls change which interventions look useful.
On LIBERO-PRO, repositioning the gripper gains 9.0 points at likely failures but costs 38.3 at likely successes. At stalls where the policy fails 74\% of the time, it changes success by $-2.4$ points $[-8.3, 4.2]$.
On RoboCasa365, a stall rule turns 180 failures into successes, yet in 109 of them it never acted.
On 2{,}048 shared LIBERO-PRO starts, supervisors trained with the task succeed 6.4 points more often $[2.6, 10.2]$ than those trained without it. No controller reliably beats a task lookup that judges no image but, on LIBERO-PRO, knows the perturbation type.
A supervisor should be credited only with what it adds to letting the robot continue and to knowing the task.
\end{abstract}

\section{Introduction}
\label{sec:intro}

Vision-language-action (VLA) policies map camera images and instructions to robot actions \citep{rt2,openvla,pi0,pi05}.
Their need for help varies sharply. On LIBERO-PRO \citep{liberopro}, a set of perturbations to LIBERO \citep{libero}, $\pi_{0.5}$ succeeds in 95.3\% of episodes with reworded instructions and 29.0\% with exchanged object positions.
A language model can supervise such a policy at selected moments, as a slow System~2 over a fast System~1 \citep{kahneman,groot,robodual,hirobot}, and request a new grasp, rephrase the instruction or set a subgoal \citep{innermonologue,racer,fpcvla}.

The gripper pauses at the handle of a moka pot. Left alone, the robot places the pot on the stove. Moving the gripper above the pot spoils the attempt.
In another scene the gripper pauses at the stove dial, far from the pot. The same correction saves the task (\cref{fig:cases}).
A stall gives a supervisor a reason to look. What gives it a reason to act?

Success after a correction does not show that the correction helped. Every intervention competes with what the robot would have done in the same remaining time. The robot might have recovered alone, and a supervisor that works on tasks it has seen may know those tasks, not the scene in front of it.

We present \textbf{Interject}, a protocol that measures what an interruption adds to a frozen VLA.
Building on simulator restoration \citep{rescue,recoverability,magmagen}, it restores one checkpoint for every candidate action, including \cont{}, under the original deadline.
One continuation sorts checkpoints into likely failures and likely successes. A fresh continuation is the reference for every action in each group, so recovery without help is not credited to the correction.
In closed loop, it pairs whole episodes from the same start and counts outcome changes with and without an executed intervention.
A task lookup and held-out tasks test what a supervisor adds to knowing the task.

We apply Interject to three policies on LIBERO-PRO, RoboCasa365 \citep{robocasa365} and RoboTwin~2.0 \citep{robotwin}, at 3{,}110 checkpoints, and to a stall rule, a task lookup, a learned supervisor and two prompted gates.
On likely LIBERO-PRO failures, moving the gripper above the object gains 9.0 points over continuing. On likely successes it costs 38.3. The asymmetry recurs for a reset on RoboCasa365 and is undecided on RoboTwin (\cref{sec:asymmetry,sec:risk}).
At the LIBERO-PRO stalls where this motion ran, the policy fails 74\% of the time, and the motion still changes success by $-2.4$ points $[-8.3, 4.2]$. High failure risk alone is not a reason to act.

In closed loop, the reliable gains on LIBERO-PRO go to controllers with task history or training on the same tasks, and an outcome flip is not a rescue.
The learned supervisor gains 6.25 points on its training tasks and $-3.91$ $[-11.44, 3.62]$ on held-out tasks. Over three recalibrated training seeds the two average 3.81 $[0.83, 6.79]$ and 1.04 $[-1.84, 3.92]$, and their gap is undecided. A task lookup that judges no image, but is told the perturbation type, gains 5.86 on the same training tasks.
On the same 2{,}048 starts, adapters trained with the task beat adapters trained without it by 6.40 points $[2.61, 10.19]$ (\cref{sec:learning}).
On 2{,}500 RoboCasa365 pairs, the stall rule turns 180 failures into successes, 109 of them without acting (\cref{sec:practice}).
On 2{,}260 further matched starts, a visual gate that adds Qwen3.5-4B image judgments does not consistently beat a history gate, and no controller reliably beats the task lookup (\cref{tab:live}).

\paragraph{Contributions.}
\begin{itemize}
\item The Interject protocol and its per-episode records.
\item Measurements on three benchmarks of when an interruption pays and what survives in closed loop. On RoboTwin, a rule fixed in advance forecast $+4.0$ points for \act{pregrasp}; we observed $+0.3$ $[-1.4, 2.0]$.
\item Four reporting practices for runtime supervision (\cref{sec:report}).
\end{itemize}

\section{Related Work}
\label{sec:related}

\paragraph{Who controls the robot?}
Language models select skills \citep{saycan}, write programs \citep{codeaspolicies}, replan \citep{innermonologue} or direct policies \citep{rth,hirobot,geminirobotics}. Robot-use agents put a planner in control \citep{captain,fastrua,nativerua,roboharnessrl,agenticroborl,opdplanner}. PyRUA-Lean \citep{pyrualean} calls a VLA as a skill. In Spotter \citep{spotter} and in every supervisor we test, the VLA acts by default.

\paragraph{From failure detection to corrective action.}
Monitors detect or explain failures \citep{reflect,doremi,sentinel,codemonitor,aha,safe,vlafixbench,resetrua}. Robots learn from corrections \citep{yay,racer,robofac,embodiedcorrector,fpcvla} and can change instructions, retrace motions or switch policies \citep{backtrack,aegis,intentaware}.
ReSET \citep{resetrua} compares triggers under a common budget. \citet{saysteer} learn a head that predicts when language steering will beat the original instruction.

\begin{figure*}[t]
\centering
\includegraphics[width=\textwidth]{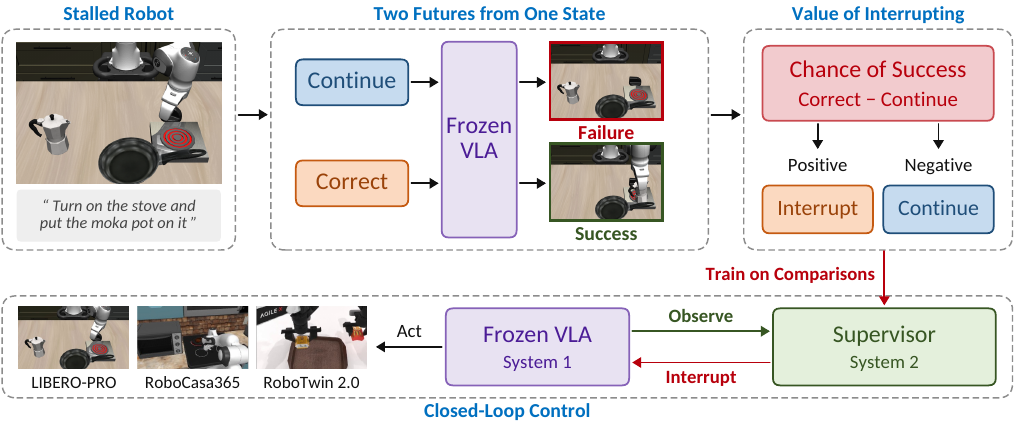}
\caption{\textbf{Interject measures what an interruption is worth.} Top: from one saved state, the frozen VLA runs with and without a correction. Repeated runs give the change in the chance of success by the same deadline (\cref{eq:advantage}). Bottom: a supervisor trained on these comparisons watches the VLA and decides when to interrupt. We compare it with rules, gates and a task lookup in whole episodes.}
\label{fig:protocol}
\end{figure*}

\paragraph{Is an outcome flip a rescue?}
For LLM agents, \citet{interventionparadox} pair runs with and without a critic and show that intervening helps only when the failure rate exceeds $d/(r+d)$, for disruption rate $d$ and recovery rate $r$. \citet{calibnotcontrol} replay an agent prefix, run continuation and each alternative, and train on the resulting intervention value.
For a frozen VLA, \citet{retreat} add a same-seed rerun of the base policy as a placebo and report rescue and breakage net of it. RoboIntervene \citep{robointervene} counts rescues and disruptions in paired episodes, and predictable failures can resist correction \citep{predictableresistant}.

\paragraph{What would happen from the same state?}
RESCUE \citep{rescue} restores checkpoints, branches continuation and a scripted recovery, and derives a break-even false-alarm rate in expected cost per completion.
MAGMA-GEN \citep{magmagen} validates corrections by re-execution. CheckVLA \citep{checkvla} scores repair rules against a stored continuation from the same snapshot. RoboAware \citep{roboaware} and ForkCast \citep{forkcast} use alternative futures to choose actions.

\paragraph{Our position.}
The break-even condition we use is that of \citet{interventionparadox} and \citet{retreat}, same-state branching follows \citet{rescue}, and the rerun control follows \citet{retreat}. We add gain and cost against a fresh continuation for a menu of motions and instructions on three benchmarks, a test at the states a trigger selects, and closed-loop comparisons with a task lookup, a gate that judges no image, and held-out tasks.

\paragraph{Learning from comparisons.}
Agents and VLAs learn from trajectory preferences \citep{eto,agentq,grape} and verifiers rerank actions \citep{vgps,robomonkey,forewarn}. Our loss \citep{dpo,kto,irpo} ranks corrections against \cont{}.

\section{Measuring the Value of an Interruption}
\label{sec:method}

\subsection{The Decision at a Checkpoint}
\label{sec:problem}

A rollout shows how the chosen action fares, not what \cont{} would have done. Interject restores the state and runs both (\cref{fig:protocol}).
A frozen VLA policy $\pi$ has $H$ steps to follow an instruction.
At selected states, or \emph{checkpoints}, a supervisor can intervene briefly before returning control to $\pi$.
Its menu $\mathcal{A}(s)$ always includes \cont{}, which leaves $\pi$ in control.
For state $s$, with its remaining budget, let
\begin{equation}
  V^{\pi}(s,a) = \Pr\left(\text{success} \mid s,\ \text{execute } a,\ \text{then follow } \pi\right).
  \label{eq:value}
\end{equation}
The value of interrupting is
\begin{equation}
  \Delta^{\pi}(s,a) = V^{\pi}(s,a) - V^{\pi}(s,\cont).
  \label{eq:advantage}
\end{equation}

\subsection{What the Supervisor Can Change}
\label{sec:menu}

\begin{figure}[t]
\centering
\includegraphics[width=\textwidth]{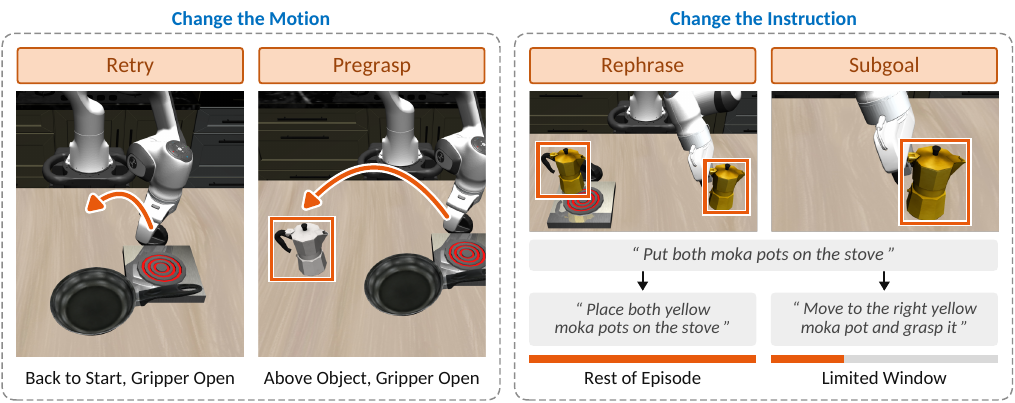}
\caption{\textbf{A correction changes either how the robot moves or what it is told.} \act{retry} opens the gripper and returns the arm to its starting pose, and \act{pregrasp} moves the open gripper above an object. \act{rephrase} replaces the instruction for the rest of the episode, and \act{subgoal} asks for one step of the task for a limited window (schematic).}
\label{fig:corrections}
\end{figure}

The supervisor can change the motion or the instruction.
\act{retry} opens the gripper and returns the arm to its starting pose.
\act{pregrasp} moves the open gripper above an object, leaving the grasp to the VLA.
A language model marks the object in a camera image, and a calibrated depth camera gives its position (\cref{app:pregrasp}).
Both motions consume episode steps.
\act{rephrase} changes the instruction for the rest of the episode.
\act{subgoal} supplies a shorter instruction for a limited window. \Cref{fig:corrections} shows all four.

\begin{figure}[t]
\centering
\includegraphics[width=\textwidth]{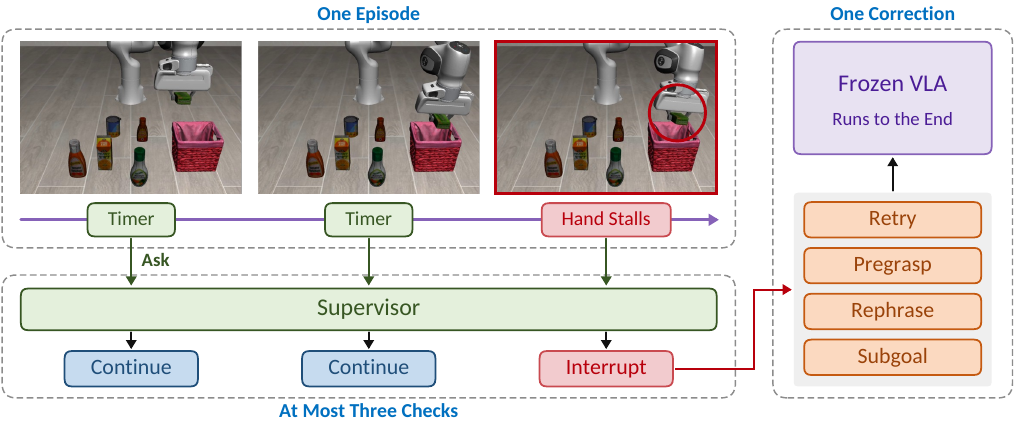}
\caption{\textbf{A timer or a stalled hand decides when the supervisor looks.} At each check it answers \cont{} or interrupts with \act{retry}, \act{pregrasp}, \act{rephrase} or \act{subgoal}. After one correction or three checks, the VLA runs alone. Photos follow one uninterrupted LIBERO-PRO replay; checks and answers are illustrative (schematic).}
\label{fig:triggers}
\end{figure}

\textbf{Supervisors under test.}
Five main supervisors run in closed loop against the VLA alone.
A \emph{stall rule} resets the arm at the first check with a stall flag.
A \emph{task lookup} applies the correction that helped most in earlier runs of the same task and, on LIBERO-PRO, the same perturbation type, and otherwise continues.
A \emph{learned supervisor} is Qwen3.5-4B \citep{qwen35} with an adapter trained on branch outcomes (\cref{sec:learning,fig:pipeline}).
Neither prompted gate uses this adapter. A \emph{history gate} decides from task history and the robot's motion. A \emph{visual gate} also asks a frozen Qwen3.5-4B twice whether the hand has useful contact (\cref{app:roundtwo}). The lookup and the history gate judge no image, although \act{pregrasp} always locates its object from the camera. On LIBERO-PRO the lookup and both gates are given the perturbation type; the stall rule and the learned supervisor are not.
Each episode allows three checks and one correction. \Cref{fig:triggers} follows these checks through one episode. Only the offline LIBERO-PRO text proposer sees simulator object state (\cref{app:proposer}).

\subsection{Same-State Branching}
\label{sec:branching}

We restore each checkpoint for every action in the menu. LIBERO-PRO and RoboCasa365 reload a saved simulator state; RoboTwin rebuilds the scene and replays the executed actions. We score success by the original deadline, including steps spent on the correction.
Repeats from a checkpoint differ by design only in the seed of the policy's action-sampling noise, and every action uses its own seeded stream (\cref{app:repeats}).
We use the first two runs per action in \cref{sec:when}, even when disagreement prompts more trials. Rollout weights approximate the policy's natural success rate.

We retain up to three checkpoints per rollout. On LIBERO-PRO the timer fires every 60 steps and a stall flag fires when the wrist moves less than 1.5\,cm in 30 steps.
For LIBERO-PRO and RoboCasa365 we call timer checks \emph{regular} and off-grid checks \emph{stalled}.
RoboTwin and all stall rules use the stall flag even on the grid (\cref{app:triggers}).

\subsection{Separating Selection from Evaluation}
\label{sec:estimators}

We select an action or form a group on one trial and score it on another.
Let $y_a^{(1)},y_a^{(2)}\in\{0,1\}$ be the outcomes of the first two runs of action $a$ at a checkpoint, and $y_c^{(1)},y_c^{(2)}$ those of \cont{}.
If a checkpoint has two rephrasings or two subgoals, we average their outcomes.
The \emph{mean effect} of $a$ averages $\hat\Delta=\frac12\sum_i (y_a^{(i)}-y_c^{(i)})$.

\paragraph{Best action.}
We select on one run per action, score on the other, then swap roles and average. This estimates the value of a single simulated trial per action.

\paragraph{Gain and cost.}
We call a checkpoint a \emph{likely failure} if the grouping continuation fails and a \emph{likely success} otherwise. A fresh continuation gives the comparison for each group.
\begin{align}
  g_a &= \mathbb{E}\big[\,y_a^{(j)}-y_c^{(j)} \,\big|\, y_c^{(i)}=0\,\big], \label{eq:gain}\\
  \ell_a &= -\mathbb{E}\big[\,y_a^{(j)}-y_c^{(j)} \,\big|\, y_c^{(i)}=1\,\big], \label{eq:cost}
\end{align}
with $i\neq j$, averaged over both assignments.

\paragraph{Why a fresh continuation.}
Sorting states by an outcome and scoring an action against that same outcome credits the action with ordinary run-to-run reversals. This is regression to the mean, and the fresh continuation is a sample split that removes it.
Among checkpoints where $a$ is available, let $p$ be the failure rate of \cont{} and $m$ the probability that run $i$ fails and run $j$ succeeds. The reverse change also has probability $m$ by construction.
Scoring repeat $j$ of action $a$ against the continuation $i$ that defined its group gives, for $0<p<1$, the raw rates
\begin{equation}
  \tilde g_a=g_a+\frac{m}{p},\qquad
  \tilde\ell_a=\ell_a+\frac{m}{1-p}.
  \label{eq:replay}
\end{equation}
The extra terms are reversals that happen without any action (\cref{fig:reference,app:reuse}).
Both scorings give the same net effect over all checkpoints and differ in how they divide it between rescue and disruption.
One continuation is itself a noisy label. Where we draw a directional conclusion we also sort by two agreeing runs (\cref{app:match,app:rtcomparison}).

\paragraph{Break-even precision.}
Define failure precision $q$ as the fraction of selected checkpoints where the grouping continuation fails. If selection preserves $g_a$ and $\ell_a$, the expected change per interruption is
\begin{equation}
  D_a(q)=q\,g_a-(1-q)\,\ell_a .
  \label{eq:net}
\end{equation}
For positive gain and cost, this quantity is positive when
\begin{equation}
  q > q_a^{\star}=\frac{\ell_a}{g_a+\ell_a}.
  \label{eq:breakeven}
\end{equation}
This is the condition of \citet{interventionparadox}, with both rates measured against a fresh continuation.
We report $q_a^{\star}=1$ when $g_a\le 0$ and $0$ when $g_a>0$ and $\ell_a\le 0$ by convention.

\paragraph{What the threshold assumes.}
\Cref{eq:net} holds only if the states a trigger selects have the measured gain and cost. A trigger reads the state, not the outcome, and the states it selects can respond differently. \Cref{sec:risk} probes this at the riskiest states.
We therefore use $q_a^{\star}$ as a summary of the measured asymmetry between rescue and disruption, not as a decision rule, and we test triggers directly in closed loop.

Unless marked $t$, intervals for restored-state and offline results are 95\% bootstrap intervals over base tasks; closed-loop intervals are $t$ intervals over tasks. Except for two Holm-adjusted tests (\cref{app:inputs}), we do not adjust for the number of comparisons. \Cref{app:claims} lists the analyses fixed in advance, and all others are exploratory.

\subsection{Policies and Benchmarks}
\label{sec:setup}

\begin{figure}[t]
\centering
\includegraphics[width=\textwidth]{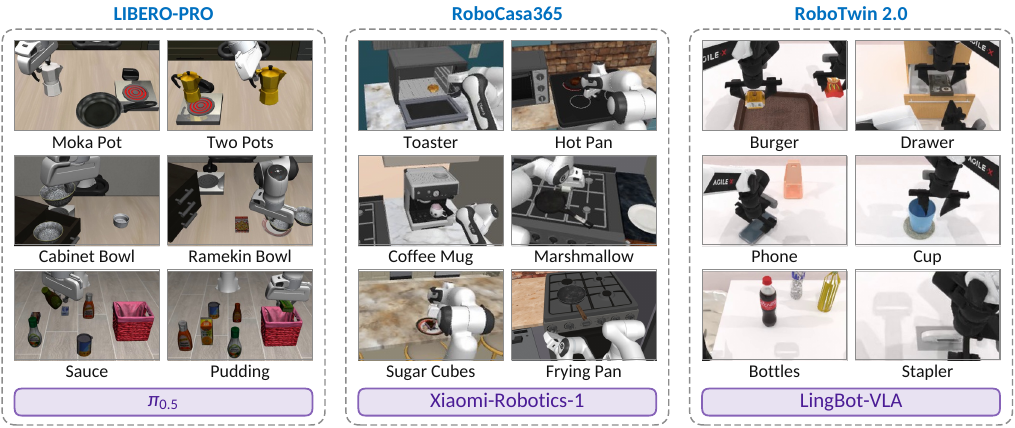}
\caption{\textbf{One question across three benchmarks and three frozen policies.} $\pi_{0.5}$ moves tabletop objects in LIBERO-PRO, Xiaomi-Robotics-1 works in the kitchens of RoboCasa365, and LingBot-VLA controls two arms in RoboTwin~2.0. In every scene, the question is whether to choose \cont{} or a correction such as \act{retry}.}
\label{fig:gallery}
\end{figure}

We evaluate $\pi_{0.5}$ with its released LIBERO weights \citep{pi05}.
LIBERO-PRO \citep{liberopro} changes the instruction wording, object attributes, object positions, or the task itself in the four suites of LIBERO, giving 40 base tasks under four perturbations.
The policy completes 58.9\% of its 8{,}000 evaluation episodes (\cref{tab:baseline}).
Branching 810 rollouts gives 1{,}739 checkpoints, 425 stalled and 1{,}314 regular.
We hold out eight tasks, two per suite, from supervisor training (\cref{sec:learning}).
We also branched Xiaomi-Robotics-1 \citep{xiaomi} on RoboCasa365 \citep{robocasa365,robocasa} at 456 checkpoints of 73 tasks, and LingBot-VLA \citep{lingbot} on RoboTwin 2.0 \citep{robotwin} at 915 checkpoints of 39 tasks.
\Cref{fig:gallery} shows tasks from each benchmark.

\section{When Does Interruption Pay?}
\label{sec:when}

\begin{table}[t]
\caption{\textbf{The value of a correction depends on the checkpoint.} Success of \cont{} (\%) and changes from it (points). Best selects on one trial and scores on the other. Bold marks task bootstrap intervals excluding zero, unadjusted for the number of cells (\cref{tab:whenci,tab:rtstall}). Preg.\ covers 1{,}629 and 506 checkpoints on LIBERO-PRO and RoboTwin. On RoboCasa365 it ran at only 34 (\cref{tab:whenci}). On LIBERO-PRO, language proposals use simulator object state.}
\label{tab:when}
\centering
\footnotesize
\setlength{\tabcolsep}{2.2pt}
\begin{tabular*}{\columnwidth}{@{\extracolsep{\fill}}lrc|cccc|c@{}}
\ijRule
Check & $n$ & \ijBase{Cont.} & Retry & Reph. & Subg. & Preg. & \ijActive{Best}\\
\ijLine
\ijGroup{8}{LIBERO-PRO\quad\rmfamily\mdseries 35 of 40 tasks with stalls}
Stalled & 425 & 26.9 & $\mathbf{-9.4}$ & $+0.3$ & $+0.7$ & $-2.4$ & \ijDelta{$\mathbf{+5.7}$}\\
Regular & 1{,}314 & 59.6 & $\mathbf{-25.1}$ & $+0.1$ & $\mathbf{-2.2}$ & $\mathbf{-19.0}$ & \ijDelta{$\mathbf{+5.2}$}\\
\ijLine
\ijGroup{8}{RoboCasa365\quad\rmfamily\mdseries 42 of 73 tasks with stalls}
Stalled & 148 & 52.1 & $-4.2$ & $\mathbf{-8.8}$ & $\mathbf{-9.0}$ & -- & \ijDelta{$+1.9$}\\
Regular & 308 & 68.3 & $\mathbf{-23.0}$ & $+0.3$ & $\mathbf{-9.0}$ & -- & \ijDelta{$+0.9$}\\
\ijLine
\ijGroup{8}{RoboTwin 2.0\quad\rmfamily\mdseries 31 of 39 tasks with stalls}
Stalled & 392 & 3.7 & $\mathbf{+15.2}$ & $+0.8$ & $\mathbf{+2.2}$ & $\mathbf{+46.6}$ & \ijDelta{$\mathbf{+30.5}$}\\
No stall & 523 & 93.4 & $\mathbf{-26.0}$ & $+0.1$ & $-0.3$ & $\mathbf{-23.1}$ & \ijDelta{$+0.3$}\\
\ijRule
\end{tabular*}
\end{table}

\begin{figure*}[t]
\centering
\includegraphics[width=\textwidth]{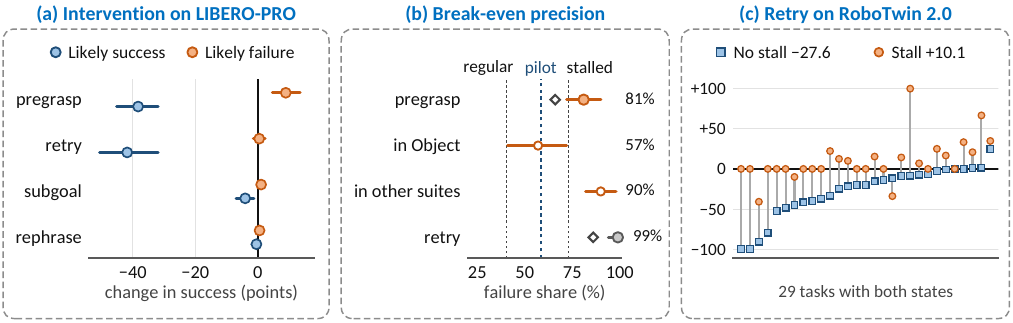}
\caption{\textbf{On LIBERO-PRO, scripted motions cost more at likely successes than they gain at likely failures.}
(a) Action effects at likely failures and successes. (b) Failure precision needed to break even. Hollow circles split \act{pregrasp} by suite. Diamonds add 150 steps. Vertical lines mark failure shares at regular checks, at stalls and among the interventions of a first 400-pair closed-loop pilot (\cref{app:pilot}). Bars in (a,b) are 95\% task bootstrap intervals.
(c) Each line compares the effect of \act{retry}, a reset, relative to continuing within one RoboTwin task. Tasks are sorted by the effect without a stall. Legend values give equal-task means before matching steps (\cref{tab:clock}).}
\label{fig:breakeven}
\end{figure*}

\subsection{Average and Selected Corrections}

The LIBERO-PRO menu average loses 1.7 points at stalls and 8.0 at regular checks (\cref{tab:whenci}). Selecting on one trial and scoring on another gains 5.3 [3.8, 7.1] over all checkpoints (split in \cref{tab:when}). On RoboCasa365 the menu average loses 8.3 points [6.1, 10.8] and selection gains 1.2 [$-0.3$, 2.7].

\subsection{Repositioning Helps More on Likely Failures}
\label{sec:asymmetry}

We split each motion's effect into gain and cost. On likely LIBERO-PRO failures, \act{pregrasp} gains 9.0 points [4.7, 13.6] over continuing and \act{retry} gains 0.5 [$-1.4$, 2.4] (\cref{fig:breakeven}a).
On likely successes they cost 38.3 [31.9, 45.2] and 41.8 [31.9, 50.6] points, respectively.
Sorting by two agreeing runs changes each by at most 2.1 points (\cref{tab:grouping}).

Both motions open the gripper. A wrist lift that leaves the gripper command unchanged costs 33.5 points [25.0, 42.0] less than \act{pregrasp} at likely successes ($t$) and gains 7.1 [1.6, 12.0] less at likely failures (\cref{app:lift}).

\subsection{Time Changes Which Failures Are Worth Targeting}

\Cref{eq:breakeven} turns gain and cost into a break-even precision. At the deadline it is 81\% [72, 90] for \act{pregrasp} and 99\% [94, 100] for \act{retry} (\cref{fig:breakeven}b).
A stall raises the failure share from 40\% to 73\%, inside the first interval. At the 385 stalls where \act{pregrasp} ran, 74\% fail and it changes success by $-2.4$ points [$-8.3$, 4.2].

\textbf{More time lowers the threshold.}
With 150 extra steps on every branch, \act{pregrasp} breaks even at 66\% [55, 77], the failure share at stalls is 64\%, and the net effect there is $+1.2$ points [$-8.7$, 11.3] (\cref{app:foresee}).

\paragraph{Failure risk and responsiveness.}
\label{sec:risk}
We probe \cref{eq:net} with a logistic failure detector on motion, grip and time. It scores each state without that state's task in the fit. In its highest-risk tenth, 88\% fail. The equation predicts $+3.2$ points for \act{pregrasp} and we measure $-0.8$ [$-10.1$, 5.7]. The gap of $-4.0$ [$-9.5$, 2.4] includes zero and vanishes when the motion's time is refunded (exploratory, \cref{tab:budgetdet,tab:alarm}).

\textbf{Recovery without help on RoboCasa365.}
Among likely failures a reset succeeds in 13.0\% of trials and a fresh continuation in 10.8\%. The gain is 2.1 points [$-2.3$, 6.6], against a cost of 29.2 [20.9, 38.4] on likely successes.
Raw scoring credits the reset with the 10.8\% that recover without it and places its break-even precision at 73.1\% instead of 93.2\%, or at 75.0\% instead of 85.9\% with two agreeing runs (\cref{tab:reuse,tab:agree}).
On RoboTwin a reset gains 10.6 points [0.7, 19.1] at likely failures. The planned test of whether cost exceeds gain is undecided for both motions, and for \act{pregrasp} the point estimate is reversed, a gain of 34.6 against a cost of 23.7 (\cref{app:rtcomparison}).

\paragraph{Stalls and timing on RoboTwin.}
A reset gains 15.2 points at 392 stalls and loses 26.0 at 523 other checkpoints (\cref{tab:when}).
In the 29 tasks with both states, its effect is 37.8 points [26.2, 49.3] higher at stalls (paired $t$), higher in 27 tasks and positive at stalls in 13 (\cref{fig:breakeven}c).

\act{pregrasp} gains 46.6 points [3.3, 69.7] at the 206 stalls where it ran. Only 7 of 24 tasks are positive, and two of them supply 93\% of the gain. Without the largest it is 27.9 points (\cref{app:rtcomparison}). In closed loop the point forecast from this gain was too large (\cref{sec:practice}).

\textbf{The gap shrinks at matched times.}
In ten tasks with both states at the same scheduled step, the gap falls from 37.6 points across all checks to 1.6 [$-10.1$, 13.2] ($t$) across 72 step-matched checks. The broad contrast mixes motion with remaining time, so it does not show that the stall flag itself is informative (\cref{tab:clock,app:rtcomparison}).

\subsection{Task History Guides Action Selection}
\label{sec:rules}
\label{sec:sparse}

History guides intervention on repeated tasks \citep{goldenticket,zetta,reweave}. A task lookup over past trials of the same task and perturbation gains 6.2 points per LIBERO-PRO rollout [3.2, 9.5] and loses 1.8 on RoboCasa365 [$-3.8$, 0.1]. Keyed on the task alone it gains 2.3 [$-0.2$, 5.1]. Dropping the ten variants with the largest gains, a deliberately pessimistic check, leaves little of the LIBERO-PRO gain (\cref{app:when}).

\section{Can a Supervisor Learn When to Interrupt?}
\label{sec:learning}

\subsection{Learning the Value of a Correction}
\label{sec:training}

We train a low-rank adapter \citep{lora} for Qwen3.5-4B \citep{qwen35} on pairs of actions from the same checkpoint and test whether it learns when to interrupt.
A pair enters training when its success rates differ by at least 0.5 and pass a confidence check. \cont{} can win or lose. We use direct preference optimization \citep{dpo} with a small likelihood term (\cref{app:training,tab:hyper}).

\begin{figure}[t]
\centering
\includegraphics[width=\textwidth]{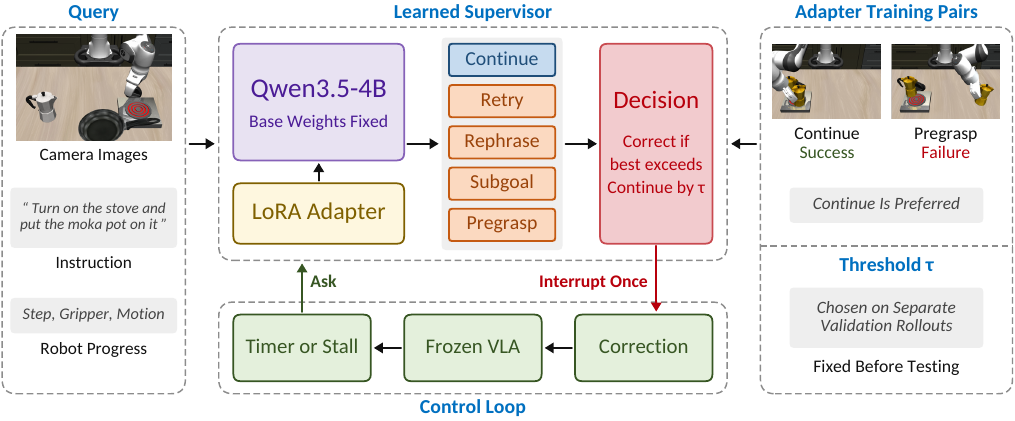}
\caption{\textbf{The learned supervisor, a controller under test (\cref{sec:learning}).} Right: repeated trials from a saved checkpoint give preference pairs, here one training example. We fit an adapter for Qwen3.5-4B to the pairs and choose $\tau$ on separate rollouts. Center: in the LIBERO-PRO control loop, a timer or a stall triggers a query if the budget allows. The supervisor interrupts only if the best correction outscores \cont{} by more than $\tau$, and otherwise the VLA continues. The prompted gates in \cref{tab:live} do not use this adapter.}
\label{fig:pipeline}
\end{figure}

When a motion test or timer prompts a query, this learned supervisor receives camera images, the instruction, robot progress and the action menu. It scores actions by the log ratio of adapted and base probabilities and acts if a correction beats \cont{} by more than $\tau$ (\cref{fig:pipeline}). The fixed adapter uses separate training and validation rollouts on 32 LIBERO-PRO tasks.

\begin{table*}[!t]
\caption{\textbf{How much does the learned supervisor add to $\pi_{0.5}$ on LIBERO-PRO?} The fixed supervisor uses $\tau=11.35$; \cref{tab:seeds} gives new thresholds and two more seeds. The rotation rows are the second sample, with two adapters on every start (\cref{tab:rotation}). Act counts interventions. Gains and losses count all outcome flips. Intervals are over tasks ($t$, \cref{tab:otinterval}).}
\label{tab:supervisors}
\centering\small
\setlength{\tabcolsep}{4pt}
\begin{tabular*}{\textwidth}{@{\extracolsep{\fill}}llrr|rrc|rrr|r@{}}
\ijRule
\multicolumn{2}{c}{Supervision} & \multicolumn{2}{c|}{Exposure} & \multicolumn{3}{c|}{Success rate (\%)} & \multicolumn{3}{c|}{Paired outcomes} & Task interval\\
Task split & Supervisor & Starts & Act & \ijBase{VLA} & \ijActive{Assisted} & $\Delta$ & Gain & Loss & Net & 95\% CI\\
\ijLine
\ijGroup{11}{Fixed supervisor\quad\rmfamily\mdseries 32 familiar tasks and 8 held-out tasks}
Familiar & Lookup & 1{,}024 & 216 & 60.35 & 66.21 & \ijDelta{$+5.86$} & 68 & 8 & $+60$ & $[2.12,9.60]$\\
Familiar & Learned & 1{,}024 & 341 & 60.35 & 66.60 & \ijDelta{$+6.25$} & 85 & 21 & $+64$ & $[2.35,10.15]$\\
Held out & Learned & 384 & 131 & 53.65 & 49.74 & \ijDelta{$-3.91$} & 15 & 30 & $-15$ & $[-11.44,3.62]$\\
\ijLine
\ijGroup{11}{Rotating supervisors\quad\rmfamily\mdseries 32 tasks, identical starts, 24 training tasks per adapter}
Held out & Learned & 2{,}048 & 362 & 61.04 & 58.59 & \ijDelta{$-2.44$} & 53 & 103 & $-50$ & $[-6.24, 1.36]$\\
Familiar & Learned & 2{,}048 & 318 & 61.04 & 64.99 & \ijDelta{$+3.96$} & 109 & 28 & $+81$ & $[1.22, 6.69]$\\
\ijRule
\end{tabular*}
\end{table*}

\subsection{A Lookup Recovers the Validation Gain}
\label{sec:validation}
\label{sec:traps}

A lookup selects the best action per task and perturbation type and continues if none helped. On the 102 LIBERO-PRO validation rollouts, the supervisor gains 19.2 points [8.7, 30.4] and the lookup gains 19.7 [8.6, 31.4]. These 102 passed an outcome filter. Over all 174, with the dropped ones counted as not acted on, the supervisor gains 9.2 [3.9, 15.3] (\cref{app:pilot}). A table keyed on the task alone gains 5.9 [$-5.3$, 18.6], so the match needs the perturbation label, which the supervisor is not given but may infer. A validation gain on known variants can thus come from recognizing the variant, not from judging the current state.

\subsection{Familiar and Held-Out Tasks in Closed Loop}
\label{sec:closedloop}

In closed loop on 1{,}408 paired starts, the learned supervisor acts on 33.3\% of familiar and 34.1\% of held-out starts and changes success by $+6.25$ and $-3.91$ points (\cref{tab:supervisors}). The gains differ by 10.16 points [2.10, 18.21] (Welch interval, \cref{fig:transfer}a). Two of the eight held-out tasks come from \textsc{Object}. Without that suite the held-out change is $+0.35$ [$-3.16$, 3.85] and the gap 3.43 [$-1.27$, 8.12]. A first pilot of 400 starts on these eight tasks gave $-5.5$ [$-12.7$, 1.6] (\cref{app:pilot}).

On familiar tasks the supervisor and the lookup differ by 0.39 points [$-1.77$, 2.55] (\cref{fig:transfer}b, \cref{app:ot}). Only the lookup is told the perturbation type. Without it a lookup gains 2.25 points [$-0.84$, 5.33] on other starts of these tasks (\cref{app:inputs}), so this small difference shows neither equality nor that the supervisor only remembers tasks.

\paragraph{Does the gap survive retraining and recalibration?}
Not reliably. We trained two more adapters with other seeds and reset all three thresholds by one rule that ignores outcomes (\cref{app:seeds}). On the same 1{,}408 starts the gain averages 3.81 points [0.83, 6.79] on familiar and 1.04 [$-1.84$, 3.92] on held-out tasks. The gap, the pre-set primary estimate, averages 2.77 [$-1.13$, 6.66] and is $-0.13$ to 4.69 by seed. In a new batch with a recalibrated threshold, the first adapter interrupts 252 starts instead of 472 and its gap falls from 10.16 to 4.69 [0.85, 8.52]. The first gap thus depends on the threshold or the batch of runs, and three seeds do not settle its size.

\begin{figure}[t]
\centering
\includegraphics[width=\textwidth]{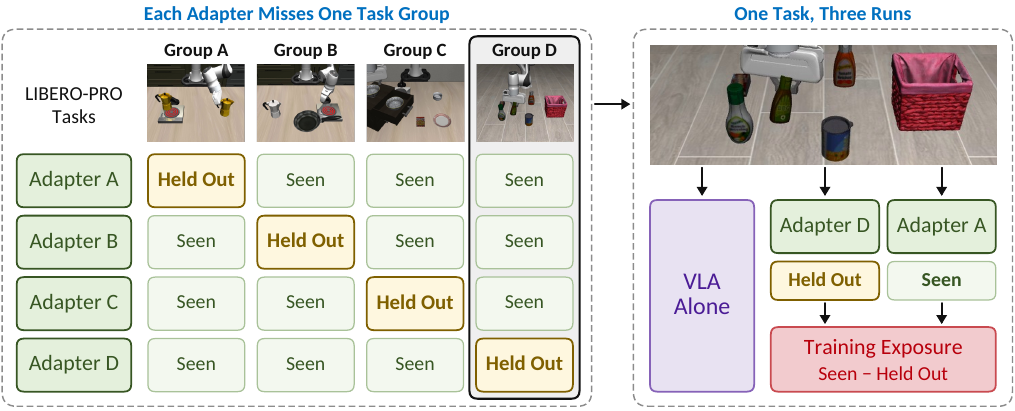}
\caption{\textbf{We hold the task and start fixed and rotate the adapters.} Each adapter trains on three groups and sets its threshold on validation runs from those groups. Each start pairs the VLA alone with two adapters, one trained with the task and one without. Photos illustrate tasks in each group.}
\label{fig:rotationmap}
\end{figure}

\paragraph{Same tasks, different supervisors.}
Four adapters, each trained once on 24 of the same 32 tasks, rotate so that every start meets one that has seen its task and one that has not (\cref{fig:rotationmap}, \cref{app:matchedtasks}).
On a first 512 starts the familiar adapter leads by 3.91 points [$-0.25$, 8.06]. We then fixed this contrast and ran 2{,}048 other starts, where it leads by 6.40 points [2.61, 10.19]. It gains 3.96 [1.22, 6.69] over the VLA, while the held-out adapter changes success by $-2.44$ [$-6.24$, 1.36]. Of the familiar adapters' 131 additional successes, 124 fall on the 510 starts where only one of the two acts (post hoc).

\paragraph{What does familiarity supply?}
In part, which variants are hard. In the larger rotation the VLA alone finishes 30.8\% of the starts that the familiar adapter interrupts, against 61.9\% for the held-out adapter. The familiar adapter also breaks fewer of the successes it interrupts, 13 of 98 against 86 of 224. Neither visibly picks harder attempts within a variant (post hoc, little power, \cref{app:rotationtwo}).

\begin{table*}[t!]
\caption{\textbf{Five controllers on matched starts (second round).} On RoboCasa365 the arms share one rollout until their decisions differ; elsewhere each arm is a separate run. Inputs: M, the robot\textquotesingle s own motion; H, outcomes of earlier episodes on the same task and, on LIBERO-PRO, perturbation type; I, image judgments by a frozen Qwen3.5-4B. $^\dagger$On RoboCasa365 and RoboTwin the lookup acts only at a stall. The two gates also differ in triggers and actions (\cref{app:roundtwo}). Act counts episodes with a correction. $\Delta$ is the paired change in success over the VLA alone in percentage points, with a 95\% $t$ interval over tasks. \Cref{tab:rounds,tab:roundone} give the two rounds by condition.}
\label{tab:live}
\centering\footnotesize
\setlength{\tabcolsep}{2pt}
\begin{tabular*}{\textwidth}{@{\extracolsep{\fill}}l|rrl|rrl|rrl@{}}
\ijRule
 & \multicolumn{3}{c|}{\sffamily\bfseries LIBERO-PRO\enspace\rmfamily\mdseries 960 starts} & \multicolumn{3}{c|}{\sffamily\bfseries RoboCasa365\enspace\rmfamily\mdseries 900 starts} & \multicolumn{3}{c}{\sffamily\bfseries RoboTwin 2.0\enspace\rmfamily\mdseries 400 starts}\\
Controller (inputs) & Succ. & Act & \ijActive{$\Delta$} [95\% CI] & Succ. & Act & \ijActive{$\Delta$} [95\% CI] & Succ. & Act & \ijActive{$\Delta$} [95\% CI]\\
\ijLine
\ijBase{VLA alone} & 58.75 & 0 & -- & 60.56 & 0 & -- & 82.50 & 0 & --\\
Stall rule (M) & 55.94 & 352 & \ijDelta{$-2.81$ [$-4.91$, $-0.71$]} & 59.89 & 309 & \ijDelta{$-0.67$ [$-2.49$, $1.16$]} & 84.50 & 62 & \ijDelta{$+2.00$ [$-0.77$, $4.77$]}\\
Task lookup (H)$^\dagger$ & 62.71 & 164 & \ijDelta{$+3.96$ [$0.81$, $7.11$]} & 60.33 & 98 & \ijDelta{$-0.22$ [$-1.33$, $0.88$]} & 84.25 & 44 & \ijDelta{$+1.75$ [$-1.05$, $4.55$]}\\
History gate (H+M) & 63.23 & 389 & \ijDelta{$+4.48$ [$0.79$, $8.17$]} & 60.89 & 164 & \ijDelta{$+0.33$ [$-1.04$, $1.70$]} & 85.50 & 80 & \ijDelta{$+3.00$ [$-1.45$, $7.45$]}\\
Visual gate (H+M+I) & 63.65 & 376 & \ijDelta{$+4.90$ [$1.50$, $8.30$]} & 61.33 & 198 & \ijDelta{$+0.78$ [$-0.65$, $2.20$]} & 84.25 & 65 & \ijDelta{$+1.75$ [$-1.18$, $4.68$]}\\
\ijLine
Visual $-$ history gate & \multicolumn{3}{c|}{$+0.42$ [$-0.86$, $1.69$]} & \multicolumn{3}{c|}{$+0.44$ [$0.01$, $0.88$]} & \multicolumn{3}{c}{$-1.25$ [$-4.20$, $1.70$]}\\
Visual $-$ task lookup & \multicolumn{3}{c|}{$+0.94$ [$-0.62$, $2.49$]} & \multicolumn{3}{c|}{$+1.00$ [$-0.22$, $2.22$]} & \multicolumn{3}{c}{$0.00$ [$-0.84$, $0.84$]}\\
History $-$ task lookup & \multicolumn{3}{c|}{$+0.52$ [$-1.37$, $2.41$]} & \multicolumn{3}{c|}{$+0.56$ [$-0.51$, $1.63$]} & \multicolumn{3}{c}{$+1.25$ [$-1.93$, $4.43$]}\\
\ijRule
\end{tabular*}
\end{table*}

\subsection{Ranking Corrections and Deciding to Act}
\label{sec:twelve}

Each image scorer picks one correction at the first opportunity on tasks outside its training fold (\cref{tab:choice}b).
The trained log ratio beats the base scorer by 8.9 to 20.7 points, but the base scorer loses 9.3 to 21.5 points to continuing.
Against continuing, the log ratio gains $-0.85$, $-3.28$ and $+1.26$ points on the three benchmarks.
It mostly rephrases, and its differences from a random rephrasing and from continuing include zero on every benchmark (\cref{fig:comparators,tab:choiceword}).
On LIBERO-PRO the threshold recipe failed its pre-set deployment test (\cref{app:transfer,tab:decision}); on the other two a stricter rule never acts (\cref{app:rccal,app:rtcal}).
Outside its training fold, the model does not reliably show when a correction beats continuing.

\subsection{Training Signal or Task Familiarity?}
\label{sec:signal}

At equal simulation cost we trained on single outcomes at $N$ states or on both actions at $N/2$ states, with five folds that rotate all 40 tasks through testing. No variant differs reliably from continuing (\cref{tab:signal}).
Offline, on 186 rollouts from 39 tasks, the average model changes success by $+1.26$ points [$-1.21$, 3.73] with the task in training and $-1.74$ [$-3.81$, 0.32] without it, when no task selects its own epoch or threshold. The difference of 3.00 [1.62, 4.39] ($t$) is positive in all five folds (\cref{fig:transfer}c). With the task in training they still trail the lookup by 7.44 [4.25, 10.64] (\cref{app:roles}).

\section{Closed-Loop Tests of Complete Supervisors}
\label{sec:practice}

\begin{figure}[t]
\centering
\includegraphics[width=\textwidth]{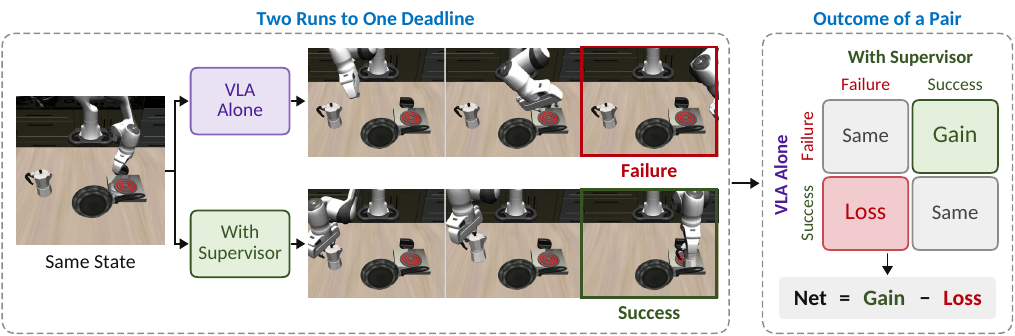}
\caption{\textbf{A pair records an outcome change.} The frames illustrate \cont{} and \act{pregrasp} from a saved checkpoint. For the matrix we pair complete episodes from the same start. We count gains and losses separately on starts with and without an intervention, then divide the net count by all starts to obtain the change in success rate.}
\label{fig:paired}
\end{figure}

\paragraph{A stall rule, and flips without a reset.}
We pair whole episodes. \Cref{fig:paired} shows how a pair counts. Resetting the arm at the first queried stall changes success by $-2.69$ points [$-6.05$, 0.67] on eight LIBERO-PRO tasks, $-0.76$ [$-2.56$, 1.04] on RoboCasa365 and $+0.65$ [$-0.18$, 1.48] on RoboTwin (\cref{tab:choice}a).
On 2{,}500 RoboCasa365 pairs, 109 of 180 gains and 74 of 199 losses occur without a reset. Equal-seed VLA runs disagree on 293 starts (\cref{tab:reruns}).

\paragraph{Checkpoint effects shrink in closed loop.}
On 2{,}000 fresh RoboTwin starts we planned one comparison, a \act{pregrasp} at the first stall against the VLA alone. It gives $+0.30$ points [$-1.42$, 2.02], and a reset gives $+1.70$ [$-0.41$, 3.81] (\cref{app:firstreach}).
A rule fixed in advance multiplies the checkpoint effect by the share of episodes with an action. It forecasts $+4.03$ points for the 173 pregrasps and $+2.61$ for the 343 resets. The first rests mostly on two tasks and spans 0.3 to 6.0 over the checkpoint interval.
The VLA alone failed 157 of the 173 starts. With the motion, 21 of these succeeded and 15 of the other 16 failed (post hoc, one run each).
In 14 earlier samples the same product for a reset has the observed sign but is too large in 13 (post hoc, \cref{tab:carry}).

\begin{figure}[t]
\centering
\includegraphics[width=\textwidth]{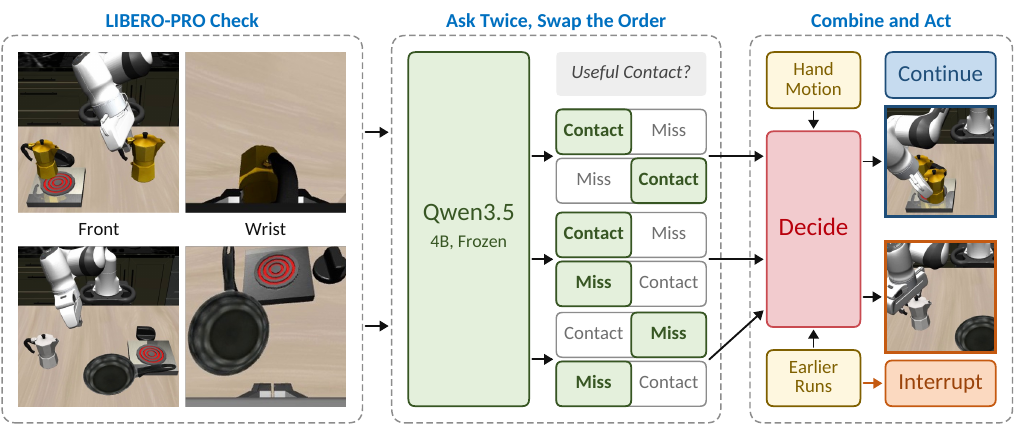}
\caption{\textbf{The visual gate combines what it sees with what it knows.} On LIBERO-PRO, a frozen Qwen3.5-4B judges contact twice, with the choices in both orders. The gate weighs agreement or disagreement together with hand motion, the gripper command and task history. A correction that worked in earlier runs can also start without a contact query (orange arrow). Photos and answers are illustrative.}
\label{fig:gate}
\end{figure}

\paragraph{Controllers that use task history gain on LIBERO-PRO.}
After a first round, in which our visual gate trailed the task lookup (\cref{tab:roundone}), we revised it, added a history gate without an image judgment, fixed the decision code and a success criterion, and ran five controllers on 2{,}260 further starts (\cref{fig:gate}, \cref{tab:live,app:roundtwo}).
On LIBERO-PRO the lookup, the history gate and the visual gate gain 3.96, 4.48 and 4.90 points. The motion-only stall rule loses 2.81 [$-4.91$, $-0.71$].
No controller differs reliably from the VLA on RoboCasa365 or RoboTwin, and none reliably beats the task lookup on any benchmark (\cref{tab:rounds}). On LIBERO-PRO both gates can execute some of the lookup's own \act{pregrasp} entries, so they are partly close to it by design. Every prior comes from the same tasks, so new tasks remain untested.

\paragraph{The visual gate does not consistently beat the history gate.}
Visual minus history excludes zero only on RoboCasa365, $+0.44$ points [0.01, 0.88] (\cref{tab:live}), and rests on six flipped starts (sign test, $p=0.22$).
The pre-set criterion, to beat the VLA, the stall rule and the lookup, failed on RoboTwin. In two follow-ups there the visual gate stays within 0.4 points of the other three controllers (\cref{tab:followup}).

\paragraph{Changing one input at a time.}
The gates also differ in triggers and actions. On 1{,}280 other LIBERO-PRO starts we therefore ran a simplified visual gate whose judge sees the current images, those of another episode of the same task and perturbation, or none (\cref{app:inputs}). Current images change success by $-0.39$ points [$-1.18$, 0.40] against another episode's. The judge's two answer orders disagree at 227 of 501 checks, so the result concerns this judge only. Current and other images gain 1.17 [$-0.36$, 2.70] and 1.56 [0.32, 2.80] over none, mostly on starts with identical interventions. Equal-seed reruns do not explain this, so we do not credit images.
On the 32 tasks with records, losing the perturbation type costs the lookup 3.42 points [0.73, 6.11].

\section{What an Evaluation Should Report}
\label{sec:report}

We recommend four practices, two of which extend prior work \citep{retreat,rescue,interventionparadox}.
\textbf{(1) A fresh reference.} Compare a correction with a fresh continuation or a paired rerun of the VLA alone. Count flips with and without an intervention separately. On RoboCasa365, pairs with a reset contribute $-54$ successes and the rest $+35$.
\textbf{(2) Disruption as well as rescue.} Report the effect on states where the policy would have succeeded, and the failure share among the states the trigger selects.
\textbf{(3) The trigger's own states.} Measure the effect where the trigger fires, since averages need not transfer.
\textbf{(4) A lookup and held-out tasks.} Include a baseline that maps the task to an action without judging the state, state every label it receives, and test on tasks absent from training, calibration and every prior table.

\section{Limitations}
\label{sec:limitations}

Each benchmark has one policy, so policy and simulator vary together. All tests are in simulation with scripted corrections. \act{pregrasp} needs a calibrated depth camera.
Simulation pauses during a query, a median of 15\,s for the learned supervisor, so success rates do not cover a robot in motion (\cref{tab:querycost}).
The rotation covers four adapters with shared training data, each trained once, and swaps eight training tasks at once. The seed study has eight held-out tasks and one VLA run. Many analyses followed a first pilot, and most intervals are not adjusted for their number (\cref{app:claims}).
A deployed supervisor would not have the perturbation type that the lookup and both gates use on LIBERO-PRO. The visual gate was revised after the first round and, on RoboTwin, twice more, with thresholds set by hand. Its judge is one frozen 4B model with unchecked contact answers.

\section{Conclusion}

Interject scores each correction against a fresh continuation from the same state and pairs whole episodes from the same start.
On LIBERO-PRO and RoboCasa365, scripted motions that open the gripper cost more at likely successes than they gain at likely failures.
In closed loop the learned supervisors gained on average on their training tasks but not reliably on others, and three training seeds left that gap undecided. From the same starts, adapters trained with the task led those without it by 6.4 points. On familiar tasks we could not separate the first supervisor from the lookup. On RoboTwin, checkpoint effects overstated closed-loop gains.
A supervisor should be credited only with what it adds to letting the robot continue and to knowing the task.

\section*{AI Disclosure Statement}
Qwen3.5-4B generates candidate instructions, localizes objects, scores actions and judges contact for the visual gate (\cref{sec:menu,sec:training,app:proposer}).
Claude and OpenAI Codex helped formulate research questions, design controls, develop the analysis, implement and debug the experiments, run simulations and interpret the results.
They also assisted with literature searches, citation checks, drafting, tables and figures.
Checks included testing estimators on synthetic data, matching seeds and recorded decisions to execution logs, and recomputing effects and intervals from paired outcomes.
The released code reproduces the closed-loop tables from anonymized per-episode records.

\section*{Impact Statement}
A robot that releases a secure grasp can damage an object or injure someone nearby.
Counting recoveries alone can encourage unnecessary corrections, especially when evaluations reuse familiar tasks.
We measure disruptions as well as rescues and report synchronous delays.
Our success measure does not capture injury risk, contact forces or damage.
All tests use simulation. Physical use would require separately validated safety controls.

\bibliographystyle{plainnat}
\bibliography{refs}

\clearpage
\appendix
\section*{A Guide to the Experiments}
The choice of control determines what a success can tell us. The appendix follows the robot from one decision to a complete episode. Each comparison below uses a different unit of analysis.

\paragraph{At a checkpoint.}
Restore the simulator, policy history and remaining budget (\cref{app:pregrasp,app:when}). A continuation that failed can identify a promising place to intervene. Use another continuation to estimate the chance of recovery there. \Cref{app:reuse} derives the resulting adjustment to the break-even threshold. \Cref{app:match} holds the eligible states fixed when comparing two motions.

\paragraph{At the first opportunity.}
A forced choice among corrections tests whether a scorer ranks actions well. Giving the policy a chance to continue changes the decision. \Cref{app:choice} compares scoring rules on the same menus. \Cref{app:training,app:transfer,app:signal} describe the training splits, the threshold and the equal-budget test.

\paragraph{From the start of an episode.}
After an intervention the robot visits states that the original policy might never reach. We therefore pair whole episodes by start and compare their final outcomes. \Cref{app:ot} tests the learned supervisor on LIBERO-PRO. \Cref{app:controls} isolates the motion rule across all three benchmarks. \Cref{app:live} compares complete controllers in two rounds and then changes one input at a time.

\paragraph{Which pairs change?}
\Cref{app:reserve,app:independent} trace a stall from its first observable sign to the outcome after a reset. \Cref{app:decompose} separates flips on episodes with and without a physical reset. \Cref{app:visual} follows the gripper in selected replays.

\paragraph{How to read the intervals.}
For the independent test, we first compute the paired change within each task. Variation across ten task means determines the interval. \Cref{app:matchedtasks} rotates Qwen across tasks. \Cref{app:replication} tests the fixed motion rule on fresh scenes.
\Cref{tab:map} lists the samples.

\section{Checkpoints and Branching}
\label{app:triggers}

\begin{table}[!htbp]
\caption{\textbf{The experiments and their units.} The same rollout can supply several checkpoints, and counts across rows overlap.}
\label{tab:map}
\centering\small
\begin{tabular*}{\textwidth}{@{\extracolsep{\fill}}lrr@{}}
\toprule
Comparison & Unit & Sample\\
\midrule
Action effects & Checkpoint & 3{,}110\\
Forced choice & Rollout & 2{,}914\\
Learned supervisor & Start & 1{,}408\\
Stall rule & Start & 6{,}100\\
Three training seeds & Start & 1{,}408\\
Qwen rotation, two samples & Start & 512, 2{,}048\\
Independent samples & Start & $2\times 2{,}000$\\
Four controllers, first round & Start & 1{,}180\\
Five controllers, second round & Start & 2{,}260\\
One input at a time & Start & 1{,}280\\
Pregrasp at the first stall & Start & 2{,}000\\
\bottomrule
\end{tabular*}
\end{table}

\begin{table}[!htbp]
\caption{Checkpoint and intervention constants. Steps count against each benchmark's budget. Branching and deployment use the same candidate rules. Grid separation applies when choosing additional grid checks after selecting stalled states for branching.}
\label{tab:triggers}
\centering
\small
\begin{tabular}{@{}lp{0.24\textwidth}p{0.24\textwidth}p{0.24\textwidth}@{}}
\toprule
& LIBERO-PRO & RoboTwin 2.0 & RoboCasa365\\
\midrule
Regular grid & every 60 steps & every 100 steps, from step 100 & every $\max(96,16\lfloor H/64\rfloor)$ steps\\
Stall rule & end effector moves $<1.5$\,cm in 30 steps & both end effectors move $<1.5$\,cm over 50 steps and neither gripper changes & end effector and base both move $<1.5$\,cm in 48 steps\\
Eligible steps & $0<t\le H-80$ & $100\le t\le H-100$ & $0<t\le H-160$\\
Grid separation & 30 steps & 100 steps & 96 steps\\
\act{subgoal} window & 80 steps & 100 steps & 160 steps\\
Step budget $H$ & 220 / 280 / 300 / 520 (\textsc{Spatial} / \textsc{Object} / \textsc{Goal} / \textsc{Long}) & official limit per task & official limit per task\\
Branch limit & $H$ (run to $H+150$, scored at $H$) & $H$ & $H$\\
\bottomrule
\end{tabular}
\end{table}

\begin{algorithm}[ht]
\caption{Same-state branching for one training rollout}
\label{alg:branch}
\begin{algorithmic}
\STATE {\bfseries Input:} frozen VLA $\pi$, task, menu generator, repeats $K_1=2$ and $K_2=4$
\STATE Roll out $\pi$ and save the simulator state at candidate checkpoints
\STATE Keep at most three checkpoints, stalled ones first, then grid points separated by the minimum gap
\FOR{each kept checkpoint $s$ in time order}
  \FOR{each action $a\in\mathcal{A}(s)$}
    \STATE Run $K_1$ times: restore $s$, execute $a$, follow $\pi$, record success
  \ENDFOR
  \IF{outcomes at $s$ differ}
    \STATE Top up \cont{}, \act{retry}, and the first candidate of each other type to $K_2$ runs
  \ENDIF
  \IF{all branches of the first two checkpoints failed}
    \STATE {\bfseries stop}
  \ENDIF
\ENDFOR
\end{algorithmic}
\end{algorithm}

\paragraph{What differs between repeats.}
\label{app:repeats}
LIBERO-PRO and RoboCasa365 restore a saved simulator state, on RoboCasa365 together with the policy's observation history. RoboTwin~2.0 rebuilds the scene from its seed and replays the rollout's executed actions up to the checkpoint. The environment seed is never changed. Before every policy call in a branch we set the seed of the policy's action-sampling noise from the rollout, the checkpoint step, the action, the repeat index and the call number. Two repeats of one action therefore differ in this noise, and a correction never shares a noise stream with \cont{}. A camera \act{pregrasp} that does not execute is not counted as a run of that action.
Runs with equal seeds can still diverge on LIBERO-PRO and RoboCasa365 (\cref{tab:reruns}). In a replay check on LIBERO-PRO we traced such divergence to multisample anti-aliasing in the renderer (\cref{app:lift}). On RoboTwin~2.0, plain reruns with equal seeds reproduced every outcome.

\paragraph{Candidate checks and online queries.}
In \cref{tab:when} a grid check counts as regular on LIBERO-PRO and RoboCasa365 even when it carries the stall flag. For RoboTwin, the two rows partition checks by the flag alone. The first-stall rule in \cref{app:controls} always reads the flag.
On LIBERO-PRO and RoboCasa365, we test for a stall only after 30 and 48 steps, respectively, since the preceding candidate.
RoboTwin tests at 50-step boundaries. RoboCasa365 tests at 16-step boundaries.
We use net displacement on all three benchmarks.
For branching we first spread up to three checks across candidates with the flag, including any on the grid.
We fill unused slots with grid candidates separated from these choices by the distances in \cref{tab:triggers}.

Online decisions use only the candidates observed so far.
The stall controls on RoboTwin and RoboCasa365 query the first eligible checks. \Cref{app:independent} isolates the response to a late stall.
On LIBERO-PRO we plan up to three evenly spaced grid checks, for example steps 60, 240 and 420 when $H=520$.
We query on a stall or a planned check, reserving the final slot for a stall or the last eligible grid point.
Every candidate restarts the 30-step clock, including grid points skipped by the plan.
All three controllers stop querying after one intervention or three queries.

\Cref{alg:branch} describes the procedure on LIBERO-PRO.
Successful rollouts are subsampled on some benchmarks to save simulation, which is why calibration reweights episodes to the natural success rate.
\paragraph{Language candidates on LIBERO-PRO.}
\phantomsection\label{app:proposer}
At all 1{,}739 LIBERO-PRO checkpoints in \cref{tab:when}, the base model wrote rephrasings and subgoals using the instruction, the progress text, and simulator object state. On both training and held-out tasks, this state listed the objects, which object the gripper held, and each object's offset, distance, and lift.
It did not see the goal conditions.
Templates that use simulator object names filled missing entries, 308 of 6{,}954.
The 383 additional test checkpoints in \cref{tab:folds} were generated by the same code and are affected in the same way.
In 69.5\% of the 2{,}968 training pairs of \cref{app:transfer}, the preferred or the rejected action was written by this proposer.
No other line of the supervisor's prompt contains this state, but the candidate texts can carry this information.
Object offsets or distances in numbers that match the simulator appear in the menu at 38 of the 1{,}613 checkpoints on training tasks and at 3 of the 126 on held-out tasks. Names that depend on object positions, such as ``left black bowl'', appear without being in the instruction at 300 and 34 of them.

In the 400-pair pilot (\cref{app:pilot}), the language proposer saw only the instruction and progress text.
Across 764 queries, none of its 3{,}032 language candidates contained a number. Of these candidates, 223 came from templates built from the instruction alone.
The same input restriction held in the fresh 1{,}408 pairs (\cref{app:dispatch}).
The effect of changing the LIBERO-PRO text inputs between offline and closed-loop evaluation remains unmeasured.
\cont{} and \act{retry} need no language candidates. \act{pregrasp} uses Qwen as a visual localizer with rendered depth and camera calibration, but no simulator object pose (\cref{app:pregrasp}).
The RoboCasa365 and RoboTwin~2.0 collections analyzed here use a proposer without simulator object state.

RoboTwin~2.0 follows \cref{alg:branch} with at most three checkpoints per rollout and two runs per action, topped up to four in the same cases. 

\paragraph{Physical retry.}
On LIBERO-PRO, \act{retry} opens the gripper for 6 steps, lifts to at least the starting height, returns to the starting pose, and clears the action queue.
On RoboTwin~2.0, both grippers open, both arms rise by 5\,cm, and motion planning returns them to the initial pose.
On RoboCasa365, the arm returns to its starting position relative to the mobile base.

\paragraph{Success checks on RoboTwin 2.0.}
While the VLA acts, the official environment checks for success at every physics step.
During a scripted action (\act{retry} or \act{pregrasp}) our code makes no such checks. It checks once when the action ends, before control returns to the VLA, and charges the episode budget in proportion to the physics steps used.
Scripted motion is therefore checked less often than VLA motion, and a success that occurs only briefly during it is not counted.
Successes registered by the check at the end of a scripted action are logged separately.

\section{Training Details}
\label{app:training}

\paragraph{Preference pairs.}
For action $a$ with $k_a$ successes in $n_a$ runs, let $\hat p(s,a)=k_a/n_a$, using all recorded runs.
Let $a^{+}$ and $a^{-}$ be two actions at the same state.
With independent uniform priors on their success probabilities $\theta^{+}$ and $\theta^{-}$, the posterior confidence that the first is better is $c=\Pr(\theta^{+}>\theta^{-}\mid \text{branches})$.
We keep the pair if $\hat p(s,a^{+})-\hat p(s,a^{-})\ge 0.5$ and $c\ge 0.85$, and give it weight
\begin{equation}
  w = \left(\hat p(s,a^{+})-\hat p(s,a^{-})\right)(2c-1).
  \label{eq:weight}
\end{equation}
At most six pairs are kept per state.
\cont{} can be on either side of a pair.
When it is preferred, the pair teaches the supervisor not to intervene.

\paragraph{Input.}
The prompt $x$ contains the instruction, the fraction of the budget used, the number of action chunks executed, recent end-effector displacement, the gripper state and how often it has toggled, and the menu.
The supervisor also receives the current images of the cameras that the VLA uses.
No prompt line lists objects, object poses, grasp status, or success signals from the simulator, but the LIBERO-PRO candidate texts used in training can carry information about object state (\cref{app:proposer}).

\paragraph{Objective.}
Let $\pi_\theta$ be the language model with a trainable low-rank adapter \citep{lora} and $\pi_{\mathrm{ref}}$ the same model with the adapter disabled.
Each menu entry is a short JSON string that the supervisor scores. We define the relative score of an action string $a$ as
\begin{equation}
  s_\theta(x,a) = \log \pi_\theta(a\mid x) - \log \pi_{\mathrm{ref}}(a\mid x),
  \label{eq:score}
\end{equation}
with log-probabilities summed over the tokens of $a$, including the end token.
For a batch $B$ of weighted pairs we minimize
\begin{multline}
  \mathcal{L}(\theta)= -\frac{\sum_{i\in B} w_i \log\sigma\left(\beta\left[s_\theta(x_i,a_i^{+})-s_\theta(x_i,a_i^{-})\right]\right)}{\sum_{i\in B} w_i}\\
  -\frac{\alpha}{|B|}\sum_{i\in B}\frac{1}{|a_i^{+}|}\log\pi_\theta(a_i^{+}\mid x_i),
  \label{eq:loss}
\end{multline}
with $\beta=0.1$ and $\alpha=0.2$.
The first term is a weighted form of direct preference optimization \citep{dpo}.
The second is a likelihood term on the preferred action, as in \citet{irpo}, normalized by its token count.
\paragraph{Score and gate.}
The score in \cref{eq:score} is used again at test time.
In direct preference optimization, $\beta s_\theta(x,a)$ equals the learned reward up to a term that depends only on $x$ \citep{dpo}, so differences between actions at the same state are meaningful.
Let $a^{\star}$ be the highest-scoring action other than \cont{}. The supervisor executes it if $m(x)=s_\theta(x,a^{\star})-s_\theta(x,\cont)>\tau$.
To choose $\tau$, each calibration rollout intervenes at its earliest checkpoint with $m>\tau$ and contributes the measured gain $\hat p(s,a^{\star})-\hat p(s,\cont)$, or zero if it never crosses.
Successful and failed rollouts are weighted to a success rate of 0.52.
We select the $\tau$ with the largest fifth percentile of the mean gain under a bootstrap over rollouts. If no $\tau$ gives a positive value, we set $\tau=\infty$ and the system is the VLA alone.
For the supervisor of \cref{sec:learning} this gave $\tau=11.35$.

\begin{table}[!htbp]
\caption{Training of the supervisor of \cref{sec:learning}.}
\label{tab:hyper}
\centering
\small
\begin{tabular}{@{}ll@{\hspace{2em}}ll@{}}
\toprule
Adapter rank / scale / dropout & 32 / 64 / 0.05 & Optimizer & AdamW, $\beta=(0.9, 0.95)$, no weight decay\\
Trainable parameters & 60.95M & Learning rate & $10^{-4}$, 5\% warmup, cosine decay\\
Preference $\beta$ & 0.1 & Batch & 16 pairs (2 with 8 accumulation steps)\\
Likelihood weight $\alpha$ & 0.2 & Epochs & 3\\
Pair threshold / confidence & 0.5 / 0.85 & Gradient clipping & 1.0\\
Pairs per state & at most 6 & Image size / text length & longer side 384 px / 2{,}048 tokens\\
\bottomrule
\end{tabular}
\end{table}

The epoch is selected by top-1 agreement with the best measured action on validation checkpoints, with ties broken by lower regret and then by the earlier epoch.
Held-out tasks play no role in the selection.

\paragraph{Pair confidence.}
With $k$ successes in $n$ runs and a uniform prior, $\theta\mid k,n\sim\mathrm{Beta}(1+k,\,1+n-k)$.
The confidence that one action is better is 0.95 for 2/2 against 0/2, 0.996 for 4/4 against 0/4, and 0.917 for 2/4 against 0/4, so all three examples pass the threshold of 0.85.

\paragraph{Simulator information on the label side.}
The code that builds training pairs uses simulator object positions and goal satisfaction to find nearly identical states with opposite preferences, and doubles the weight of their pairs. This information never enters the prompt and is not used at test time.
On RoboCasa365 no such states occurred in any of the three collections (\cref{app:when}), so the weighting had no effect there.
On LIBERO-PRO such states occur. In the models of \cref{app:transfer} the weighting affects 2 to 6 of the more than 2{,}100 training pairs of each fold, so these pairs carry privileged information from the simulator. The comparison in \cref{app:signal} does not use this weighting.
Simulator object state also entered the LIBERO-PRO candidate texts (\cref{app:proposer}).

\section{Transfer Test on LIBERO-PRO}
\label{app:transfer}
The supervisor of \cref{sec:learning} had its threshold calibrated on other rollouts of its training tasks.
As \cref{sec:traps} explains, this cannot show transfer to new tasks, so we test the same recipe on training tasks that are left out.
We designed this test after seeing the 400-pair pilot (\cref{app:pilot}), and fixed its rule before training any of its models. The eight held-out tasks are not used.

The recipe was developed on these 32 tasks, so a left-out task is new to the scored model but not to us. At 150 of the 1{,}613 left-out checkpoints the exact instruction also occurs in the training pairs.

\textbf{Design.} The 32 training tasks form folds 2 to 5 of \cref{tab:folds}. For each fold and each of three seeds, a supervisor is trained on the other 24 tasks and scored on all checkpoints of the 8 left-out tasks, 1{,}613 in total.
The $\tau$ for a fold is chosen by the rule of \cref{app:training}, but resampling tasks instead of rollouts, from the scores of the other three folds, each on tasks its own model was not trained on. These scores come from different models, so we also report whether their scales agree. Those models were trained on tasks of the assessed fold, so $\tau$ is not fully independent of it.
The gain of an action is computed from its first two runs, which every action has.
Within each fold, successful rollouts share a weight of 0.602, the success rate on the 32 tasks in the development sample of \cref{app:splits}. The comparison in \cref{app:signal} was fixed earlier and uses 0.52.
The gain is averaged over folds and seeds, with a 95\% interval from 2{,}000 resamples of the 32 tasks. The interval keeps $\tau$ fixed and is probably somewhat too narrow.
This test selects $\tau$ by the criterion of the pilot, the largest 5\% bootstrap bound, but resamples tasks instead of rollouts and uses all checkpoints of left-out tasks. The criterion does not correct for the choice among thresholds and may return a finite $\tau$ by chance. The outcomes of the assessed tasks are not used directly in that choice, so the optimism of picking the best threshold does not carry over to the gain. Only the indirect dependence noted above remains.

All menus in this test contain texts written with simulator object state (\cref{app:proposer}). It therefore shows transfer to new tasks with such menus, and not with those of the test-time proposer.

\textbf{Decision rule.} We proceed to closed-loop evaluation only if the lower limit of the interval is positive and the point estimate beats the best simple rule. The rule sees only the flags described below.
Such rules choose one action always, or one per checkpoint type, stall flag (whether the stall criterion is met), perturbation type, or combination of perturbation type and stall flag, and are chosen on the other three folds. Never intervening is included.
Otherwise we set $\tau=\infty$ for this recipe.
We claim an advantage over these rules only if the interval of the paired difference is above zero for every one of them.
In simulations with assumed noise, a true gain of 1.2, 4.2, or 7.3 points passes in 25, 82, and 100\% of cases. This may be optimistic.

\textbf{Result.} The test is not passed (\cref{tab:transfer}).
On tasks left out of training the supervisors gain 0.2 points per rollout [$-0.8$, 1.1], and the best simple rule, one action per combination of perturbation type and stall flag, gains 1.6. This rule is the best of six families, is counted per rollout and not per checkpoint as in \cref{sec:rules}, and its $t$ interval includes zero.
We therefore set $\tau=\infty$ for this recipe and run none of the 12 models in closed loop.

At the thresholds of the test a gain of about 1 point cannot be excluded, and at other thresholds not one of 2 to 3 points.
Five of the 12 models, among them all four of the first seed, have no finite $\tau$. The other thresholds lie between 27.8 and 50.0.
Only four models ever step in, at 100 of the 2{,}247 scored rollouts and always with \act{pregrasp}, and the gain is exactly zero on 24 of the 32 tasks.
Rare action does not explain the result, however. If $\tau$ is calibrated on each model's own training tasks, as for the earlier supervisor but resampling tasks instead of rollouts, the models step in at 777 rollouts and gain 0.0 [$-2.4$, 2.7] on left-out tasks. On their training tasks the same thresholds gain 7.5 [3.2, 12.6], which is optimistic because they were chosen there.
The median score margin ranges from 2.5 to 4.8 across the 12 models. At the 90th percentile, where the threshold matters, the range widens to 17--57.
With one threshold for all models, a check made after the result, the gain lies between $-0.9$ and $+1.1$ at each of 17 values from 0 to 60, and no $t$ interval excludes zero.
Side analyses fixed in advance do not change the decision.
With successful rollouts weighted 0.52, as in \cref{app:signal}, the gain is 1.2 [$-0.3$, 3.0] and the best simple rule gains 1.1. With each fold's own success rate they are 0.7 [$-0.6$, 2.2] and 1.3.
Without the 38 checkpoints whose menus contain object coordinates the gain is 0.2 [$-0.8$, 1.1].
With the choice restricted to \cont{}, \act{retry}, and \act{pregrasp} the calibration returns the same thresholds, so the gain is the same, because every intervention was \act{pregrasp}. The prompt still shows the other texts. The best simple rule then gains only 0.1, so its 1.6 rests on texts written with simulator object state.

\begin{table}[!htbp]
\caption{Offline transfer test: gain per rollout in points for 12 supervisors (four folds, three seeds). The first interval resamples the 32 tasks, the second is a $t$ interval over tasks and was added after the result. The simple rule is the best of six families by this same gain. ``Own'' thresholds for trained tasks are chosen without the assessed task.}
\label{tab:transfer}
\centering
\small
\begin{tabular}{@{}lccc@{}}
\toprule
& Gain & Bootstrap & $t$\\
\midrule
\multicolumn{4}{@{}l}{\emph{Tasks left out of training} (749 rollouts)}\\
Supervisor & $+0.2$ & [$-0.8$, 1.1] & [$-0.9$, 1.2]\\
\quad seeds 1 / 2 / 3 & 0.0 / $+0.6$ / $-0.1$ & &\\
Best simple rule & $+1.6$ & [0.0, 3.4] & [$-0.1$, 3.4]\\
Supervisor minus this rule & $-1.5$ & [$-3.6$, 0.5] & [$-3.7$, 0.7]\\
\midrule
\multicolumn{4}{@{}l}{\emph{Validation rollouts of the trained tasks} (174, also used to choose the epoch)}\\
Supervisor, own $\tau$ & $+6.5$ & [1.9, 11.5] & [1.3, 11.6]\\
Supervisor, $\tau$ of the test above & $+1.7$ & [0.5, 3.2] & [0.4, 3.1]\\
\midrule
\multicolumn{4}{@{}l}{\emph{Trained minus left-out tasks}}\\
Each with its own $\tau$ & $+6.3$ & [2.2, 10.8] & [1.7, 11.0]\\
Same $\tau$ & $+1.6$ & [0.5, 2.8] & [0.4, 2.7]\\
\bottomrule
\end{tabular}
\end{table}

\textbf{The same models on tasks they were trained on.}
We also scored each model on validation rollouts of its own 24 tasks. These numbers were planned but have no role in the decision.
There the supervisors gain 6.5 points [1.9, 11.5].
The gain of 0.2 on left-out tasks uses all 749 rollouts and the gain of 6.5 only the 174 validation rollouts, with different thresholds. After seeing the result we therefore compared the same 174 rollouts, each scored by the models of the three folds that trained on its task and by those of the one fold that did not.
At $\tau=0$, where every positive score difference leads to an intervention, models trained on the task gain 6.1 points more than the others ($t$ interval [2.5, 9.7]). At the thresholds of the test the difference is 1.4 [0.4, 2.5], because these rarely allow an intervention.
The epoch of each model was chosen on validation rollouts of its training tasks, which favors the trained side to some degree.

The gain on trained tasks does not show that the supervisor judges states.
A table from task variant to action, fitted on the training rollouts of these tasks and also added afterwards, gains 6.0 or 7.3 points on the same rollouts in two implementations that differ in how they average checkpoints and treat missing actions ($t$ intervals [0.5, 11.6] and [1.5, 13.0]). The supervisor minus the table is $+0.4$ [$-2.8$, 3.7] and $-0.8$ [$-4.3$, 2.7].
One \textsc{Object} task contributes 2.0 of the 6.5 points.

\paragraph{How much does the threshold change?}
\label{app:decision}
We kept the 12 models and their scored menus fixed and changed only the final choice.
At a zero threshold any positive margin triggers an interruption.
The supervisor intervenes in 2{,}243 of 2{,}247 rollout--seed pairs.
With the fitted thresholds it intervenes in 100.
The raw counts give equal weight to recorded rollouts. \Cref{tab:decision} restores the success mix of the ordinary policy within each fold.
The increase in activity brings both more opportunities and more disruption.
At zero, the positive and negative parts of the paired change contribute $+5.65$ and $-6.59$ points. At the fitted thresholds they contribute $+0.76$ and $-0.59$.
We split the change into these parts after averaging the two branch outcomes per action.
The paired difference in net gain is $-1.10$ points [$-3.62$, 1.47].

\begin{table}[!htbp]
\caption{\textbf{Frequent interruptions can coexist with high action accuracy.} All six rules use the same archived model outputs. We report the weighted percentage of rollouts interrupted, gain over continuing in percentage points, paired change in gain from the fitted rule, and the percentage of checkpoint decisions tied for best or uniquely best on the full menu. Intervals resample tasks 2{,}000 times and condition on the fitted models and thresholds.}
\label{tab:decision}
\centering\small
\setlength{\tabcolsep}{6pt}
\begin{tabular}{@{}lrrrr@{}}
\toprule
Choice rule & Interrupt (\%) & Gain [95\% interval] & Change [95\% interval] & Best (\%)\\
\midrule
Fitted margin & 3.62 & $+0.17$ [$-0.84$, 1.15] & Reference & 85.05\\
Zero threshold & 99.79 & $-0.94$ [$-4.18$, 2.28] & $-1.10$ [$-3.62$, 1.47] & 84.70\\
Exclude \act{pregrasp} & 7.31 & $-0.17$ [$-0.52$, 0.14] & $-0.33$ [$-1.34$, 0.73] & 84.57\\
Language corrections only & 17.07 & $-0.11$ [$-0.52$, 0.30] & $-0.28$ [$-1.37$, 1.00] & 84.61\\
Adapted log probability & 3.59 & $+0.17$ [$-0.84$, 1.15] & $0.00$ [0.00, 0.00] & 85.05\\
Base log probability & 0.00 & $0.00$ [0.00, 0.00] & $-0.17$ [$-1.15$, 0.84] & 84.78\\
\bottomrule
\end{tabular}
\end{table}

Each rule except the zero threshold fits its own threshold on the other three folds at the same training seed using the pointwise criterion of this transfer test.
The last two rows use the indicated model alone to score the menu. Excluding a motion leaves the original prompt and all remaining scores intact. These comparisons measure action availability at decision time. They leave open what a model trained without depth information would achieve.

The last column scores all 1{,}613 checkpoints independently. Success rates tie across the entire menu at 884 of them.
Even choosing \cont{} everywhere matches the best observed outcome at 84.78\% of weighted checkpoints. Restricting to checkpoints with different outcomes across actions reduces this figure to 70.7\%, against 71.2\% with fitted margins. By contrast, rollout gain credits only the first intervention.
These secondary analyses leave the deployment criterion unchanged and use unadjusted intervals.

\paragraph{Does the supervisor need to know where the objects are?}
\phantomsection\label{app:positions}
We repeat the LIBERO-PRO transfer test with a list of objects from the simulator.
The list names the object in the gripper and gives each object's offset and distance from the gripper and its lift.
All 1{,}613 checkpoints have a list. We add it to the supervisor's prompt during training and offline evaluation.
We keep the images, menus, training pairs, folds, seeds and rules for choosing the epoch and $\tau$ fixed.
We use only the 32 development tasks. The diagnostic sets no deployment threshold.

\textbf{Result.}
The list raises the weighted intervention rate from 3.62\% to 9.83\%.
Its effect on success is $+0.57$ points [$-0.81$, 2.08] on the same 749 rollouts.
The three training seeds give differences of $+0.66$, $+0.49$ and $+0.57$ points.
Neither recipe beats the best simple rule ($+1.64$ points) or passes the deployment test.

\begin{center}
\small
\setlength{\tabcolsep}{4pt}
\begin{tabular}{@{}lrrrrc@{}}
\toprule
Prompt & Finite $\tau$ & Models acting & \act{pregrasp} & \act{retry} & Gain over \cont{} (points)\\
\midrule
Original & 7/12 & 4/12 & 100 & 0 & $+0.17\;[-0.84,1.15]$\\
With object list & 12/12 & 9/12 & 292 & 4 & $+0.74\;[-0.36,2.09]$\\
\bottomrule
\end{tabular}
\end{center}
Action counts are unweighted over 2{,}247 rollout--seed pairs per condition.
A model with a finite threshold can still choose \cont{} throughout its test fold.
In a post hoc decomposition, the increase in intervention rate is 6.21 points [1.03, 11.39].
Improved outcomes contribute an extra $+0.82$ points [$-0.35$, 2.00] and worsened outcomes contribute $-0.24$ [$-1.28$, 0.85]. We compute the net change before rounding.

\textbf{Can the score predict failure?}
We use the best alternative's margin over \cont{} to rank checkpoints by the risk that \cont{} will fail.
Mean within-task AUC on the 31 tasks with both outcomes changes from 0.624 to 0.620, a difference of $-0.003$ [$-0.052$, 0.043].
The proposer already saw object state when writing menus for both conditions (\cref{app:proposer}).
Excluding the 39 checkpoints where candidates mention coordinates or lengths and refitting thresholds gives $+0.62$ points [$-0.79$, 2.19] for the effect of the list on success.
The list omits orientations and the state of drawers, doors and stove knobs.
At 339 checkpoints the task asks the robot to open, close or turn on something.

\textbf{How we interpret the interval.}
We fixed the following rules after seeing the 400-pair pilot (\cref{app:pilot}), before any of the 12 reference runs finished.
We first require at least eight finite thresholds with the list.
We then test whether the lower bound for the paired difference exceeds zero. Only in that case do we compare against a list from a different rollout to separate the effect of correct positions from adding names and about 200 tokens.
Otherwise we test whether the upper bound excludes an improvement of two points.
Here the interval covers both zero and two points. The diagnostic is inconclusive and the shuffled control was not triggered.

Both conditions use the same bootstrap draws of the 32 tasks, holding the fitted models and thresholds fixed.
In simulations with assumed noise, our rule detects a true four-point improvement in 71--94\% of cases and a two-point improvement in 34--58\%.
When both recipes gain about two points in expectation, training variation alone produces a positive lower bound in 8--12\% of cases (10--13\% in an independent implementation).

\section{Equal-Budget Training and Transfer}
\label{app:signal}

\Cref{tab:signal} gives the three arms. A sees \cont{} at half of $N$ states and one random intervention at the rest. B sees both actions at $N/2$ states, using \cref{eq:loss} on untied pairs. B$'$ uses the same data as B with the outcome loss of A, including ties. Across 995 rollouts, B gains 0.57 points over A [$-0.99$, 2.08]. At fixed states B loses 0.38 points to B$'$.

\begin{table}[!htbp]
\caption{\textbf{Training at equal simulation cost.} Each arm uses $N$ state--action pairs. Act is the weighted share of interrupted test rollouts. Gain is relative to continuing, with task-bootstrap 95\% intervals.}
\label{tab:signal}
\centering\small
\setlength{\tabcolsep}{3pt}
\begin{tabular*}{.62\textwidth}{@{\extracolsep{\fill}}lll|cc|r@{}}
\ijRule
Arm & States & Loss & $\tau<\infty$ & Act (\%) & \ijActive{Gain} (points)\\
\ijLine
A & $N$ & Label & 12/15 & 43.0 & \ijDelta{$-0.4\;[-2.1, 1.3]$}\\
B$'$ & $N/2$ & Label & 13/15 & 24.3 & \ijDelta{$+0.5\;[-0.9, 2.0]$}\\
B & $N/2$ & Contrast & 11/15 & 33.6 & \ijDelta{$+0.1\;[-0.9, 1.2]$}\\
\ijRule
\end{tabular*}
\end{table}

\textbf{Gain.} The gain of a model is computed per test rollout. It is the measured success of the chosen action minus that of \cont{} at the first checkpoint whose score difference exceeds $\tau$, and zero if there is none.

\textbf{Data.} The intervention at a state is drawn uniformly from the menu entries that were executed there.
A and B$'$ fit a class-weighted binary cross-entropy loss with a learned scale and intercept on the score in \cref{eq:score}.
\act{rephrase} and \act{subgoal} usually have two entries each and are therefore drawn more often.
For B, a pair is kept if the success rates over the first two runs differ by at least 0.5. The confidence threshold of \cref{app:training} is not applied, because two runs per action cannot reach it unless both outcomes differ. For the label loss, the target is the success rate over the two runs, so it can be 0, 0.5, or 1. The weight in \cref{eq:weight} is unchanged, so a pair that differs in one run has weight 0.3 and one that differs in both has weight 0.9.
Within a fold, A, B$'$ and B all spend $2N$ runs, two per state--action pair. Rounding the training size down to an even number gives $N=1{,}236$, $1{,}056$, $1{,}036$, $1{,}008$ and $1{,}024$.
Each fit uses 558 updates of 32 action sequences. We check steps 30, 60, 120, 186, 372 and 558 and retain the earliest step with the highest validation gain at $\tau=0$.
A and B$'$ pass over their examples about 14--18 times. B uses 70--104 informative pairs per fit, so it passes over them 86--128 times.
In the first fold, B has 104, 96, and 99 informative pairs from 618 states for the three seeds, and \cont{} is the better action in about 63\% of them.

\begin{table}[!htbp]
\caption{Folds of the 40 LIBERO-PRO base tasks, by task index within each suite, with the number of training checkpoints, test checkpoints, and test rollouts. The last column counts test rollouts whose instruction also occurs in the training or validation data of that fold. The first fold includes 185 rollouts with 383 checkpoints that were collected later on the same eight tasks and are used only for testing.}
\label{tab:folds}
\centering
\small
\begin{tabular}{@{}lcccccccc@{}}
\toprule
Fold & \textsc{Long} & \textsc{Goal} & \textsc{Object} & \textsc{Spatial} & Train & Test & Rollouts & Repeated\\
\midrule
1 & 0, 4 & 2, 6 & 0, 4 & 3, 7 & 1{,}237 & 509 & 246 & 69\\
2 & 3, 8 & 5, 7 & 6, 7 & 1, 8 & 1{,}057 & 402 & 190 & 25\\
3 & 1, 2 & 1, 8 & 8, 9 & 2, 9 & 1{,}037 & 404 & 181 & 28\\
4 & 5, 9 & 0, 9 & 1, 2 & 0, 4 & 1{,}008 & 402 & 190 & 28\\
5 & 6, 7 & 3, 4 & 3, 5 & 5, 6 & 1{,}025 & 405 & 188 & 23\\
\bottomrule
\end{tabular}
\end{table}

\textbf{Folds.} Tasks were paired within each suite so that few instructions are shared between folds, using instruction text only and no model output (\cref{tab:folds}).
Some goal strings also recur across splits. Among the original 810 test rollouts, 28, 67, 66, 71 and 52 per fold share a goal string with training or validation data.
We used the tasks of folds 2--5 to develop the recipe. Before fitting any of the 51 models we also knew earlier adapters' scores on 43 checkpoint groups from fold 1 and the result of the pilot in \cref{app:pilot}. The 185 additional rollouts were reserved for testing.

\textbf{Calibration.} The validation set covers new starts of the 32 training tasks in that fold. We choose $\tau$ from the observed margins and $-\infty$, using 500 bootstrap samples of validation rollouts. If no candidate clears the lower bound in \cref{app:training}, $\tau=+\infty$ and the model always continues. The count in \cref{tab:signal} includes every fit with $\tau<+\infty$.

\textbf{Decision rule.} The primary quantity is the difference in mean gain between B and A on the test tasks, each model with its own calibrated $\tau$.
Within each fold, successful test rollouts share a weight of 0.52 and failed ones 0.48, so every fold counts equally and the pooled estimate is the mean of the five fold values.
We average over seeds and use two 95\% intervals, both with $\tau$ fixed.
The first resamples the 40 tasks 2{,}000 times.
It is too narrow on its own, because any two folds share 24 of their 32 training tasks and all tasks in a fold share the same models.
The second is a $t$ interval over the five fold differences, $\bar d\pm t_{0.975,4}\,s_d/\sqrt{5}$, where $\bar d$ is their mean and equals the pooled estimate.
The fold test also shares training data and serves as a second condition.
The following rules are applied in order.
(1)~If fewer than 10 of the 15 models of A, or of B, have $\tau<+\infty$, the comparison is undecided.
(2)~If the upper end of the task interval is below $+2$ points, the hypothesis is not supported.
(3)~Support requires positive lower limits for both intervals and a positive point estimate for B itself. The estimated difference must also remain positive after we remove rollouts with repeated instructions (\cref{tab:folds}) and be positive for at least two of three seeds.
(4)~All remaining outcomes are inconclusive.
Support concerns the whole same-state recipe, including differences in exposure to each example.
``Not supported'' refers to the two-point margin in step (2).
The value of 2 points is our choice of the smallest difference worth having and is not derived from data.
Comparisons with B$'$ are secondary and do not enter the rule.

\textbf{Power.} Before training, we simulated low, middle and high variation between runs on the real folds. With no true difference, a rule based only on the task interval declared support in 3--23\% of the simulations across settings, compared with 0--4\% for the full rule.
If A itself gains about 4 points, a true difference of 3 points would be declared supported in 52, 32, and 17\% of simulations, and one of 5 points in 88, 64, and 35\%. With no difference, support would be declared in 2 to 4\%.
The hypothesis would be wrongly declared not supported in 12, 18, and 16\% of simulations at a true difference of 2 points, and in 3, 6, and 12\% at 3 points.
If A gains only about 1 point or less, too few of its models have a finite $\tau$, and rule~(1) alone returns undecided in 67 to 97\% of simulations.
An undecided outcome is therefore likely if the true difference is small or if outcome labels give a weak supervisor.

\textbf{Changes to the protocol.} The protocol was changed twice before any model of this comparison was trained.
The first change replaced the sampling of actions (\cref{app:splits}).
The second, made after a power analysis, replaced the test on 8 tasks by five folds and added the interval over folds.

\textbf{Limits of the comparison.} B$'$ and B share the same simulated outcomes. B$'$ uses ties and B excludes them. This difference in usable data is part of the loss comparison.
All variants share the same recorded menus, whose rephrasings and subgoals were written with simulator object state (\cref{app:proposer}). This favors no variant by design, but the variants could use such texts to different degrees, and the result may not hold for test-time menus.
The contrast loss includes the likelihood term of \cref{eq:loss}, and \cont{} is the preferred action in most pairs, so B can also learn a general preference for leaving the policy alone.

\paragraph{Results.}
\Cref{tab:sigdiff,tab:sigsens} give the arm contrasts and sensitivity checks. Additional trials were collected selectively, so using all repeats changes which checkpoints have the most precise outcome estimates. Our primary test uses the first two repeats for every action.
The five fold differences B$-$A are $-1.76,\,+1.56,\,+1.15,\,+1.26,\,+0.65$ points. The three seed differences are $+0.59,\,+0.20,\,+0.92$. Resampling tasks and then seeds within folds gives $+0.57\;[-1.69, 3.00]$.

Six extra models on fold 1 draw on 22{,}704 training branches. C uses the mean over all repeats and D uses the original preference pairs. With three seeds per loss, the outcome loss (C) gives $+1.11\;[-1.48, 3.59]$ points and the contrast loss (D) gives $+1.02\;[-0.87, 2.82]$. The paired difference D$-$C is $-0.09\;[-1.10, 0.95]$. These fits use more branch runs than A and B.

\begin{table}[!htbp]
\caption{\textbf{Outcome labels and contrasts.} Act and Harm are the fractions of test rollouts with an intervention and with a drop in the measured success rate, respectively. Balanced accuracy gives equal weight to both signs of the effect among untied comparisons. Within a checkpoint we divide one unit equally between those comparisons. Differences are in points. Intervals resample tasks.}
\label{tab:sigdiff}
\centering\small
\setlength{\tabcolsep}{5pt}
\begin{tabular}{@{}lrrllr@{}}
\toprule
Fit & Act (\%) & Harm (\%) & Gain at fitted $\tau$ & Gain at $\tau=0$ & Balanced (\%)\\
\midrule
A & 43.0 & 4.5 & $-0.43\;[-2.12, 1.29]$ & $-1.08\;[-3.68, 1.73]$ & 63.5\\
B$'$ & 24.3 & 2.4 & $+0.52\;[-0.89, 2.01]$ & $-2.19\;[-5.27, 1.08]$ & 62.5\\
B & 33.6 & 2.5 & $+0.14\;[-0.91, 1.19]$ & $+0.30\;[-0.96, 1.66]$ & 54.9\\
\midrule
B$-$A & $-9.4$ & $-2.0$ & $+0.57\;[-0.99, 2.08]$ & $+1.38\;[-0.90, 3.68]$ & $-8.5$\\
B$^{\prime}-$A & $-18.7$ & $-2.1$ & $+0.95\;[-0.19, 2.22]$ & $-1.12\;[-3.49, 1.23]$ & $-0.9$\\
B$-$B$'$ & $+9.3$ & $+0.1$ & $-0.38\;[-1.80, 1.11]$ & $+2.49\;[-0.30, 5.31]$ & $-7.6$\\
\bottomrule
\end{tabular}
\end{table}
\begin{table}[!htbp]
\caption{\textbf{Sensitivity of the equal-budget test.} Each row after the first changes one choice. Original collection drops the extra 185 rollouts in fold 1. The last two rows change the number of repeats or the success weight in calibration and evaluation. B$-$A uses the same mean with two 95\% intervals.}
\label{tab:sigsens}
\centering\small
\setlength{\tabcolsep}{4pt}
\begin{tabular}{@{}lrrrll@{}}
\toprule
Test population or scoring & Rollouts & A & B & B$-$A by task & B$-$A by fold\\
\midrule
Primary & 995 & $-0.43$ & $+0.14$ & $+0.57\;[-0.99, 2.08]$ & $+0.57\;[-1.09, 2.24]$\\
No repeated instruction & 822 & $-0.90$ & $+0.28$ & $+1.17\;[-0.08, 2.50]$ & $+1.17\;[-0.26, 2.61]$\\
Original collection & 810 & $-0.92$ & $-0.12$ & $+0.80\;[-0.64, 2.27]$ & $+0.80\;[-0.25, 1.86]$\\
All repeats & 995 & $-0.08$ & $-0.26$ & $-0.18\;[-2.15, 1.60]$ & $-0.18\;[-2.27, 1.91]$\\
Success weight 0.5888 & 995 & $-0.73$ & $-0.14$ & $+0.60\;[-0.95, 2.15]$ & $+0.60\;[-0.83, 2.02]$\\
\bottomrule
\end{tabular}
\end{table}

\paragraph{Holding the validation rollouts fixed.}
\label{app:roles}
The gap in \cref{sec:closedloop} compares different tasks. Here we keep the task, rollout, menu and branch outcomes fixed and change which models score them.
Each of 186 validation rollouts in the original collection also appears in the test set of the fold that holds out its task. This gives 398 checkpoints on 39 tasks. The additional 185 rollouts have no matching validation role.
The five folds contribute 12, 53, 46, 33 and 42 rollouts. Estimates for the first fold rest on especially few observations.

For each rollout we average across 36 models trained with the task ($K$) and separately across the nine trained without it ($N$).
To measure $K$, we remove the focal task from validation and reselect both the training step and $\tau$. This leaves one fewer task for selection.
For $N$, the original choices already exclude it. A silent model contributes zero.
The lookup $L$ ranks action types by mean paired gain on training rollouts of the task and perturbation.
It averages entries within each type, then checkpoints within a rollout, then rollouts equally. A choice requires observations on at least two rollouts and a positive mean. It acts only at the first query and continues if the choice is unavailable.

Calibration uses the 0.52 success weight. For reporting we pool the 84 successful and 102 failed rollouts with weights 0.5888 and 0.4112, respectively.
For rollout difference $d_i$ with normalized weight $w_i$, the estimate is $G=\sum_i w_i d_i$.
We form a $t$ interval with 38 degrees of freedom and standard error
$\big[\frac{39}{38}\sum_t\{\sum_{i\in t}w_i(d_i-G)\}^2\big]^{1/2}$.
The second interval averages the five fold means equally with four degrees of freedom, preserving the relative rollout weights within each fold. Its center can differ from $G$.

We specified this supplement during training. We knew the pilot results, training and some validation metrics, a short fragment of one test file and the lookup's gain. We had not computed test gains for these models.
The resampling procedure reselects the training step and the threshold together.
The test requires at least 23 of 45 original thresholds below $+\infty$. A repeated advantage requires positive lower limits for both intervals on $K-N$ and positive differences in at least four folds.
Failing that, two upper limits below three points rule out an overestimate of that size under this test. Other outcomes leave the comparison undecided.
The models share training tasks, and the five folds give the units of the second interval.

\paragraph{Results on identical rollouts.}
Of 45 models, 36 have $\tau<+\infty$ and nine always continue. All five folds favor the familiar role, meeting both interval conditions. Removing the focal task changes the selected step in 105 of 1{,}404 model--task combinations, affecting 32 models.
Allowing the task into both selection steps gives a gap of 5.65 points. Reselecting both gives 3.00 points. With only physical actions the latter estimate is 3.21 points [1.69, 4.73] (\cref{tab:roles}).
The five fold differences $K-N$ are $+1.25,\,+2.97,\,+3.19,\,+3.43,\,+2.95$ points. The differences by training signal are A $+5.07$, B$'$ $+2.12$, B $+1.82$. All 45 validation estimates are at or below the matching lookup estimate under both selection rules.
The validation winner scores above the mean held-out gain in two of five folds under either selection (\cref{tab:picknine}).
These secondary comparisons have no multiplicity adjustment.

\begin{table}[!htbp]
\caption{\textbf{Scoring the same 186 rollouts with and without the task in training.} All entries are gains or differences in points. Both columns show 95\% intervals. The first clusters by task and the second weights folds equally. Physical actions allow only \cont{}, \act{retry} and \act{pregrasp}. The last four rows keep the epoch chosen with the focal task available for validation.}
\label{tab:roles}
\centering\small
\setlength{\tabcolsep}{5pt}
\begin{tabular}{@{}lll@{}}
\toprule
Training and selection & Weighted mean, task interval & Mean of five folds\\
\midrule
Trained with the task ($K$) & $+1.26\;[-1.21, 3.73]$ & $+1.73\;[-1.32, 4.77]$\\
Held out ($N$) & $-1.74\;[-3.81, 0.32]$ & $-1.03\;[-4.78, 2.71]$\\
$K-N$ & $+3.00\;[1.62, 4.39]$ & $+2.76\;[1.68, 3.83]$\\
Task-variant lookup ($L$) & $+8.70\;[3.97, 13.43]$ & $+9.42\;[4.63, 14.20]$\\
$K-L$ & $-7.44\;[-10.64, -4.25]$ & $-7.69\;[-10.90, -4.48]$\\
Lookup, physical actions only & $+6.34\;[1.47, 11.22]$ & $+4.57\;[-4.89, 14.03]$\\
\midrule
Physical actions only, $K$ & $+0.72\;[-2.15, 3.60]$ & $+0.96\;[-2.37, 4.30]$\\
Physical actions only, $N$ & $-2.49\;[-5.01, 0.03]$ & $-1.59\;[-6.18, 3.01]$\\
Physical actions only, $K-N$ & $+3.21\;[1.69, 4.73]$ & $+2.55\;[0.14, 4.97]$\\
Refit threshold only, $K$ & $+1.99\;[-0.59, 4.58]$ & $+2.37\;[-0.49, 5.24]$\\
Refit threshold only, $K-N$ & $+3.74\;[2.17, 5.30]$ & $+3.41\;[1.96, 4.85]$\\
Original choices, $K$ & $+3.91\;[1.02, 6.80]$ & $+4.37\;[0.62, 8.12]$\\
Original choices, $K-N$ & $+5.65\;[3.56, 7.75]$ & $+5.40\;[4.00, 6.80]$\\
\bottomrule
\end{tabular}
\end{table}
\begin{table}[!htbp]
\caption{\textbf{Can validation pick a supervisor?} Held-out gain of the validation winner compared with the average of the nine candidates per fold. Refit drops each focal task from the validation data used to select the epoch and threshold for measuring familiar-task gain. Both selections use the same held-out scores. Differences use unrounded values.}
\label{tab:picknine}
\centering\small
\setlength{\tabcolsep}{5pt}
\begin{tabular}{@{}crrrrr@{}}
\toprule
Fold & All nine & Top by original fit & Difference & Top after refit & Difference\\
\midrule
1 & $+2.97$ & $0.00$ & $-2.97$ & $0.00$ & $-2.97$\\
2 & $-4.27$ & $-9.22$ & $-4.95$ & $-6.02$ & $-1.75$\\
3 & $+0.73$ & $-0.95$ & $-1.68$ & $-0.95$ & $-1.68$\\
4 & $-3.63$ & $-1.85$ & $+1.79$ & $0.00$ & $+3.63$\\
5 & $-0.96$ & $+4.58$ & $+5.54$ & $+4.58$ & $+5.54$\\
\bottomrule
\end{tabular}
\end{table}

\paragraph{Interrupted training runs.}
Two jobs stopped partway through training, affecting ten runs across four groups. All ten restarted from the initial weights with their original splits, seeds and training settings. The interrupted runs had reached 310--340 of 558 updates. None had been scored on held-out tasks. Some validation metrics had been visible. We retained the same run list and excluded the interrupted logs and checkpoints from the comparison. The same restart rule applied after storage failures.

\section{Camera-Based Pregrasp}
\label{app:pregrasp}

\begin{figure}[!htbp]
\centering
\includegraphics[width=\textwidth]{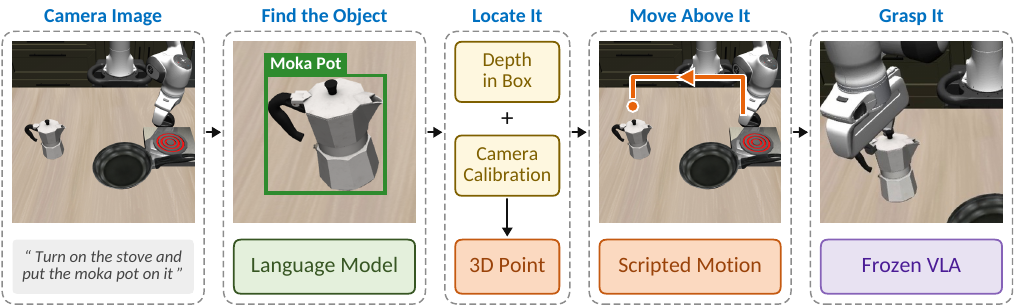}
\caption{\textbf{\act{pregrasp} finds its target from a camera image, without a simulator object pose.} The language model names the object and boxes it. Depth inside the box and the camera calibration give a 3D point. A script moves the open gripper above it, and the frozen VLA makes the grasp (schematic).}
\label{fig:localize}
\end{figure}

The language model first names the single object to be grasped or moved next, given the instruction and an image, and then returns a bounding box for it.
Depth pixels inside the box are back-projected with the camera calibration.
The script raises the arm, moves the open gripper above the target point, and lowers it to a hover height above the object. \Cref{fig:localize} follows these steps on one LIBERO-PRO scene.

On LIBERO-PRO the third-person camera is rendered with depth at $768\times768$.
Points inside the predicted box are kept if their depth lies within 12\,cm of the depth at the box center, and the horizontal target is the midpoint of their extent.
If fewer than 20 points remain, the center point with the median depth is used.
The hover height is 8\,cm above the object height estimated from the same points.
We require valid depth and a box with sides of at least 6 pixels that covers at most half the image. The target must lie 0.20 to 0.85\,m from the robot base and between 3\,cm below and 45\,cm above the estimated support surface.
On RoboTwin~2.0 the head camera ($320\times240$) is used, and the arm is chosen by the side on which the target lies.
Its depth comes from the renderer's position buffer and contains no sensor noise.
\Cref{tab:loc} reports localization error. On RoboCasa365 we combine two camera views. Of 456 queries, 34 (7.5\%) pass. The most frequent reason for rejection is that the two views disagree on the horizontal position (281 queries).

\begin{table}[!htbp]
\caption{Offline localization error of the object to be grasped. Simulator poses are used here for measurement only. They are not available to the method.}
\label{tab:loc}
\centering
\small
\begin{tabular}{@{}llcc@{}}
\toprule
Benchmark & Queries & Median error & Within 5\,cm\\
\midrule
LIBERO-PRO & all pick targets (516) & 1.2\,cm & 77.9\%\\
           & after the scene has changed & 2.0\,cm & 70.3\%\\
RoboTwin 2.0 & start of episode & 1.9\,cm & 95\%\\
             & during the episode & 2.8\,cm & 77\%\\
RoboCasa365$^{*}$ & all with a measured error (301 of 456) & 14.7\,cm & 18\%\\
            & passing all checks (32 of 34) & 5.9\,cm & 47\%\\
\bottomrule
\end{tabular}
\end{table}
{\footnotesize $^{*}$Horizontal distance to the object that the language model named, or to the nearest one if several share the name. An error in choosing the object is therefore not counted. The other queries have no error value, because no box was returned, the name matched no object in the scene, or the query was rejected early, so these errors are likely optimistic.}

\section{Effect of Untrained Interventions}
\label{app:when}

\begin{table}[!htbp]
\caption{LIBERO-PRO and RoboCasa365 results in \cref{tab:when}, with 95\% intervals from a bootstrap over tasks. All entries are percentage points relative to \cont{}, except the first row, which is its success rate in percent.}
\label{tab:whenci}
\centering
\small
\begin{tabular}{@{}lcccc@{}}
\toprule
& \multicolumn{2}{c}{LIBERO-PRO} & \multicolumn{2}{c}{RoboCasa365}\\
\cmidrule(lr){2-3}\cmidrule(l){4-5}
& Stalled & Regular & Stalled & Regular\\
\midrule
\cont{} & 26.9 [21.1, 32.6] & 59.6 [55.0, 64.0] & 52.1 [38.9, 63.9] & 68.3 [60.0, 76.1]\\
Mean over menu entries & $-1.7$ [$-4.3$, 1.0] & $-8.0$ [$-9.9$, $-6.0$] & $-8.2$ [$-13.5$, $-2.7$] & $-8.4$ [$-10.7$, $-6.2$]\\
\act{retry} & $-9.4$ [$-15.7$, $-3.0$] & $-25.1$ [$-31.4$, $-18.6$] & $-4.2$ [$-10.7$, 2.2] & $-23.0$ [$-30.6$, $-15.7$]\\
\act{rephrase} & $+0.3$ [$-1.7$, 2.2] & $+0.1$ [$-0.9$, 1.0] & $-8.8$ [$-15.6$, $-2.2$] & $+0.3$ [$-1.7$, 2.6]\\
\act{subgoal} & $+0.7$ [$-1.6$, 3.2] & $-2.2$ [$-4.2$, $-0.6$] & $-9.0$ [$-16.1$, $-2.1$] & $-9.0$ [$-12.1$, $-6.2$]\\
\act{pregrasp} & $-2.4$ [$-8.3$, 4.2] & $-19.0$ [$-25.3$, $-12.9$] & $-8.8$ [$-69.1$, 34.1] & $-30.1$ [$-48.9$, $-12.5$]\\
Best action, cross-validated & $+5.7$ [3.4, 8.4] & $+5.2$ [3.3, 7.4] & $+1.9$ [$-1.0$, 5.4] & $+0.9$ [$-0.7$, 2.5]\\
\bottomrule
\end{tabular}
\end{table}

\paragraph{RoboCasa365.}
Over all 456 checkpoints the mean over menu entries is $-8.3$ [$-10.8$, $-6.1$], or $-10.1$ [$-12.8$, $-7.4$] with equal weight for the four action types. The best action gains $+1.2$ [$-0.3$, 2.7]. Selecting and evaluating on the same runs gives $+10.1$, which is too high.
The difference between stalled and regular checkpoints is $+0.2$ [$-5.2$, 5.8] for the mean over the menu, $+18.8$ [9.1, 28.5] for \act{retry}, and $-9.1$ [$-15.8$, $-2.0$] for \act{rephrase}.
At 9 of the 308 regular checkpoints the robot also met the stall criterion. Counted as stalled, they change \act{retry} at stalls from $-4.2$ to $-5.5$ [$-12.3$, 0.8].
\act{pregrasp} was executed at only 7 stalled and 27 regular checkpoints, where its checks passed. At the others it does nothing and is left out of all rows, so the equal-weight mean there covers three types.

At stalled checkpoints \act{retry} may gain 9.6 points [0.1, 19.0], an exploratory result from one of several cells. It would break even at 64\% [42, 97], and the policy fails from 48\% of these checkpoints, so retrying at every stall is not shown to pay.

On RoboCasa365 some action beats \cont{} once at 12.2\% of checkpoints, and its advantage in the other run, 9.5 points [$-2.2$, 21.9], is not confirmed.

\paragraph{Open and closed gripper.}
\Cref{tab:gripper} splits \cref{fig:breakeven}a by the last gripper command before the checkpoint. We made this split after the closed-loop result. A closed command does not prove that an object is held.
\act{pregrasp} costs 12.1 points [2.3, 23.8] more with a closed gripper, and \act{retry} costs 14.6 [0.3, 26.4] less.

\begin{table}[!htbp]
\caption{Gain where the policy would have failed and cost where it would have succeeded, by gripper command, in points on LIBERO-PRO. $q^{\star}$ is the break-even precision (\%).}
\label{tab:gripper}
\centering
\small
\begin{tabular}{@{}llcccc@{}}
\toprule
Gripper & Action & $n$ & Gain & Cost & $q^{\star}$\\
\midrule
Open & \act{pregrasp} & 634 & 6.0 [3.2, 8.9] & 29.5 [17.7, 38.6] & 83 [72, 91]\\
 & \act{retry} & 679 & 0.0 [$-2.5$, 2.6] & 52.3 [35.8, 65.3] & 100 [94, 100]\\
Closed & \act{pregrasp} & 995 & 11.6 [4.4, 19.2] & 41.6 [34.0, 49.4] & 78 [67, 91]\\
 & \act{retry} & 1{,}060 & 0.9 [$-2.2$, 4.1] & 37.7 [29.2, 45.9] & 98 [90, 100]\\
\bottomrule
\end{tabular}
\end{table}

\paragraph{Rules by perturbation.}
Knowing the kind of perturbation, which our supervisor is not told, does not help either.
If the rules for each perturbation are learned again in every bootstrap draw, the interval widens to about $\pm4$ points, so small effects on new tasks remain possible.

\paragraph{More time.}
\phantomsection\label{app:foresee}
We made this analysis after all other LIBERO-PRO results were known, when an internal review asked how much of the cost is due to the step limit.
Each branch was run until success or until 150 steps past the official limit of 220 to 520 steps. We rescore the same branches in two ways.
In the first, every action, \cont{} included, gets the same extra steps. In the second, the steps of the scripted motion are not charged, while \cont{} keeps the official limit.
\Cref{tab:budget} shows that the gain of \act{pregrasp} grows more than its cost shrinks.
Scripted motion takes 29 steps in the median for \act{pregrasp} (10th to 90th percentile 16 to 54) and 32 (18 to 44) for \act{retry}.
Of the runs that \act{pregrasp} fails within the limit although \cont{} succeeds in both runs, 17\% finish within the extra 150 steps. For \act{retry} it is 19\%.
With 150 more steps the policy fails from 64\% [56, 73] of stalled checkpoints and 38\% [33, 43] of regular ones, and \act{pregrasp} changes success by $+1.2$ points [$-8.7$, 11.3] and $-13.8$ [$-20.7$, $-6.9$] there.
The checkpoints were still selected under the official limit. Branching had stopped on 220 rollouts whose first two checkpoints failed under every action, and in 43 of these some branch succeeds with the extra steps.

\begin{table}[!htbp]
\caption{Gain on failing runs, cost on successful runs, and break-even precision on LIBERO-PRO when branches get more time. ``Refunded'' does not charge the scripted motion. Intervals use separate bootstrap draws and can differ from \cref{sec:asymmetry} by a few tenths.}
\label{tab:budget}
\centering
\small
\setlength{\tabcolsep}{4pt}
\begin{tabular}{@{}llccc@{}}
\toprule
Action & Limit & Gain (points) & Cost (points) & Break-even (\%)\\
\midrule
\act{pregrasp} & official & 9.0 [4.5, 13.6] & 38.3 [31.6, 44.8] & 81 [72, 90]\\
 & refunded & 13.8 [8.3, 19.5] & 36.0 [29.5, 42.6] & 72 [62, 82]\\
 & $+50$ steps & 13.2 [7.3, 19.3] & 35.3 [28.6, 42.0] & 73 [62, 84]\\
 & $+100$ steps & 15.6 [9.2, 22.5] & 34.2 [27.6, 41.0] & 69 [58, 80]\\
 & $+150$ steps & 16.9 [10.2, 23.9] & 32.7 [26.0, 39.5] & 66 [55, 77]\\
\midrule
\act{retry} & official & 0.5 [$-1.5$, 2.4] & 41.8 [32.2, 50.4] & 99 [94, 100]\\
 & refunded & 2.4 [0.2, 4.7] & 37.3 [27.2, 46.7] & 94 [87, 100]\\
 & $+150$ steps & 5.6 [1.4, 10.0] & 35.1 [24.4, 45.7] & 86 [74, 97]\\
\bottomrule
\end{tabular}
\end{table}

The validation gain of \cref{sec:validation} hardly depends on the limit. With 150 more steps the supervisor gains 18.9 points [9.4, 28.9] instead of 19.2. A variant table rebuilt for this check gains 17.4 [7.7, 27.5], and 20.7 under the official limit.

\paragraph{What could be gained.}
We also asked, after the results, how much a chooser with a simulator could gain per rollout.
It runs \cont{}, \act{retry}, and \act{pregrasp} once from each checkpoint, acts at the first one where an intervention does better, and is scored in the other run.
On the 749 rollouts of \cref{sec:twelve} this gains 8.6 points ($t$ interval [5.3, 12.0]), weighted as in \cref{app:transfer}. On the 61 branched rollouts of the eight held-out tasks it gains 5.0 ($t$ interval [$-5.7$, 15.6]). The wide held-out interval leaves the available gain in \cref{sec:closedloop} uncertain.

\paragraph{A failure detector.}
We made this analysis after the closed-loop result and later repeated it under the other limits.
The detector uses logistic regression with a unit $\ell_2$ penalty on all coefficients, including the intercept, to predict whether \cont{} fails. Each of the 40 tasks is scored by a model fitted on the other 39.
The inputs include log gripper travel over the last 30 and 60 steps, the latest gripper command, and the number of gripper switches. We also include the fraction of the budget spent, steps left, a stall trigger indicator, and its product with the fraction spent.
\Cref{tab:budgetdet} takes the checkpoints with the highest predicted risk among the 1{,}629 where \act{pregrasp} was executed. A failing run is identified in one run of \cont{} and the effect is read from the other.
We replace missing travel values with the median, take $\log(1+x)$ of distances in centimeters, and standardize features over the full set. Training weights average one in each fit. The top fractions use cumulative rollout weight. ``Predicted'' inserts the failure rate of the selected checkpoints and the average gain and cost under the same limit into \cref{eq:net}.
The intervals in \cref{tab:budgetdet} resample tasks and keep the fitted detector fixed.

Under the official limit \act{pregrasp} rescues fewer of the most foreseeable failures. The size of this difference depends on how the inputs are coded, and for some codings its interval includes zero.
It need not be a property of such failures: in the top tenth the difference vanishes once the scripted motion is refunded or all branches get more time. In the top 30\% most of it remains.
With the motion refunded, the top tenth shows a net gain of 10.1 points [0.6, 19.8], a comparison that favors the intervention because \cont{} gets no extra time.

\begin{table}[!htbp]
\caption{\act{pregrasp} at the checkpoints where a failure detector is most confident, in points on LIBERO-PRO, under three step limits. \emph{Fail} is the share (\%) from which the policy fails. \emph{Net} is the average effect. The last column is the gain on failing runs among the other checkpoints minus that among the selected ones. The detector and the selection are the same in all rows.}
\label{tab:budgetdet}
\centering
\small
\setlength{\tabcolsep}{4pt}
\begin{tabular}{@{}llcccc@{}}
\toprule
Selected & Limit & Fail & Net & Predicted & Others minus selected\\
\midrule
Top 10\% ($n=196$) & official & 87.8 [82.7, 93.5] & $-0.8$ [$-6.6$, 5.5] & $+3.2$ & 8.0 [1.0, 14.1]\\
 & refunded & 87.8 [82.7, 93.5] & $+10.1$ [0.6, 19.8] & $+7.7$ & 0.0 [$-6.9$, 5.9]\\
 & $+150$ steps & 74.8 [62.2, 87.8] & $+9.2$ [$-6.7$, 24.4] & $+4.4$ & $-5.6$ [$-13.7$, 2.4]\\
\midrule
Top 20\% ($n=383$) & official & 82.6 [77.6, 88.2] & $-2.1$ [$-7.4$, 2.9] & $+0.7$ & 8.8 [1.7, 15.4]\\
 & refunded & 82.6 [77.6, 88.2] & $+4.7$ [$-2.0$, 12.0] & $+5.1$ & 4.9 [$-1.3$, 10.8]\\
 & $+150$ steps & 72.9 [63.6, 82.7] & $+3.1$ [$-7.2$, 14.1] & $+3.4$ & 4.1 [$-2.1$, 9.7]\\
\midrule
Top 30\% ($n=557$) & official & 76.0 [69.5, 82.7] & $-4.0$ [$-9.1$, 1.3] & $-2.4$ & 10.8 [2.9, 18.2]\\
 & refunded & 76.0 [69.5, 82.7] & $+1.9$ [$-4.0$, 8.5] & $+1.8$ & 7.8 [0.6, 14.3]\\
 & $+150$ steps & 68.2 [59.6, 78.0] & $+1.4$ [$-7.2$, 10.6] & $+1.1$ & 8.0 [1.9, 13.5]\\
\bottomrule
\end{tabular}
\end{table}

\paragraph{What a failure alarm selects.}
Let $S$ denote selection by the detector. Write $q=\Pr(y_c^{(i)}=0\mid S)$ and let $g_{a,S}$ and $\ell_{a,S}$ be the gain and cost in that subset.
The actual effect $D_{a,S}$ differs from the prediction using the overall rates by
\begin{equation}
 D_{a,S}-D_a(q)
 =\underbrace{q(g_{a,S}-g_a)}_{\text{failure component}}
 +\underbrace{(1-q)(\ell_a-\ell_{a,S})}_{\text{success component}} .
 \label{eq:alarm}
\end{equation}
The two terms reflect differences in how selected states respond to the action. This differs from the replay correction in \cref{eq:excess}, which changes the reference outcome used for scoring. Here both estimates already use the second continuation.

At the official limit the detector finds many likely failures. On the top tenth, repositioning gains 2.4 points on those failures, against 10.4 on the remaining failures. Relative to the prediction at the same failure rate, the smaller gain contributes $-5.7$ points. A smaller cost on likely successes returns 1.8 points. The observed effect falls 3.95 points below the prediction before rounding.

\begin{table}[!htbp]
\caption{\textbf{Where the alarm prediction changes.} The two signed terms in \cref{eq:alarm} sum to the observed effect minus the prediction, in percentage points. Net is the observed effect of repositioning over continuing. Each 95\% interval resamples tasks and refits the detector. Selection uses the same risk score under all three time limits within each draw.}
\label{tab:alarm}
\centering
\footnotesize
\setlength{\tabcolsep}{4pt}
\begin{tabular}{@{}llrrrr@{}}
\toprule
Top & Limit & Failure component & Success component & Sum & Net\\
\midrule
10\% & official & $-5.7$ [$-10.3$, $-0.9$] & $+1.8$ [$-2.3$, $5.6$] & $-4.0$ [$-9.5$, $2.4$] & $-0.8$ [$-10.1$, $5.7$]\\
 & refunded & $0.0$ [$-7.7$, $4.5$] & $+2.4$ [$-1.7$, $5.9$] & $+2.4$ [$-7.0$, $8.2$] & $+10.1$ [$-4.2$, $19.1$]\\
 & $+150$ & $+3.5$ [$-4.0$, $8.0$] & $+1.4$ [$-7.3$, $6.8$] & $+4.8$ [$-8.7$, $12.1$] & $+9.2$ [$-14.2$, $22.5$]\\
\midrule
20\% & official & $-4.8$ [$-8.1$, $-1.1$] & $+2.0$ [$-1.0$, $5.4$] & $-2.8$ [$-6.5$, $2.0$] & $-2.1$ [$-8.5$, $3.2$]\\
 & refunded & $-2.7$ [$-5.3$, $1.1$] & $+2.2$ [$-0.4$, $5.4$] & $-0.5$ [$-3.9$, $4.4$] & $+4.7$ [$-3.0$, $12.0$]\\
 & $+150$ & $-2.0$ [$-4.6$, $1.3$] & $+1.7$ [$-2.7$, $6.0$] & $-0.3$ [$-5.0$, $5.3$] & $+3.1$ [$-9.0$, $13.8$]\\
\midrule
30\% & official & $-4.3$ [$-7.0$, $-1.0$] & $+2.7$ [$-0.8$, $5.5$] & $-1.6$ [$-5.7$, $2.7$] & $-4.0$ [$-10.7$, $0.7$]\\
 & refunded & $-3.1$ [$-5.5$, $-0.2$] & $+3.2$ [$-0.2$, $5.9$] & $+0.1$ [$-4.0$, $4.1$] & $+1.9$ [$-5.6$, $7.2$]\\
 & $+150$ & $-2.9$ [$-4.8$, $-0.6$] & $+3.2$ [$-1.0$, $6.6$] & $+0.3$ [$-4.4$, $4.5$] & $+1.4$ [$-9.1$, $9.0$]\\
\bottomrule
\end{tabular}
\end{table}

\paragraph{Uncertainty from fitting the alarm.}
For \cref{tab:alarm} we resample 40 tasks with replacement 2{,}000 times. Within a draw, we refit the detector for each held-out task, excluding all copies of that task, then select the highest risks anew. We keep the rollout weights and the feature transformations fixed. Refitting the medians and standardization on the training tasks alone in the original sample yields the same top-tenth estimates.
Allowing the fitted alarm to vary widens the interval on the top-tenth net effect with a motion refund from [0.6, 19.8] to [$-4.2$, 19.1]. All nine intervals for the prediction gap include zero. We made this decomposition after seeing \cref{tab:budgetdet}. These comparisons are exploratory.

\paragraph{Tables for known variants.}
This analysis was also made after the other results were known.
For each rollout, the table holds the average effect of every action over the other rollouts of the same base task and perturbation. It acts once, at the first checkpoint where the best average is above zero.
It gains 6.2 points per rollout [3.2, 9.5] over all 40 tasks. It acts in 349 of 810 rollouts, with a better outcome in 99 and a worse one in 28. On RoboCasa365 a table keyed on the task and learned from the other rollouts of that task changes success by $-1.8$ points [$-3.8$, 0.1]. It acts in 75 of 228 rollouts, with a better outcome in 11 and a worse one in 19.
No two rollouts of a variant share an initial state.
Three checks change the size of the gain but not its sign.
Weights based on estimated success rates of each variant, instead of one rate for all, give 5.2 [2.2, 8.4].
Redrawing rollouts and learning the table again widens the interval by about a fifth.
If the ten variants with the largest gains are left out, which is a pessimistic check because they were picked by their gains, little remains (0.2 to 0.9 points under two other weightings).
A table keyed on the base task alone gains 2.3 points [$-0.2$, 5.1]. One learned from the same base task under the other perturbations changes success by $-2.4$ [$-4.8$, 0.0], computed with slightly different weights.

\paragraph{Noise.}
Comparing single runs over all checkpoints, an intervention turns failure into success in 3.7\% of comparisons on LIBERO-PRO and success into failure in 10.3\%.
Two runs of \cont{} differ in each direction in 2.7\%.
On RoboCasa365 these shares are 4.6\%, 12.9\%, and 3.9\%, so rescues are only slightly more frequent than flips between two runs of \cont{}.

\paragraph{Sampling limits.}
The weights to the natural success rate are approximate, because LIBERO-PRO rollouts were drawn with quotas on success and failure and only a share of the successful rollouts on RoboCasa365 was branched.
We collected RoboCasa365 rollouts three times. The first collection has 912 rollouts, two for each of 456 scenes of 152 tasks (a number that equals our 456 checkpoints only by coincidence). The second and third consist of 324 rollouts each, two for each of 162 of these scenes, from 74 tasks.
All RoboCasa365 results in \cref{tab:when} use the third collection, after the rendering fix. The first collection documents scene selection because its exposure to the fault is unknown. We discarded the second.
A scene was chosen if at least one of its two rollouts in the first collection had been branched, which favors harder scenes: there the policy completed 65.7\% of the rollouts of these scenes and 75.0\% of all 444 of the same tasks. Because the rendering fault may have affected both values, they are only a rough reference, also for the weights below. In the third collection the policy completes 67.0\%.
All 107 failed rollouts were branched, and 121 of the 217 successful ones, which were drawn with probability 0.34 and are weighted by its inverse. These weights give successful rollouts 77\% of the total, near the 75.0\% above.
The realized share of branched successes is higher, probably because the earlier draw had already influenced which scenes were included.
With weights from the realized counts (216/121, as one successful rollout reached no checkpoint), which give 67\%, \cont{} succeeds at 42.1\% of stalled and 59.8\% of regular checkpoints, the mean over menu entries is $-6.9$ [$-9.2$, $-4.7$] and the best-action gain $+1.5$ [$-0.2$, 3.3]. At stalled checkpoints the mean is $-5.8$ [$-10.8$, $-0.9$] with these weights and $-3.4$ [$-7.9$, 1.2] without any, so its size depends on the weighting.
Of the branched RoboCasa365 rollouts, 36 were abandoned after two checkpoints.
On LIBERO-PRO, 220 of 810 rollouts were abandoned after their first two checkpoints failed under every action, so later states of failing rollouts are missing and the averages over all checkpoints lean toward states the policy can still solve.
The best-action gain on the held-out LIBERO-PRO tasks is $+4.7$ ($t$ interval [$-0.0$, 9.4]) from 126 checkpoints on 8 tasks.

On RoboTwin~2.0, rollouts are collected in 160 units of 16 scene seeds each, two units for each of the 40 training tasks in each of the two conditions.
A unit branches at most 2 successful and 4 failed rollouts that reach a checkpoint. Further ones are only recorded, and the unit stops once both quotas are full.
The branched rollouts therefore contain more failures than the policy produces, and the number of rollouts per task depends on its success rate.

\paragraph{Actions without simulator object state.}
The LIBERO-PRO rows for \act{rephrase} and \act{subgoal} measure texts written with simulator object state (\cref{app:proposer}), not those of the test-time proposer.
We therefore repeated the best-action estimate with only \cont{}, \act{retry}, and \act{pregrasp}.
The gain is $+5.1$ [3.5, 6.9] at all checkpoints, $+4.8$ [2.4, 7.3] at stalled ones, $+5.1$ [3.3, 7.3] at regular ones, and $+2.9$ [$-0.7$, 6.7] on the held-out tasks.
With only \cont{} and the two language actions it is $+0.9$ [0.4, 1.5] at all checkpoints.
We added this analysis after seeing the estimates in \cref{tab:when}.

\paragraph{Gain and cost by subgroup.}
\Cref{tab:gaincost} gives the values behind \cref{fig:breakeven}a,b, and \cref{tab:subgroups} splits those of \act{pregrasp}.
The subgroups are exploratory.
One run of \cont{} can fail by chance at a state where the policy usually succeeds, which lowers the estimated gain. As a check, we also require the original rollout, which is one more run of \cont{} from the same state, to end the same way as the run that sorts the state.
\act{pregrasp} then gains 10.7 [6.8, 15.0], costs 39.1 [32.3, 45.7], and breaks even at 79\% [71, 86]. \act{retry} gains 2.6 [1.1, 4.4], costs 42.2 [32.7, 51.0], and breaks even at 94\% [90, 98].
The break-even precision on the 32 training tasks is 80\% [71, 89] for \act{pregrasp} (gain 9.6, cost 38.1) and 99\% [93, 100] for \act{retry} (gain 0.6, cost 42.3).
By suite, as used in \cref{tab:pilot}, it is 53\% [34, 71] and 92\% [78, 100] in the \textsc{Object} suite and 89\% [80, 96] and 100\% [94, 100] in the other three. Over all 40 tasks the values for \act{pregrasp} are 57\% [41, 72] in the \textsc{Object} suite and 90\% [82, 98] in the other three.
On the eight held-out tasks alone, \act{pregrasp} has a gain of only 1.2 [$-12.0$, 10.9], a cost of 41.2 [18.4, 62.8], and a break-even precision of 97\% [79, 100], from 114 checkpoints. The gain is 13.1 [0.0, 18.3] on the two \textsc{Object} tasks and $-6.0$ [$-17.4$, 4.5] on the other six.
Counting the 84 regular checkpoints that meet the stall criterion as stalled, \cont{} succeeds at 25.0\% [19.0, 30.8] of stalled checkpoints instead of 26.9\%, and \act{pregrasp} breaks even there at 86\% [62, 96] instead of 83\%.

\begin{table}[!htbp]
\caption{Effect of each action by what the policy does in the other run of \cont{}, in percentage points, with the break-even precision in percent. All LIBERO-PRO checkpoints at which the action was executed.}
\label{tab:gaincost}
\centering
\small
\begin{tabular}{@{}lccc@{}}
\toprule
Action & Policy would fail & Policy would succeed & Break-even\\
\midrule
\act{retry} & $+0.5$ [$-1.4$, 2.4] & $-41.8$ [$-50.6$, $-31.9$] & 99 [94, 100]\\
\act{rephrase} & $+0.6$ [$-0.6$, 1.7] & $-0.4$ [$-1.8$, 0.8] & 38 [0, 100]\\
\act{subgoal} & $+1.1$ [0.0, 2.2] & $-4.0$ [$-6.9$, $-1.2$] & 79 [54, 100]\\
\act{pregrasp} & $+9.0$ [4.7, 13.6] & $-38.3$ [$-45.2$, $-31.9$] & 81 [72, 90]\\
\quad stalled & $+4.9$ [1.0, 9.3] & $-23.6$ [$-35.7$, $-7.3$] & 83 [53, 97]\\
\quad regular & $+10.9$ [5.0, 16.9] & $-40.0$ [$-47.4$, $-33.3$] & 79 [69, 90]\\
\bottomrule
\end{tabular}
\end{table}

\begin{table}[!htbp]
\caption{\act{pregrasp} by suite and perturbation. \emph{Fail} is the failure rate of \cont{} in percent; the other columns are percentage points.}
\label{tab:subgroups}
\centering
\small
\begin{tabular}{@{}lcccc@{}}
\toprule
Subgroup & Checkpoints & Fail & Policy would fail & Policy would succeed\\
\midrule
\textsc{Long} & 480 & 51 & $+3.6$ [$-1.7$, 9.9] & $-40.3$ [$-54.2$, $-24.9$]\\
\textsc{Goal} & 454 & 46 & $+4.2$ [$-1.7$, 10.1] & $-41.2$ [$-50.9$, $-33.5$]\\
\textsc{Object} & 420 & 54 & $+20.0$ [12.3, 28.3] & $-26.3$ [$-39.9$, $-15.3$]\\
\textsc{Spatial} & 275 & 40 & $+8.1$ [$-2.1$, 19.3] & $-44.9$ [$-59.4$, $-28.6$]\\
\midrule
Instruction wording & 297 & 15 & $+3.0$ [$-2.7$, 9.4] & $-38.2$ [$-47.5$, $-28.2$]\\
Object attributes & 318 & 24 & $+2.5$ [$-5.6$, 13.2] & $-36.1$ [$-45.6$, $-27.5$]\\
Object positions & 513 & 67 & $+8.5$ [3.1, 14.0] & $-35.8$ [$-53.7$, $-23.9$]\\
Task & 501 & 75 & $+12.0$ [5.2, 20.0] & $-47.9$ [$-60.9$, $-32.2$]\\
\bottomrule
\end{tabular}
\end{table}

\paragraph{Gain and cost on RoboCasa365.}
\Cref{tab:gaincostrc} applies the same split to the 456 RoboCasa365 checkpoints. The analysis code is that of LIBERO-PRO with other data and weights. We ran it after seeing the averages in \cref{tab:when}, and its cells are exploratory.
Only the first two runs of each action are used, and the sampling limits above apply.
\act{pregrasp} was executed at only 34 checkpoints and is not split.
If an earlier run from the same state told us whether the policy fails, no single action would have a confirmed gain per checkpoint over all 456 checkpoints: $+0.8$ [$-0.8$, 2.5] for \act{retry}, $+1.1$ [$-0.3$, 2.5] for \act{rephrase}, and $+0.3$ [$-1.3$, 1.8] for \act{subgoal}. At stalled checkpoints \act{retry} would gain $+4.6$ [0.0, 9.0], a borderline and exploratory value.

\begin{table}[!htbp]
\caption{Gain, cost, and break-even precision on RoboCasa365, as in \cref{tab:gaincost}. \emph{Fail} is the failure rate of \cont{} in percent. The break-even precision is set to 100 where the gain is not positive.}
\label{tab:gaincostrc}
\centering
\small
\begin{tabular}{@{}lccc@{}}
\toprule
Action & Policy would fail & Policy would succeed & Break-even\\
\midrule
\multicolumn{4}{@{}l}{\emph{All 456 checkpoints (Fail 36.1)}}\\
\act{retry} & $+2.1$ [$-2.3$, 6.6] & $-29.2$ [$-38.4$, $-20.9$] & 93 [81, 100]\\
\act{rephrase} & $+2.9$ [$-0.9$, 6.7] & $-5.1$ [$-9.3$, $-1.1$] & 64 [32, 100]\\
\act{subgoal} & $+1.0$ [$-3.6$, 5.1] & $-14.6$ [$-19.8$, $-9.9$] & 94 [74, 100]\\
\midrule
\multicolumn{4}{@{}l}{\emph{148 stalled checkpoints (Fail 47.9)}}\\
\act{retry} & $+9.6$ [0.1, 19.0] & $-16.9$ [$-28.7$, $-7.5$] & 64 [42, 97]\\
\act{rephrase} & $+3.8$ [$-2.0$, 10.2] & $-20.4$ [$-29.0$, $-10.4$] & 84 [64, 100]\\
\act{subgoal} & $+5.3$ [$-0.8$, 11.5] & $-22.1$ [$-32.3$, $-9.9$] & 81 [63, 100]\\
\midrule
\multicolumn{4}{@{}l}{\emph{308 regular checkpoints (Fail 31.7)}}\\
\act{retry} & $-2.1$ [$-7.3$, 2.5] & $-32.7$ [$-42.3$, $-23.6$] & 100 [93, 100]\\
\act{rephrase} & $+2.4$ [$-2.6$, 7.0] & $-0.7$ [$-3.2$, 2.0] & 22 [0, 100]\\
\act{subgoal} & $-1.5$ [$-7.6$, 4.1] & $-12.5$ [$-16.9$, $-8.6$] & 100 [75, 100]\\
\bottomrule
\end{tabular}
\end{table}

\paragraph{Simple rules.}
Leaving one task out at a time, we obtain a gain per checkpoint of $-0.6$ [$-1.3$, 0.1] for one fixed action and $-0.8$ [$-1.4$, $-0.1$] for a rule based on checkpoint type. A rule based on perturbation gains $+0.1$ [$-0.5$, 0.8]. Adding checkpoint type gives $+0.0$ [$-0.8$, 0.9], while adding the suite instead gives $+0.0$ [$-2.0$, 1.8]. A rule based on whether the checkpoint occurs at step 60 gives $-0.7$ [$-1.5$, 0.1].

\textbf{Rendering on LIBERO-PRO.} LIBERO-PRO uses the same rendering library as RoboCasa365, where a fault damaged images (see below). Here each context remains current when released, which avoids that fault. A separate source of pixel variation appears in \cref{app:lift}. We found no damaged image in 1{,}205 probe episodes, most of them short and with random actions. Images of the evaluation itself were not stored.

\textbf{Rendering on RoboCasa365.} When an old rendering context was released, the simulator's rendering code could delete the frame buffer in use, so later images were read from unwritten memory. Of the 449 checkpoints in the second collection, 145 are known to be affected, 134 are verified clean, and 170 cannot be verified. The first collection was not checked in this way. We discarded the second and collected its 324 rollouts again with a corrected renderer, which gave 456 checkpoints and 8{,}628 branches (\cref{tab:whenci}). Every branch ran until success or the step limit.
An old context is now made current before it is released, and the context in use is then restored.
Before each read, the array that receives the image is filled with a known color. If a pixel stays unwritten, the depth is out of range, or the frame buffer is missing, the image is rendered again, at most twice, and otherwise the rollout is repeated.
No fault occurred in 13.6 million reads, although 102 times an old context came up for release while another one was in use, the situation that caused the fault. A separate check of the images at 283{,}111 policy calls found no damaged one.

\section{Why Interventions Lose Ground in the Pilot}
\label{app:pilot}

\begin{figure}[!htbp]
\centering
\includegraphics{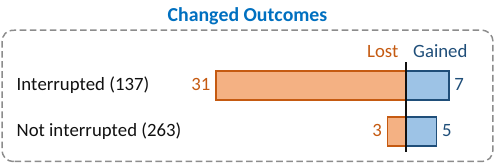}
\caption{\textbf{Changed outcomes in the 400-pair pilot.} Number of pairs in which the supervised run fails where the VLA alone succeeds (left) or succeeds where it fails (right). Pairs are split by whether the supervisor interrupted, with the number of pairs in parentheses.}
\label{fig:pilotgate}
\end{figure}

\begin{table}[!htbp]
\caption{Interrupted episodes in the original pilot on held-out tasks, by suite and action. \emph{Fail} is the share that the VLA alone fails under the same seeds. $q^{\star}$ is the break-even precision measured on the 32 training tasks, for the same suites. \emph{Net} is rescued minus broken episodes. One further interruption used \act{subgoal} and changed nothing.}
\label{tab:pilot}
\centering
\footnotesize
\setlength{\tabcolsep}{3.3pt}
\begin{tabular}{@{}llccccr@{}}
\toprule
Suite & Action & Ep. & Fail & $q^{\star}$ & Resc./Brok. & Net\\
\midrule
\textsc{Object} & \act{pregrasp} & 57 & 56\% & 53\% & 6 / 11 & $-5$\\
 & \act{retry} & 34 & 47\% & 92\% & 1 / 13 & $-12$\\
Other three & \act{pregrasp} & 25 & 76\% & 89\% & 0 / 4 & $-4$\\
 & \act{retry} & 20 & 60\% & 100\% & 0 / 3 & $-3$\\
\midrule
\multicolumn{2}{@{}l}{Together} & 136 & 58\% & & 7 / 31 & $-24$\\
\bottomrule
\end{tabular}
\end{table}

\paragraph{Execution and outcomes.}
The pilot pairs 400 starts under identical weights, seeds and deadlines. All 764 queries follow the score rule.
On 43 held-out checkpoints filtered by outcome as in validation, the offline gain was $-9.9$ points ($t$ interval [$-21.8$, 1.9]).
Closed-loop success changed from 213 to 191 of 400, or $-5.5$ points (task $t$ interval [$-12.7$, 1.6], task bootstrap [$-11.5$, $-0.5$]).
We use the $t$ interval for inference with eight tasks.
Of 137 interrupted pairs, seven improved and 31 worsened. Of 263 uninterrupted pairs, five improved and three worsened (\cref{fig:pilotgate}). The total change is $-24+2=-22$ episodes.
Two tasks account for 91 interventions. The reset accounts for 15 of the 24 net losses among interruptions but had contributed only 0.3 points to the validation gain.

\paragraph{Details of the validation.}
At all 20 validation checkpoints where the supervisor chose \act{pregrasp}, \cont{} had failed in every recorded run.
On the set filtered by outcome the supervisor gains 18.3 points even without a threshold, although always taking one fixed action would lose.

On the 102 validation rollouts the supervisor gains 19.2 points [8.7, 30.4] and the lookup table of \cref{sec:traps}, keyed on task and perturbation type, gains 19.7 [8.6, 31.4]. The supervisor minus the table is $-0.4$ [$-5.5$, 4.3]. Counting the rollouts dropped by the outcome filter as not acted on, the supervisor gains 9.2 points [3.9, 15.3] over all 174 (200{,}000 task resamples). The table intervenes in 25 of the 26 rollouts in which the supervisor does. A table that knows only the task gains 5.9 points [$-5.3$, 18.6], so matching the supervisor also takes the perturbation type, which the supervisor is not told but may infer from the instruction and the images.

\paragraph{Which runs it interrupted.}
Of the 137 interrupted episodes, 80 fail under the VLA alone. Interrupting as many episodes at random within each variant would give 77.3 on average, with 95\% of draws between 75 and 80.
In 113 of the 137 interventions, every episode of the variant was interrupted or all plain outcomes of the variant agree, so the number of failing runs among the 137 could only lie between 72 and 82.
Of the other 24 episodes, 14 fail, against 11.3 expected when episodes are drawn at random within each variant.
The first score difference in an episode separates plain failures from successes with an area under the curve of 0.547 [0.46, 0.65].

In the first row of \cref{tab:pilot} the share of failing runs is slightly above $q^{\star}$, whose interval is [34, 71], and the net is still negative.

\paragraph{Familiar instructions.}
In 99 episodes the instruction also occurs in the training or validation data. Success falls from 43 to 26 there and from 170 to 165 in the other 301. The concentration of repeated instructions in \textsc{Object} confounds repetition with suite.

\paragraph{What the branches predict.}
The branches of the training tasks predict a loss for these interventions, but not its size.
With the gain and cost of \cref{eq:net} pooled over suites, the expected net loss is 18 episodes [13, 23]. Matched by suite it is 9 [3, 15], well short of the observed 24. These estimates were formed after the fact, and their intervals leave out the noise of the 136 episodes.
We therefore do not know how much of the loss is due to timing and how much to the choice of action, and $q^{\star}$ is too imprecise to predict single rows of \cref{tab:pilot}.

\begin{table}[!htbp]
\caption{Closed-loop outcomes on 400 held-out episodes by the moment and kind of intervention, as numbers of successes. The subgroups were formed after the fact.}
\label{tab:pilotfull}
\centering
\small
\begin{tabular}{@{}lccccc@{}}
\toprule
& Episodes & Plain & Supervised & Rescued & Broken\\
\midrule
All & 400 & 213 & 191 & 12 & 34\\
No intervention & 263 & 156 & 158 & 5 & 3\\
Intervention & 137 & 57 & 33 & 7 & 31\\
\midrule
\quad step 60, not stalled & 65 & 28 & 5 & 2 & 25\\
\quad later, not stalled & 51 & 26 & 26 & 5 & 5\\
\quad stalled & 21 & 3 & 2 & 0 & 1\\
\midrule
\quad \act{pregrasp} & 82 & 31 & 22 & 6 & 15\\
\quad \act{retry} & 54 & 26 & 11 & 1 & 16\\
\bottomrule
\end{tabular}
\end{table}

\Cref{tab:pilotfull} shows where the episodes were lost.
Of the net 24 episodes lost by interventions, 23 were lost at step 60, the first regular checkpoint.
Leaving out any one task gives a change between $-3.1$ and $-6.6$ points.
In the \textsc{Goal} and \textsc{Spatial} suites, runs without an intervention are not exactly repeatable, which explains the changes among episodes without one.

\paragraph{Match with the branches.}
For 136 of the interventions the branch data contain the same task, action, and kind of checkpoint. The success rates recorded there predict 36.9 successes after the intervention, and 33 were observed. With the perturbation matched as well, 24.8 are predicted and 30 observed for 132 interventions.
Many cells are small, so this would miss a moderate difference.
Afterwards, 20 stored states with 140 actions were scored by both the closed-loop system and the offline scorer. The largest difference was $4.8\times10^{-6}$ and no decision changed. Live image capture, text proposals, and object localization were not covered by this check.

\paragraph{Predicting the loss from the branches.}
For each of the 136 interventions with \act{pregrasp} or \act{retry}, we take the average effect recorded on the 32 training tasks, either given that the policy fails or succeeds (using the plain outcome of the episode) or without this condition (\cref{tab:predict}).
The result depends on which branches are averaged, because the \textsc{Object} suite has both the largest gain and most of the interventions.
All of this was computed after the closed-loop result.

\begin{table}[!htbp]
\caption{Net change in episodes predicted from the branches of the training tasks. Observed: $-24$. Intervals resample the training tasks and do not include the noise of the 136 episodes.}
\label{tab:predict}
\centering
\small
\begin{tabular}{@{}lcc@{}}
\toprule
Averages taken over & Given failure or success & Unconditional\\
\midrule
All suites & $-17.7$ [$-23.1$, $-13.0$] & $-24.5$ [$-31.3$, $-18.8$]\\
Same suite & $-9.0$ [$-14.9$, $-3.5$] & $-14.2$ [$-22.4$, $-6.8$]\\
Same perturbation & $-17.0$ [$-22.5$, $-12.3$] & $-22.2$ [$-29.3$, $-16.6$]\\
Same suite, step 60 or not & $-8.3$ [$-14.3$, $-3.2$] & $-13.8$ [$-22.3$, $-5.7$]\\
\bottomrule
\end{tabular}
\end{table}

\paragraph{Validation of the same supervisor.}
On the 154 filtered validation checkpoints, 20 of the 26 interventions were \act{pregrasp}, with 19 better outcomes and none worse, and 6 were \act{retry}, with 2 better and 2 worse.
If the 222 unscored checkpoints are counted against the supervisor in the worst way, the gain over all 174 rollouts is $+6.9$ instead of $+9.2$.
On all 376 validation checkpoints the lookup table gains $+8.3$ [2.5, 15.0]. A table that knows only the task and not the perturbation gains $+5.9$ [$-5.3$, 18.6] on the filtered set.
We tried several table definitions, and the choice of task and perturbation was not fixed in advance.
On 43 checkpoints of the held-out tasks, with the same outcome filter, the supervisor's gain was already negative before the closed-loop run ($-9.9$, $t$ interval [$-21.8$, 1.9]). We started the run without using this as a stopping condition.

\section{Which Analyses Were Planned}
\label{app:claims}

\Cref{tab:claims} lists our main results and when their analysis was fixed. ``Planned'' means that the rule was fixed before this result was computed. The branch data themselves had already been used. Intervals are not adjusted for the number of analyses.

\begin{table}[!htbp]
\caption{Timing of the main analyses. Rows refer to LIBERO-PRO unless a comparison covers multiple benchmarks.}
\label{tab:claims}
\centering
\footnotesize
\begin{tabular}{@{}p{0.36\textwidth}p{0.21\textwidth}p{0.38\textwidth}@{}}
\toprule
Result & Data & Analysis fixed\\
\midrule
Average effect at stalled and regular checkpoints (\cref{tab:when}) & 1{,}739 checkpoints, 40 tasks & Planned\\
Gain, cost, and break-even precision (\cref{fig:breakeven}a,b) & The same & After the pilot\\
Gripper split, failure detector (\cref{app:when}) & The same & After the pilot\\
Sorting by two runs (\cref{app:when}) & The same & After the pilot analyses\\
Step limit, possible gain (\cref{app:foresee}) & The same, 150 more steps & After the pilot analyses\\
Replay contribution (\cref{tab:reuse}) & Three benchmarks & After the matched comparison and the corresponding RoboTwin test\\
Matched motions (\cref{tab:matched}) & 1{,}629 shared checkpoints & After the horizon analysis\\
Validation gain of the learned supervisor & 102 validation rollouts & Planned\\
Lookup table for known variants & The same; all 810 rollouts & After the pilot\\
Closed loop, bootstrap interval & 400 paired episodes, 8 tasks & Planned; the $t$ interval was added later\\
Twelve supervisors on tasks left out & 749 rollouts, 32 tasks & Planned after the pilot\\
Object list (\cref{app:positions}) & Same rollouts, 12 more models & Before the reference runs finished\\
Decision rules (\cref{tab:decision}) & Same 12 models, six rules & Retrospective, fixed model scores\\
The same rollouts, trained and not trained & 174 rollouts & After the result of the 12 supervisors\\
Closed-loop gap (\cref{fig:transfer}) & 1{,}408 fresh pairs & Planned after the pilot, before new runs\\
Checks with and without a stall (\cref{app:dispatch}) & 2{,}543 queries in those pairs & After observing the group difference\\
Alarm decomposition (\cref{tab:alarm}) & 1{,}629 checkpoints & After the alarm and horizon analyses\\
Training signals (\cref{tab:signal}) & 40 tasks, five folds & Revised twice before training\\
First correction (\cref{tab:choice}) & 749 rollouts here, also two other benchmarks & After the calibration scores, wording control after type shares\\
Retry rules (\cref{app:controls}) & 1{,}600, 2{,}500 and 2{,}000 starts & Before paired results on each benchmark\\
Changing train/test roles (\cref{tab:roles}) & 186 rollouts, 39 tasks & Fixed during training, before computing test gains\\
Query schedules on RoboTwin (\cref{app:independent}) & 2{,}000 starts, three arms & One comparison fixed before launch\\
Second RoboTwin sample (\cref{app:replication}) & 2{,}000 starts & Controller and conditions fixed from the first sample\\
Supervisors trained with and without a task (\cref{app:matchedtasks}) & 512 starts, 32 tasks & Design fixed before outcome analysis\\
Three training seeds (\cref{tab:seeds}) & 1{,}408 starts, three adapters & Protocol before launch, with the earlier results on these starts known; comparisons with the first threshold and between seeds, and the row without \textsc{Object}, after the outcomes\\
Second rotation (\cref{tab:rotation}) & 2{,}048 starts, 32 tasks & Sample and primary contrast before launch, after the first rotation; choice of variant or state after the outcomes\\
First-round controllers (\cref{tab:roundone}) & 1{,}180 starts & After the checkpoint studies\\
Dispatch and contact (\cref{tab:livecontrol}) & 320 and 300 starts & After the first-round results\\
Second-round controllers (\cref{tab:live}) & 2{,}260 starts & Code and criterion before the first outcome; rules and thresholds after the first round\\
Checkpoint effects against the closed loop (\cref{tab:carry}) & 14 samples & After the outcomes of these samples\\
One input at a time (\cref{tab:inputs}) & 1{,}280 starts & Sample and two primary comparisons before launch, after the second round; current-image rerun after launch, before outcomes; most of its comparisons with other arms after the outcomes; no-image rerun designed after the outcomes\\
Pregrasp at the first stall (\cref{tab:firstreach}) & 2{,}000 starts & Sample, primary comparison and multipliers before launch, with earlier results on these tasks known; screening step added before outcomes; split by VLA outcome after them\\
RoboTwin follow-ups (\cref{tab:followup}) & 800 and 1{,}200 starts & Code before the first outcome of each; rules after the second round; no criterion\\
Sorting by two runs across benchmarks (\cref{tab:agree}) & Three benchmarks & After the replay analysis\\
\bottomrule
\end{tabular}
\end{table}

\section{Recovery on Repeated Continuations}
\label{app:reuse}

\paragraph{A replay identity.}
Consider a fixed action, a fixed horizon, and the population of checkpoints where the action was available.
Write $C_i$ for the binary outcome of continuation $i$ and $A_j$ for the outcome of the correction in repeat $j$. Each checkpoint contributes both $(i,j)=(1,2)$ and $(2,1)$ with equal weight.
Let $p=\Pr(C_i=0)$, with $0<p<1$, and $m=\Pr(C_i=0,C_j=1)$. By symmetry $m=\Pr(C_i=1,C_j=0)$ even in a finite sample.

The raw recovery rate $\tilde g_a=\mathbb E[A_j\mid C_i=0]$ asks how often the corrected run succeeds after the first continuation fails.
The raw disruption rate $\tilde\ell_a=\mathbb E[1-A_j\mid C_i=1]$ asks how often it fails after the first continuation succeeds.
Both are observable rates. To measure the change relative to continuing, we keep the same groups and the very same correction runs and replace only the reference outcome.
Subtracting \cref{eq:gain,eq:cost} from these two rates gives
\[
  \tilde g_a-g_a=\mathbb E[C_j\mid C_i=0]=m/p,\qquad
  \tilde\ell_a-\ell_a=\mathbb E[1-C_j\mid C_i=1]=m/(1-p).
\]
This proves \cref{eq:replay} without assuming independent action outcomes. For example, substituting a second continuation for the correction gives $g_a=\ell_a=0$, even if both raw rates are positive. The correction concerns attribution within outcome groups. It leaves the overall success difference unchanged because $p\,\tilde g_a-(1-p)\tilde\ell_a=p\,g_a-(1-p)\ell_a$.

\begin{figure}[!htbp]
\centering
\includegraphics[width=\textwidth]{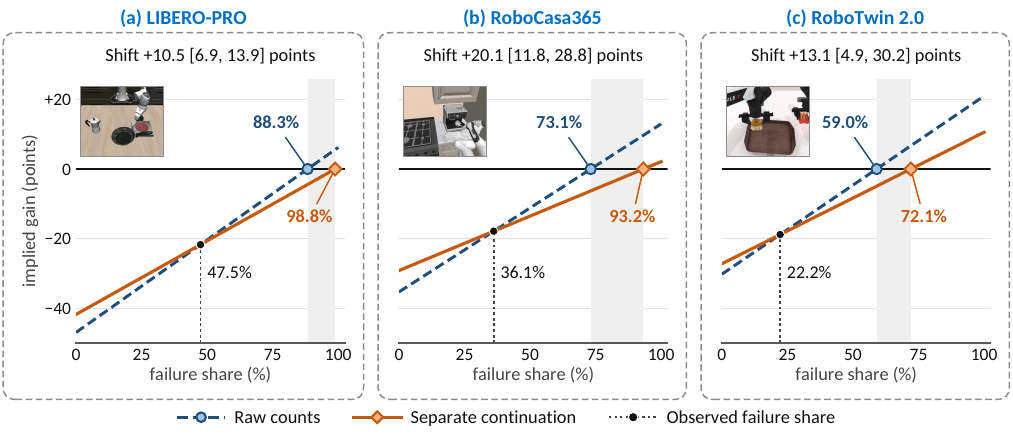}
\caption{\textbf{A second continuation raises the break-even precision for a reset on all three benchmarks.}
Each line varies the failure share among interruptions while holding conditional rates fixed. We use the first two repeats in each panel. The lines meet at the observed failure share of all eligible checkpoints (black dot). Between the two zero crossings (shaded), raw counts imply a benefit while the separate replay implies a loss. Labels give point estimates. Intervals at the top of each panel are paired 95\% task bootstrap intervals for the shift, as in \cref{tab:reuse}. The curves illustrate \cref{eq:excess} and do not measure a deployed detector. Photos show one task from each benchmark.}
\label{fig:reference}
\end{figure}

\paragraph{Why the two estimates cross.}
For each action, subtract the two expressions for implied gain at failure share $q$ (\cref{fig:reference}).
\begin{equation}
\widetilde D_a(q)-D_a(q)=q\frac{m}{p}-(1-q)\frac{m}{1-p}
                     =\frac{m(q-p)}{p(1-p)}.
\label{eq:excess}
\end{equation}
The gap is linear in the failure share. Both lines hold conditional rates fixed. A deployed supervisor can change those rates by selecting different states (\cref{tab:budgetdet}).

\paragraph{Effect on the break-even precision.}
For positive $g_a,\ell_a$, let $\tilde q_a$ denote the break-even precision calculated from the raw rates. Substitution gives
\[
 \tilde q_a=\lambda q_a^\star+(1-\lambda)p,\qquad
 \lambda=\frac{g_a+\ell_a}{g_a+\ell_a+m/[p(1-p)]}.
\]
Thus the raw estimate moves toward the cohort failure rate. When the action loses on average, using the raw rates understates the precision required to break even. If it helps on average, the direction reverses. These identities compare two ways of scoring the same cohort. Predicting the effect of a supervisor with either threshold requires that its selected states have the assumed conditional gain and cost.

\begin{table}[!htbp]
\centering
\caption{\textbf{Replay variation changes how much recovery we credit to the action.} On the same checkpoints, raw recovery and disruption rates ($\tilde g,\tilde\ell$) include ordinary run-to-run changes. Using a second continuation gives $g,\ell$. Rates and break-even precisions are shown on a 0--100 scale. The last column gives the paired change in break-even precision in percentage points with a 95\% task bootstrap interval.}
\label{tab:reuse}
\small
\setlength{\tabcolsep}{5pt}
\begin{tabular}{@{}lrrrrrrrl@{}}
\toprule
Action & $n$ & $\tilde g$ & $g$ & $\tilde\ell$ & $\ell$ & $\tilde q$ & $q^\star$ & $q^\star-\tilde q$\\
\midrule
\multicolumn{9}{@{}l}{\emph{LIBERO-PRO}}\\
\act{pregrasp} & 1629 & 14.2 & 9.0 & 43.2 & 38.3 & 75.2 & 81.0 & 5.8 [3.2, 9.4]\\
\act{retry} & 1739 & 6.2 & 0.5 & 46.9 & 41.8 & 88.3 & 98.8 & 10.5 [6.9, 13.9]\\
\act{rephrase} & 1739 & 6.3 & 0.6 & 5.5 & 0.4 & 46.7 & 38.3 & $-8.4$ [$-46.5$, 53.2]\\
\act{subgoal} & 1739 & 6.8 & 1.1 & 9.1 & 4.0 & 57.4 & 78.9 & 21.5 [4.0, 38.2]\\
\midrule
\multicolumn{9}{@{}l}{\emph{RoboCasa365}}\\
\act{retry} & 456 & 13.0 & 2.1 & 35.3 & 29.2 & 73.1 & 93.2 & 20.1 [11.8, 28.8]\\
\act{rephrase} & 456 & 13.8 & 2.9 & 11.2 & 5.1 & 44.9 & 63.5 & 18.6 [$-4.1$, 53.5]\\
\act{subgoal} & 456 & 11.8 & 1.0 & 20.8 & 14.6 & 63.8 & 93.8 & 30.1 [14.9, 40.6]\\
\midrule
\multicolumn{9}{@{}l}{\emph{RoboTwin 2.0}}\\
\act{retry} & 915 & 21.0 & 10.6 & 30.2 & 27.2 & 59.0 & 72.1 & 13.1 [4.9, 30.2]\\
\act{pregrasp} & 506 & 42.6 & 34.6 & 25.8 & 23.7 & 37.7 & 40.7 & 2.9 [$-0.3$, 33.0]\\
\bottomrule
\end{tabular}
\end{table}

We added this diagnostic after the paired motion analysis. We use the first two repeats, the original rollout weights and the same action coverage as \cref{tab:gaincost,tab:gaincostrc,tab:rtcheck}. We resample whole tasks 20{,}000 times and recompute both quantities in each draw, using the boundary convention in \cref{sec:estimators}. We report percentile intervals without multiplicity correction. Within one benchmark, actions with identical coverage have the same replay terms up to rounding. For \act{retry} the extra recovery credited by the raw rate is 5.7 points [3.8, 7.7] on LIBERO-PRO, 10.8 [7.4, 14.9] on RoboCasa365 and 10.4 [5.7, 16.6] on RoboTwin.

The original action intervals in \cref{tab:gaincost,tab:gaincostrc} used 2{,}000 task draws. The code reproduces all seven full-action rows with those draws.
For the same 2.13-point gain on RoboCasa365, the original interval is $[-2.3,6.6]$ after rounding. The 20{,}000 paired draws here give $[-2.47,6.60]$.

\textbf{Extension to RoboTwin.}
After seeing the results in \cref{tab:rtcheck}, we applied the same calculation to both motions, grouping by one continuation.

\paragraph{How the shift depends on the grouping.}
\Cref{tab:reuse} sorts states by one continuation and scores against the other. A stricter rule keeps a checkpoint only when the original rollout and one replayed continuation agree, and still scores the correction against the other replay. \Cref{tab:agree} repeats the calculation for \act{retry}. The raw rate now compares the correction with the continuation that formed the group. The stricter rule classifies 95\%, 89\% and 97\% of the weighted pairs.
The shift in break-even precision falls from 10.5 to 3.0 points on LIBERO-PRO and from 20.1 to 10.8 on RoboCasa365. On RoboTwin 2.0 it falls from 13.1 to $-0.1$ [$-2.7$, 3.0]. The estimated gain rises under the stricter rule on all three benchmarks, by 2.1, 2.8 and 6.1 points, and the paired interval for RoboCasa365 includes zero.
The size of the shift therefore depends on how likely failures are identified. We report $q^\star$ under both rules and do not treat the shift as a constant of the benchmark.

\begin{table}[!htbp]
\centering
\caption{\textbf{Sorting by two agreeing runs shrinks the shift.} \act{retry} on the checkpoints of \cref{tab:reuse}. ``One run'' sorts by one replayed continuation. ``Two runs'' requires the original rollout and that continuation to agree. Both score against the other replay. Rates are on a 0--100 scale with 95\% task bootstrap intervals from 2{,}000 draws.}
\label{tab:agree}
\small
\setlength{\tabcolsep}{5pt}
\begin{tabular}{@{}llrrrrl@{}}
\toprule
Benchmark & Sorting & $g$ & $\ell$ & $\tilde q$ & $q^\star$ & $q^\star-\tilde q$\\
\midrule
LIBERO-PRO & One run & 0.5 [$-1.5$, 2.5] & 41.8 & 88.3 & 98.8 & 10.5 [7.0, 14.0]\\
 & Two runs & 2.6 [1.2, 4.3] & 42.2 & 91.2 & 94.2 & 3.0 [1.6, 5.0]\\
RoboCasa365 & One run & 2.1 [$-2.5$, 6.7] & 29.2 & 73.1 & 93.2 & 20.1 [11.9, 28.8]\\
 & Two runs & 5.0 [1.7, 8.7] & 30.1 & 75.0 & 85.9 & 10.8 [6.6, 16.7]\\
RoboTwin 2.0 & One run & 10.6 [0.8, 18.7] & 27.2 & 59.0 & 72.1 & 13.1 [4.8, 29.3]\\
 & Two runs & 16.7 [8.6, 23.0] & 27.5 & 62.3 & 62.2 & $-0.1$ [$-2.7$, 3.0]\\
\bottomrule
\end{tabular}
\end{table}

At 915 checkpoints, a reset succeeds in 20.98\% of runs selected by a failed continuation. Another continuation succeeds in 10.42\%. The difference before rounding is 10.55 points [0.70, 19.08].
The paired shift of 13.1 points in \cref{fig:reference}c concerns how to score the same resets. The separate test of whether cost exceeds gain uses both grouping rules and the task deletion interval (\cref{app:rtcomparison}). That comparison remains undecided.

\section{Paired Comparisons of Two Corrective Motions}
\label{app:match}

This exploratory analysis uses the 1{,}629 of 1{,}739 LIBERO-PRO checkpoints with two runs of each of \cont{}, \act{retry}, and \act{pregrasp}. All 40 tasks contribute. Each state has the same weight in the two action estimates. The two assignments give 1{,}935 likely-failure and 1{,}323 likely-success comparisons before weighting. They share checkpoints and are dependent. We classify a state using repeat $i$ of \cont{} and compare actions on repeat $j\ne i$, then exchange $i$ and $j$. We retain the original rollout weights. The same 20{,}000 bootstrap draws of tasks give the two estimates and their paired difference. Intervals are percentile intervals without adjustment for multiple comparisons.

\begin{table}[!htbp]
\centering
\caption{Difference in success between \act{pregrasp} and \act{retry} on matched checkpoints, in percentage points. Positive differences favor \act{pregrasp}. At each horizon we use the continuation scored at that horizon to define both groups.}
\label{tab:matched}
\small
\begin{tabular}{@{}lrrr@{}}
\toprule
Horizon & Likely failure & Likely success & All eligible checkpoints\\
\midrule
Official & $+8.4$ [4.4, 12.4] & $+2.5$ [$-6.5$, 10.8] & $+5.3$ [0.1, 10.1]\\
Official $+150$ & $+10.1$ [4.1, 16.4] & $+2.0$ [$-7.9$, 11.3] & $+5.6$ [$-0.6$, 11.4]\\
\bottomrule
\end{tabular}
\end{table}

At the official horizon on these matched states, \act{retry} gains 0.6 points on likely failures. The 0.5 points in \cref{sec:asymmetry} use every checkpoint with \act{retry}, including those without \act{pregrasp}. Longer episodes change both the chance of recovery and which states count as likely failures. Across horizons the gain of \act{pregrasp} rises by 7.9 points [4.6, 11.4] and its cost falls by 5.7 [2.6, 9.0]. Holding the original group assignments fixed and changing only the scoring horizon gives an increase in gain of 4.8 points [1.2, 8.4] and a decline in cost of 4.9 [2.3, 7.7]. The gain of \act{retry} under this last comparison changes by 2.4 [$-2.1$, 6.6] and its cost declines by 6.5 [3.1, 10.6]. The paired change in the gap between the two motions on likely failures is $+1.8$ [$-2.1$, 5.7] when groups are defined at each horizon.

\paragraph{Does one unusual task explain the difference?}
Dropping each LIBERO-PRO task in turn leaves the advantage of \act{pregrasp} over \act{retry} on likely failures between 7.26 and 9.00 points.
If we also require that the original rollout failed, the estimate is 7.95 points [4.04, 12.14], with leave-one-task-out estimates between 6.74 and 8.48.
Both motions use the same checkpoints, weights and grouping runs in each comparison.

\paragraph{Does the ordering hold on separate runs?}
At 715 of the 1{,}629 checkpoints, the initial branch outcomes varied across runs or actions, so we have four repeats of each motion and of \cont{} (\cref{alg:branch}).
This selection favors states where actions can make a difference.
On these states alone the advantage on likely failures is 29.6 points [15.9, 43.5] using the first two repeats.
Keeping those groups and scoring the two motions on repeats three and four gives 27.4 [13.1, 41.0].
Using only repeats three and four for both grouping and scoring, with one role per repeat and then swapping, gives 27.9 [14.6, 40.3].
These comparisons test the ordering of the actions within the selected subset. The full-sample estimate remains 8.4 points.

\begin{table}[!htbp]
\centering
\caption{\textbf{Does cost outweigh gain across policies?} Single groups by one continuation. Agreement also requires the original rollout to agree. Tasks gives the numbers contributing to the failure and success groups, respectively. Intervals for cost minus gain use a 95\% task jackknife in percentage points. The first two benchmarks are exploratory. We fixed the RoboTwin comparison during collection (\cref{app:rtcomparison}).}
\label{tab:grouping}
\small
\begin{tabular}{@{}lllrrrr@{}}
\toprule
Benchmark & Motion & Grouping & Tasks & Gain & Cost & Cost minus gain\\
\midrule
LIBERO-PRO & \act{pregrasp} & Single & 39/40 & 9.0 & 38.3 & 29.4 [20.2, 38.6]\\
 & & Agreement & 39/40 & 10.7 & 39.1 & 28.4 [19.4, 37.4]\\
 & \act{retry} & Single & 39/40 & 0.5 & 41.8 & 41.3 [30.5, 52.0]\\
 & & Agreement & 39/40 & 2.6 & 42.2 & 39.6 [29.2, 50.0]\\
RoboCasa365 & \act{retry} & Single & 51/70 & 2.1 & 29.2 & 27.0 [16.9, 37.2]\\
 & & Agreement & 47/62 & 5.0 & 30.1 & 25.1 [15.0, 35.3]\\
RoboTwin 2.0 & \act{pregrasp} & Single & 28/35 & 34.6 & 23.7 & $-10.9$ [$-52.1$, 30.3]\\
 &  & Agreement & 27/34 & 38.9 & 23.9 & $-15.0$ [$-56.2$, 26.3]\\
 & \act{retry} & Single & 33/39 & 10.6 & 27.2 & 16.7 [$-0.4$, 33.7]\\
 &  & Agreement & 33/38 & 16.7 & 27.4 & 10.8 [$-5.2$, 26.8]\\
\bottomrule
\end{tabular}
\end{table}

\paragraph{Failure classification across benchmarks.}
The stricter grouping increases the estimated gain of \act{retry} on all three benchmarks (\cref{tab:grouping}).
Under either definition, the lower confidence limit for cost minus gain is positive for both LIBERO-PRO motions and for \act{retry} on RoboCasa365. Both RoboTwin intervals include zero for each motion.
We use the task deletion procedure in \cref{app:rtcomparison} and keep each benchmark's original weights.
Only 34 RoboCasa365 checkpoints support \act{pregrasp}, so we show its overall effect in \cref{tab:whenci} and omit a failure split.
The accompanying analysis archive reproduces these comparisons and \cref{tab:reuse} from anonymous task summaries.

\section{Additional Evaluation Protocols}
\label{app:extensions}

We designed these comparisons after seeing the LIBERO-PRO pilot. We state which choices preceded each experiment.

\paragraph{Untrained control on LIBERO-PRO.}
We used the base model's action log probabilities from seed zero in each of the four transfer folds. We pooled 1{,}613 checkpoints on 749 rollouts of 32 tasks and applied the simultaneous lower bound with 500 task resamples. The selected threshold was infinite, so this control leaves every episode to the original policy by construction. This differs from the earlier control with simulator information in \cref{app:splits}.

\subsection{Do gains and costs have the same ordering on RoboTwin 2.0?}
\label{app:rtcomparison}

An interim sample of 110 checkpoints on 30 tasks showed large average losses for both scripted actions. The split into gains on likely failures and costs on likely successes was still unknown. The interim sample contributes to the final collection, so this is a test of a new contrast on partly observed data.

The analysis requires all 160 collection units to pass integrity checks. We use the first two repeats of each action and count success by the official horizon. When the branching quota excludes a rollout with a checkpoint, we allocate its weight to branched rollouts with the same original outcome, first within the unit, then within the task, then across tasks. We report the coverage of \act{pregrasp} separately. The primary calculation includes only executions. A sensitivity analysis also counts attempts that began but failed to plan. We withhold the analysis if more than 1\% of branch starts disagree with their reference state.

\paragraph{Scoring candidate actions.}
We sum the log probabilities of the response tokens in sequence order. The same tokenization and reduction order apply to every action in the menu.

\paragraph{Classifying a likely failure.}
When failures are rare, one unlucky continuation can put a promising state in the failure group. We therefore require the original rollout and one repeat of \cont{} to agree. We evaluate the action against \cont{} in the other repeat, swap the repeats, and combine the weighted sums and denominators. We also use the single-repeat classification of \cref{sec:when}. Agreement is required for a directional conclusion. Neither classification identifies the outcome of an individual unseen continuation with certainty.

\paragraph{Decision rule.}
For each scripted action we estimate cost minus gain. We delete each task in turn and use a jackknife standard error with a two-sided 95\% $t$ interval. Degrees of freedom equal the smaller number of contributing tasks on the two sides minus one. Fewer than ten tasks with weight on the failure side preclude a directional claim. We require both intervals to lie on the same side of zero for each action, and both actions to pass before generalizing to the pair. We also report intervals from 5{,}000 task bootstrap draws. A stall on a scheduled checkpoint counts as a stall here. On LIBERO-PRO the split uses the trigger that created the checkpoint. RoboTwin trajectories end at the official horizon. The extended-horizon analysis applies to LIBERO-PRO.

\paragraph{Coverage.}
All 160 units passed. Of 1{,}841 valid rollouts, 302 reached no checkpoint, 1{,}061 reached one after their outcome quota filled, and 478 were branched. Every omitted rollout with a checkpoint had a recipient within its unit.
We stopped 111 branched rollouts after all options failed at the first two checks.
The sample covers 39 of the 40 development tasks, with 915 checkpoints.
None of the 12{,}800 scored branch starts failed the state check.
Of 1{,}830 scheduled \act{pregrasp} trials, 1{,}012 executed at 506 checkpoints and 818 never started. None started and then failed to plan. Median charges were 8 steps for \act{pregrasp} and 12 for \act{retry}.

\paragraph{The ordering remains unresolved on RoboTwin.}
For LingBot-VLA under agreement, cost minus gain is $-15.0$ [$-56.2$, 26.3] for \act{pregrasp} and $+10.8$ [$-5.2$, 26.8] for \act{retry} (\cref{tab:rtcheck}).
Neither motion passes the decision rule. For \act{retry} under single classification, the percentile interval excludes zero but the decision interval includes it.
Grouping related tasks into families or using equal rollout weights yields the same decision.
Restricting \act{retry} to the 506 checkpoints supporting both motions changes its estimated gain and cost to 20.0 and 15.7 points.
In an exploratory comparison on these same checkpoints, the advantage of \act{pregrasp} on likely failures is 18.9 points [$-8.6$, 37.1] under agreement and 19.1 [$-6.8$, 36.6] under single classification (task bootstrap).

\begin{table}[!htbp]
\centering
\caption{\textbf{RoboTwin 2.0 under the two definitions of likely failure.}
A requires agreement between the original rollout and a continuation. S uses the continuation alone. $n$ counts eligible checkpoints before assigning groups.
F/S counts the tasks or families contributing on the failure and success sides.
Gain, cost and their difference are in percentage points. The interval following the difference uses deletion of one cluster at a time. The adjacent column gives its percentile interval.
The last column reports break-even precision in percent. All intervals are 95\%. We use 5{,}000 cluster resamples for the percentile intervals.}
\label{tab:rtcheck}
\footnotesize
\setlength{\tabcolsep}{3.2pt}
\begin{tabular}{@{}llrrrrrrr@{}}
\toprule
Motion & Rule & $n$ & F/S & Gain & Cost & Cost minus gain & Percentile & $q^\star$ [percentile]\\
\midrule
\multicolumn{9}{@{}l}{\emph{Task clusters, quota weights}}\\
\act{pregrasp} & A & 506 & 27/34 & 38.9 & 23.9 & $-15.0$ [$-56.2$, 26.3] & [$-39.8$, 23.0] & 38 [25, 89]\\
 & S & 506 & 28/35 & 34.6 & 23.7 & $-10.9$ [$-52.1$, 30.3] & [$-36.6$, 27.4] & 41 [26, 100]\\
\act{retry} & A & 915 & 33/38 & 16.7 & 27.4 & 10.8 [$-5.2$, 26.8] & [$-2.1$, 27.3] & 62 [47, 79]\\
 & S & 915 & 33/39 & 10.6 & 27.2 & 16.7 [$-0.4$, 33.7] & [2.6, 33.9] & 72 [54, 98]\\
\midrule
\multicolumn{9}{@{}l}{\emph{Task family clusters, quota weights}}\\
\act{pregrasp} & A & 506 & 24/29 & 38.9 & 23.9 & $-15.0$ [$-56.0$, 26.1] & [$-40.1$, 23.8] & 38 [25, 88]\\
 & S & 506 & 25/30 & 34.6 & 23.7 & $-10.9$ [$-51.8$, 30.0] & [$-36.7$, 28.2] & 41 [26, 100]\\
\act{retry} & A & 915 & 29/32 & 16.7 & 27.4 & 10.8 [$-8.8$, 30.4] & [$-4.1$, 30.4] & 62 [45, 80]\\
 & S & 915 & 29/33 & 10.6 & 27.2 & 16.7 [$-4.1$, 37.4] & [0.3, 37.3] & 72 [50, 98]\\
\midrule
\multicolumn{9}{@{}l}{\emph{Task clusters, equal rollout weights}}\\
\act{pregrasp} & A & 506 & 27/34 & 28.4 & 26.3 & $-2.1$ [$-33.3$, 29.1] & [$-25.0$, 25.8] & 48 [32, 90]\\
 & S & 506 & 28/35 & 27.5 & 25.1 & $-2.4$ [$-34.0$, 29.2] & [$-25.8$, 26.0] & 48 [31, 93]\\
\act{retry} & A & 915 & 33/38 & 14.9 & 28.7 & 13.8 [$-0.7$, 28.2] & [1.3, 28.6] & 66 [52, 80]\\
 & S & 915 & 33/39 & 13.1 & 27.5 & 14.4 [$-0.4$, 29.2] & [1.5, 29.7] & 68 [52, 84]\\
\midrule
\multicolumn{9}{@{}l}{\emph{Action coverage checks with task clusters and quota weights}}\\
Matched reset & A & 506 & 27/34 & 20.0 & 15.7 & -- & -- & 44 [28, 68]\\
Started & A & 506 & 27/34 & 38.9 & 23.9 & -- & -- & 38 [25, 89]\\
\bottomrule
\end{tabular}
\end{table}

\paragraph{Timing from robot state.}
Our secondary analysis uses the stall flag at query time. Both wrists must have moved less than 1.5\,cm in net displacement over the last 50 steps, with neither gripper changing state.
Of 392 stalls, 175 triggered an extra check and 217 coincided with a scheduled check.
The remaining 523 checks had no stall.
The continuation failed at 96.3\% of stalls and 6.6\% of other checks after weighting (\cref{tab:rtstall}).
A reset gains 15.2 points at stalls, with estimates ranging from 11.2 to 16.8 when we omit one task at a time. Away from stalls it costs 26.0 points.

\begin{table}[!htbp]
\centering
\caption{\textbf{Resetting improves success at stalls and reduces it elsewhere on RoboTwin 2.0.}
The first row reports continuation success (\%). Other rows give changes relative to continuing in percentage points.
We report the number of checkpoints with and without a stall, and 95\% task bootstrap intervals. The last column weights trajectories to account for the sampling quotas. The two subgroup columns use the same weights within each group.}
\label{tab:rtstall}
\small
\begin{tabular}{@{}llccc@{}}
\toprule
Action & $n$ & Stall & No stall & All\\
\midrule
\cont{} & 392/523 & 3.7 [0.9, 8.4] & 93.4 [90.3, 95.9] & 77.8 [69.3, 84.8]\\
Menu mean & 392/523 & 8.0 [2.4, 12.6] & $-7.2$ [$-10.1$, $-4.9$] & $-4.6$ [$-7.4$, $-1.8$]\\
\act{retry} & 392/523 & 15.2 [4.1, 23.3] & $-26.0$ [$-38.4$, $-16.4$] & $-18.8$ [$-29.7$, $-9.6$]\\
\act{pregrasp} & 206/300 & 46.6 [3.3, 69.7] & $-23.1$ [$-33.6$, $-15.5$] & $-11.7$ [$-24.5$, 2.3]\\
\act{rephrase} & 392/523 & 0.8 [$-0.6$, 2.8] & 0.1 [$-1.2$, 1.2] & 0.2 [$-0.9$, 1.1]\\
\act{subgoal} & 392/523 & 2.2 [0.9, 4.0] & $-0.3$ [$-1.7$, 0.9] & 0.1 [$-1.0$, 1.2]\\
Best action & 392/523 & 30.5 [9.0, 48.7] & 0.3 [$-0.3$, 1.1] & 5.6 [1.3, 11.9]\\
\bottomrule
\end{tabular}
\end{table}

\paragraph{Holding the task fixed.}
After inspecting the two groups, we compared the same motion within each task that contributed to both groups (\cref{fig:breakeven}c).
We retained quota weights within tasks and then gave each task equal weight.
Across 29 tasks, the reset effect changes from $-27.6$ points without a stall to $+10.1$ with one. The difference is 37.8 [26.2, 49.3] (paired $t$), ranging from 35.2 to 39.9 when dropping one task. Equal rollout weights give 34.3 [22.9, 45.6].
The effect increases in 27 tasks, stays the same in one and decreases in one. At stalls, 13 effects are positive, 13 are zero and three are negative.
Task identity alone therefore does not explain the contrast. Timing, remaining steps and object states may all differ within tasks.

\paragraph{Sensitivity to coverage.}
For \act{pregrasp}, \texttt{click\_bell} contributes 27\% of the weight at stalls. Without it the estimate falls from 46.6 to 27.9 points. With one more task it supplies 93\% of the gain. Among 22 tasks with the motion in both groups, the equal-task mean changes from $-33.2$ to $+4.5$ points. At stalls, 5 of these 22 and 7 of all 24 tasks have positive effects.
Closed-loop evaluation also needs to account for which states the supervisor visits and selects.

\paragraph{Do the comparisons cover the same steps?}
After observing the RoboTwin stall contrast we repeated it on all three benchmarks, counting stalls that coincided with scheduled checks. This adds 84 stalls on LIBERO-PRO and nine on RoboCasa365 relative to the trigger classification in \cref{tab:when}.
The stall rule still uses the motion signals specific to each robot (\cref{tab:triggers}).
We restrict the comparison first by task and then by task, horizon and elapsed step. For exact matches we use only scheduled checks.
Within each matched cell, we average each action's two trials per checkpoint and retain the original weights. We average the paired contrasts equally over eligible steps within each task and then over tasks.

\begin{table}[!htbp]
\centering
\caption{\textbf{A comparison at the same step is possible for only a subset of tasks.}
Each row uses tasks with both stalled and nonstalled observations.
Each benchmark starts with all such tasks. The next three keep only tasks that permit an exact match on at least one scheduled step.
Checks gives counts with and without a stall. The two effect columns report reset minus continuation, in points.
The last three columns subtract the no-stall estimate from the stall estimate for each action and for their difference.
Intervals are paired 95\% $t$ intervals across tasks, shown for at least ten tasks. All contrasts are exploratory.}
\label{tab:clock}
\footnotesize
\setlength{\tabcolsep}{3.5pt}
\begin{tabular}{@{}lrrccrrc@{}}
\toprule
 & & & \multicolumn{2}{c}{Reset effect} & \multicolumn{3}{c}{Change at stalls}\\
\cmidrule(lr){4-5}\cmidrule(l){6-8}
Sample & Tasks & Checks & Stall & No stall & Continue & Reset & Reset effect\\
\midrule
\multicolumn{8}{@{}l}{\emph{LIBERO-PRO (33 matched task and step combinations)}}\\
All tasks with both states & 35 & 509/1068 & $-4.0$ & $-24.9$ & $-38.1$ & $-17.2$ & 20.9 [13.7, 28.2]\\
Matched tasks & 20 & 368/655 & $-7.1$ & $-22.1$ & $-29.5$ & $-14.5$ & 15.0 [6.0, 24.0]\\
Scheduled only & 20 & 69/655 & $-10.4$ & $-22.1$ & $-38.9$ & $-27.2$ & 11.7 [$-4.1$, 27.6]\\
Same scheduled step & 20 & 53/260 & $-9.5$ & $-23.3$ & $-34.2$ & $-20.4$ & 13.8 [$-4.9$, 32.4]\\
\midrule
\multicolumn{8}{@{}l}{\emph{RoboCasa365 (4 matched task and step combinations)}}\\
All tasks with both states & 42 & 146/184 & $-6.1$ & $-14.1$ & $-19.8$ & $-11.9$ & 7.9 [$-3.3$, 19.1]\\
Matched tasks & 4 & 14/20 & $-30.9$ & $-12.4$ & $-9.9$ & $-28.4$ & $-18.5$\\
Scheduled only & 4 & 4/20 & $-37.5$ & $-12.4$ & $-22.9$ & $-48.0$ & $-25.1$\\
Same scheduled step & 4 & 4/9 & $-37.5$ & $-6.1$ & $-23.7$ & $-55.1$ & $-31.4$\\
\midrule
\multicolumn{8}{@{}l}{\emph{RoboTwin 2.0 (15 matched task and step combinations)}}\\
All tasks with both states & 29 & 315/442 & 10.1 & $-27.6$ & $-85.8$ & $-48.0$ & 37.8 [26.2, 49.3]\\
Matched tasks & 10 & 99/229 & 13.1 & $-24.5$ & $-85.1$ & $-47.5$ & 37.6 [21.4, 53.9]\\
Scheduled only & 10 & 60/229 & 11.0 & $-24.5$ & $-84.9$ & $-49.4$ & 35.5 [20.1, 50.9]\\
Same scheduled step & 10 & 37/35 & 9.2 & 7.7 & $-7.3$ & $-5.7$ & 1.6 [$-10.1$, 13.2]\\
\bottomrule
\end{tabular}
\end{table}

A reset can have a lower success rate at stalls and still be more useful there.
On the 29 RoboTwin tasks the chance of success after a reset drops by 48.0 points at stalls. Success on continuation drops by 85.8 points. Their difference gives the 37.8-point change in the value of resetting.
The intermediate rows of \cref{tab:clock} show how matching changes the task mix.
The ten RoboTwin tasks with exact matches retain a 37.6-point gap across all checks and a 35.5-point gap across scheduled checks. Within the 15 matched task and step combinations the estimate is 1.6 points.
Time matching also changes which states contribute and their relative weights. The data do not isolate a causal effect of elapsed time.
Only four RoboCasa365 tasks have an exact match, with just one stalled check per task.

\subsection{Familiar and held-out tasks in closed loop}
\label{app:ot}

\begin{figure*}[!ht]
\centering
\includegraphics[width=.82\textwidth]{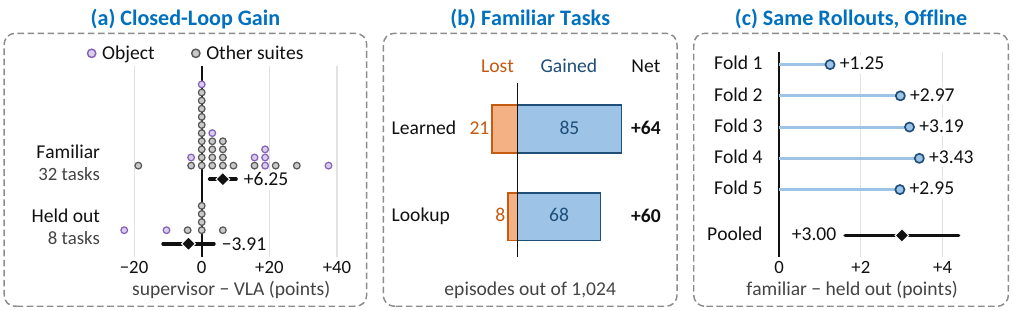}
\caption{\textbf{The learned supervisor on familiar and held-out tasks.}
(a) Its paired gain on each LIBERO-PRO task, with means and task-level 95\% $t$ intervals.
(b) Episodes the supervisor and the lookup gain and lose on the same familiar starts.
(c) A separate offline comparison holds the rollouts fixed. Each point compares models trained with and without the task. The diamond pools 186 rollouts with a 95\% interval over tasks.}
\label{fig:transfer}
\end{figure*}

The follow-up study uses the learned supervisor of the pilot and its threshold unchanged, with paired seeds for each plain and supervised episode. The design covers 32 familiar tasks with eight initial states per perturbation and eight held-out tasks with twelve per perturbation. Each task has four perturbations, giving 1{,}024 and 384 pairs respectively. The 400 pilot episodes do not enter the primary contrast.

Within each task, we average paired success differences equally over the four perturbations. We then subtract the mean on held-out tasks from the mean on familiar tasks and use a 95\% Welch interval across tasks. The groups may differ in difficulty as well as familiarity. Training, epoch selection and calibration all use familiar tasks, so this design cannot attribute the gap to any one of them. The lookup chooses the action type from the task and perturbation at the first query. A \act{pregrasp} entry still requires camera localization to execute. We use this control on familiar tasks only. Only 232 episodes require a separate execution. Where the table prescribes no action, its paired effect is zero by construction. The supervised arm includes ordinary rerun variation even when it abstains.

\paragraph{Selection of initial states.}
We sample initial states from two uninterrupted policy runs. We excluded the union of 1{,}001 task-variant and initial-state combinations used for branching and 532 used in pilot or setup runs. The union contains 1{,}360 distinct combinations, disjoint from all 1{,}408 pairs. Within each variant we stratified by the number of successes in two historical runs and sampled from the remaining states. In 18 of 160 variants a requested stratum had too few states, so the nearest stratum supplied the balance. Averaged over these historical runs, success on familiar tasks was 60.3\% before selection and 60.9\% in the selected set. For the held-out tasks these rates were 52.2\% and 52.1\%. The two historical runs used different machines and disagreed on 390 of 8{,}000 episodes. They serve only to define the strata and describe the sample. Each primary comparison uses a fresh plain-policy run paired by initial state and seed.

\paragraph{Execution controls.}
The paired runs share an accelerator model, driver and worker count. With an empty lookup table the policy follows its uninterrupted trajectory. A populated table fixes both the action and its timing.

\paragraph{Reading the contrast.}
The primary contrast is the difference between two within-task effects. We require the lower limit of its 95\% Welch interval to be positive to conclude that the supervisor gains more on familiar tasks. A positive gain on familiar tasks additionally requires a positive lower limit for that group. The comparison with the table and the result on the eight held-out tasks are secondary. We report them separately from the original pilot and do not adjust secondary intervals for multiplicity.

\paragraph{The complete paired comparison.}
The primary run contains 1{,}408 fresh plain and 1{,}408 supervised executions. The 232 separate table executions bring the total to 3{,}048. The integrity checks found no missing, voided or duplicate records.
The paired comparison uses joint outcomes by task and perturbation. The primary interval in \cref{tab:otinterval} lies above zero, as does the interval for the supervisor on familiar tasks. Recalibrating the same adapter cuts the gap to 4.69 [0.85, 8.52], and averaged over three seeds its interval includes zero (\cref{app:seeds}). Both task groups include all four suites. Training exposure, calibration and the specific tasks in each group may all contribute to the gap.

\begin{table}[!htbp]
\caption{\textbf{Paired success differences in closed loop.} A positive estimate favors the first policy or group. The primary contrast subtracts the held-out task effect from the familiar task effect. We use the $t$ intervals for inference. The check on the right resamples whole tasks independently within each group 10{,}000 times. All values are in percentage points.}
\label{tab:otinterval}
\centering\small
\setlength{\tabcolsep}{5pt}
\begin{tabular}{@{}llrrr@{}}
\toprule
Group & Contrast & Estimate & 95\% $t$ interval & 95\% bootstrap\\
\midrule
Familiar & Qwen minus VLA & $+6.25$ & [$2.35$, $10.15$] & [$2.64$, $10.16$]\\
Held out & Qwen minus VLA & $-3.91$ & [$-11.44$, $3.62$] & [$-10.16$, $1.30$]\\
Difference & Familiar minus held out & $+10.16$ & [$2.10$, $18.21$] & [$3.68$, $17.55$]\\
\midrule
Familiar & Lookup minus VLA & $+5.86$ & [$2.12$, $9.60$] & [$2.54$, $9.67$]\\
Familiar & Qwen minus lookup & $+0.39$ & [$-1.77$, $2.55$] & [$-1.66$, $2.44$]\\
\bottomrule
\end{tabular}
\end{table}

Only eight tasks enter the held-out estimate. An exploratory two-sided check of all $2^8$ sign changes of the task differences gives $p=0.375$. Neither the task $t$ interval nor the bootstrap establishes a loss or rules out the pilot loss. These are new initial states. We keep the pilot separate, even though the supervisor happens to finish 191 episodes in each sample.

\paragraph{Where the extra successes come from.}
Among the 406 familiar-task starts on which the VLA alone fails, both Qwen and the lookup succeed on 57. Qwen alone succeeds on 28 and the lookup alone on 11.
Of the 618 plain successes, both lose two, Qwen alone loses 19 and the lookup alone loses six.
The methods differ on 64 episodes. Their total successes differ by four (\cref{fig:transfer}b). The data allow a Qwen advantage larger than two points as well as a small disadvantage.

\begin{table}[!htbp]
\caption{\textbf{Exploratory breakdown of paired episodes.} Each cell reports the number of episodes and the counts changing to success or to failure relative to the fresh plain run. Each block partitions the same episodes. The query number indicates the query at which an action ran. The 792 familiar starts with no lookup entry inherit the plain outcome by design.}
\label{tab:otflip}
\centering\footnotesize
\setlength{\tabcolsep}{5pt}
\begin{tabular}{@{}lrrr@{\quad}rrr@{\quad}rrr@{}}
\toprule
& \multicolumn{3}{c}{Familiar, Qwen} & \multicolumn{3}{c}{Familiar, lookup} & \multicolumn{3}{c}{Held out, Qwen}\\
\cmidrule(lr){2-4}\cmidrule(lr){5-7}\cmidrule(lr){8-10}
 & Pairs & Gains & Losses & Pairs & Gains & Losses & Pairs & Gains & Losses\\
\midrule
All & 1{,}024 & 85 & 21 & 1{,}024 & 68 & 8 & 384 & 15 & 30\\
\midrule
Spatial suite & 256 & 14 & 9 & 256 & 12 & 1 & 96 & 1 & 1\\
Object suite & 256 & 41 & 6 & 256 & 42 & 2 & 96 & 10 & 26\\
Goal suite & 256 & 18 & 4 & 256 & 5 & 2 & 96 & 4 & 3\\
Long suite & 256 & 12 & 2 & 256 & 9 & 3 & 96 & 0 & 0\\
\midrule
Instruction wording & 256 & 4 & 3 & 256 & 1 & 1 & 96 & 0 & 0\\
Object attributes & 256 & 1 & 9 & 256 & 1 & 4 & 96 & 1 & 20\\
Exchanged positions & 256 & 31 & 7 & 256 & 26 & 1 & 96 & 3 & 8\\
Changed task & 256 & 49 & 2 & 256 & 40 & 2 & 96 & 11 & 2\\
\midrule
\act{pregrasp} & 270 & 76 & 12 & 165 & 66 & 2 & 71 & 9 & 12\\
\act{retry} & 71 & 3 & 4 & 51 & 2 & 6 & 60 & 1 & 15\\
No intervention & 683 & 6 & 5 & 808 & 0 & 0 & 253 & 5 & 3\\
\midrule
First query & 199 & 69 & 11 & 216 & 68 & 8 & 63 & 3 & 26\\
Second query & 127 & 9 & 4 & -- & -- & -- & 58 & 7 & 1\\
Third query & 15 & 1 & 1 & -- & -- & -- & 10 & 0 & 0\\
No intervention & 683 & 6 & 5 & 808 & 0 & 0 & 253 & 5 & 3\\
\bottomrule
\end{tabular}
\end{table}

The 216 lookup interventions occur at the first query. Sixteen of the 232 separate runs have no intervention. A run can end before a query or the target may be unavailable. Among uninterrupted Qwen pairs, 11 of 683 familiar outcomes and eight of 253 held-out outcomes still change. These shifts contribute $+1$ and $+2$ episodes to the respective totals.

\paragraph{When do the outcomes diverge?}
Group the pairs by when Qwen actually intervenes (\cref{tab:otflip}). At the first query, familiar tasks have 69 gains and 11 losses. Held-out tasks have three gains and 26 losses. With all pairs in each denominator, these episodes contribute $100(58/1{,}024+23/384)=11.65$ points to the group difference. Later interventions contribute $-1.07$ and uninterrupted pairs $-0.42$, for a total of 10.16 points. This exploratory split describes the observed trajectories. The supervisor chooses which states to interrupt, so these numbers cannot predict the effect of forcing it to wait.

\paragraph{Sensitivity to task composition.}
In the \textsc{Object} suite the net change is $+35$ episodes on familiar tasks and $-16$ on held-out tasks.
Removing that suite leaves 24 and six tasks. The paired effects are 3.78 points [0.02, 7.53] and 0.35 [$-3.16$, 3.85]. The gap falls to 3.43 points [$-1.27$, 8.12].
The suite groups base tasks. The object-attribute perturbation, which occurs within each suite, is a separate factor.

We next removed each suite in turn from both comparisons in \cref{fig:transfer}. We chose this check after seeing both results and the \textsc{Object} exclusion above.
We kept the models, selected epochs and thresholds fixed. For the offline comparison, each remaining rollout retains its relative weight.
The same-rollout gap ranges from 2.50 to 3.67 points across the four exclusions (\cref{tab:omit}).
Removing one task at a time gives 2.66 to 3.19 points. Weighting the 39 tasks equally gives 2.61 points [1.47, 3.75].
These exclusions assess which tasks drive the estimates. They leave the training data unchanged.

\begin{table}[!htbp]
\caption{\textbf{How much does each task suite matter?} Familiar minus held-out gain in points with 95\% intervals. A row removes one suite from evaluation only. The closed-loop contrast compares different tasks (32 versus eight in the first row, 24 versus six elsewhere). Offline, both sets of models score the same rollouts. The two offline summaries use the weights of \cref{tab:roles}.}
\label{tab:omit}
\centering\small
\setlength{\tabcolsep}{5pt}
\begin{tabular}{@{}llrll@{}}
\toprule
Omit & Closed loop & Rollouts & Offline, by task & Offline, by fold\\
\midrule
None & $+10.16\;[2.10, 18.21]$ & 186 & $+3.00\;[1.62, 4.39]$ & $+2.76\;[1.68, 3.83]$\\
Long & $+12.24\;[1.24, 23.23]$ & 137 & $+2.59\;[0.95, 4.23]$ & $+2.36\;[1.08, 3.65]$\\
Goal & $+12.07\;[1.86, 22.27]$ & 137 & $+3.24\;[1.58, 4.90]$ & $+3.00\;[1.27, 4.73]$\\
Object & $+3.43\;[-1.27, 8.12]$ & 138 & $+2.50\;[0.93, 4.07]$ & $+2.33\;[0.93, 3.73]$\\
Spatial & $+12.89\;[1.96, 23.82]$ & 146 & $+3.67\;[2.08, 5.25]$ & $+3.22\;[1.09, 5.36]$\\
\bottomrule
\end{tabular}
\end{table}

\paragraph{How often does the supervisor run?}
We audited the clocks after measuring success. The 1{,}408 supervised episodes contain 328{,}122 simulated steps and 2{,}543 queries. The timer requests candidates, localization and scoring at a checkpoint. A query can therefore involve several model calls.
The counts for zero, one, two and three queries are 13, 589, 464 and 342 episodes. The supervisor acts on the first, second and third queries in 262, 185 and 25 episodes, respectively. It leaves the policy in control throughout the other 936.

\paragraph{When does Qwen interrupt?}
\phantomsection\label{app:dispatch}
Of 2{,}021 scheduled checks without a stall flag, Qwen chose \cont{} at 1{,}586, \act{retry} at 108 and \act{pregrasp} at 327.
The corresponding counts were 46, 0 and 1 at 47 scheduled checks with the flag, and 439, 23 and 13 at 475 checks off the grid.
The intervention rates were 21.5\% without the flag and 7.1\% with it. An episode could contribute several checks but only one intervention.

We split paired outcomes after seeing the results. At scheduled checks without a flag, Qwen acted on 322 familiar starts (76 gains and 15 losses) and 113 held-out starts (10 gains and 26 losses).
These pairs account for $100(61/1{,}024+16/384)=10.12$ points of the 10.16-point group difference.
The 37 actions at stalls contribute $+0.46$ and the 936 uninterrupted pairs $-0.42$ points.
Disabling a scheduled correction could change all later checks. This accounting cannot predict that policy's success.

\paragraph{What did the supervisor receive?}
We rebuilt both text prompts at all 2{,}543 checks and matched their recorded hashes.
The proposer received the instruction and progress text. The supervisor also received the menu and two camera views.
The progress line appends \emph{looks stalled} for displacement below 2\,cm over 30 steps.
The scheduler uses 1.5\,cm and a spacing rule (\cref{tab:triggers}).
Of 559 checks carrying the phrase, 522 had the flag. Qwen acted at eight of the remaining 37.
Neither signal reports success or failure.

Of 10{,}131 language alternatives, 551 came from instruction templates. Three suggested numerical distances.
We recomputed all 17{,}617 menu scores from the adapter and base log probabilities.
Applying the recorded threshold to the best alternative score minus the continuation score reproduced every executed decision.

\paragraph{Does the robot wait?}
Simulation pauses during a query. Four simulation workers in each task group shared one 80\,GB GPU with the supervisor and localizer.
The server's scoring timer starts after receiving a request. Client timers also include communication and waiting for shared resources.
The full query timer starts before preparing the observation and stops after any scripted correction. To measure time spent waiting without a correction, we use the 2{,}071 queries returning \cont{} (\cref{tab:querycost}).
The paired episode clocks also include differences in how long the two policies run.
These timings describe synchronous simulation under load. Physical deployment would require a separate latency budget.

\begin{table}[!htbp]
\caption{\textbf{Cost of a supervisor query on LIBERO-PRO.} Seconds of wall time from the paired closed-loop experiment. The first three timers cover every query. The fourth covers complete queries that return control immediately to the VLA. Episode timers start before environment construction. The last row summarizes within-pair differences. Medians and 95th percentiles need not add.}
\label{tab:querycost}
\centering\small
\setlength{\tabcolsep}{6pt}
\begin{tabular}{@{}lrrrrrr@{}}
\toprule
& \multicolumn{2}{c}{Familiar} & \multicolumn{2}{c}{Held out} & \multicolumn{2}{c}{All starts}\\
\cmidrule(lr){2-3}\cmidrule(lr){4-5}\cmidrule(lr){6-7}
Clock & Median & 95th & Median & 95th & Median & 95th\\
\midrule
Generate candidate texts & 5.81 & 10.66 & 6.14 & 10.90 & 5.89 & 10.78\\
Prepare camera target & 4.58 & 5.56 & 4.84 & 5.76 & 4.65 & 5.64\\
Score menu on server & 3.35 & 4.68 & 3.22 & 4.64 & 3.32 & 4.67\\
Full query returning \cont{} & 15.16 & 21.80 & 15.83 & 22.65 & 15.36 & 22.18\\
\midrule
Plain episode & 20.50 & 47.10 & 22.55 & 48.04 & 21.30 & 47.20\\
Supervised episode & 43.40 & 89.69 & 48.20 & 92.14 & 45.65 & 90.60\\
Supervised minus plain & 24.40 & 53.27 & 27.00 & 57.27 & 25.00 & 54.97\\
\bottomrule
\end{tabular}
\end{table}

\subsection{Does a small motion reduce the cost of intervening?}
\label{app:lift}

Both scripted actions in the original comparison open the gripper. Our follow-up on LIBERO-PRO keeps the last gripper command at the checkpoint and raises the wrist toward a target 5\,cm above it. The motion stops within 1\,cm of the target or after 15 charged steps, subject to the episode limit. The original collection ran 816 rollouts. Six of them succeeded before the first check at step 60, which leaves the 810 branched rollouts of \cref{sec:setup}. We selected 360 of the 816 identifiers by a fixed hash order and replayed them. We compare two fresh runs each of \cont{}, \act{pregrasp}, and the lift at each saved checkpoint. Reusing identifiers makes this a paired diagnostic with overlapping scenes.

The two primary estimates at the official horizon are the reduction in cost relative to \act{pregrasp} where both actions executed, and the gain of the lift across all eligible checkpoints. We use separate task-level 95\% $t$ intervals without multiplicity adjustment. A reduction in cost alone does not establish that the motion helps on likely failures.

\paragraph{A replay check identified variation in the camera images.}
We repeated ordinary continuation twice with identical action noise at every checkpoint on six test rollouts. Four of 15 pairs ended in different simulator states. Stepwise checks first located a difference in the main camera image while commands and simulator states still matched.
On the two affected scenes, we then applied fixed commands for 26 steps and compared two camera views in three repeats against the first pass. Of the 312 frame comparisons, 131 differed at the default four samples per pixel and 65 at two samples. With multisample anti-aliasing disabled, all 312 matched.

We used this last setting for all three actions on the 360 sampled trajectories. Compared with the default setting, mean absolute pixel differences were 1.35 and 1.25 on a 0--255 scale across the two scenes. Rerunning the same six tests produced 14 checkpoints. All 14 continuations reproduced their final state and step count. The 28 lift trials moved the wrist 4.1--5.3\,cm in four or five steps.
Changing the renderer can change the trajectory itself. We regenerated both controls alongside the lift. The checks contribute no outcomes to the analysis. Of 360 new rollouts, 289 agreed in outcome with their original run. The differences include ordinary rerun variation.

\paragraph{Lift execution.}
All 360 selected rollouts passed the integrity tests. Of these, 356 reached a checkpoint. We kept up to three checks per rollout, including late checks even when every option failed on the first two.
All 876 checkpoints had two runs per action and identical starting states across their six branches. The lift kept the preceding gripper command in all 1{,}752 runs, reached its target tolerance in 1{,}720, and rose 4.5\,cm in the median.
The median duration was four steps, with the 10th and 90th percentiles at four and five.
We weight rollouts reaching a checkpoint so that 58.88\% of their mass comes from successful ordinary rollouts at the original horizon.

\begin{table}[!htbp]
\centering
\caption{\textbf{A short lift with the gripper command held fixed.}
All three actions use the same set of new rollouts. Counts refer to checkpoints eligible for each motion.
Gain, cost and average effect are changes in percentage points. The final column gives the cost of repositioning minus the cost of lifting where both executed.
Intervals are task-level 95\% $t$ intervals, except for break-even precision $q^\star$ (\%), which uses 5{,}000 task bootstrap draws.
Only the cost difference and the gain of lifting at $H$ on all eligible states determine the two conclusions.}
\label{tab:lift}
\footnotesize
\setlength{\tabcolsep}{3.1pt}
\begin{tabular}{@{}llrcccrc@{}}
\toprule
Checks & Motion & $n$ & Gain & Cost & $q^\star$ & Mean & Cost difference\\
\midrule
$H$ & \act{pregrasp} & 816 & 7.7 [3.1, 12.4] & 40.6 [33.4, 47.7] & 84 [76, 93] & $-15.8$ & \\
 & Lift & 876 & 0.8 [$-1.3$, 2.9] & 7.7 [3.2, 12.1] & 91 [63, 100] & $-3.3$ & 33.5 [25.0, 42.0]\\
\midrule
$H+150$ & \act{pregrasp} & 816 & 14.8 [6.9, 22.7] & 35.5 [28.9, 42.0] & 71 [59, 84] & $-11.6$ & \\
 & Lift & 876 & 0.8 [$-0.4$, 2.0] & 6.7 [3.4, 10.0] & 89 [70, 100] & $-3.2$ & 29.0 [21.7, 36.3]\\
\midrule
Stalled & \act{pregrasp} & 201 & 3.8 [$-0.5$, 8.0] & 26.4 [12.9, 39.9] & 87 [73, 100] & $-4.7$ & \\
 & Lift & 222 & 4.3 [0.1, 8.6] & 8.9 [$-4.7$, 22.5] & 67 [0, 97] & 0.6 & 19.2 [2.0, 36.3]\\
\midrule
Regular & \act{pregrasp} & 615 & 9.5 [3.3, 15.8] & 42.6 [34.2, 51.1] & 82 [72, 93] & $-19.0$ & \\
 & Lift & 654 & $-0.9$ [$-2.6$, 0.7] & 7.5 [2.9, 12.0] & 100 [88, 100] & $-4.5$ & 35.6 [26.4, 44.8]\\
\midrule
Open & \act{pregrasp} & 356 & 1.3 [$-1.4$, 4.0] & 33.0 [21.7, 44.4] & 96 [89, 100] & $-10.4$ & \\
 & Lift & 378 & 0.2 [$-2.6$, 3.1] & 11.5 [1.3, 21.7] & 98 [44, 100] & $-3.8$ & 21.8 [5.4, 38.2]\\
\midrule
Closed & \act{pregrasp} & 460 & 14.8 [7.3, 22.4] & 43.5 [34.8, 52.3] & 75 [64, 88] & $-19.6$ & \\
 & Lift & 498 & 1.4 [$-1.5$, 4.3] & 6.1 [2.0, 10.3] & 82 [46, 100] & $-3.0$ & 38.1 [29.0, 47.2]\\
\bottomrule
\end{tabular}
\end{table}

\paragraph{Lower disruption and lower gain.}
At the 816 checks where both motions executed twice, the cost drops from 40.6 points for \act{pregrasp} to 7.1 [2.6, 11.5] for lifting.
The paired reduction is 33.5 [25.0, 42.0]. Over all 876 checks the lift costs 7.7 [3.2, 12.1] and needs an estimated 91\% [63, 100] failure precision.
Even the upper cost limit lies below half the point estimate for \act{pregrasp}, meeting our criterion for avoiding most of the cost. The gain from lifting on likely failures is 0.8 points [$-1.3$, 2.9].
The lift, repositioning and continuation results all come from this collection (\cref{tab:lift}). A lift differs in target, travel, duration and gripper behavior.

\paragraph{A matched comparison after the two tests.}
Restricting the gain comparison to the same 816 checks gives 7.7 points for \act{pregrasp} and 0.7 for lifting. The paired difference is 7.1 [1.6, 12.0] and increases to 13.8 [5.9, 21.3] with 150 more steps (task bootstrap).
At the original horizon the estimated break-even precision on that common set is 84\% for \act{pregrasp} and 91\% for lifting. The difference is $-7.2$ points [$-23.2$, 27.3]. In 1{,}358 of 5{,}000 resamples the estimated lift gain is nonpositive and the precision is set to 100\% by convention.
For positive gain and cost, \cref{eq:breakeven} depends on their ratio. Cutting the cost of an interruption eases the precision requirement only if the motion retains enough of its gain.

\subsection{When should a robot retry in closed loop?}
\label{app:controls}

At a checkpoint, the cost of a reset depends on what the policy would have done next.
In a full episode, its effect also depends on whether the rule intervenes at all.
We compare complete policies over all initial states, including episodes that end before a check.
For each task we use the same starts and seeds for a fresh plain run and each retry rule.
The paired difference of task means gives the change in success, with a two-sided 95\% $t$ interval over tasks.
A separate comparison to the historical plain run measures repeatability (\cref{tab:reruns}).
During a check on a stalled worker, an execution log displayed four partial RoboTwin counts.
The starts, policies and analysis rules were already fixed and remained unchanged.

\paragraph{Two ways to trigger the same action.}
The stall rule resets the arm once, at the first check with a positive motion-based stall flag. This includes stalls that coincide with a scheduled check.
The fixed rule on LIBERO-PRO resets once at step 60 if the episode lasts that long.
Both rules use the history available at the decision. The logged flags and actions reproduce their timing (\cref{tab:triggercheck}).

\paragraph{Timing the reset on LIBERO-PRO.}
On the eight held-out tasks in \cref{app:splits}, each rule and the fresh plain run use all 1{,}600 starts.
The stall rule beats the fixed rule on all eight tasks, by 13.00 points [5.66, 20.34] on average.
It also resets far less often, 779 times versus 1{,}599.
The comparison measures the combined effect of changing timing and frequency.
The VLA alone completes 43 more episodes than the stall rule.

\paragraph{Rerun variation on RoboCasa365.}
We paired 50 starts on each of 50 held-out tasks with the corrected renderer throughout.
Switching from the new plain run to the stall rule changes 180 failures to successes and 199 successes to failures. This gives $-0.76$ points [$-2.56$, 1.04].
Even the two plain runs disagree on 293 starts.
Of the 837 pairs with a reset, 71 improve and 125 worsen. A further 109 improve and 74 worsen without a reset.
Counting all 180 improvements as rescues by a reset would credit the rule for 109 episodes in which the arm never reset.
On 530 of the 1{,}049 starts where the plain run failed, the stall rule never acted. All but four of those 530 reached a check (\cref{tab:reach}).

\paragraph{A small net change on RoboTwin.}
On the ten held-out tasks in \cref{app:splits}, the rule raises success from 1{,}629 to 1{,}642 of 2{,}000 starts, a change of 0.65 points [$-0.18$, 1.48].
Five tasks improve, four tie and one declines. Omitting any one task leaves a point estimate between 0.39 and 0.83.
Of 285 resets, 254 occur on starts where the fresh plain run fails. The rule recovers 33 of those starts and loses 20 of the other 31.
The 1{,}715 pairs without a reset match in outcome and episode length. So do the 2{,}000 pairs of plain runs, although the historical run applied a rendering fix only to a subset.
A worker timed out during one episode. The restart used the same initial state and repeated the same three decisions. We count only checks in completed episodes.

\begin{table}[!htbp]
\caption{\textbf{Paired closed-loop controls.} Base and Hits give success counts for the reference and evaluated policies. Each plain rerun uses the historical run as reference. Subsequent rows use the new plain rerun. Act counts episodes with an intervention. Up, Down and Same count paired outcomes over all starts. Changes use 95\% $t$ intervals over tasks. The rendering guard changed between the two plain RoboTwin runs.}
\label{tab:reruns}
\centering\small
\setlength{\tabcolsep}{3pt}
\begin{tabular}{@{}llrrrrrrrl@{}}
\toprule
Benchmark & Policy & Base & Hits & Success (\%) & Act & Up & Down & Same & Change (points)\\
\midrule
LIBERO-PRO & Plain rerun & 839 & 842 & 52.63 & 0 & 23 & 20 & 1,557 & $+0.19\;[-0.52, 0.89]$\\
 & Stall & 842 & 799 & 49.94 & 779 & 25 & 68 & 1,507 & $-2.69\;[-6.05, 0.67]$\\
 & Step 60 & 842 & 591 & 36.94 & 1,599 & 55 & 306 & 1,239 & $-15.69\;[-24.55, -6.83]$\\
\midrule
RoboCasa365 & Plain rerun & 1,458 & 1,451 & 58.04 & 0 & 143 & 150 & 2,207 & $-0.28\;[-1.57, 1.01]$\\
 & Stall & 1,451 & 1,432 & 57.28 & 837 & 180 & 199 & 2,121 & $-0.76\;[-2.56, 1.04]$\\
\midrule
RoboTwin 2.0 & Plain rerun & 1,629 & 1,629 & 81.45 & 0 & 0 & 0 & 2,000 & $0.00\;[0.00, 0.00]$\\
 & Stall & 1,629 & 1,642 & 82.10 & 285 & 33 & 20 & 1,947 & $+0.65\;[-0.18, 1.48]$\\
\bottomrule
\end{tabular}
\end{table}

\paragraph{From checkpoints to the closed loop.}
\label{app:carry}
The stall rule resets at the first stalled check and otherwise leaves the policy alone. If the reset effect at stalled checkpoints carried over, its change in success would equal that effect times the share of episodes with a reset. \Cref{tab:carry} compares this product with the paired closed-loop samples of the stall rule for which we report a reset count. It leaves out the later reset arm of \cref{app:firstreach} and an arm that spends its three queries on the first three checks, which changes success by $+1.10$ points [$-0.36$, 2.56] (\cref{app:independent}).
The sign agrees in all 14 samples, but only five observed intervals exclude zero. The mean absolute error is 1.0 point (largest 2.0), against 1.8 for predicting no change. The prediction lies inside the observed interval in 13 samples. The same product with the effect at checkpoints without a stall misses by 6.2 points on average and lies outside every observed interval.

On RoboCasa365 the sign is undecided on both sides. The checkpoint effect is $-4.2$ [$-10.7$, 2.2] with rollout weights and $+1.0$ without them (\cref{tab:developmentcontact}). In the first round the rule changes success by $+1.00$ point [$-2.88$, 4.88] against its own control instead of $-3.67$ against the separate run of the VLA (\cref{app:liveprotocol}).

The prediction is too large in magnitude in 13 of 14 samples. Branching collected rollouts under outcome quotas, used stalls at any check rather than the first, and its weights only approximate the natural success rate. On LIBERO-PRO and RoboCasa365 the estimate also leaves out stalls on the grid, at which the rule does reset.
The comparison was designed after the outcomes of these 14 samples were known. \Cref{app:firstreach} repeats it on fresh starts with multipliers fixed in advance. For the reset the product is $+2.61$ and the observed change $+1.70$ [$-0.41$, 3.81]. The rows of one benchmark share one checkpoint estimate and often tasks, so they are not 14 independent tests. The intervals for the predictions treat the reset share as fixed. None of the 50 RoboCasa365 tasks or the ten RoboTwin tasks was used for branching. All 40 LIBERO-PRO tasks were.
The product fails for the rule at step 60. That rule resets 1{,}599 of 1{,}600 episodes, and the effect at regular checkpoints predicts $-25.1$ points, outside the observed $-15.69$ [$-24.55$, $-6.83$]. (Regular checkpoints cover all steps.)

\begingroup
\renewcommand{\arraystretch}{0.89}
\begin{table}[!htbp]
\caption{\textbf{Checkpoint effects at stalls and the closed-loop stall rule, compared post hoc.} Predicted: effect of \act{retry} at stalled checkpoints (\cref{tab:whenci,tab:rtstall}) times the share of episodes in which the rule reset, with the checkpoint interval scaled by that share. From regular: the same product with the effect at checkpoints without a stall. Observed: change against the VLA alone with its 95\% $t$ interval. Points.}
\label{tab:carry}
\centering\small
\begin{tabular*}{\textwidth}{@{\extracolsep{\fill}}lrr|rl|r|rl@{}}
\ijRule
Closed-loop sample & Starts & Reset (\%) & \multicolumn{2}{c|}{Predicted from stalls} & From regular & \multicolumn{2}{c}{Observed}\\
\ijLine
\ijGroup{8}{LIBERO-PRO}
Eight tasks & 1{,}600 & 48.7 & $-4.58$ & [$-7.64$, $-1.46$] & $-12.22$ & $-2.69$ & [$-6.05$, $0.67$]\\
First round & 480 & 39.2 & $-3.68$ & [$-6.15$, $-1.18$] & $-9.83$ & $-2.08$ & [$-4.15$, $-0.01$]\\
Dispatch test & 320 & 36.9 & $-3.47$ & [$-5.79$, $-1.11$] & $-9.26$ & $-3.13$ & [$-6.23$, $-0.02$]\\
Second round & 960 & 36.7 & $-3.45$ & [$-5.76$, $-1.10$] & $-9.20$ & $-2.81$ & [$-4.91$, $-0.71$]\\
\ijGroup{8}{RoboCasa365}
Fifty starts per task & 2{,}500 & 33.5 & $-1.41$ & [$-3.58$, $0.74$] & $-7.70$ & $-0.76$ & [$-2.56$, $1.04$]\\
First round & 300 & 39.3 & $-1.65$ & [$-4.21$, $0.87$] & $-9.05$ & $-3.67$ & [$-8.08$, $0.75$]\\
Second round & 900 & 34.3 & $-1.44$ & [$-3.67$, $0.76$] & $-7.90$ & $-0.67$ & [$-2.49$, $1.16$]\\
\ijGroup{8}{RoboTwin 2.0}
Controls & 2{,}000 & 14.2 & $+2.17$ & [$0.58$, $3.32$] & $-3.70$ & $+0.65$ & [$-0.18$, $1.48$]\\
First sample & 2{,}000 & 15.7 & $+2.38$ & [$0.64$, $3.65$] & $-4.07$ & $+1.45$ & [$-0.60$, $3.50$]\\
Replication & 2{,}000 & 15.7 & $+2.38$ & [$0.64$, $3.65$] & $-4.07$ & $+1.20$ & [$-0.10$, $2.50$]\\
First round & 400 & 16.8 & $+2.55$ & [$0.69$, $3.90$] & $-4.36$ & $+1.50$ & [$0.25$, $2.75$]\\
Second round & 400 & 15.5 & $+2.36$ & [$0.64$, $3.61$] & $-4.03$ & $+2.00$ & [$-0.77$, $4.77$]\\
First follow-up & 800 & 15.8 & $+2.39$ & [$0.65$, $3.67$] & $-4.09$ & $+1.50$ & [$-2.00$, $5.00$]\\
Second follow-up & 1{,}200 & 15.3 & $+2.33$ & [$0.63$, $3.57$] & $-3.99$ & $+1.50$ & [$0.25$, $2.75$]\\
\ijRule
\end{tabular*}
\end{table}

\paragraph{Which failures does the stall rule reach?}
On LIBERO-PRO it intervenes on 587 of the 758 starts where the fresh plain run fails.
All 171 remaining starts reach at least one check, but none triggers a reset.
Among the 779 pairs with a reset, 17 change from failure to success and 62 in the opposite direction.
A further eight improve and six worsen without a reset (\cref{tab:reach}).
This partition describes the paths taken. It cannot tell us what a reset would have done in the 171 missed cases.

\begin{table}[!htbp]
\caption{\textbf{When the rules fire.} The Queries column counts all logged checks. Zero counts episodes without a check. First and Later split resets by whether they occur at the first query. Both counts resets where a scheduled check coincides with a detected stall. These are a subset of Retry, which counts all resets.}
\label{tab:triggercheck}
\centering\small
\setlength{\tabcolsep}{5pt}
\begin{tabular}{@{}llrrrrrrr@{}}
\toprule
Benchmark & Rule & Queries & Zero & First & Later & Both & Retry & Episodes\\
\midrule
LIBERO-PRO & Stall & 3,151 & 1 & 124 & 655 & 24 & 779 & 1,600\\
LIBERO-PRO & Step 60 & 1,721 & 1 & 1,477 & 122 & 11 & 1,599 & 1,600\\
RoboCasa365 & Stall & 4,123 & 180 & 367 & 470 & 21 & 837 & 2,500\\
RoboTwin 2.0 & Stall & 3,468 & 1 & 1 & 284 & 175 & 285 & 2,000\\
\bottomrule
\end{tabular}
\end{table}

\begin{table}[!htbp]
\caption{\textbf{How many failed starts does a rule reach?} A failure of the fresh run of the VLA alone is reached if the paired rule runs a reset. Up and Down count all outcome changes in the two directions, split by execution of a reset. The split uses the rule trajectory and is descriptive.}
\label{tab:reach}
\centering\small
\setlength{\tabcolsep}{4pt}
\begin{tabular}{@{}llrrrrrrr@{}}
\toprule
 & & \multicolumn{3}{c}{Plain failures} & \multicolumn{2}{c}{Reset} & \multicolumn{2}{c}{No reset}\\
\cmidrule(lr){3-5}\cmidrule(lr){6-7}\cmidrule(lr){8-9}
Benchmark & Rule & All & Reached & Unreached & Up & Down & Up & Down\\
\midrule
LIBERO-PRO & Stall & 758 & 587 & 171 & 17 & 62 & 8 & 6\\
LIBERO-PRO & Step 60 & 758 & 758 & 0 & 55 & 306 & 0 & 0\\
RoboCasa365 & Stall & 1,049 & 519 & 530 & 71 & 125 & 109 & 74\\
RoboTwin 2.0 & Stall & 371 & 254 & 117 & 33 & 20 & 0 & 0\\
\bottomrule
\end{tabular}
\end{table}

\begin{minipage}{\linewidth}
\textbf{Where do the changes occur?}
We break down the first-stall comparison by evaluation condition. Each row includes all paired starts, even if the arm never resets. Plain and Stall count successes. Retry counts actual resets. Up and Down refer to paired changes in outcome.
\begin{center}
\small
\setlength{\tabcolsep}{3pt}
\begin{tabular}{@{}llrrrrrrrr@{}}
\toprule
Benchmark & Condition & Tasks & Starts & Plain & Stall & Retry & Up & Down & Points\\
\midrule
LIBERO-PRO & Instruction & 8 & 400 & 387 & 382 & 95 & 8 & 13 & $-1.25$\\
 & Object attributes & 8 & 400 & 302 & 277 & 159 & 8 & 33 & $-6.25$\\
 & Positions & 8 & 400 & 33 & 31 & 307 & 3 & 5 & $-0.50$\\
 & Task & 8 & 400 & 120 & 109 & 218 & 6 & 17 & $-2.75$\\
\midrule
RoboCasa365 & Atomic, seen & 18 & 900 & 727 & 726 & 113 & 39 & 40 & $-0.11$\\
 & Composite, seen & 16 & 800 & 466 & 449 & 373 & 83 & 100 & $-2.13$\\
 & Composite, unseen & 16 & 800 & 258 & 257 & 351 & 58 & 59 & $-0.13$\\
\midrule
RoboTwin 2.0 & Clean & 10 & 1,000 & 827 & 835 & 144 & 19 & 11 & $+0.80$\\
 & Randomized & 10 & 1,000 & 802 & 807 & 141 & 14 & 9 & $+0.50$\\
\bottomrule
\end{tabular}
\end{center}
\end{minipage}
\endgroup

On RoboCasa365, seen and unseen are benchmark categories. All 50 tasks are held out from the supervisor and use pretraining kitchens. On RoboTwin, the two settings have separate expert screens (\cref{app:splits}).
We specified these descriptive checks after the LIBERO-PRO comparison and before either of the other two finished.

\paragraph{How late can a check occur?}
\label{app:window}
We examined check times after seeing the paired outcomes. Among plain failures without a reset in the paired run, the rule spends all three checks on 101 of 171 starts on LIBERO-PRO, 401 of 530 on RoboCasa365 and all 117 on RoboTwin. On the first two benchmarks, the third check always comes after the midpoint of these episodes' time limits.

On RoboTwin, all 117 runs use their checks at steps 100, 200 and 300, then run to the time limit. The last check falls at or before the midpoint in 61 cases.
For example, the robot has 1{,}700 steps to put bottles in a dustbin.
Both policies solve the same 156 of 200 starts.
On 42 of the 44 failures the arm never resets and the final 1{,}400 steps pass without a check.

Even across all 2{,}000 RoboTwin starts, no check occurs after step 300.
By contrast, the offline sampler can select stalls anywhere on a completed trajectory.
On the separate development tasks, 151 of 392 stalled checkpoints fall after step 300 (33.0\% of the weight). Resetting gains 10.6 points over continuing at these later stalls and 17.5 points at the 241 earlier stalls, using the original weights and both trials.
The two periods cover different mixes of tasks. An uninterrupted trajectory reveals stalls beyond the final query. \Cref{app:reserve} locates the first stall on each development trajectory.

\paragraph{When the learned rule always continues.}
The cross-task test in \cref{app:transfer} selects $\tau=\infty$ for the trained LIBERO-PRO recipe.
We also calibrate the untrained model on its own scores using a simultaneous lower bound over thresholds on the 32 development tasks. It too always continues.
Both policies therefore inherit the fresh plain run by construction. Their advantage over the stall rule is 2.69 points [$-0.67$, 6.05].
These policies use different calibration from the supervisor tested in the 1{,}408 pairs in \cref{sec:closedloop}.

On RoboCasa365, the trained and base image scorers in \cref{app:rccal} also select continuation. By construction, each gains 0.76 points [$-1.04$, 2.56] relative to the stall rule.
The two image scorers on RoboTwin choose continuation as well (\cref{app:rtcal}). Each scores $-0.65$ points [$-1.48$, 0.18] relative to the stall rule.

\paragraph{Calibration across RoboTwin task families.}
\label{app:rtcal}
Four folds cover 1{,}841 rollouts on 40 tasks. Each supervisor scores only held-out families. Training and deployment use the same prompt tokens, action order and image preprocessing at all 915 validation states.

Of these rollouts, 302 have no check and contribute zero. The 478 with branches carry the weight of 1{,}061 omitted by quota within collection unit and outcome class (\cref{app:rtcomparison}). Tasks with more starts weigh more. We chose this rule after 65 units and before training. We also report pooled redistribution and equal task weights.

For each cutoff, we find the first checkpoint where the best alternative clears the margin and average its first two branch repeats. In each of 500 task bootstrap draws we take the maximum of the bootstrap curve minus the fitted curve over cutoffs. Subtracting the 95th percentile of these maxima from the fitted gain curve gives a simultaneous lower band. When no cutoff has a positive lower bound, $\tau=\infty$ gives zero gain.

All four scorers continue under all three weightings (\cref{tab:rtcal}). Pointwise bounds would trigger the trained text model on 66 rollouts and the trained image model on none. Both deployed image scorers inherit the plain run.

\begin{table}[!htbp]
\caption{\textbf{RoboTwin calibration on 40 development tasks.} Always takes the highest-ranked alternative at the first opportunity. Peak gives the highest fitted gain across thresholds, including never intervening. Lower is the largest simultaneous lower bound before defaulting to continuation. Act counts validation rollouts selected at the chosen threshold. Pooled and Equal report the largest simultaneous lower bounds with pooled redistribution and equal task weights. Gains and bounds are in points.}
\label{tab:rtcal}
\centering\small
\setlength{\tabcolsep}{5pt}
\begin{tabular}{@{}llrrrrrrr@{}}
\toprule
Input & Score & Always & Peak & Lower & $\tau$ & Act & Pooled & Equal\\
\midrule
Image & Trained & $+1.26$ & $+1.26$ & $-2.84$ & $\infty$ & 0 & $-2.61$ & $-2.45$\\
Image & Base & $-9.33$ & $+0.77$ & $-4.55$ & $\infty$ & 0 & $-3.99$ & $-4.51$\\
Text & Trained & $+1.18$ & $+1.43$ & $-0.80$ & $\infty$ & 0 & $-1.00$ & $-0.87$\\
Text & Base & $-7.35$ & $+0.05$ & $-4.89$ & $\infty$ & 0 & $-4.25$ & $-4.65$\\
\bottomrule
\end{tabular}
\end{table}

\subsection{Ranking corrections at the same checkpoint}
\label{app:choice}

\begin{figure}[!htbp]
\centering
\includegraphics[width=\textwidth]{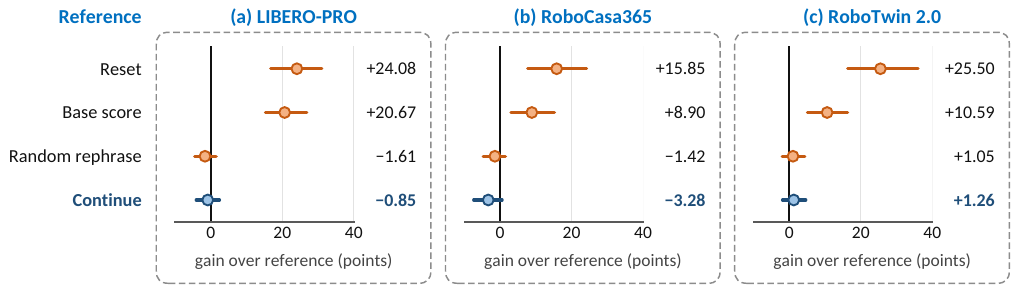}
\caption{\textbf{The advantage depends on what the correction replaces.}
The trained scorer makes one choice per available first checkpoint. Each row changes only the reference action.
Reset always moves home. Base score chooses the alternative with the highest base log probability. Random rephrase averages the two offered instructions. Continue lets the original policy act.
Points give the paired offline gain of the trained scorer over each reference, in percentage points, under the original summed scores with image inputs. Bars show 95\% task bootstrap intervals.}
\label{fig:comparators}
\end{figure}

This diagnostic grew out of the first-opportunity results on RoboTwin and RoboCasa365. We apply it across all three benchmarks. \Cref{fig:comparators} holds the trained choice fixed and varies its reference. \Cref{tab:choicepanel} compares the scored actions. None of these comparisons changes a deployment decision.

\paragraph{Hold timing, candidates and branch outcomes fixed.}
Take the first checkpoint of each rollout offering an alternative to \cont{}.
Every score must choose an alternative there. We use the first two outcomes of that candidate and subtract the first two continuation outcomes, averaging each pair.
If the rollout never reaches a checkpoint its contribution is zero.
The image comparison in \cref{tab:choice} uses 32, 74 and 40 development tasks, respectively.
Every model scores tasks outside its training fold. On LIBERO-PRO we average three seeds on each of 749 rollouts before resampling.
On RoboCasa365 we have 228 branched rollouts out of 324. On RoboTwin we have 478 out of 1{,}841.
We use the original calibration weights, including redistribution for rollouts excluded by the branching quota.
We resample whole tasks 5{,}000 times with replacement and normalize by their total weight in each draw. All comparisons within a benchmark share draws.
The intervals condition on the fitted models and have no multiplicity correction.

\paragraph{What changes when we train the scorer?}
Base and Adapter rank action strings by their summed log probabilities. Ratio subtracts the Base score from the Adapter score for each candidate (\cref{app:training}).
The comparison of Ratio and Base changes both training and scoring. Holding the scoring function fixed, Adapter beats Base by 20.41 points on LIBERO-PRO, 5.65 on RoboCasa365 and 10.70 on RoboTwin for image inputs (\cref{tab:choiceadapter}).
The advantage of Ratio over Adapter varies by benchmark (\cref{tab:choicepair}).
Scores are over entire strings. Action types differ in length, so a preference for a category can arise without using the current state.

\paragraph{Does action preference explain the improvement?}
Base often picks \act{pregrasp}, in 90.1\% of weighted LIBERO-PRO choices and 48.2\% on RoboTwin.
Ratio often chooses \act{rephrase} (\cref{tab:choicetypes}).
To isolate the contribution of type frequencies, we group menus by counts of the four types.
Within a group we sample a type according to the weighted frequency of Ratio's choices, then sample a candidate of that type uniformly.
We compute this expectation exactly, recomputing the frequencies in each task draw.
This diagnostic uses the scored set's own action frequencies. A difference can still reflect task identity or instruction content.

\paragraph{A simple wording control.}
After seeing these frequencies, we tested a simpler rule.
Every menu at the chosen checkpoints includes exactly two rephrasings, at least one subgoal and a reset.
We average the two rephrasing outcomes, equivalent in expectation to choosing one at random.
All three image-based intervals for Ratio minus this rule include zero (\cref{tab:choiceword}).
The rule retains the language proposer. On LIBERO-PRO the proposer saw simulator object state (\cref{app:proposer}).
The text-only ablations and the uniform subgoal control use the same stored outcomes.

\begin{table}[!htbp]
\caption{\textbf{First-opportunity effects relative to continuing.} Values are points per weighted development rollout. Ratio subtracts the base log score from the adapter log score. Uniform samples alternatives equally. Mix preserves type frequencies within menu compositions. Reph.\ and Subgoal average all candidates of the specified type.}
\label{tab:choicepanel}
\centering\small
\setlength{\tabcolsep}{3.4pt}
\begin{tabular}{@{}llrrrrrrrr@{}}
\toprule
Benchmark & Input & Base & Adapter & Ratio & Reset & Uniform & Mix & Reph. & Subgoal\\
\midrule
LIBERO-PRO & Image & $-21.51$ & $-1.10$ & $-0.85$ & $-24.93$ & $-8.34$ & $-4.71$ & $+0.76$ & $-2.94$\\
RoboCasa365 & Image & $-12.19$ & $-6.54$ & $-3.28$ & $-19.13$ & $-8.31$ & $-4.58$ & $-1.86$ & $-8.47$\\
RoboTwin 2.0 & Image & $-9.33$ & $+1.37$ & $+1.26$ & $-24.24$ & $-6.12$ & $-1.52$ & $+0.22$ & $+0.22$\\
RoboCasa365 & Text & $-10.93$ & $-1.99$ & $+1.10$ & $-19.13$ & $-8.31$ & $-2.99$ & $-1.86$ & $-8.47$\\
RoboTwin 2.0 & Text & $-7.35$ & $+1.00$ & $+1.18$ & $-24.24$ & $-6.12$ & $-3.13$ & $+0.22$ & $+0.22$\\
\bottomrule
\end{tabular}
\end{table}

\begin{table}[!htbp]
\caption{\textbf{Paired advantage of the log ratio over four alternatives.} Each column names the comparison score or action. Units are points with 95\% task bootstrap intervals.}
\label{tab:choicepair}
\centering\footnotesize
\setlength{\tabcolsep}{3pt}
\begin{tabular}{@{}llcccc@{}}
\toprule
Benchmark & Input & Base & Adapter & Reset & Uniform\\
\midrule
LIBERO-PRO & Image & $+20.7\;[15.3, 26.8]$ & $+0.3\;[-0.8, 1.3]$ & $+24.1\;[16.7, 31.1]$ & $+7.5\;[4.5, 10.3]$\\
RoboCasa365 & Image & $+8.9\;[3.0, 15.2]$ & $+3.3\;[0.3, 6.7]$ & $+15.8\;[7.7, 24.2]$ & $+5.0\;[1.6, 8.6]$\\
RoboTwin 2.0 & Image & $+10.6\;[5.1, 16.3]$ & $-0.1\;[-0.9, 0.5]$ & $+25.5\;[16.3, 36.0]$ & $+7.4\;[4.5, 10.4]$\\
RoboCasa365 & Text & $+12.0\;[6.1, 18.6]$ & $+3.1\;[0.0, 6.7]$ & $+20.2\;[11.9, 28.7]$ & $+9.4\;[6.6, 12.3]$\\
RoboTwin 2.0 & Text & $+8.5\;[3.9, 13.3]$ & $+0.2\;[-0.7, 1.1]$ & $+25.4\;[16.1, 36.1]$ & $+7.3\;[5.0, 9.7]$\\
\bottomrule
\end{tabular}
\end{table}

\begin{table}[!htbp]
\caption{\textbf{Can the scorer beat a simple language instruction or continuation?} The same paired contrasts as in \cref{tab:choicepair}, using the candidate mix, individual language categories and continuation.}
\label{tab:choiceword}
\centering\footnotesize
\setlength{\tabcolsep}{3pt}
\begin{tabular}{@{}llcccc@{}}
\toprule
Benchmark & Input & Mix & Rephrase & Subgoal & Continue\\
\midrule
LIBERO-PRO & Image & $+3.9\;[1.4, 6.5]$ & $-1.6\;[-4.5, 1.5]$ & $+2.1\;[-1.6, 5.8]$ & $-0.8\;[-4.1, 2.4]$\\
RoboCasa365 & Image & $+1.3\;[-1.4, 4.0]$ & $-1.4\;[-4.7, 1.5]$ & $+5.2\;[0.9, 9.6]$ & $-3.3\;[-7.4, 0.6]$\\
RoboTwin 2.0 & Image & $+2.8\;[0.2, 5.9]$ & $+1.0\;[-2.0, 4.4]$ & $+1.0\;[-1.9, 4.3]$ & $+1.3\;[-1.9, 4.6]$\\
RoboCasa365 & Text & $+4.1\;[2.0, 6.1]$ & $+3.0\;[0.9, 5.0]$ & $+9.6\;[6.0, 13.5]$ & $+1.1\;[-2.5, 4.7]$\\
RoboTwin 2.0 & Text & $+4.3\;[2.5, 6.1]$ & $+1.0\;[-1.3, 3.2]$ & $+1.0\;[-0.9, 2.8]$ & $+1.2\;[-0.9, 3.2]$\\
\bottomrule
\end{tabular}
\end{table}

\begin{table}[!htbp]
\caption{\textbf{What does each scoring method select?} Weighted percentages among rollouts with an opportunity. Agree is the percentage of identical candidate choices under Ratio and Base.}
\label{tab:choicetypes}
\centering\small
\setlength{\tabcolsep}{5pt}
\begin{tabular}{@{}lllrrrrr@{}}
\toprule
Benchmark & Input & Score & Reset & Reposition & Rephrase & Subgoal & Agree\\
\midrule
LIBERO-PRO & Image & Ratio & 1.4 & 18.9 & 56.4 & 23.4 & 18.8\\
 &  & Base & 6.3 & 90.1 & 0.3 & 3.3 & \\
 &  & Adapter & 1.5 & 22.1 & 52.5 & 23.9 & \\
\midrule
RoboCasa365 & Image & Ratio & 8.5 & 0.0 & 73.1 & 18.4 & 7.8\\
 &  & Base & 18.5 & 9.5 & 7.3 & 64.7 & \\
 &  & Adapter & 11.0 & 0.0 & 53.2 & 35.8 & \\
\midrule
RoboTwin 2.0 & Image & Ratio & 6.1 & 1.7 & 69.5 & 22.7 & 5.2\\
 &  & Base & 1.4 & 48.2 & 3.5 & 46.9 & \\
 &  & Adapter & 6.4 & 1.8 & 60.7 & 31.1 & \\
\midrule
RoboCasa365 & Text & Ratio & 0.0 & 0.0 & 83.3 & 16.7 & 3.9\\
 &  & Base & 22.0 & 6.5 & 0.0 & 71.6 & \\
 &  & Adapter & 0.9 & 0.0 & 57.0 & 42.2 & \\
\midrule
RoboTwin 2.0 & Text & Ratio & 16.1 & 0.4 & 60.6 & 22.8 & 6.7\\
 &  & Base & 2.0 & 41.5 & 5.7 & 50.8 & \\
 &  & Adapter & 14.9 & 0.8 & 57.1 & 27.3 & \\
\bottomrule
\end{tabular}
\end{table}

\begin{table}[!htbp]
\caption{\textbf{Holding the scoring function fixed.} The adapter and base models both rank by log probability. The last two columns compare each rephrasing, in menu order, to continuing. Entries give points and 95\% task intervals.}
\label{tab:choiceadapter}
\centering\small
\setlength{\tabcolsep}{4pt}
\begin{tabular}{@{}llccc@{}}
\toprule
Benchmark & Input & Adapter minus base & First wording & Second wording\\
\midrule
LIBERO-PRO & Image & $+20.41\;[15.13, 26.29]$ & $+0.56\;[-0.89, 2.01]$ & $+0.97\;[-0.51, 2.41]$\\
RoboCasa365 & Image & $+5.65\;[0.32, 11.40]$ & $-4.46\;[-7.82, -1.03]$ & $+0.74\;[-2.69, 4.24]$\\
RoboTwin 2.0 & Image & $+10.70\;[5.17, 16.42]$ & $+1.06\;[-0.44, 2.48]$ & $-0.62\;[-2.76, 1.07]$\\
RoboCasa365 & Text & $+8.94\;[3.28, 14.96]$ & $-4.46\;[-7.82, -1.03]$ & $+0.74\;[-2.69, 4.24]$\\
RoboTwin 2.0 & Text & $+8.35\;[3.94, 13.11]$ & $+1.06\;[-0.44, 2.48]$ & $-0.62\;[-2.76, 1.07]$\\
\bottomrule
\end{tabular}
\end{table}

\paragraph{Does answer length change the comparison?}
After observing these preferences we recomputed each ranking by dividing the original score by the number of response tokens, including the end token.
The model processor and a separate encoding using its tokenizer file agree on all 3{,}899 distinct answers.
This changes 60\% of Base choices on RoboCasa365 with image inputs (\cref{tab:tokens}).
With both scores normalized, the paired advantage of Ratio over Base falls from 8.90 to 1.26 points there. On LIBERO-PRO and RoboTwin it remains positive in the paired intervals (\cref{tab:norm}).
This sensitivity analysis leaves the fitted models and deployment rules unchanged.

\begin{table}[!htbp]
\caption{\textbf{String lengths and changes of choice.} Median tokens per candidate, followed by the percentage of weighted choices changed by length normalization for the log ratio ($R$), base ($B$) and adapted model ($A$). The medians count each observed candidate once per rollout.}
\label{tab:tokens}
\centering\small
\setlength{\tabcolsep}{4.5pt}
\begin{tabular}{@{}llrrrrrrr@{}}
\toprule
Benchmark & Input & Reset & Reposition & Rephrase & Subgoal & $R$ & $B$ & $A$\\
\midrule
LIBERO-PRO & Image & 7 & 16 & 24 & 23 & 9.8 & 9.6 & 8.8\\
RoboCasa365 & Image & 7 & 16 & 32 & 18 & 16.1 & 59.6 & 20.9\\
RoboTwin 2.0 & Image & 7 & 16 & 36 & 30 & 11.4 & 48.0 & 12.1\\
RoboCasa365 & Text & 7 & 16 & 32 & 18 & 17.2 & 62.1 & 18.9\\
RoboTwin 2.0 & Text & 7 & 16 & 36 & 30 & 7.0 & 41.2 & 10.2\\
\bottomrule
\end{tabular}
\end{table}

\begin{table}[!htbp]
\caption{\textbf{Ranking by mean log score per token.} A bar indicates normalization. $C$ denotes continuing. Differences in success use the same paired task draws as \cref{tab:choicepair}.}
\label{tab:norm}
\centering\footnotesize
\setlength{\tabcolsep}{3pt}
\begin{tabular}{@{}llcccc@{}}
\toprule
Benchmark & Input & $\bar R-\bar B$ & $\bar A-\bar B$ & $R-\bar B$ & $\bar R-C$\\
\midrule
LIBERO-PRO & Image & $+18.5\;[12.3, 25.4]$ & $+18.3\;[12.4, 24.8]$ & $+18.5\;[12.4, 25.4]$ & $-0.9\;[-4.0, 2.3]$\\
RoboCasa365 & Image & $+1.3\;[-3.4, 5.9]$ & $+1.9\;[-1.9, 5.8]$ & $+2.7\;[-1.9, 7.5]$ & $-4.7\;[-8.7, -0.9]$\\
RoboTwin 2.0 & Image & $+3.9\;[0.1, 8.1]$ & $+5.0\;[2.0, 8.7]$ & $+4.2\;[0.5, 8.3]$ & $+1.0\;[-2.1, 4.4]$\\
RoboCasa365 & Text & $+2.1\;[-3.0, 7.0]$ & $+3.4\;[0.0, 7.1]$ & $+4.9\;[0.9, 9.2]$ & $-1.8\;[-6.6, 2.7]$\\
RoboTwin 2.0 & Text & $+5.2\;[1.9, 9.0]$ & $+6.7\;[3.6, 10.4]$ & $+5.8\;[2.6, 9.5]$ & $+0.6\;[-1.4, 2.5]$\\
\bottomrule
\end{tabular}
\end{table}

\section{When Should the Gripper Move?}
\label{app:examples}

We chose the two contrasting LIBERO-PRO training examples in \cref{fig:cases} by recorded outcome. Replays matched the trigger and gripper state, with end-effector and object positions within a centimetre. Both actions reproduced the displayed outcomes. \Cref{fig:protocol} shows a later replay of state (b). A separate \act{retry} from it changed outcome on replay.

\section{Task Splits}
\label{app:splits}

\textbf{LIBERO-PRO}, held-out base tasks by index within each suite: \textsc{Long} 0, 4; \textsc{Goal} 2, 6; \textsc{Object} 0, 4; \textsc{Spatial} 3, 7.
Each appears under all four perturbations with 50 episodes, giving 1{,}600 episodes.
The frozen VLA completes 839 of these episodes and 4{,}710 of all 8{,}000. Uninterrupted repeats disagree on 164 of 8{,}000 starts, with 82 changes in either direction.

\emph{Repeated instructions.} A perturbation can turn the instruction of a held-out task into one that occurs elsewhere.
The instruction text, compared exactly, also occurs in training or validation for 400 of the 1{,}600 episodes (150 with changed object attributes, 150 with exchanged positions, 100 with a changed task) and for 43 of the 126 branching checkpoints.

\paragraph{What is held out?}
The eight tasks supply no training examples for the learned supervisor. Their identities were known during development. Branch analyses and pilot evaluations on these tasks informed the choice of supervisor and the transfer study. We measure transfer to tasks excluded from fitting, using fresh starting states (\cref{app:transfer}).

\paragraph{Inputs and deployment.}
The offline proposer can use simulator object information. The online supervisor acts on observations available to the robot. In the 400-pair image pilot (\cref{app:pilot}), the supervised policy gains 12 successes and loses 34. Seven gains and 31 losses occur on interrupted pairs. The average difference is $-5.5$ points with a task-level $t$ interval of $[-12.7,1.6]$. The fixed-supervisor study holds the deployment interface constant across familiar and held-out tasks.

{\raggedright \textbf{RoboTwin 2.0.} The VLA alone completed 1{,}629 of 2{,}000 episodes (81.45\%) on ten held-out tasks, with 100 episodes per task in each of two conditions. The full 50-task rate was 86.18\% (8{,}618 of 10{,}000). Of the 2{,}000 held-out episodes, 412 used a guarded renderer that treats invalid ray origins as misses. The paired runs in \cref{app:controls} use the guard throughout. The ten held-out tasks are
\texttt{move\_stapler\_pad}, \texttt{open\_microwave}, \texttt{place\_a2b\_left}, \texttt{place\_a2b\_right}, \texttt{place\_burger\_fries}, \texttt{place\_empty\_cup}, \texttt{place\_mouse\_pad}, \texttt{place\_phone\_stand}, \texttt{put\_bottles\_dustbin}, \texttt{put\_object\_cabinet}.\par}

\paragraph{Which RoboTwin starts entered evaluation?}
We used the same \texttt{lingbot-vla-4b-posttrain-robotwin} weights in both fresh runs.
For each task in the clean and randomized settings, we considered seeds in increasing order from 100{,}000 and kept the first 100 for which the expert could plan and complete the task.
This required 1{,}668 checks in the clean setting and 2{,}434 in the randomized setting.
Of 2{,}102 exclusions, the expert failed in 1{,}660 cases, including 372 with a planner exception.
The logs marked 311 starts unstable and recorded 131 other expert errors.
Both arms share the same eligibility decisions and task instructions.
Each arm executed the robot policy afresh. The success rates condition on passing this screen.

\paragraph{RoboCasa365.}
We use the released RoboCasa365 checkpoint of Xiaomi-Robotics-1. None of the 50 evaluated tasks is used for branching.
A further 30 tasks are excluded from training and used only for offline tests:
{\raggedright \texttt{AddSweetener}, \texttt{AdjustToasterOvenTemperature}, \texttt{AfterwashSorting}, \texttt{CloseDishwasher}, \texttt{CookieDoughPrep}, \texttt{CupcakeCleanup}, \texttt{DistributeChicken}, \texttt{DryDrinkware}, \texttt{FreshProduceOrganization}, \texttt{HeatMug}, \texttt{LoadFridgeFifo}, \texttt{MakeLoadedPotato}, \texttt{MicrowaveCorrectMeal}, \texttt{MixCakeFrosting}, \texttt{MoveToFreezerDrawer}, \texttt{OpenBlenderLid}, \texttt{OpenFridgeDrawer}, \texttt{OpenToasterOvenDoor}, \texttt{OrganizeVegetables}, \texttt{PastryDisplay}, \texttt{PickPlaceToasterOvenToCounter}, \texttt{PressChicken}, \texttt{ReorganizeFrozenVegetables}, \texttt{RinseBowls}, \texttt{ScrubBowl}, \texttt{SeasoningSteak}, \texttt{SlideOvenRack}, \texttt{StoreLeftoversByType}, \texttt{TurnOnBlender}, \texttt{TurnOnStove}.\par}
Training uses the same family of pretraining kitchens as the evaluation, with disjoint episode seeds.

\emph{Supervisors trained on RoboCasa365.}
\phantomsection\label{app:rccal}
We fit image and text supervisors with the loss in \cref{sec:learning}. The image input is primary. Each of the 456 checkpoints receives an out-of-fold score from a model trained without its task. The four folds partition the 74 training tasks.
The threshold $\tau$ maximizes a 5\% bootstrap bound over tasks that holds for all thresholds together, and is infinite if no bound is positive. This rule was frozen before any of these models was scored.
Both trained supervisors and the untrained model return $\tau=\infty$ and never interrupt (\cref{tab:rccal}).
In simulations of this setting, the rule returns a finite $\tau$ in 3, 54, and 99\% of cases if \act{retry} raises success to 90\% at 5, 10, and 20\% of the checkpoints and costs 10 points at the others.
The image supervisor selects continuation even with a pointwise bound. Every finite threshold has a nonpositive estimated gain.
A post hoc pointwise bound on the text scores illustrates the cost of threshold selection. It would allow $\tau=3.94$ with a lower bound of 0.6 points, and interrupt 103 of the 228 branched rollouts. Under a simulated null with equally effective actions, this rule selects a finite $\tau$ in 29\% of data sets.
The simultaneous rule selects continuation on new tasks. Its sensitivity to gains confined to rare checkpoints is limited.

\begin{table}[!htbp]
\caption{Calibration on RoboCasa365, in points per rollout. \emph{Always} takes the highest-ranked alternative at the first checkpoint of every rollout, with a 95\% interval over tasks. \emph{Best} is the largest gain over all thresholds, and \emph{bound} the largest corrected 5\% lower bound. Offline estimates from stored branches.}
\label{tab:rccal}
\centering
\small
\begin{tabular}{@{}lcccc@{}}
\toprule
Supervisor & Always & Best & Bound & $\tau$\\
\midrule
Trained, images (primary) & $-3.3$ [$-7.4$, 0.7] & 0.0 & $-3.9$ & $\infty$\\
Trained, text only (ablation) & 1.1 [$-2.5$, 4.7] & 2.3 & $-1.0$ & $\infty$\\
Untrained, images & $-12.2$ [$-17.7$, $-7.1$] & 0.0 & $-4.7$ & $\infty$\\
\bottomrule
\end{tabular}
\end{table}

\paragraph{Rendering and task exposure.}
We use the same frame checks in both arms of the paired evaluation. The task identities and kitchen seeds were also used in development. Runs affected by the rendering fault in \cref{app:when} contribute no observations to this comparison.

\section{Success Rates of the Uninterrupted Policies}
\label{app:baselines}

\begin{table}[!htbp]
\caption{Success of the VLA alone (\%), before any supervision. 500 episodes per cell. The perturbations change instruction wording (Lang.), object attributes (Obj.), object positions (Pos.), or the task (Task).}
\label{tab:baseline}
\centering
\small
\setlength{\tabcolsep}{4pt}
\begin{tabular}{@{}lccccc@{}}
\toprule
\multicolumn{6}{@{}l}{\emph{LIBERO-PRO, $\pi_{0.5}$ (8{,}000 episodes)}}\\
Suite & Lang. & Obj. & Pos. & Task & Mean\\
\midrule
\textsc{Long} (\texttt{libero\_10}) & 89.8 & 67.4 & 10.0 & 15.4 & 45.7\\
\textsc{Goal}    & 93.8 & 85.2 & 34.0 & 21.2 & 58.6\\
\textsc{Object}  & 98.8 & 94.2 & 21.2 & 10.4 & 56.2\\
\textsc{Spatial} & 98.8 & 98.4 & 50.8 & 52.6 & 75.2\\
\midrule
Mean             & 95.3 & 86.3 & 29.0 & 24.9 & \textbf{58.9}\\
\midrule
\multicolumn{5}{@{}l}{\emph{8 held-out base tasks (1{,}600 episodes)}} & \textbf{52.4}\\
\bottomrule
\end{tabular}
\end{table}

\paragraph{Where does the kitchen policy struggle?}
In pretraining kitchens, Xiaomi-Robotics-1 \citep{xiaomi} completes 1{,}458 of 2{,}500 episodes across 50 tasks (58.32\%, task bootstrap interval [50.0, 66.4]). Success reaches 81.1\% on atomic tasks, 60.1\% on seen composites and 30.9\% on unseen composites. We check each image read and retain both failed episodes that contain single-color frames.

\section{When Does a Stall Become Actionable?}
\label{app:reserve}

On RoboTwin, more than a quarter of first stalls occur after step 300 in development. The supervisor can watch for them between queries.

\begin{figure}[!htbp]
\centering
\includegraphics[width=.995\textwidth]{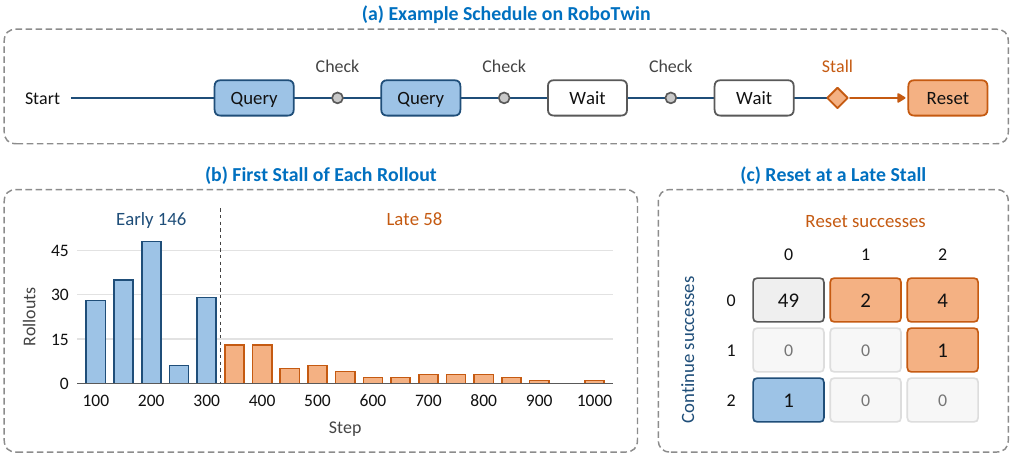}
\caption{\textbf{Motion tells the supervisor when to look.}
(a) The controller tracks the gripper between queries. At Wait it holds the last query and keeps watching. When motion stalls, it uses the remaining query to reset the arm.
(b) The histogram locates the first stall of each trajectory. Orange marks the late stalls, after step 300.
(c) Paired branches, two trials per action, show which late stalls respond to a reset. Cells above the diagonal favor resetting. Those below favor continuing.}
\label{fig:window}
\end{figure}

\paragraph{Watch the gripper between queries.}
A motion check reads the displacement of both end effectors and the gripper commands. A query also collects camera views and builds the action menu. Neither step uses a simulator failure label.

We check motion every 50 steps from step 100 while at least 100 steps remain. A stall or a multiple of 100 makes a check eligible. The first two eligible checks receive a query. The final query waits for a stall or the last eligible grid point. A queried stall triggers one reset within the episode budget and returns control to the VLA.

\paragraph{Which stalls signal failure?}
Of 1{,}841 development runs, 204 contain a stall. The VLA fails on 137 of 146 runs with an early stall and 57 of 58 with a late stall. We define a stall as late when the first flag arrives after step 300. Replaying these decisions reaches every first stall with 4{,}766 motion checks and 2{,}424 queries.

\paragraph{Which failures respond to a reset?}
We branch at 117 early and 57 late stalls. Quotas omit 27 stalls and the stopping rule omits three. With two trials per action, we can compare the risk of a failure with the extra successes a reset earns at the same states (\cref{tab:stallpaired}).

\begin{table}[!htbp]
\caption{\textbf{Failure risk and response to a reset in development.} The first two columns count uninterrupted runs and failures. The next three refer to the subset with branches, with two trials per state and action. Gain uses quota weights.}
\label{tab:stallpaired}
\centering\small
\begin{tabular*}{\textwidth}{@{\extracolsep{\fill}}lrrrrrr@{}}
\toprule
First stall & Runs & Failures & States & Continue hits & Reset hits & Gain (points)\\
\midrule
By step 300 & 146 & 137 & 117 & 11/234 & 42/234 & $+14.4$\\
Later & 58 & 57 & 57 & 3/114 & 12/114 & $+7.9$\\
\bottomrule
\end{tabular*}
\end{table}

A later stall predicts failure more often, yet a reset earns about half as much at those states as it does at earlier stalls.

\paragraph{Which choice wins at each state?}
Among the 57 late stalls with branches, seven favor a reset and one favors continuing. At the other 49, both choices fail in both trials (\cref{fig:window}c). 

\section{Which Failures Can a Reset Reverse?}
\label{app:independent}
\label{app:opportunity}

Opening a microwave and discarding bottles both produce late stalls. In the microwave task, the reset converts nine of eleven uninterrupted failures into successes. In the bottle task it converts one of twenty-two. Failure is more common on bottles. Recovery is more common on the microwave.

\begin{figure}[!htbp]
\centering
\includegraphics[width=.995\textwidth]{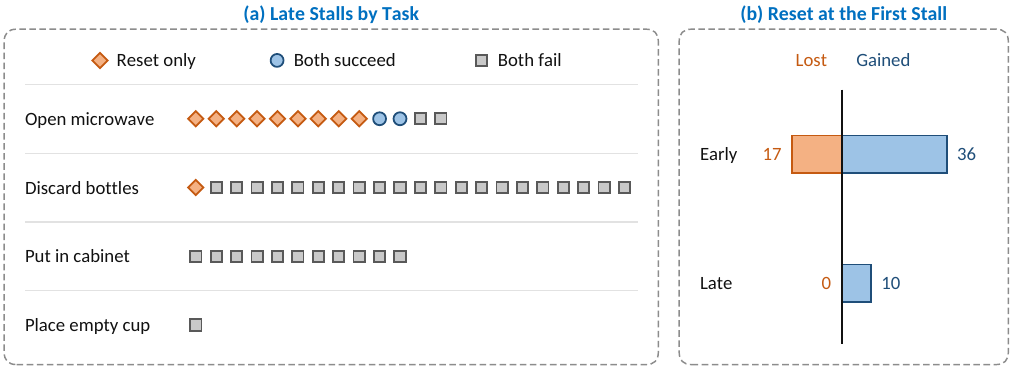}
\caption{\textbf{Late stalls concentrate on bottles, rescues on the microwave.}
(a) Each mark pairs an uninterrupted execution with a reset at the first late stall. Diamonds mark success only after the reset. Circles and squares mark shared outcomes.
(b) Gains count failures that turn into successes. Losses count successes that turn into failures. Early resets account for all observed losses.}
\label{fig:schedule}
\end{figure}

\paragraph{Paired closed-loop executions.}
We evaluate the controller in \cref{app:reserve} on 2{,}000 independent starts across the ten tasks in \cref{app:controls}. For each task we use 100 clean and 100 randomized scenes. Each pair shares the expert screen, instruction, noise key, renderer and time limit. LingBot-VLA acts in both executions. The controller uses motion alone to trigger a reset.

\begin{table}[!htbp]
\caption{\textbf{Risk and response at the first stall.} We group starts by the first flag on the uninterrupted run. Each row partitions the starts into shared failures, gains, losses and shared successes.}
\label{tab:opportunity}
\centering
\small
\begin{tabular}{@{}lrrrrr@{}}
\toprule
First stall & Starts & Both fail & Gained & Lost & Both succeed\\
\midrule
Through step 300 & 266 & 207 & 36 & 17 & 6\\
After step 300 & 47 & 35 & 10 & 0 & 2\\
No stall & 1{,}687 & 65 & 0 & 0 & 1{,}622\\
\midrule
All starts & 2{,}000 & 307 & 46 & 17 & 1{,}630\\
\bottomrule
\end{tabular}
\end{table}

\paragraph{How much room does a late reset have?}
Of 353 uninterrupted failures, 45 have a late stall. Even perfect recovery on these cases would add at most 2.25 points across all starts. The ten observed gains contribute 0.50 points. Across early and late stalls, the controller recovers 46 failures and interrupts 17 successes. These paired counts describe where the outcome changes within the independent query study. The task breakdown is exploratory.

\paragraph{The comparison fixed in advance.}
The study has three arms on the same 2{,}000 starts. The VLA alone solves 1{,}647. A rule that spends its three queries on the first three checks solves 1{,}669. A rule that saves the last query for a stall solves 1{,}676. The plan named one confirmatory comparison, the saving rule against the first-three rule. It gives $+0.35$ points [$-0.33$, 1.03], with 13 gains and 6 losses, two tasks higher and eight tied. Against the VLA alone the first-three rule changes success by $+1.10$ points [$-0.36$, 2.56] and the saving rule by $+1.45$ [$-0.60$, 3.50]. The paired counts above and in \cref{tab:opportunity} compare the saving rule with the VLA alone.

\paragraph{Sampling and budget.}
We take the first ten expert-approved starts in each of ten blocks per task and condition, beginning at $100{,}000(2+b)$ for $b=0,\dots,9$. Of 4{,}133 candidates, the expert excludes 1{,}311 for failure, 359 for planner exceptions, 292 for instability and 171 for other errors. The controller uses 6{,}754 motion checks, 3{,}186 queries and 313 resets. The resets consume 4{,}145 policy steps.

\paragraph{Scene conditions.}
The reset rule gains 17 successes on clean scenes and 12 on randomized scenes. Across ten tasks the changes are $+1.70$ points [$-1.00$, 4.40] and $+1.20$ [$-0.26$, 2.66], respectively (paired task $t$ intervals).

\section{Where the Paired Outcomes Change}
\label{app:decompose}

A reset can change the trajectory only when the robot takes it. We split the observed change in success into two contributions. For start $i$, let $Y_i$ and $Z_i$ indicate success with the stall rule and the uninterrupted policy. Let $R_i$ indicate that the rule actually resets the arm. With $N$ starts in the group,
\[
 \underbrace{\frac{100}{N}\sum_i(Y_i-Z_i)}_{\text{paired change in points}}
 =
 \underbrace{\frac{100}{N}\sum_i R_i(Y_i-Z_i)}_{\text{pairs with a reset}}
 +
 \underbrace{\frac{100}{N}\sum_i (1-R_i)(Y_i-Z_i)}_{\text{pairs without a reset}} .
\]
Both terms use the full group as the denominator. The split describes the trajectories that produced each change. Conditioning on a reset selects particular states, so the causal comparison of actions at a state still requires the branches in \cref{sec:estimators}.

\begin{table}[!htbp]
\caption{\textbf{Outcome flips by evaluation condition.} Hits count successful episodes for the VLA and the stall rule. Each gain changes a failure to a success. Each loss changes a success to a failure. The final column includes both kinds of pair.}
\label{tab:flip-conditions}
\centering\small
\setlength{\tabcolsep}{3pt}
\begin{tabular*}{\textwidth}{@{\extracolsep{\fill}}llrrrrrrrrr@{}}
\toprule
&&&\multicolumn{2}{c}{Hits}&&\multicolumn{2}{c}{With reset}&\multicolumn{2}{c}{No reset}&\\
\cmidrule(lr){4-5}\cmidrule(lr){7-8}\cmidrule(lr){9-10}
Benchmark & Condition & Starts & VLA & Rule & Resets & Gain & Loss & Gain & Loss & Change\\
\midrule
LIBERO-PRO & Rewording & 400 & 387 & 382 & 95 & 7 & 13 & 1 & 0 & $-1.25$\\
 & Object attributes & 400 & 302 & 277 & 159 & 5 & 30 & 3 & 3 & $-6.25$\\
 & Object positions & 400 & 33 & 31 & 307 & 3 & 3 & 0 & 2 & $-0.50$\\
 & Task change & 400 & 120 & 109 & 218 & 2 & 16 & 4 & 1 & $-2.75$\\
\midrule
RoboCasa365 & Atomic, seen & 900 & 727 & 726 & 113 & 15 & 26 & 24 & 14 & $-0.11$\\
 & Composite, seen & 800 & 466 & 449 & 373 & 34 & 66 & 49 & 34 & $-2.13$\\
 & Composite, unseen & 800 & 258 & 257 & 351 & 22 & 33 & 36 & 26 & $-0.13$\\
\midrule
RoboTwin 2.0 & Clean & 1,000 & 827 & 835 & 144 & 19 & 11 & 0 & 0 & $+0.80$\\
 & Randomized & 1,000 & 802 & 807 & 141 & 14 & 9 & 0 & 0 & $+0.50$\\
\bottomrule
\end{tabular*}
\end{table}

\paragraph{A similar total can conceal opposing changes.}
On unseen composite tasks in RoboCasa365 the two policies finish just one episode apart. Pairs with a reset account for eleven fewer successes and pairs without a reset for ten more. In the randomized RoboTwin scenes all five extra successes come from pairs with a reset (\cref{tab:flip-conditions}). \Cref{fig:all-tasks} resolves these changes by task.

\begin{table}[!htbp]
\caption{\textbf{Independent RoboTwin test by task.} Each task has 200 starts. The left group counts successes and resets. The middle group counts changed outcomes across all starts. The last group restricts attention to first stalls after step 300, with failures measured on the uninterrupted run.}
\label{tab:independent-full}
\centering\small
\setlength{\tabcolsep}{3pt}
\begin{tabular*}{\textwidth}{@{\extracolsep{\fill}}lrrrrrrrrr@{}}
\toprule
& \multicolumn{3}{c}{Execution} & \multicolumn{3}{c}{Paired changes} & \multicolumn{3}{c}{Late stalls}\\
\cmidrule(lr){2-4}\cmidrule(lr){5-7}\cmidrule(lr){8-10}
Task & VLA & Rule & Resets & Gain & Loss & Net & Stalls & Failures & Rescues\\
\midrule
Move stapler & 132 & 131 & 66 & 4 & 5 & -1 & 0 & 0 & 0\\
Open microwave & 106 & 124 & 113 & 29 & 11 & +18 & 13 & 11 & 9\\
Place A to B, left & 165 & 171 & 21 & 6 & 0 & +6 & 0 & 0 & 0\\
Place A to B, right & 155 & 159 & 27 & 4 & 0 & +4 & 0 & 0 & 0\\
Burger and fries & 197 & 197 & 1 & 0 & 0 & 0 & 0 & 0 & 0\\
Place cup & 198 & 198 & 1 & 0 & 0 & 0 & 1 & 1 & 0\\
Place mouse & 168 & 169 & 29 & 2 & 1 & +1 & 0 & 0 & 0\\
Place phone & 190 & 190 & 10 & 0 & 0 & 0 & 0 & 0 & 0\\
Discard bottles & 159 & 160 & 24 & 1 & 0 & +1 & 22 & 22 & 1\\
Put in cabinet & 177 & 177 & 21 & 0 & 0 & 0 & 11 & 11 & 0\\
\midrule
All tasks & 1{,}647 & 1{,}676 & 313 & 46 & 17 & $+29$ & 47 & 45 & 10\\
\bottomrule
\end{tabular*}
\end{table}

\paragraph{How much does one task matter?}
Opening the microwave accounts for 18 of 29 additional successes. Omitting it leaves 11 extra successes across 1{,}800 starts. Across all ten leave-one-task-out estimates, the change ranges from $+0.61$ to $+1.67$ points. These descriptive checks use the independent sample in \cref{app:independent}.

\subsection{How Each Task Contributes to the Benchmark}
\begin{figure}[!htbp]
\centering
\includegraphics[page=1,width=\textwidth]{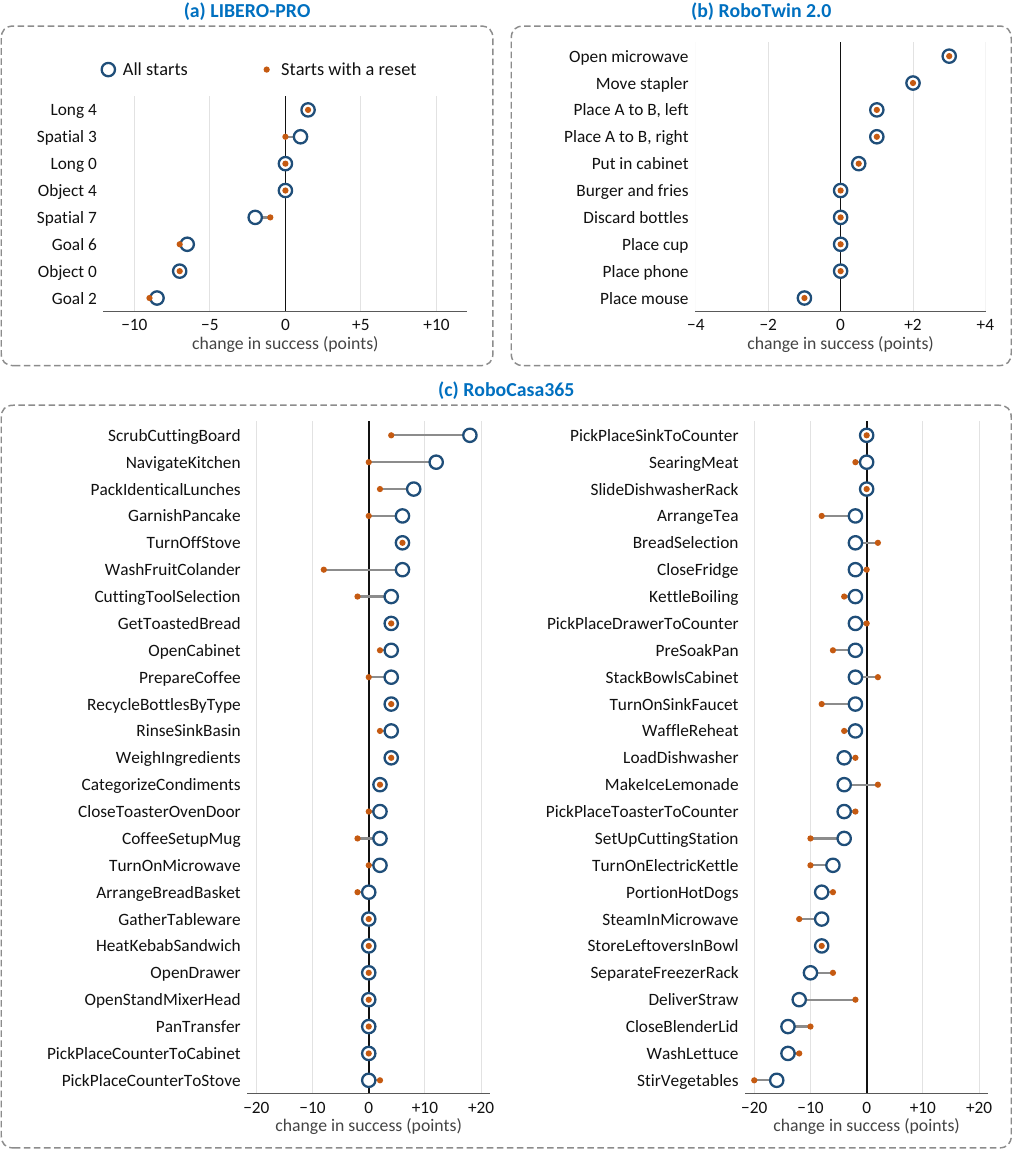}
\caption{\textbf{What remains when we count only changes that follow a reset?} Open circles show the change in success over all matched starts of a task. The filled marker retains only gains and losses on starts where the rule acted, using the same denominator. Their separation gives the contribution from starts without a reset. Each panel has its own horizontal scale. The two RoboCasa365 columns form one list ordered by total change. On RoboTwin, the markers coincide for every task. On NavigateKitchen the rule never resets the arm, yet six paired outcomes change, all in its favor.}
\label{fig:all-tasks}
\end{figure}

\Cref{fig:all-tasks} separates the change on starts where the rule reset the arm from the change on all other starts, for every task in this test (8 on LIBERO-PRO, 10 on RoboTwin and 50 on RoboCasa365).

\section{Camera Views of Policy Decisions}
\label{app:visual}
\begin{figure}[!htbp]
\centering
\includegraphics[page=2,width=\textwidth]{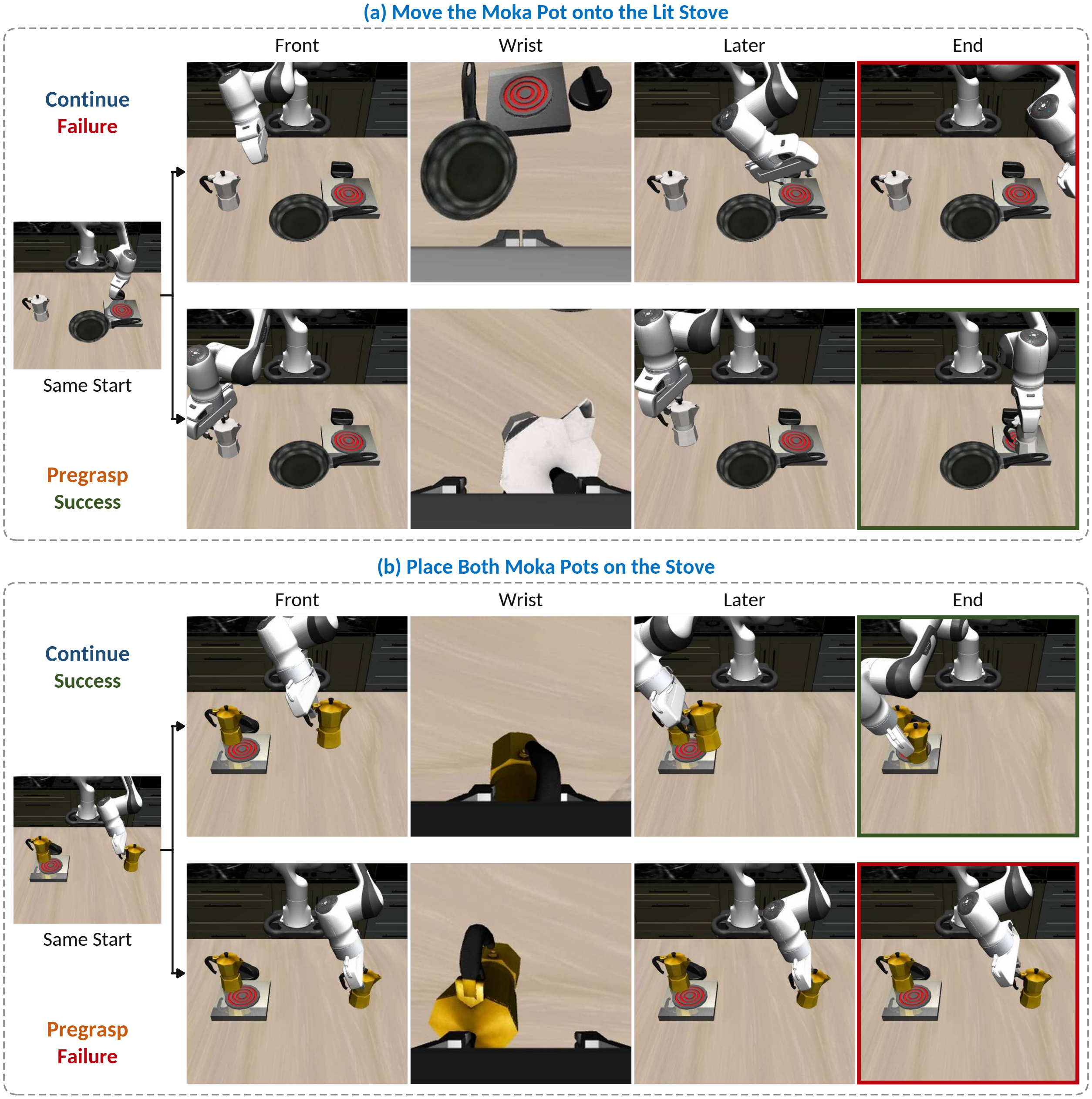}
\caption{\textbf{One motion, opposite outcomes on LIBERO-PRO.} Each pair begins at the same restored state, shown at the left. The two rows follow \cont{} and \act{pregrasp}. In (a), the hand leaves the stove dial and approaches the pot after the correction. In (b), the VLA already has a route to the handle. After the extra approach, the second pot remains off the stove at the deadline. We sample each branch over its own duration. The adjacent front and wrist views show the same instant. The final image shows completion or the common deadline. These examples illustrate the two directions of a paired change.}
\label{fig:potviews}
\end{figure}

The figures in this section show what the policies see around a decision. All are selected simulation replays recorded for illustration, and none enters a performance table. \Cref{fig:potviews} starts with one motion that has opposite outcomes.

\begin{figure}[!htbp]
\centering
\includegraphics[page=3,width=\textwidth]{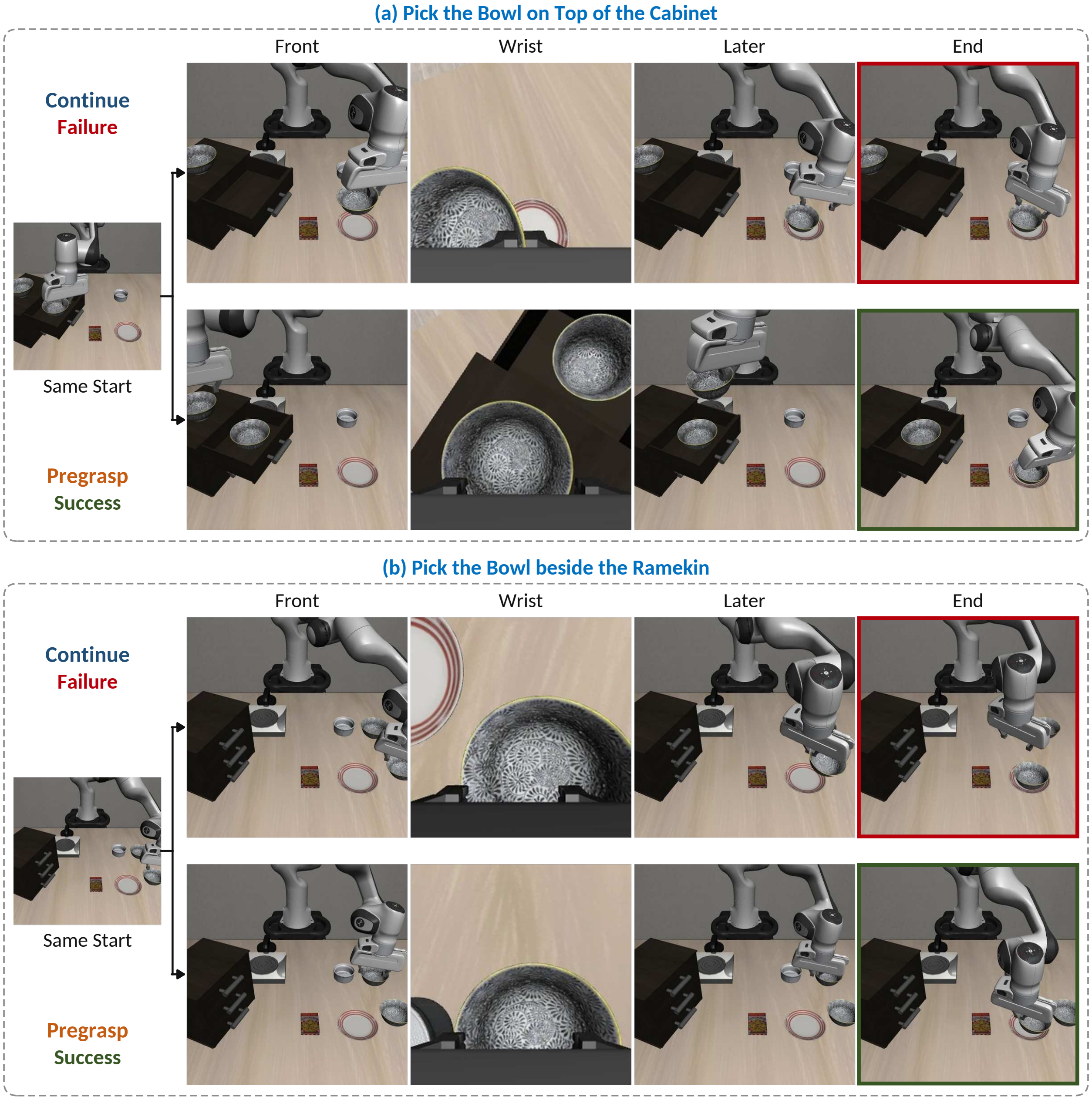}
\caption{\textbf{Both tasks ask the robot to put the specified bowl on the plate.} The instruction identifies a bowl on the cabinet in (a) and one beside a ramekin in (b). Front views preserve the relation between the bowl, cabinet and plate. The wrist view shows what the gripper can reach. The two rows of each example follow the uninterrupted and corrected actions under the same time limit. Following the hand alone would hide which bowl the instruction selects.}
\label{fig:bowlviews}
\end{figure}

\paragraph{Locating the target among similar objects.}
\Cref{fig:bowlviews} shows two instructions that name a bowl by its place. A trigger that watches only the motion of the hand cannot tell whether the robot is reaching for the right one. We follow both branches of each example under one time limit.

\begin{figure}[!htbp]
\centering
\includegraphics[page=4,width=\textwidth]{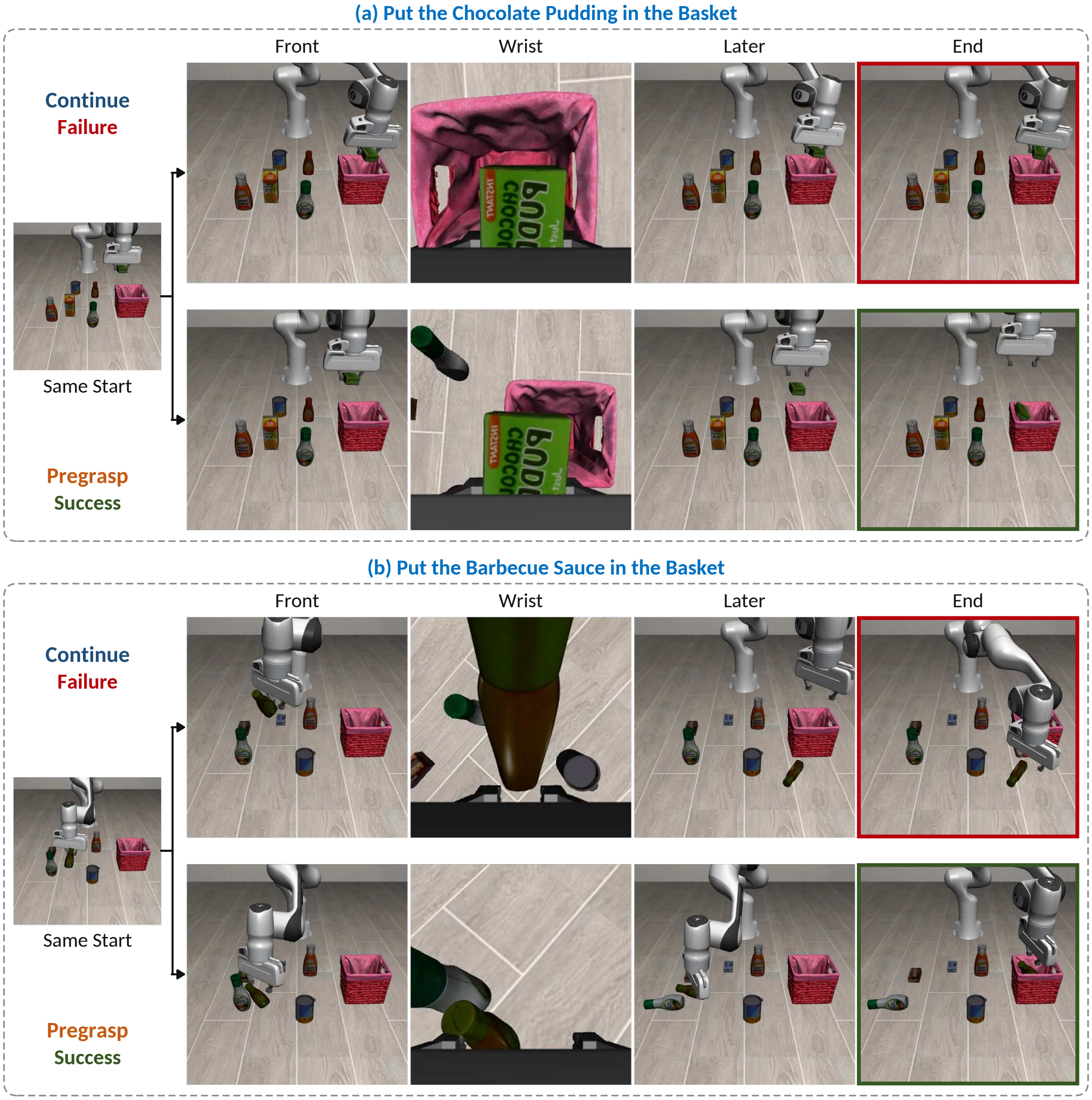}
\caption{\textbf{A grasp and a completed placement are different events.} In (a), both branches move the pudding toward the basket. The uninterrupted branch reaches the time limit before the simulator registers success. In (b), the bottle tips during the uninterrupted attempt. In both examples, success is evaluated at the task level. A wrist view that contains the target alone cannot establish where the robot eventually puts it.}
\label{fig:packviews}
\end{figure}

\paragraph{From contact to placement.}
A grasp is an intermediate event. \Cref{fig:packviews} follows two objects from first contact to the place where the simulator checks success, or to the time limit.

\begin{figure}[!htbp]
\centering
\includegraphics[page=5,width=\textwidth]{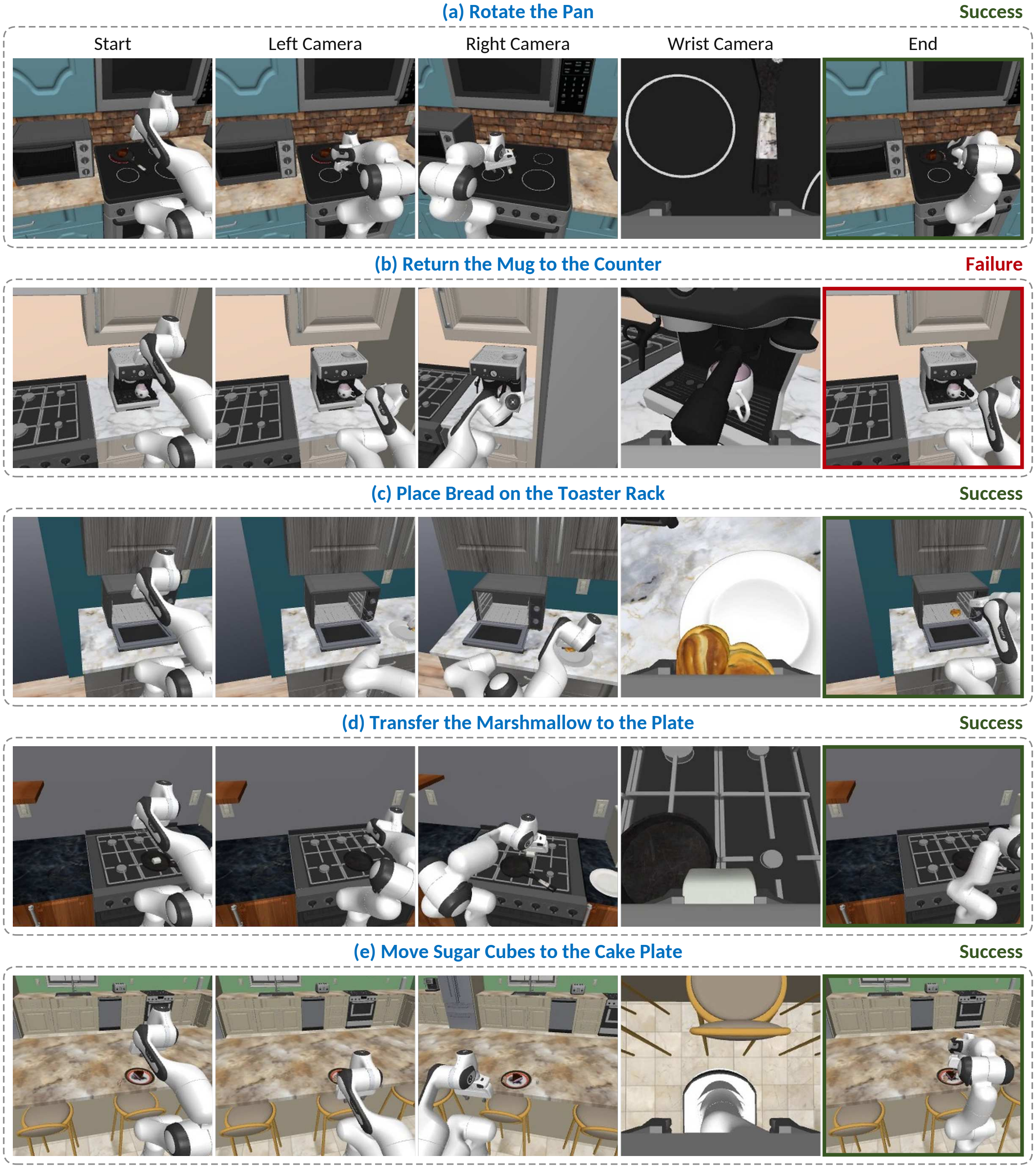}
\caption{\textbf{RoboCasa365 viewed by Xiaomi-Robotics-1.} The middle three images in each row are synchronized. The fixed views show appliance geometry and the destination. The wrist camera resolves local contact but frequently crops out the destination, as on the toaster rack. The end views distinguish a completed transfer from the mug left under the dispenser. These are uninterrupted policy executions. Reading across a row connects the local grasp to the destination specified in the instruction.}
\label{fig:kitchenviews}
\end{figure}

\paragraph{Seeing the grasp and its destination in a kitchen.}
\Cref{fig:kitchenviews} shows the three camera views that Xiaomi-Robotics-1 receives on RoboCasa365. No single view contains both the contact and the destination throughout a transfer.

\begin{figure}[!htbp]
\centering
\includegraphics[page=6,width=\textwidth]{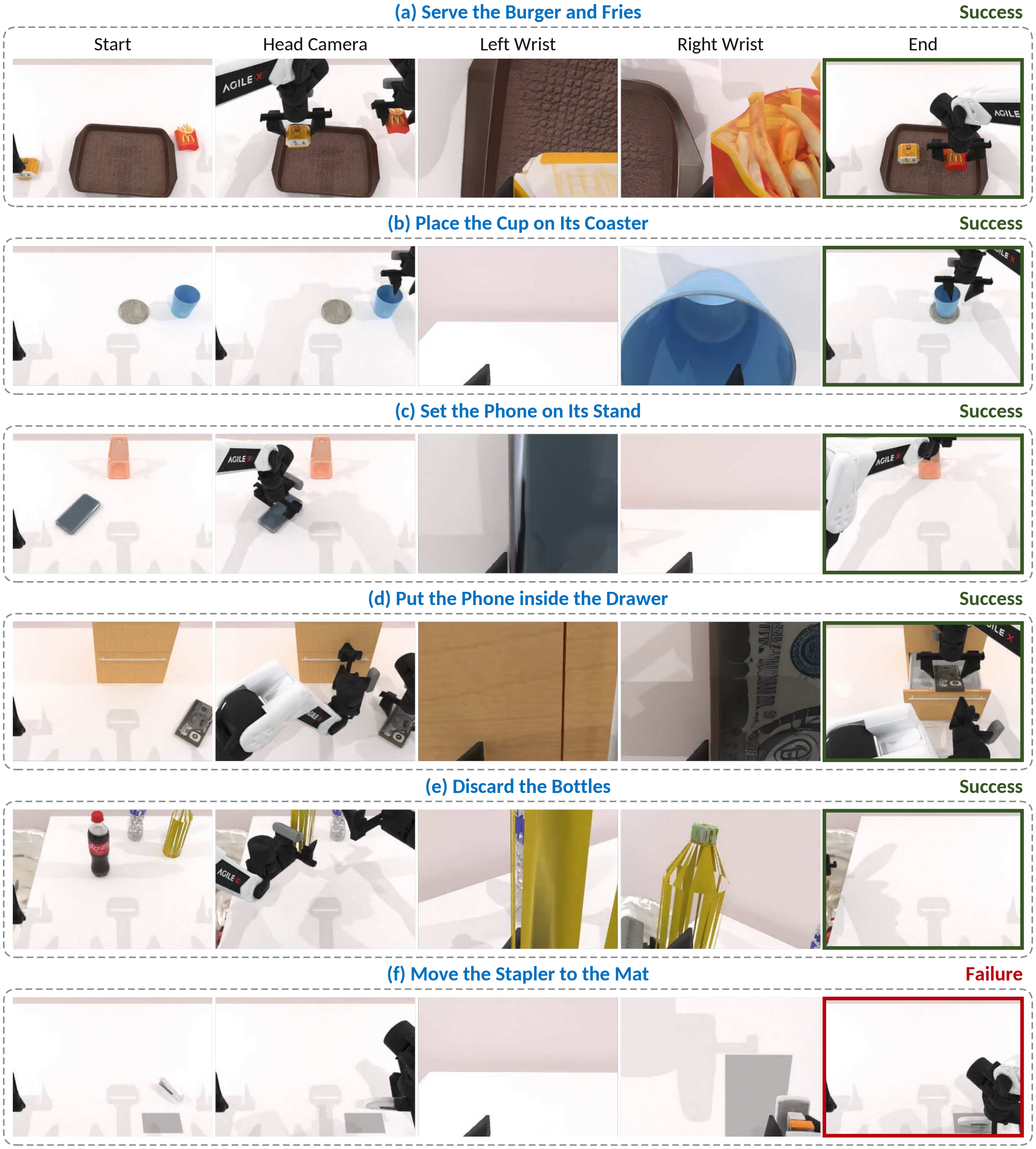}
\caption{\textbf{RoboTwin 2.0 viewed by LingBot-VLA.} The middle panels align the head camera and both wrist cameras. As the hands approach the food tray, the head camera shows the joint task and the wrists show different objects. These uninterrupted executions and the preceding camera sequences are selected simulation replays recorded for visualization. Only the paired evaluation records enter the performance tables.}
\label{fig:dualviews}
\end{figure}

\paragraph{Following both arms through a manipulation.}
With two arms, the two hands can face different objects at the same moment. \Cref{fig:dualviews} aligns the head camera and the two wrist cameras of LingBot-VLA on RoboTwin~2.0.

\section{Testing Qwen on the Same Tasks with and without Training Exposure}
\label{app:matchedtasks}
The gap in \cref{fig:transfer}a compares two different sets of tasks. We can hold the task fixed by changing who provides advice. Consider a single manipulation problem. We run $\pi_{0.5}$ from the same start alone, with an adapter trained on other tasks, and with an adapter whose training set includes that problem. The two models have the same size, number of training tasks and query budget.

\paragraph{A balanced rotation.}
We use the four eight-task groups from the 32-task study in \cref{sec:learning}. Each has two tasks from each suite. The supervisor assigned to group $g$ trains on the other three groups. For the familiar comparison, we use the supervisor assigned to the next group cyclically. Each adapter serves both roles equally often. The contrast changes the composition of the training set by eight tasks. The original eight held-out tasks play no role here.

\paragraph{An intervention budget from source tasks.}
The score scale varies across adapters. We give every adapter the same target frequency of threshold crossings on its own source validation rollouts. Write $s(a)$ for the log ratio score. For each source rollout $j$, compute
\[
 m_j = \max_{t\in\mathcal{Q}_j}\left[\max_{a\ne\cont{}}s_t(a)-s_t(\cont{})\right],
 \qquad \tau=\max\left(0,m_{(\lceil 0.85\,M\rceil)}\right),
\]
where $\mathcal{Q}_j$ denotes recorded checkpoints and $m_{(k)}$ the $k$th smallest maximum among $M$ rollouts. We compare scores within a checkpoint before taking the maximum across time. This makes the calibration unit a rollout, even when a robot has three opportunities to seek help. The rule uses no test scores or returns. In closed loop, the first strict crossing triggers the correction. Actual intervention frequency can shift with the task and trajectory.

\begin{table}[!htbp]
\caption{\textbf{The same adapter in both roles.} An adapter excludes the group in the first column from training and calibration. It acts on that group and on the group in the second column, each with 128 test starts. Crossings count source rollouts with $m_j>\tau$.}
\label{tab:matchedcal}
\centering\small
\setlength{\tabcolsep}{3pt}
\renewcommand{\arraystretch}{1.1}
\begin{tabular*}{\textwidth}{@{\extracolsep{\fill}}cc|rrr|rr|rr@{}}
\ijRule
\multicolumn{2}{c|}{Test group} & \multicolumn{3}{c|}{Source calibration} & \multicolumn{2}{c|}{\ijBase{Held out}} & \multicolumn{2}{c}{\ijActive{Familiar}}\\
Held out & Familiar & Rollouts & Crossings & $\tau$ & Queries & Acts & Queries & Acts\\
\ijLine
A & D & 121 & 18 & 27.59 & 245 & 31 & 235 & 30\\
B & A & 128 & 19 & 20.59 & 231 & 35 & 244 & 20\\
C & B & 141 & 21 & 65.38 & 256 & 11 & 239 & 19\\
D & C & 132 & 19 & 46.79 & 276 & 14 & 256 & 9\\
\ijRule
\end{tabular*}
\end{table}

\paragraph{Paired execution.}
For each task and perturbation we sampled four initial states in a fixed hash order after removing branching states and earlier supervised test starts. The three arms share an initial state, environment seed, policy seed and deadline. We use the archived seed-zero image adapters chosen on source validation data. Proposals, localization, scores and limits of three queries and one intervention follow \cref{sec:closedloop}. The coverage target tests transfer under a fixed opportunity to intervene. Selecting a threshold for positive expected value asks a separate question (\cref{sec:traps}).

\begin{table}[!htbp]
\caption{\textbf{First rotation by test group.} Counts are successful episodes. The primary effect is the held-out supervisor minus the VLA. The second contrast swaps the two supervisors on the same starts. Changes are in points with 95\% task $t$ intervals.}
\label{tab:matchfold}
\centering\small
\setlength{\tabcolsep}{3pt}
\renewcommand{\arraystretch}{1.1}
\begin{tabular*}{\textwidth}{@{\extracolsep{\fill}}lr|rrr|cr|cr@{}}
\ijRule
\multicolumn{2}{c|}{Evaluation} & \multicolumn{3}{c|}{Successes} & \multicolumn{2}{c|}{Held out $-$ VLA} & \multicolumn{2}{c}{Familiar $-$ held out}\\
Split & Starts & VLA & Held out & Familiar & $\Delta$ & 95\% CI & $\Delta$ & 95\% CI\\
\ijLine
All tasks & 512 & 313 & 304 & 324 & \ijDelta{$-1.76$} & $[-5.52, 2.01]$ & \ijDelta{$+3.91$} & $[-0.25, 8.06]$\\
Group A & 128 & 79 & 78 & 79 & \ijDelta{$-0.78$} & $[-9.80, 8.24]$ & \ijDelta{$+0.78$} & $[-10.54, 12.10]$\\
Group B & 128 & 79 & 81 & 84 & \ijDelta{$+1.56$} & $[-3.85, 6.97]$ & \ijDelta{$+2.34$} & $[-2.44, 7.13]$\\
Group C & 128 & 82 & 83 & 84 & \ijDelta{$+0.78$} & $[-1.07, 2.63]$ & \ijDelta{$+0.78$} & $[-4.40, 5.96]$\\
Group D & 128 & 73 & 62 & 77 & \ijDelta{$-8.59$} & $[-21.68, 4.49]$ & \ijDelta{$+11.72$} & $[-1.21, 24.65]$\\
\ijRule
\end{tabular*}
\end{table}

Against the VLA alone, the familiar adapter changes success by $+2.15$ points [$-0.39$, 4.68] over the 32 tasks.

\paragraph{What changed on the interrupted starts?}
All 169 interventions were \act{pregrasp}. With the task held out, the 91 interrupted starts account for 13 gains and 19 losses. With the task included, the 78 interrupted starts account for 18 gains and six losses. The remaining starts contribute net changes of $-3$ and $-1$. Each supervisor selects its own starts, so the full paired comparison includes both sets.
\subsection{How Each Task Responds to the Supervisor}
Each task contributes 16 paired starts. Within task, we average the paired differences over the four perturbations with equal weight. The primary interval uses these 32 means. It describes task variation conditional on the fitted adapters. The four training sets overlap. We therefore also report each test group and recompute the mean after omitting one group at a time.

\begin{table}[!htbp]
\caption{\textbf{Every LIBERO-PRO task in the first rotation.} Task numbers use the suite index starting at zero. Hits are successful episodes. Net compares each supervisor with the VLA. The final column subtracts the held-out supervisor from the familiar one, in episodes.}
\label{tab:matchtask}
\centering\small
\setlength{\tabcolsep}{3pt}
\renewcommand{\arraystretch}{1.08}
\begin{tabular*}{\textwidth}{@{\extracolsep{\fill}}lcr|rrrrc|rrrrc|c@{}}
\ijRule
\multicolumn{3}{c|}{Initial condition} & \multicolumn{5}{c|}{\ijBase{Held out}} & \multicolumn{5}{c|}{\ijActive{Familiar}} & Gap\\
Task & Group & VLA & Act & Hits & Gain & Loss & Net & Act & Hits & Gain & Loss & Net & Hits\\
\ijLine
Spatial 0 & C & 12 & 0 & 12 & 0 & 0 & $0$ & 2 & 11 & 0 & 1 & $-1$ & $-1$\\
Spatial 1 & A & 11 & 9 & 8 & 0 & 3 & $-3$ & 0 & 13 & 2 & 0 & $+2$ & $+5$\\
Spatial 2 & B & 12 & 6 & 13 & 1 & 0 & $+1$ & 3 & 13 & 1 & 0 & $+1$ & $0$\\
Spatial 4 & C & 12 & 0 & 12 & 0 & 0 & $0$ & 3 & 13 & 1 & 0 & $+1$ & $+1$\\
Spatial 5 & D & 16 & 8 & 9 & 0 & 7 & $-7$ & 0 & 16 & 0 & 0 & $0$ & $+7$\\
Spatial 6 & D & 11 & 5 & 10 & 1 & 2 & $-1$ & 0 & 12 & 1 & 0 & $+1$ & $+2$\\
Spatial 8 & A & 13 & 4 & 14 & 1 & 0 & $+1$ & 1 & 13 & 0 & 0 & $0$ & $-1$\\
Spatial 9 & B & 12 & 3 & 12 & 0 & 0 & $0$ & 0 & 12 & 0 & 0 & $0$ & $0$\\
\ijLine
Object 1 & C & 16 & 8 & 16 & 0 & 0 & $0$ & 0 & 16 & 0 & 0 & $0$ & $0$\\
Object 2 & C & 8 & 2 & 9 & 1 & 0 & $+1$ & 0 & 8 & 0 & 0 & $0$ & $-1$\\
Object 3 & D & 8 & 0 & 8 & 0 & 0 & $0$ & 12 & 9 & 1 & 0 & $+1$ & $+1$\\
Object 5 & D & 8 & 1 & 8 & 0 & 0 & $0$ & 14 & 9 & 5 & 4 & $+1$ & $+1$\\
Object 6 & A & 10 & 10 & 9 & 1 & 2 & $-1$ & 5 & 10 & 0 & 0 & $0$ & $+1$\\
Object 7 & A & 8 & 6 & 8 & 0 & 0 & $0$ & 13 & 7 & 0 & 1 & $-1$ & $-1$\\
Object 8 & B & 6 & 10 & 7 & 3 & 2 & $+1$ & 9 & 8 & 2 & 0 & $+2$ & $+1$\\
Object 9 & B & 8 & 7 & 10 & 3 & 1 & $+2$ & 7 & 12 & 4 & 0 & $+4$ & $+2$\\
\ijLine
Goal 0 & C & 8 & 0 & 8 & 0 & 0 & $0$ & 0 & 8 & 0 & 0 & $0$ & $0$\\
Goal 1 & B & 12 & 0 & 11 & 0 & 1 & $-1$ & 0 & 11 & 0 & 1 & $-1$ & $0$\\
Goal 3 & D & 10 & 0 & 7 & 0 & 3 & $-3$ & 2 & 11 & 2 & 1 & $+1$ & $+4$\\
Goal 4 & D & 8 & 0 & 8 & 0 & 0 & $0$ & 1 & 8 & 0 & 0 & $0$ & $0$\\
Goal 5 & A & 5 & 1 & 8 & 3 & 0 & $+3$ & 0 & 6 & 1 & 0 & $+1$ & $-2$\\
Goal 7 & A & 16 & 0 & 16 & 0 & 0 & $0$ & 0 & 16 & 0 & 0 & $0$ & $0$\\
Goal 8 & B & 11 & 0 & 11 & 1 & 1 & $0$ & 0 & 11 & 1 & 1 & $0$ & $0$\\
Goal 9 & C & 8 & 1 & 8 & 0 & 0 & $0$ & 0 & 8 & 0 & 0 & $0$ & $0$\\
\ijLine
Long 1 & B & 10 & 9 & 9 & 1 & 2 & $-1$ & 0 & 10 & 0 & 0 & $0$ & $+1$\\
Long 2 & B & 8 & 0 & 8 & 0 & 0 & $0$ & 0 & 7 & 0 & 1 & $-1$ & $-1$\\
Long 3 & A & 8 & 0 & 8 & 0 & 0 & $0$ & 1 & 8 & 0 & 0 & $0$ & $0$\\
Long 5 & C & 12 & 0 & 12 & 0 & 0 & $0$ & 4 & 14 & 2 & 0 & $+2$ & $+2$\\
Long 6 & D & 8 & 0 & 8 & 0 & 0 & $0$ & 1 & 8 & 0 & 0 & $0$ & $0$\\
Long 7 & D & 4 & 0 & 4 & 0 & 0 & $0$ & 0 & 4 & 0 & 0 & $0$ & $0$\\
Long 8 & A & 8 & 1 & 7 & 2 & 3 & $-1$ & 0 & 6 & 1 & 3 & $-2$ & $-1$\\
Long 9 & C & 6 & 0 & 6 & 0 & 0 & $0$ & 0 & 6 & 0 & 0 & $0$ & $0$\\
\ijRule
\end{tabular*}
\end{table}

\paragraph{Dependence on individual groups.}
Omitting one group leaves a held-out effect between $-2.86$ and $0.52$ points. The familiar minus held-out difference ranges from $1.30$ to $4.95$ points. Each calculation uses the same fitted adapters on the remaining 24 tasks.
\paragraph{How closely do the paired runs match?}
Of the 504 starts queried by both supervisors, 495 share the first query step and 247 also match both camera hashes. Even before a correction, matching seeds does not ensure identical observations. In an exploratory subset of 245 starts the prompt, progress, menu and trigger also agree. At this first query both continue on 179 and both reposition on four. The familiar adapter alone repositions on 42 and the held-out adapter alone on 20. The familiar and held-out supervisors finish 144 and 135 of these episodes successfully. Later observations can differ.

\subsection{A Second, Larger Rotation}
\label{app:rotationtwo}
The first rotation left the difference between the two supervisors undecided. We ran a second one with the same adapters, thresholds and limits, and 16 states for each of the 32 tasks and four perturbations. A fixed hash order picked the states after we removed every state used for branching, for pilot or setup runs, for the first rotation, for the familiar and held-out comparison, and for the controller tests on LIBERO-PRO in \cref{tab:rounds,tab:roundone,tab:livecontrol}. Of the 2{,}048 starts, 499 restore a state that the study of \cref{app:inputs} also uses. The evaluation of the VLA alone had visited all stored states before. Environment and policy seeds are new.

The first rotation took the held-out supervisor minus the VLA as its primary effect. For the second we fixed the familiar minus the held-out supervisor before launch, knowing the result of the first. We report the two samples separately and never pool them. All 6{,}144 episodes finished.

\begin{table}[!htbp]
\caption{\textbf{A rotation on 2{,}048 starts.} The same start is run by the VLA alone, by an adapter trained without the task (held out) and by one trained with it (familiar). Hits are successful episodes, Act counts interventions. Changes are in points with 95\% task $t$ intervals. The last column of the first row is the primary contrast, fixed before launch.}
\label{tab:rotation}
\centering\footnotesize
\setlength{\tabcolsep}{2pt}
\begin{tabular*}{\textwidth}{@{\extracolsep{\fill}}lr|rrr|rr|cc|c@{}}
\ijRule
& & \multicolumn{3}{c|}{Hits} & \multicolumn{2}{c|}{Act} & \multicolumn{2}{c|}{Minus VLA} & Familiar\\
Split & Starts & VLA & Held & Fam. & Held & Fam. & Held out & Familiar & $-$ held out\\
\ijLine
All tasks & 2{,}048 & 1250 & 1200 & 1331 & 362 & 318 & $-2.44$ [$-6.2$, $1.4$] & $+3.96$ [$1.2$, $6.7$] & $+6.40$ [$2.6$, $10.2$]\\
\quad without \textsc{Object} & 1{,}536 & 953 & 894 & 986 & 203 & 75 & $-3.84$ [$-8.1$, $0.4$] & $+2.15$ [$-0.3$, $4.6$] & $+5.99$ [$1.3$, $10.7$]\\
\ijLine
Group A & 512 & 322 & 314 & 326 & 96 & 96 & $-1.56$ [$-6.3$, $3.2$] & $+0.78$ [$-1.4$, $3.0$] & $+2.34$ [$-2.1$, $6.8$]\\
Group B & 512 & 329 & 334 & 365 & 170 & 68 & $+0.98$ [$-8.5$, $10.5$] & $+7.03$ [$-1.3$, $15.3$] & $+6.05$ [$-0.5$, $12.6$]\\
Group C & 512 & 312 & 302 & 326 & 38 & 35 & $-1.95$ [$-8.3$, $4.4$] & $+2.73$ [$-3.3$, $8.8$] & $+4.69$ [$-3.5$, $12.9$]\\
Group D & 512 & 287 & 250 & 314 & 58 & 119 & $-7.23$ [$-20.0$, $5.5$] & $+5.27$ [$-1.8$, $12.3$] & $+12.50$ [$-0.4$, $25.4$]\\
\ijLine
Rewording & 512 & 493 & 473 & 489 & 63 & 32 & $-3.91$ [$-8.1$, $0.3$] & $-0.78$ [$-1.9$, $0.3$] & $+3.13$ [$-1.3$, $7.5$]\\
Object attributes & 512 & 451 & 429 & 450 & 78 & 57 & $-4.30$ [$-9.1$, $0.5$] & $-0.20$ [$-2.9$, $2.5$] & $+4.10$ [$-0.7$, $8.9$]\\
Object positions & 512 & 179 & 160 & 214 & 117 & 92 & $-3.71$ [$-11.2$, $3.7$] & $+6.84$ [$-1.3$, $14.9$] & $+10.55$ [$1.3$, $19.7$]\\
Task change & 512 & 127 & 138 & 178 & 104 & 137 & $+2.15$ [$-3.8$, $8.1$] & $+9.96$ [$1.6$, $18.4$] & $+7.81$ [$1.2$, $14.4$]\\
\ijRule
\end{tabular*}
\end{table}

\paragraph{How stable is the difference?}
It is positive in all four groups, though each group alone includes zero (\cref{tab:rotation}). Omitting one group leaves between 4.36 [1.12, 7.61] and 7.75 [2.89, 12.61] points. The familiar adapter leads on 17 tasks, trails on nine and ties on six. The largest task effect is 40.6 points, on one \textsc{Spatial} task. Without that task, a check added after the results like the split by perturbation, the difference is 5.29 [2.14, 8.44]. Without \textsc{Object} it is 5.99 [1.32, 10.66], while the familiar gain over the VLA falls to 2.15 [$-0.31$, 4.61]. The intervals describe variation over tasks for these four adapters, which share training data. Swapping an adapter changes eight training tasks at once, so the contrast does not isolate memory of a single task.

\paragraph{Where does each supervisor act?}
Both adapters use only \act{pregrasp}. The familiar adapter leads by 52 successes on 233 starts where only it acts and by 72 on 277 where only the held-out adapter acts. Its lead is two on 85 starts where both act and five on 1{,}453 where neither acts. This post hoc split locates the net difference across all 2{,}048 starts. Among its interrupted starts, the familiar adapter turns 90 of 220 failures of the VLA into successes and breaks 13 of 98 successes. The held-out adapter turns 34 of 138 failures and breaks 86 of 224 successes. Outcomes also change on starts without an intervention, 19 gains and 15 losses for the familiar adapter and 19 and 17 for the held-out one.

\paragraph{Variant or state?}
After seeing these results, we asked whether a supervisor picks hard variants or hard attempts. For each interrupted start, we compare the VLA's outcome with its mean over the other 15 starts of the same task and perturbation. The mean of this second number captures what a choice of variants alone explains. The two numbers are 30.8\% and 31.2\% for the familiar adapter, and 61.9\% and 63.1\% for the held-out one. Their differences are $-0.4$ points [$-1.6$, 0.6] and $-1.2$ [$-3.8$, 0.5], with percentile intervals from resampling tasks. The gap between 61.9\% and 30.8\% is 31.1 points [11.4, 53.1]. The VLA always or never succeeds in 94 of the 128 variants. Only 40 familiar and 74 held-out interruptions fall in the other 34, where a choice between states could show.

\subsection{Three Training Seeds}
\label{app:seeds}
The supervisor of \cref{sec:closedloop} is one training run. We trained two more adapters with seeds 1 and 2 on the same 2{,}968 examples, with the same split, hyperparameters and rule for choosing the epoch. Seed 0 is the adapter of \cref{sec:closedloop}. Each runs on all 1{,}408 starts of that comparison, with the same initial states, seeds and deadlines, and is paired with the archived run of the VLA alone. Every change therefore crosses two batches, and the noise of that single VLA run is common to all three seeds. The protocol was fixed before launch, when the earlier results on these starts were known.

\paragraph{Thresholds.}
All three thresholds are new. For each of the 32 familiar tasks and four perturbations a fixed hash picked one stored state, regardless of outcome and outside all branching, test and rotation states. Each adapter ran from these 128 starts without intervening. Its threshold is the 85th percentile (nearest rank) of the largest margin between a correction and \cont{} in a rollout, and not below zero. One rollout per adapter offered no scored check and counts as minus infinity. By construction 19 of the 128 rollouts cross it. Neither the choice of states nor the threshold uses success, and no held-out task enters.

\begin{table}[!htbp]
\caption{\textbf{Three training seeds.} Every adapter runs on the 1{,}024 familiar and 384 held-out starts of \cref{tab:supervisors}. Gains and losses count outcome flips against the archived run of the VLA alone, which solves 618 and 206. Changes are in points with 95\% intervals over tasks, Welch for the gap. The gap averaged over seeds is the primary estimate. The protocol fixed the first exclusion, and we added the second to match \cref{sec:closedloop}.}
\label{tab:seeds}
\centering\footnotesize
\setlength{\tabcolsep}{2.5pt}
\begin{tabular*}{\textwidth}{@{\extracolsep{\fill}}lr|rrc|rrc|c@{}}
\ijRule
& & \multicolumn{3}{c|}{Familiar tasks} & \multicolumn{3}{c|}{Held-out tasks} & Familiar\\
Adapter & $\tau$ & Act & Gain/loss & $\Delta$ & Act & Gain/loss & $\Delta$ & $-$ held out\\
\ijLine
Seed 0 & 46.1 & 193 & 71/15 & $+5.47$ [$1.86$, $9.08$] & 59 & 11/8 & $+0.78$ [$-0.81$, $2.38$] & $+4.69$ [$0.85$, $8.52$]\\
Seed 1 & 30.8 & 187 & 61/28 & $+3.22$ [$-1.06$, $7.50$] & 54 & 12/14 & $-0.52$ [$-3.11$, $2.07$] & $+3.74$ [$-1.05$, $8.54$]\\
Seed 2 & 19.1 & 161 & 52/24 & $+2.73$ [$0.23$, $5.24$] & 80 & 20/9 & $+2.86$ [$-2.79$, $8.52$] & $-0.13$ [$-6.05$, $5.79$]\\
\ijLine
Mean of the seeds & & & & $+3.81$ [$0.83$, $6.79$] & & & $+1.04$ [$-1.84$, $3.92$] & $+2.77$ [$-1.13$, $6.66$]\\
\quad no object perturbation & & & & $+5.34$ [$1.30$, $9.37$] & & & $+2.31$ [$-2.01$, $6.63$] & $+3.02$ [$-2.52$, $8.57$]\\
\quad no \textsc{Object} suite & & & & $+2.13$ [$-0.24$, $4.50$] & & & $+0.23$ [$-1.86$, $2.33$] & $+1.90$ [$-1.01$, $4.80$]\\
\ijRule
\end{tabular*}
\end{table}

\paragraph{What changes across seeds?}
The primary estimate, the gap averaged over seeds, is 2.77 points [$-1.13$, 6.66] and does not establish a difference between the two groups of tasks. The seeds give 4.69, 3.74 and $-0.13$, with a standard deviation of 2.55. No two seeds differ reliably, the largest difference being 4.82 [$-0.07$, 9.71] (post hoc). The familiar gain is positive for every seed, though one interval includes zero, and averages 3.81 points [0.83, 6.79]. No seed gains reliably on held-out tasks. The gap is 3.02 [$-2.52$, 8.57] without the object perturbation and 1.90 [$-1.01$, 4.80] without the \textsc{Object} suite. The adapters often disagree on when to act. Of the 1{,}024 familiar starts, 279 are interrupted by at least one adapter and 85 by all three. Of the 384 held-out starts, the counts are 119 and 22.

\paragraph{Seed or threshold?}
The first adapter used $\tau=11.35$ in \cref{sec:closedloop} and uses 46.1 here. It interrupts 193 instead of 341 familiar and 59 instead of 131 held-out starts. Its familiar gain is 5.47 instead of 6.25, its held-out change $+0.78$ instead of $-3.91$, and its gap 4.69 instead of 10.16, a larger shift than between any two seeds. This comparison was made after the outcomes and crosses two batches of runs. The seed comparison holds the calibration rule fixed but not the thresholds, which are 46.1, 30.8 and 19.1.

\paragraph{How does this fit the rotation?}
The two studies ask different questions. Here one adapter faces different familiar and held-out tasks, which can differ in difficulty, and only eight tasks are held out. The rotation compares two adapters on each start of 32 tasks. Neither interval covers new training runs. Both describe variation over tasks, here for three fixed adapters and there for four.

\section{Does the Same Motion Rule Work on Fresh Scenes?}
\label{app:replication}
On a new kitchen layout a policy may approach the handle from a different angle, finish earlier or stall without enough time to retry. We test whether the same intervention helps on a second sample of scenes. The controller, ten tasks and evaluation conditions are fixed. This experiment measures generalization across starts within task. The task rotation in \cref{app:matchedtasks} changes the tasks available to the learned supervisor.

\paragraph{Two policies, one screen.}
We evaluate the frozen LingBot-VLA alone and with the motion controller in \cref{app:reserve}. The controller can issue one reset. It uses the arm and gripper history and receives no failure flag. After two checks without a stall, the controller saves its last query for the first stall or the final eligible grid point. The reset consumes the same episode budget as other actions. Neither arm calls Qwen.

\paragraph{Pairing.}
For each task and condition, block $b\in\{0,\ldots,9\}$ starts at seed $10^5(20+b)$. We take the first ten evaluable starts approved by the expert, in ascending order. The second arm reuses that list, instruction, policy noise key, time limit and renderer. The seed ranges are disjoint from those in \cref{app:controls,app:independent}. We fix both the stopping rule and the comparisons before measuring the success rates.

\begin{table}[!htbp]
\caption{\textbf{Independent draws of RoboTwin scenes.} Each sample gives each task 100 clean and 100 randomized starts. The primary comparison uses both conditions in the replication sample. $\Delta$ is the change in success in percentage points. The last column gives a paired 95\% interval over ten tasks.}
\label{tab:newrep}
\centering\small
\setlength{\tabcolsep}{3pt}
\renewcommand{\arraystretch}{1.14}
\begin{tabular*}{\textwidth}{@{\extracolsep{\fill}}llrr|rr|rrc|cr@{}}
\ijRule
\multicolumn{4}{c|}{RoboTwin 2.0} & \multicolumn{2}{c|}{Success (\%)} & \multicolumn{3}{c|}{Flips} & \multicolumn{2}{c}{Task effect}\\
Sample & Scenes & Pairs & Resets & \ijBase{VLA} & \ijActive{Rule} & Gain & Loss & Net & $\Delta$ & 95\% CI\\
\ijLine
First sample & Both & 2{,}000 & 313 & 82.35 & 83.80 & 46 & 17 & $+29$ & \ijDelta{$+1.45$} & $[-0.60, 3.50]$\\
 & Clean & 1{,}000 & 161 & 83.00 & 84.70 & 27 & 10 & $+17$ & \ijDelta{$+1.70$} & $[-1.00, 4.40]$\\
 & Randomized & 1{,}000 & 152 & 81.70 & 82.90 & 19 & 7 & $+12$ & \ijDelta{$+1.20$} & $[-0.26, 2.66]$\\
\ijLine
Replication & Both & 2{,}000 & 313 & 83.15 & 84.35 & 32 & 8 & $+24$ & \ijDelta{$+1.20$} & $[-0.10, 2.50]$\\
 & Clean & 1{,}000 & 136 & 86.30 & 87.20 & 14 & 5 & $+9$ & \ijDelta{$+0.90$} & $[-0.47, 2.27]$\\
 & Randomized & 1{,}000 & 177 & 80.00 & 81.50 & 18 & 3 & $+15$ & \ijDelta{$+1.50$} & $[0.10, 2.90]$\\
\ijLine
Both samples & Both & 4{,}000 & 626 & 82.75 & 84.08 & 78 & 25 & $+53$ & \ijDelta{$+1.33$} & $[-0.29, 2.94]$\\
 & Clean & 2{,}000 & 297 & 84.65 & 85.95 & 41 & 15 & $+26$ & \ijDelta{$+1.30$} & $[-0.70, 3.30]$\\
 & Randomized & 2{,}000 & 329 & 80.85 & 82.20 & 37 & 10 & $+27$ & \ijDelta{$+1.35$} & $[0.09, 2.61]$\\
\ijRule
\end{tabular*}
\end{table}

\paragraph{The unit of inference.}
Let $d_{tk}$ be the paired change in success in points on task $t$ in sample $k$. The replication estimates $\sum_t d_{t2}/10$. The pooled analysis first averages the two samples within task and then takes the mean over the same ten tasks. All intervals use the standard error over task means and the two-sided Student critical value with nine degrees of freedom. The additional starts improve the estimates within tasks. They leave the number of tasks unchanged.

\paragraph{Screening exceptions.}
The expert considered 4{,}064 candidates. Of these, 1{,}247 failed expert execution, 515 failed with a reported exception, 301 were unstable. All approved starts were evaluated.
For randomized cabinet seed 2{,}000{,}001, the expert alternated between a failed plan and a missing target pose in six launches on two workers. We classified this case as unresolved during collection, before inspecting policy outcomes. Neither arm used it. We continued in seed order to complete the block.
\paragraph{Trajectory checks.}
A worker stalled on the last start in one mouse block. We resumed at the same seed and verified the first nine records and the expert list byte for byte. In all 2{,}000 pairs the recorded action prefixes agree at common checks. The controller makes 3{,}138 queries and executes 313 resets, each at the first eligible stall in the unaided trajectory. All pairs finish without rollout errors. All 40 changes in outcome follow a reset.

\paragraph{What carries across scenes?}
In both samples the rule recovers more failures than it disrupts successes in each scene condition. The first sample gains 17 successes on clean scenes and 12 on randomized scenes. The replication gains nine and 15, respectively. The net improvement persists across scene draws even as the relative contributions shift.
\subsection{How Much Does One Task Determine the Mean?}
Does the same task drive the improvement in both samples? We pair the two samples by task to distinguish these cases. For each row, the first two sets of counts refer to different scenes. The last two columns compare the average across both samples with the pooled estimate when the task is omitted.

\begin{table}[!htbp]
\caption{\textbf{Ten tasks, two independent sets of scenes.} Each sample supplies 200 paired starts per task. VLA and Rule give successes. The arrows count gains and losses. Averaging the changes across samples gives the task effect in points (Mean). Omit gives the mean over the other nine tasks.}
\label{tab:newtask}
\centering\small
\setlength{\tabcolsep}{3pt}
\renewcommand{\arraystretch}{1.14}
\begin{tabular*}{\textwidth}{@{\extracolsep{\fill}}l|rrrrc|rrrrc|cr@{}}
\ijRule
\multicolumn{1}{c|}{Task} & \multicolumn{5}{c|}{First sample} & \multicolumn{5}{c|}{Replication} & \multicolumn{2}{c}{Pooled}\\
 & \ijBase{VLA} & \ijActive{Rule} & $\uparrow$ & $\downarrow$ & $\Delta$ & \ijBase{VLA} & \ijActive{Rule} & $\uparrow$ & $\downarrow$ & $\Delta$ & Mean & Omit\\
\ijLine
Move stapler & 132 & 131 & 4 & 5 & \ijDelta{$-0.50$} & 137 & 140 & 4 & 1 & \ijDelta{$+1.50$} & \ijDelta{$+0.50$} & $+1.42$\\
Open microwave & 106 & 124 & 29 & 11 & \ijDelta{$+9.00$} & 101 & 113 & 17 & 5 & \ijDelta{$+6.00$} & \ijDelta{$+7.50$} & $+0.64$\\
Place A to B (left) & 165 & 171 & 6 & 0 & \ijDelta{$+3.00$} & 155 & 156 & 1 & 0 & \ijDelta{$+0.50$} & \ijDelta{$+1.75$} & $+1.28$\\
Place A to B (right) & 155 & 159 & 4 & 0 & \ijDelta{$+2.00$} & 163 & 166 & 3 & 0 & \ijDelta{$+1.50$} & \ijDelta{$+1.75$} & $+1.28$\\
Burger and fries & 197 & 197 & 0 & 0 & \ijDelta{$0.00$} & 197 & 197 & 0 & 0 & \ijDelta{$0.00$} & \ijDelta{$0.00$} & $+1.47$\\
Place empty cup & 198 & 198 & 0 & 0 & \ijDelta{$0.00$} & 199 & 199 & 0 & 0 & \ijDelta{$0.00$} & \ijDelta{$0.00$} & $+1.47$\\
Move mouse & 168 & 169 & 2 & 1 & \ijDelta{$+0.50$} & 172 & 172 & 2 & 2 & \ijDelta{$0.00$} & \ijDelta{$+0.25$} & $+1.44$\\
Place phone & 190 & 190 & 0 & 0 & \ijDelta{$0.00$} & 192 & 194 & 2 & 0 & \ijDelta{$+1.00$} & \ijDelta{$+0.50$} & $+1.42$\\
Discard bottles & 159 & 160 & 1 & 0 & \ijDelta{$+0.50$} & 172 & 172 & 0 & 0 & \ijDelta{$0.00$} & \ijDelta{$+0.25$} & $+1.44$\\
Object in cabinet & 177 & 177 & 0 & 0 & \ijDelta{$0.00$} & 175 & 178 & 3 & 0 & \ijDelta{$+1.50$} & \ijDelta{$+0.75$} & $+1.39$\\
\ijRule
\end{tabular*}
\end{table}

\paragraph{Sensitivity to task choice.}
In the replication the rule helps on six tasks and ties on four. Dropping one task at a time yields means from $0.67$ to $1.33$ points. The microwave stands out in the first sample (\cref{fig:schedule}). Excluding it gives $+0.67$ points $[0.12, 1.21]$ in the replication and $+0.64$ $[0.12, 1.16]$ across both samples. As a second check, we assign both signs to each task effect and enumerate all $2^{10}$ combinations. Under independent sign symmetry the two-sided tail probabilities are 0.0313 and 0.0078, respectively, for the ten-task replication and pooled means.

\begin{table}[!htbp]
\caption{\textbf{The opportunity to recover and the realized gain.} We group starts by the first eligible stall of the uninterrupted policy. Ceiling gives the maximum gain if every failure in the group turned into a success with no losses. Both quantities in points divide by all starts in the sample.}
\label{tab:newwhen}
\centering\small
\setlength{\tabcolsep}{3pt}
\renewcommand{\arraystretch}{1.1}
\begin{tabular*}{\textwidth}{@{\extracolsep{\fill}}llrr|rrc|rc@{}}
\ijRule
\multicolumn{4}{c|}{Uninterrupted VLA} & \multicolumn{3}{c|}{Paired outcomes} & \multicolumn{2}{c}{Points}\\
Sample & First stall & Starts & Failures & Gain & Loss & Net & Ceiling & \ijActive{Realized}\\
\ijLine
First sample & By step 300 & 266 & 243 & 36 & 17 & $+19$ & 12.15 & \ijDelta{$+0.95$}\\
 & Later & 47 & 45 & 10 & 0 & $+10$ & 2.25 & \ijDelta{$+0.50$}\\
 & None & 1{,}687 & 65 & 0 & 0 & $0$ & 3.25 & \ijDelta{$0.00$}\\
\ijLine
Replication & By step 300 & 276 & 256 & 28 & 8 & $+20$ & 12.80 & \ijDelta{$+1.00$}\\
 & Later & 37 & 34 & 4 & 0 & $+4$ & 1.70 & \ijDelta{$+0.20$}\\
 & None & 1{,}687 & 47 & 0 & 0 & $0$ & 2.35 & \ijDelta{$0.00$}\\
\ijLine
Both samples & By step 300 & 542 & 499 & 64 & 25 & $+39$ & 12.48 & \ijDelta{$+0.98$}\\
 & Later & 84 & 79 & 14 & 0 & $+14$ & 1.98 & \ijDelta{$+0.35$}\\
 & None & 3{,}374 & 112 & 0 & 0 & $0$ & 2.80 & \ijDelta{$0.00$}\\
\ijRule
\end{tabular*}
\end{table}

\paragraph{Why use the unaided trajectory?}
A reset can prevent a second stall or create a new one. Grouping by a stall observed after the intervention would therefore change the membership of the group with the policy. Here the unaided trajectory assigns each start to one row. Summing the three contributions recovers the full paired effect, including any changes on trajectories without a reset.

\paragraph{Which late failures are recoverable?}
In the replication the rule rescues two of four late microwave failures and two of 16 late cabinet failures. All 14 late bottle failures persist. Across samples, the corresponding counts are eleven of 15, two of 27 and one of 36. These tasks concentrate late failures, yet their ranking by number of failures differs from their ranking by recoveries.

\section{From a Checkpoint to a Closed-Loop Decision}
\label{app:live}
\begin{table*}[t!]
\caption{\textbf{When does a correction improve task success?} (a) We pair an uninterrupted VLA with one reset at the first queried stall. Gains and losses count outcome flips, split by whether the reset occurred. (b) Each scorer picks a correction from the same menu on held-out rollouts. Entries give points over continuing. (c) A fresh continuation changes the precision a reset needs to break even. All changes are in points. We use task $t$ intervals in (a) and task bootstrap intervals in (b,c).}
\label{tab:choice}
\centering\small
\setlength{\tabcolsep}{3.7pt}
\renewcommand{\arraystretch}{1.045}
\begin{tabular*}{\textwidth}{@{\extracolsep{\fill}}lrr|rrcr|rr|rr@{}}
\ijRule
\multicolumn{3}{c|}{(a) Closed-loop execution} & \multicolumn{4}{c|}{Success rate (\%) and paired change} & \multicolumn{2}{c|}{With reset} & \multicolumn{2}{c}{No reset}\\
Condition & Starts & Resets & \ijBase{VLA} & \ijActive{Rule} & $\Delta$ & 95\% CI & Gain & Loss & Gain & Loss\\
\ijLine
\ijGroup{11}{LIBERO-PRO\quad\rmfamily\mdseries\small $\pi_{0.5}$}
Rewording & 400 & 95 & 96.75 & 95.50 & \ijDelta{$-1.25$} & $[-7.75, 5.25]$ & 7 & 13 & 1 & 0\\
Object attributes & 400 & 159 & 75.50 & 69.25 & \ijDelta{$-6.25$} & $[-16.10, 3.60]$ & 5 & 30 & 3 & 3\\
Object positions & 400 & 307 & 8.25 & 7.75 & \ijDelta{$-0.50$} & $[-3.29, 2.29]$ & 3 & 3 & 0 & 2\\
Task change & 400 & 218 & 30.00 & 27.25 & \ijDelta{$-2.75$} & $[-7.39, 1.89]$ & 2 & 16 & 4 & 1\\
\textbf{All} & \textbf{1{,}600} & \textbf{779} & \textbf{52.63} & \textbf{49.94} & \ijDelta{$-2.69$} & $[-6.05, 0.67]$ & 17 & 62 & 8 & 6\\
\ijLine
\ijGroup{11}{RoboCasa365\quad\rmfamily\mdseries\small Xiaomi-Robotics-1}
Atomic, seen & 900 & 113 & 80.78 & 80.67 & \ijDelta{$-0.11$} & $[-2.72, 2.50]$ & 15 & 26 & 24 & 14\\
Composite, seen & 800 & 373 & 58.25 & 56.13 & \ijDelta{$-2.13$} & $[-6.75, 2.50]$ & 34 & 66 & 49 & 34\\
Composite, unseen & 800 & 351 & 32.25 & 32.13 & \ijDelta{$-0.13$} & $[-2.57, 2.32]$ & 22 & 33 & 36 & 26\\
\textbf{All} & \textbf{2{,}500} & \textbf{837} & \textbf{58.04} & \textbf{57.28} & \ijDelta{$-0.76$} & $[-2.56, 1.04]$ & 71 & 125 & 109 & 74\\
\ijLine
\ijGroup{11}{RoboTwin 2.0\quad\rmfamily\mdseries\small LingBot-VLA}
Clean & 1{,}000 & 144 & 82.70 & 83.50 & \ijDelta{$+0.80$} & $[-0.31, 1.91]$ & 19 & 11 & 0 & 0\\
Randomized & 1{,}000 & 141 & 80.20 & 80.70 & \ijDelta{$+0.50$} & $[-0.20, 1.20]$ & 14 & 9 & 0 & 0\\
\textbf{All} & \textbf{2{,}000} & \textbf{285} & \textbf{81.45} & \textbf{82.10} & \ijDelta{$+0.65$} & $[-0.18, 1.48]$ & 33 & 20 & 0 & 0\\
\ijRule
\end{tabular*}\par
\begin{tabular*}{\textwidth}{@{\extracolsep{\fill}}lr|rrr|rrr|r@{}}
\multicolumn{2}{l|}{(b) Forced choice} & \multicolumn{3}{c|}{Fixed or random} & \multicolumn{3}{c|}{Qwen scoring} & Paired change\\
Benchmark & $n$ & Reset & Uniform & Rephrase & \ijBase{Base} & Adapted & \ijActive{Ratio} & Ratio $-$ Base [95\% CI]\\
\ijLine
LIBERO-PRO & 749 & $-24.93$ & $-8.34$ & $+0.76$ & $-21.51$ & $-1.10$ & $-0.85$ & \ijDelta{$\mathbf{+20.67}\;[15.26, 26.84]$}\\
RoboCasa365 & 324 & $-19.13$ & $-8.31$ & $-1.86$ & $-12.19$ & $-6.54$ & $-3.28$ & \ijDelta{$\mathbf{+8.90}\;[3.03, 15.23]$}\\
RoboTwin 2.0 & 1{,}841 & $-24.24$ & $-6.12$ & $+0.22$ & $-9.33$ & $+1.37$ & $+1.26$ & \ijDelta{$\mathbf{+10.59}\;[5.09, 16.35]$}\\
\ijRule
\end{tabular*}\par
\begin{tabular*}{\textwidth}{@{\extracolsep{\fill}}l|rrc|r@{}}
(c) Likely failures & \ijBase{Continue} (\%) & \ijActive{Reset} (\%) & $\Delta$ (points) & Break-even shift [95\% CI]\\
\ijLine
LIBERO-PRO & 5.72 & 6.22 & \ijDelta{$+0.50$} & \ijDelta{$+10.52\;[6.88, 13.87]$}\\
RoboCasa365 & 10.84 & 12.97 & \ijDelta{$+2.13$} & \ijDelta{$+20.07\;[11.78, 28.85]$}\\
RoboTwin 2.0 & 10.42 & 20.98 & \ijDelta{$+10.55$} & \ijDelta{$+13.05\;[4.87, 30.18]$}\\
\ijRule
\end{tabular*}
\end{table*}

\paragraph{Two comparisons isolate different skills.}
The scorer in panel (b) must choose a correction at the first opportunity. A controller operating the robot can decline every opportunity. This difference matters even with the same action menu. A model that ranks corrections perfectly can still interrupt at states where every correction loses to continuing. Panel (c) estimates how accurately a reset policy must identify failures to pay for the interruptions it makes on successful trajectories. Panel (a) traces the outcome changes when a fixed rule operates the robot.

\paragraph{Two rounds.}
We tested complete controllers in two rounds, followed by two RoboTwin follow-ups (\cref{tab:followup}) and an experiment that changes one input at a time (\cref{app:inputs}). The first round ran four controllers on 1{,}180 matched starts (\cref{tab:roundone,app:liveprotocol}). After inspecting its results we rewrote the visual gate, added a history gate, and ran five controllers on 2{,}260 further starts (\cref{tab:live,tab:rounds,app:roundtwo}). Neither round uses the trained adapters of \cref{sec:learning}. Both visual gates prompt the base Qwen3.5-4B and read tables of earlier outcomes on the same tasks.

\subsection{Second round: five controllers}
\label{app:roundtwo}

\paragraph{What was fixed, and when.}
For each benchmark we hashed the decision code and a short plan before submitting any job. Every result file records the same hash. The plans name three primary comparisons, the visual gate against the VLA alone, the stall rule and the task lookup. The LIBERO-PRO and RoboTwin plans require all three to be positive on each benchmark, and the RoboTwin plan further requires every lower limit to exceed zero for a statistical claim. The history gate was pre-specified as an ablation. No start was dropped. We wrote the scripts for the primary comparisons while the jobs ran. The breakdowns of where the two gates differ and of the prompt answers were added after the outcomes.
Seven of the nine comparisons are positive, one is zero and one is negative. Three lower limits exceed zero. The requirement was not met on RoboTwin 2.0.

\paragraph{What the design had seen.}
We wrote the rules, prompts and thresholds after inspecting the first-round outcomes by task and condition. We set every threshold by hand, with no search and no validation run.
On LIBERO-PRO the history of each task and perturbation comes from the 800 first-round starts and their outcomes, 480 in \cref{tab:roundone} and 320 in \cref{tab:livecontrol}, five per cell.
On RoboCasa365 the history uses 2{,}800 earlier starts on the same 50 tasks, 300 of them from the first round.
On RoboTwin 2.0 the timing thresholds use the VLA-alone arm of the two 2{,}000-start samples (\cref{app:independent,app:replication}) and the lookup uses the first sample.
The 2{,}260 evaluation starts are disjoint from all of these, so no evaluation start was used to design a controller. The tasks are familiar. LIBERO-PRO stores 50 initial states per task and perturbation, and the 8{,}000-episode evaluation of the VLA alone uses all of them. Every second-round LIBERO-PRO start therefore restores a stored state that this evaluation had already run, with a new environment seed and a new policy noise seed. On the eight held-out tasks the stall-rule study of \cref{app:controls} also ran all 50 states. No second-round start shares a task, perturbation and initial state with the first round, the dispatch test, the familiar and held-out comparison, the rotation or any branching collection.

\paragraph{LIBERO-PRO.}
Each of 40 tasks contributes six states under each of four perturbations, none used in the first round or the studies listed above. Each arm is a separate run from the same initial state and seeds. Each episode has at most three checks. They fall on a stall or on planned steps of a 60-step grid (60, 120, 180, or 60, 240, 420 under the 520-step limit), never in the last 80 steps, and the last one is kept for a stall or the final grid step. The stall rule resets at the first stalled check. The lookup executes its entry at the first check, which happened on 164 of the 174 starts with an entry. Of 160 cells, 29 have an entry, 22 for \act{pregrasp} and 7 for \act{retry}.
For each cell the history records how many of five earlier runs of the VLA alone succeeded ($y$), how many lookup runs succeeded, and the median unaided length. On position and task perturbations both gates execute a \act{pregrasp} entry at the first check if the lookup had succeeded at least once. Otherwise they consider acting at the first check when $y\le 2$, at a stall when $y\le 4$, or at a later check when $y\le 2$ and the step has passed the median length.
The history gate then approaches the object when $y\le 2$ or when the cell has a \act{pregrasp} entry under a position or task perturbation, and otherwise resets at a stall with an open gripper. An approach is executed only if the camera localizer finds the object, so this gate judges no image but is not image-free. Of its 389 actions, 372 are approaches.
The visual gate asks Qwen twice, with the answer order swapped, whether the hand has useful contact. Two answers for contact, a closed gripper and no stall leave the policy in control. Two answers for contact at a stall with a closed gripper and $y\le 2$ yield a temporary subgoal. Otherwise the gate approaches the object if $y\le 2$, if the cell has a \act{pregrasp} entry under a position or task perturbation, or if both answers report a miss. If the camera localizer finds no target on a cell with $y\le 2$, the gate issues a temporary subgoal instead. This fallback accounts for 20 of its 26 subgoals. It never resets on this benchmark, so the two gates differ in their actions as well as in the image judgment.

\paragraph{RoboCasa365.}
Each of 50 tasks contributes 18 starts, with environment seed $15007+50j+i$ for task index $j$ and trial $i$. We simulate each start once without intervention. Every arm states its choice at each check of that run, and only distinct choices are restored from a snapshot and run on. The 4{,}500 arm episodes are therefore 1{,}256 rollouts, and an arm can differ from the VLA only on a start where it acted.
The stall rule resets at the first stalled check. The lookup resets at a stall on the 16 tasks whose earlier reset gain is positive. The history gate scores a stall from earlier reset outcomes for the task, the gripper command by quarter of the horizon, the number of gripper switches and the aperture, and resets when the score is at least 0.007.
The visual gate queries at a stall or after a task-specific time, the upper quartile of successful unaided lengths. Eight tasks with fewer than five such successes use half the horizon. The history gate has no time trigger and no subgoal. It resets at a stall when the score is at least 0.04. Otherwise two answers for contact continue, a stall with a score of at least 0.007 resets, and two answers for a miss at a stall with a score of at least $-0.015$ reset. Any other agreed miss yields a temporary subgoal for 160 steps.

\paragraph{RoboTwin 2.0.}
Each of ten tasks contributes 20 clean and 20 randomized starts from scans that begin at seeds $5{,}300{,}000$ and $5{,}400{,}000$, after the expert check. Checks fall on 50-step boundaries. The stall rule resets at the first stall. The lookup resets at a stall on the five tasks with a positive net gain in the first sample. The history gate resets at the first stall, or at one check at the task's time threshold, the first 100-step boundary at or after the 85th percentile of successful unaided lengths (200, 300 or 700 steps).
The visual gate uses the same two triggers. At a stall it resets if the task has at least three net earlier rescues, if the step has reached the time threshold, or unless both answers say to keep going. At the time check without a stall it resets only when both answers ask for a reset. A reset after two answers for a reset also replaces the instruction with a restatement written by Qwen for 100 steps.
In the records every agreed answer to keep going at a stall was still followed by a reset. The images changed whether the gate reset only at 32 time checks without a stall, where it reset 7 times and withheld 25. They also attached a restated instruction to 15 of its 65 resets, 9 of them at stalls.

\paragraph{What the image prompts answered.}
A decision is one pair of prompts with the answer order swapped. On LIBERO-PRO, 162 of 372 decisions disagree across the two orders, 117 agree on a miss and 93 on contact. Of 376 interventions, 78 follow a lookup entry without a contact query, 143 follow disagreement, 117 follow agreement on a miss and 38 follow agreement on contact (post hoc). On RoboCasa365, 480 of 644 disagree, 64 agree on a miss and 100 on contact. Every disagreement there chose the second option in both orders. On RoboTwin 2.0, 62 of 90 disagree or are unreadable (39 are two readable answers that disagree), 18 agree on a reset and 10 on keeping going.

\paragraph{Where the two gates differ.}
The gates take a different action on 70 LIBERO-PRO starts. The history gate solves 6 of them and the visual gate 11. The other flips between the two arms, 9 gains and 10 losses, fall on starts with identical recorded actions.
On RoboCasa365 they differ on 59 starts, solving 11 and 15. On RoboTwin 2.0 they differ on 25 starts, all at the time check where the history gate reset and the visual gate did not. The history gate solves 8 of them and the visual gate 4. The fifth lost episode is a start where both gates reset at the same step and the visual gate's reset carried a restated instruction.
On RoboCasa365 the outcomes of the two gates differ on six starts in five tasks, five in favor of the visual gate (two-sided exact sign test, $p=0.22$); on LIBERO-PRO on 30 starts in 16 tasks ($p=0.58$) and on RoboTwin 2.0 on nine starts in three tasks ($p=0.18$).

\paragraph{Flips without an action.}
On LIBERO-PRO, 21 of the visual gate's 91 flips against the VLA alone fall on starts where the gate took no action.

\paragraph{Against the task lookup.}
The history gate differs from the task lookup by $+0.52$ points [$-1.37$, 2.41] on LIBERO-PRO, $+0.56$ [$-0.51$, 1.63] on RoboCasa365 and $+1.25$ [$-1.93$, 4.43] on RoboTwin 2.0, and the stall rule by $-6.77$ [$-10.55$, $-2.99$], $-0.44$ [$-1.90$, 1.01] and $+0.25$ [$-0.32$, 0.82] (\cref{tab:rounds,tab:roundone}). No interval for a controller minus the lookup lies above zero in either round.

\paragraph{After the second round.}
After these outcomes the RoboTwin gates were revised twice, and all five controllers ran on new starts each time (\cref{tab:followup}). Nine outcome differences among the 400 second-round starts motivated the first revision. Neither run is a confirmatory test, and neither replaces the pre-specified result above.
The first follow-up uses 800 starts from seed streams that begin at 5.5 to 5.8 million. At the time check without a stall, both gates consult how often earlier runs of the VLA alone recovered on the task, and the visual gate reads the first-token score of each prompt. At a stall the visual gate now keeps an agreed answer to keep going unless the task has at least three net earlier rescues, even after the time threshold.
The second follow-up uses 1{,}200 starts from streams that begin at 6.1 to 6.6 million and removes the restated instruction, so every controller's only action is the same reset under the original instruction. It also changes when both gates may reset: only on tasks whose reset gain at the first stall is positive in one of the two 2{,}000-start samples and not negative in the other. Its decision code was fixed after the outcomes of the first follow-up.
Neither set shares a start with any earlier RoboTwin sample in our records.
In both runs the visual gate differs from the stall rule, the lookup and the history gate by at most 0.34 points, and no interval excludes zero. The open-microwave task supplies 11 of its 13 net gained episodes in the first follow-up and 7 of 16 in the second. Neither run meets the criterion fixed for the second round. Across all eight RoboTwin samples we ran, including these two and the later one in \cref{app:firstreach}, resetting at a stall has a positive point estimate, from 0.65 to 2.00 points.

\begin{table}[!htbp]
\caption{\textbf{RoboTwin 2.0 follow-ups after the second round.} Both were designed after the outcomes of the 400 second-round starts in \cref{tab:rounds} and are not confirmatory. Columns as in \cref{tab:rounds}. In the second follow-up the only action of every controller is a reset under the original instruction.}
\label{tab:followup}
\centering\small
\setlength{\tabcolsep}{4pt}
\begin{tabular*}{\textwidth}{@{\extracolsep{\fill}}l|rrr|rrr|l@{}}
\ijRule
Controller & Success (\%) & Solved & Act & Gain & Loss & Net & $\Delta$ vs.\ VLA [95\% CI]\\
\ijLine
\ijGroup{8}{First follow-up\quad\rmfamily\mdseries\small 10 tasks $\cdot$ 800 starts}
\ijBase{VLA alone} & 83.62 & 669 & 0 & -- & -- & -- & --\\
Stall rule & 85.12 & 681 & 126 & 20 & 8 & $+12$ & \ijDelta{$+1.500$ [$-2.00$, $5.00$]}\\
Task lookup & 85.38 & 683 & 87 & 20 & 6 & $+14$ & \ijDelta{$+1.750$ [$-1.63$, $5.13$]}\\
History gate & 85.38 & 683 & 136 & 22 & 8 & $+14$ & \ijDelta{$+1.750$ [$-1.83$, $5.33$]}\\
Visual gate & 85.25 & 682 & 133 & 21 & 8 & $+13$ & \ijDelta{$+1.625$ [$-1.70$, $4.95$]}\\
\rowcolor{ijwash}\multicolumn{4}{@{}l|}{Visual gate $-$ stall rule} & 3 & 2 & $+1$ & $+0.125$ [$-0.53$, $0.78$]\\
\rowcolor{ijwash}\multicolumn{4}{@{}l|}{Visual gate $-$ task lookup} & 3 & 4 & $-1$ & $-0.125$ [$-1.01$, $0.76$]\\
\rowcolor{ijwash}\multicolumn{4}{@{}l|}{Visual gate $-$ history gate} & 0 & 1 & $-1$ & $-0.125$ [$-0.41$, $0.16$]\\
\rowcolor{ijwash}\multicolumn{4}{@{}l|}{History gate $-$ task lookup} & 3 & 3 & $0$ & $0.000$ [$-0.84$, $0.84$]\\
\ijLine
\ijGroup{8}{Second follow-up, one action\quad\rmfamily\mdseries\small 10 tasks $\cdot$ 1{,}200 starts}
\ijBase{VLA alone} & 81.67 & 980 & 0 & -- & -- & -- & --\\
Stall rule & 83.17 & 998 & 184 & 26 & 8 & $+18$ & \ijDelta{$+1.500$ [$0.25$, $2.75$]}\\
Task lookup & 82.67 & 992 & 125 & 17 & 5 & $+12$ & \ijDelta{$+1.000$ [$-0.31$, $2.31$]}\\
History gate & 83.17 & 998 & 156 & 23 & 5 & $+18$ & \ijDelta{$+1.500$ [$0.10$, $2.90$]}\\
Visual gate & 83.00 & 996 & 158 & 21 & 5 & $+16$ & \ijDelta{$+1.333$ [$-0.11$, $2.77$]}\\
\rowcolor{ijwash}\multicolumn{4}{@{}l|}{Visual gate $-$ stall rule} & 8 & 10 & $-2$ & $-0.167$ [$-1.28$, $0.95$]\\
\rowcolor{ijwash}\multicolumn{4}{@{}l|}{Visual gate $-$ task lookup} & 5 & 1 & $+4$ & $+0.333$ [$-0.47$, $1.14$]\\
\rowcolor{ijwash}\multicolumn{4}{@{}l|}{Visual gate $-$ history gate} & 0 & 2 & $-2$ & $-0.167$ [$-0.54$, $0.21$]\\
\rowcolor{ijwash}\multicolumn{4}{@{}l|}{History gate $-$ task lookup} & 7 & 1 & $+6$ & $+0.500$ [$-0.35$, $1.35$]\\
\ijRule
\end{tabular*}
\end{table}

\begin{table}[!htbp]
\caption{\textbf{Second round by condition.} The same 2{,}260 starts as \cref{tab:live}. Query counts episodes with a decision opportunity. Gain and Loss count outcome flips from the VLA alone, including flips in episodes where the controller did not act. On RoboCasa365, Seen and Unseen partition composite tasks and Comp.\ pools them. On RoboTwin, sets A and B are disjoint seed blocks.}
\label{tab:rounds}
\centering\small
\setlength{\tabcolsep}{2.6pt}
\begin{tabular*}{\textwidth}{@{\extracolsep{\fill}}l|rrrrr|rrr|rrr|l@{}}
\ijRule
& \multicolumn{5}{c|}{Success rate (\%)} & \multicolumn{3}{c|}{Episodes} & \multicolumn{3}{c|}{Flips from the VLA} & Change (points)\\
\ijLine
\ijGroup{13}{LIBERO-PRO\quad\rmfamily\mdseries\small $\pi_{0.5}$ $\cdot$ 40 tasks $\cdot$ 960 starts}
Controller & Wording & Object & Position & Task & \ijActive{All} & Solved & Query & Act & Gain & Loss & Net & $\Delta$ vs.\ VLA [95\% CI]\\
\ijBase{VLA alone} & 94.17 & 85.83 & 30.00 & 25.00 & 58.75 & 564 & 0 & 0 & -- & -- & -- & --\\
Stall rule & 90.42 & 82.92 & 27.92 & 22.50 & 55.94 & 537 & 949 & 352 & 14 & 41 & $-27$ & \ijDelta{$-2.81$ [$-4.91$, $-0.71$]}\\
Task lookup & 94.17 & 84.58 & 34.58 & 37.50 & 62.71 & 602 & 949 & 164 & 59 & 21 & $+38$ & \ijDelta{$+3.96$ [$0.81$, $7.11$]}\\
History gate & 94.17 & 84.58 & 34.58 & 39.58 & 63.23 & 607 & 950 & 389 & 74 & 31 & $+43$ & \ijDelta{$+4.48$ [$0.79$, $8.17$]}\\
Visual gate & 94.58 & 86.25 & 34.17 & 39.58 & 63.65 & 611 & 949 & 376 & 69 & 22 & $+47$ & \ijDelta{$+4.90$ [$1.50$, $8.30$]}\\
\rowcolor{ijwash}\multicolumn{9}{@{}l|}{Visual gate $-$ stall rule} & 91 & 17 & $+74$ & $+7.71$ [$3.98$, $11.44$]\\
\rowcolor{ijwash}\multicolumn{9}{@{}l|}{Visual gate $-$ task lookup} & 29 & 20 & $+9$ & $+0.94$ [$-0.62$, $2.49$]\\
\rowcolor{ijwash}\multicolumn{9}{@{}l|}{Visual gate $-$ history gate} & 17 & 13 & $+4$ & $+0.42$ [$-0.86$, $1.69$]\\
\rowcolor{ijwash}\multicolumn{9}{@{}l|}{Stall rule $-$ task lookup} & 22 & 87 & $-65$ & $-6.77$ [$-10.55$, $-2.99$]\\
\rowcolor{ijwash}\multicolumn{9}{@{}l|}{History gate $-$ task lookup} & 28 & 23 & $+5$ & $+0.52$ [$-1.37$, $2.41$]\\
\ijLine
\ijGroup{13}{RoboCasa365\quad\rmfamily\mdseries\small Xiaomi-Robotics-1 $\cdot$ 50 tasks $\cdot$ 900 starts}
Controller & Atomic & Seen & Unseen & Comp. & \ijActive{All} & Solved & Query & Act & Gain & Loss & Net & $\Delta$ vs.\ VLA [95\% CI]\\
\ijBase{VLA alone} & 81.79 & 62.85 & 34.38 & 48.61 & 60.56 & 545 & 0 & 0 & -- & -- & -- & --\\
Stall rule & 80.56 & 60.42 & 36.11 & 48.26 & 59.89 & 539 & 842 & 309 & 25 & 31 & $-6$ & \ijDelta{$-0.67$ [$-2.49$, $1.16$]}\\
Task lookup & 81.17 & 62.15 & 35.07 & 48.61 & 60.33 & 543 & 842 & 98 & 9 & 11 & $-2$ & \ijDelta{$-0.22$ [$-1.33$, $0.88$]}\\
History gate & 81.48 & 62.50 & 36.11 & 49.31 & 60.89 & 548 & 842 & 164 & 16 & 13 & $+3$ & \ijDelta{$+0.33$ [$-1.04$, $1.70$]}\\
Visual gate & 82.10 & 63.19 & 36.11 & 49.65 & 61.33 & 552 & 842 & 198 & 21 & 14 & $+7$ & \ijDelta{$+0.78$ [$-0.65$, $2.20$]}\\
\rowcolor{ijwash}\multicolumn{9}{@{}l|}{Visual gate $-$ stall rule} & 22 & 9 & $+13$ & $+1.44$ [$0.10$, $2.79$]\\
\rowcolor{ijwash}\multicolumn{9}{@{}l|}{Visual gate $-$ task lookup} & 15 & 6 & $+9$ & $+1.00$ [$-0.22$, $2.22$]\\
\rowcolor{ijwash}\multicolumn{9}{@{}l|}{Visual gate $-$ history gate} & 5 & 1 & $+4$ & $+0.44$ [$0.01$, $0.88$]\\
\rowcolor{ijwash}\multicolumn{9}{@{}l|}{Stall rule $-$ task lookup} & 16 & 20 & $-4$ & $-0.44$ [$-1.90$, $1.01$]\\
\rowcolor{ijwash}\multicolumn{9}{@{}l|}{History gate $-$ task lookup} & 10 & 5 & $+5$ & $+0.56$ [$-0.51$, $1.63$]\\
\ijLine
\ijGroup{13}{RoboTwin 2.0\quad\rmfamily\mdseries\small LingBot-VLA $\cdot$ 10 tasks $\cdot$ 400 starts}
Controller & Clean & Random & Set A & Set B & \ijActive{All} & Solved & Query & Act & Gain & Loss & Net & $\Delta$ vs.\ VLA [95\% CI]\\
\ijBase{VLA alone} & 84.50 & 80.50 & 81.50 & 83.50 & 82.50 & 330 & 0 & 0 & -- & -- & -- & --\\
Stall rule & 87.00 & 82.00 & 83.00 & 86.00 & 84.50 & 338 & 62 & 62 & 10 & 2 & $+8$ & \ijDelta{$+2.00$ [$-0.77$, $4.77$]}\\
Task lookup & 86.50 & 82.00 & 83.00 & 85.50 & 84.25 & 337 & 62 & 44 & 9 & 2 & $+7$ & \ijDelta{$+1.75$ [$-1.05$, $4.55$]}\\
History gate & 88.50 & 82.50 & 83.50 & 87.50 & 85.50 & 342 & 80 & 80 & 16 & 4 & $+12$ & \ijDelta{$+3.00$ [$-1.45$, $7.45$]}\\
Visual gate & 87.00 & 81.50 & 83.00 & 85.50 & 84.25 & 337 & 80 & 65 & 10 & 3 & $+7$ & \ijDelta{$+1.75$ [$-1.18$, $4.68$]}\\
\rowcolor{ijwash}\multicolumn{9}{@{}l|}{Visual gate $-$ stall rule} & 0 & 1 & $-1$ & $-0.25$ [$-0.82$, $0.32$]\\
\rowcolor{ijwash}\multicolumn{9}{@{}l|}{Visual gate $-$ task lookup} & 1 & 1 & $0$ & $0.00$ [$-0.84$, $0.84$]\\
\rowcolor{ijwash}\multicolumn{9}{@{}l|}{Visual gate $-$ history gate} & 2 & 7 & $-5$ & $-1.25$ [$-4.20$, $1.70$]\\
\rowcolor{ijwash}\multicolumn{9}{@{}l|}{Stall rule $-$ task lookup} & 1 & 0 & $+1$ & $+0.25$ [$-0.32$, $0.82$]\\
\rowcolor{ijwash}\multicolumn{9}{@{}l|}{History gate $-$ task lookup} & 7 & 2 & $+5$ & $+1.25$ [$-1.93$, $4.43$]\\
\ijRule
\end{tabular*}
\end{table}

\begin{table}[!htbp]
\caption{\textbf{First round by condition.} The first design of the visual gate on 1{,}180 matched starts, with the stall rule and task lookup. This round has no history gate. Columns as in \cref{tab:rounds}.}
\label{tab:roundone}
\centering\small
\setlength{\tabcolsep}{2.6pt}
\begin{tabular*}{\textwidth}{@{\extracolsep{\fill}}l|rrrrr|rrr|rrr|l@{}}
\ijRule
& \multicolumn{5}{c|}{Success rate (\%)} & \multicolumn{3}{c|}{Episodes} & \multicolumn{3}{c|}{Flips from the VLA} & Change (points)\\
\ijLine
\ijGroup{13}{LIBERO-PRO\quad\rmfamily\mdseries\small $\pi_{0.5}$ $\cdot$ 40 tasks $\cdot$ 480 starts}
Controller & Wording & Object & Position & Task & \ijActive{All} & Solved & Query & Act & Gain & Loss & Net & $\Delta$ vs.\ VLA [95\% CI]\\
\ijBase{VLA alone} & 96.67 & 85.83 & 30.00 & 24.17 & 59.17 & 284 & 0 & 0 & -- & -- & -- & --\\
Stall rule & 93.33 & 84.17 & 25.83 & 25.00 & 57.08 & 274 & 475 & 188 & 10 & 20 & $-10$ & \ijDelta{$-2.08$ [$-4.15$, $-0.01$]}\\
Task lookup & 97.50 & 88.33 & 35.00 & 35.83 & 64.17 & 308 & 475 & 83 & 29 & 5 & $+24$ & \ijDelta{$+5.00$ [$1.60$, $8.40$]}\\
Visual gate & 98.33 & 85.83 & 33.33 & 27.50 & 61.25 & 294 & 475 & 94 & 16 & 6 & $+10$ & \ijDelta{$+2.08$ [$0.40$, $3.76$]}\\
\rowcolor{ijwash}\multicolumn{9}{@{}l|}{Visual gate $-$ stall rule} & 29 & 9 & $+20$ & $+4.17$ [$2.08$, $6.26$]\\
\rowcolor{ijwash}\multicolumn{9}{@{}l|}{Visual gate $-$ task lookup} & 11 & 25 & $-14$ & $-2.92$ [$-6.03$, $0.19$]\\
\rowcolor{ijwash}\multicolumn{9}{@{}l|}{Stall rule $-$ task lookup} & 7 & 41 & $-34$ & $-7.08$ [$-10.53$, $-3.64$]\\
\ijLine
\ijGroup{13}{RoboCasa365\quad\rmfamily\mdseries\small Xiaomi-Robotics-1 $\cdot$ 50 tasks $\cdot$ 300 starts}
Controller & Atomic & Seen & Unseen & Comp. & \ijActive{All} & Solved & Query & Act & Gain & Loss & Net & $\Delta$ vs.\ VLA [95\% CI]\\
\ijBase{VLA alone} & 81.48 & 58.33 & 32.29 & 45.31 & 58.33 & 175 & 0 & 0 & -- & -- & -- & --\\
Stall rule & 79.63 & 46.88 & 34.38 & 40.62 & 54.67 & 164 & 279 & 118 & 17 & 28 & $-11$ & \ijDelta{$-3.67$ [$-8.08$, $0.75$]}\\
Task lookup & 86.11 & 48.96 & 31.25 & 40.10 & 56.67 & 170 & 279 & 35 & 19 & 24 & $-5$ & \ijDelta{$-1.67$ [$-6.93$, $3.60$]}\\
Visual gate & 81.48 & 50.00 & 34.38 & 42.19 & 56.33 & 169 & 279 & 111 & 22 & 28 & $-6$ & \ijDelta{$-2.00$ [$-7.03$, $3.03$]}\\
\rowcolor{ijwash}\multicolumn{9}{@{}l|}{Visual gate $-$ stall rule} & 21 & 16 & $+5$ & $+1.67$ [$-2.07$, $5.40$]\\
\rowcolor{ijwash}\multicolumn{9}{@{}l|}{Visual gate $-$ task lookup} & 24 & 25 & $-1$ & $-0.33$ [$-5.62$, $4.95$]\\
\rowcolor{ijwash}\multicolumn{9}{@{}l|}{Stall rule $-$ task lookup} & 25 & 31 & $-6$ & $-2.00$ [$-7.47$, $3.47$]\\
\ijLine
\ijGroup{13}{RoboTwin 2.0\quad\rmfamily\mdseries\small LingBot-VLA $\cdot$ 10 tasks $\cdot$ 400 starts}
Controller & Clean & Random & Set A & Set B & \ijActive{All} & Solved & Query & Act & Gain & Loss & Net & $\Delta$ vs.\ VLA [95\% CI]\\
\ijBase{VLA alone} & 84.00 & 80.00 & 82.00 & 82.00 & 82.00 & 328 & 0 & 0 & -- & -- & -- & --\\
Stall rule & 85.50 & 81.50 & 83.00 & 84.00 & 83.50 & 334 & 67 & 67 & 9 & 3 & $+6$ & \ijDelta{$+1.50$ [$0.25$, $2.75$]}\\
Task lookup & 84.00 & 81.50 & 82.50 & 83.00 & 82.75 & 331 & 67 & 45 & 6 & 3 & $+3$ & \ijDelta{$+0.75$ [$-0.11$, $1.61$]}\\
Visual gate & 84.00 & 81.50 & 83.00 & 82.50 & 82.75 & 331 & 67 & 61 & 6 & 3 & $+3$ & \ijDelta{$+0.75$ [$-0.11$, $1.61$]}\\
\rowcolor{ijwash}\multicolumn{9}{@{}l|}{Visual gate $-$ stall rule} & 1 & 4 & $-3$ & $-0.75$ [$-1.61$, $0.11$]\\
\rowcolor{ijwash}\multicolumn{9}{@{}l|}{Visual gate $-$ task lookup} & 1 & 1 & $0$ & $0.00$ [$-0.84$, $0.84$]\\
\rowcolor{ijwash}\multicolumn{9}{@{}l|}{Stall rule $-$ task lookup} & 3 & 0 & $+3$ & $+0.75$ [$-0.46$, $1.96$]\\
\ijRule
\end{tabular*}
\end{table}

\subsection{Changing one input at a time}
\label{app:inputs}

\paragraph{Question and design.}
The two gates of the second round differ in triggers, actions and the image judgment. This experiment changes only what one gate's judge sees, and separately only the key of the task lookup. Each of 40 LIBERO-PRO tasks contributes eight starts under each of four perturbations, 1{,}280 in total, each run once under six controllers that share the initial state, environment seed, policy seed and step limit. The sample, the controllers, the two primary comparisons and a Holm correction across them were fixed before launch. The rerun of the current-image arm and its flip comparison, the restriction to cells where the judge can be asked, the counts of decisions a label could change and the success counts on starts with different interventions were specified after launch and before any outcome was read. The split of net gains by whether the interventions matched was made after the outcomes.

\paragraph{The gate.}
The gate keeps the history, triggers and two-order contact question of the second-round visual gate (\cref{app:roundtwo}) with two simplifications. Its only action is an approach, without subgoals. Two answers for contact with a closed gripper leave the policy in control, also at a stall. Its results therefore concern this rule and are not a rerun of the visual gate in \cref{tab:live}.
In the \emph{current} arm the judge sees the external and wrist views at the check, preceded at later checks by the previous external view. In the \emph{other-episode} arm it sees the same set of views from another start of the same task and perturbation at the same check index, recorded in a run of the VLA alone. At each check index a fixed hash orders the starts that reached it in that run, and each receives the views of the next. Every recorded set with a partner is assigned once and never to its own start. In the \emph{no-image} arm the judge is not asked and the gate follows its task history. When a start has no assigned set at a check, all three arms do so. The VLA and the camera localizer always see the real scene, and the judge's prompt always states the instruction and last gripper command of the real scene. At 98 of the 489 checks judged in the other-episode arm that command differs from the one in the run that supplied the views.

\paragraph{The image.}
Current images change success by $-0.39$ points [$-1.18$, 0.40] against images of another episode (Holm-adjusted $p=0.32$, \cref{tab:inputs}). The upper 95\% limit is a gain of 0.40 points for this judge and this rule, averaged over all starts. It does not test other judges.
The rule leaves the judge little room. On 79 of 160 cells all five earlier runs succeeded and the judge is never asked. Along the no-image runs, up to the first correction, a label could have changed the requested action on 300 of 1{,}280 starts. This counts opportunities and does not bound the effect of a better judge. On the 648 starts in the other 81 cells, 37 tasks, the difference is $-1.52$ points [$-3.63$, 0.59].
The judge responds to the images but is unreliable. At 470 checks judged in both arms its label differs in 171. In the current-image arm its two answer orders disagree at 227 of 501 checks, and at 215 of these it chose the second option both times. The executed interventions differ on 72 starts, of which the current-image arm solves 12 and the other-episode arm 15.
The simulator's contact state was not recorded, so we cannot say how often the judge is right.

\paragraph{Any images against none.}
Images of another episode beat no image by 1.56 points [0.32, 2.80], and current images beat no image by 1.17 [$-0.36$, 2.70]. We did not expect the first result. Both comparisons are secondary and unadjusted, and the first was added after launch, before any outcome was read. We do not detect a loss from wrong images in this sample, so we find no evidence that the content of the current scene explains the gain.
Most of it arises where the judge did not change what the robot did. On starts where the two arms executed the same intervention or none, the arm with images gains 18 episodes and loses 5 (another episode) and gains 19 and loses 5 (current). Starts with different interventions contribute $+0.55$ points [$-0.13$, 1.22] and $+0.08$ [$-0.69$, 0.85]. On the 642 starts where no arm intervened, the six arms solve between 603 and 613 and the no-image arm the fewest. The next paragraph asks whether run-to-run variation explains it.

\paragraph{Reruns of the current-image and no-image arms.}
We ran the current-image arm a second time on all 1{,}280 starts with equal seeds, in a separate batch added after launch and before any outcome was read. The judge sees the views of the new run, which need not match those of the first pixel for pixel. The two runs differ in success on 20 starts, 11 in favor of the first and 9 of the second, a net change of 0.16 points [$-0.40$, 0.71]. They differ in executed interventions on 35 starts, and in the judge's label at 50 of the 489 checks judged in both. Another episode's images change the label at 171 of 470 such checks, so the judge does react to its images.

The rerun bears on two results above. The first is the comparison of current images with those of another episode. Swapping the images flips the outcome of the current-image arm on 0.55 points more starts than rerunning it [$-0.33$, 1.42], a comparison fixed before the outcomes were read. Measured from the rerun, the excess is 0.86 points [$-0.02$, 1.74]. We therefore cannot reliably separate the effect of the swap on outcomes from rerun variation. The rerun gives no support for a benefit of current images. It scores 0.55 points below the other-episode arm [$-1.29$, 0.20], and 1.97 below [$-3.88$, $-0.06$] on the starts where the judge can be asked.

The second result is the deficit of the no-image arm, which the rerun leaves unexplained. The rerun beats the no-image arm by 1.02 points [$-0.31$, 2.34]. The outcomes of the no-image arm differ from those of the current-image arm on 1.64 points more starts than the outcomes of the rerun do [0.71, 2.57]. On the 632 starts in cells where the judge is never asked, no gate run intervened, so all four should match the VLA alone, which solves 626. The current, rerun and other-episode runs solve 625, 627 and 626, and the no-image run 621. Part of the deficit therefore arises where images play no role. After seeing this, we ran the no-image arm again on all 1{,}280 starts, alone in its own batch. It solves 820 episodes against 818, with 16 gains and 14 losses, a change of $+0.16$ points [$-0.88$, 1.19], and again 621 of the 632, with two gains and two losses. The deficit there thus recurs without a cause we can name, and we do not read it as an effect of images. Measured from the new run, current images gain 1.02 points [$-0.31$, 2.34] (25 gains, 12 losses, by coincidence the estimate and interval given above) and those of another episode 1.41 [0.50, 2.31]. The runs also differ in batch and time, and we keep the original run in every table.
Apart from the first flip comparison, the comparisons of the current-image rerun with other arms were chosen after the outcomes. The no-image rerun was planned after them, and its protocol did not list the comparison with another episode's images. None is adjusted.

\paragraph{The key of the lookup.}
Both lookups are built from the same 1{,}237 training checkpoints with the same estimator and act at the first check. One is keyed on task and perturbation, the other on the task alone. On the 32 tasks with records the task key loses 3.42 points [0.73, 6.11] (Holm-adjusted $p=0.029$). Against the VLA alone the two gain 5.66 [1.93, 9.40] and 2.25 [$-0.84$, 5.33]. The second is close to the offline estimate of 2.3 (\cref{app:when}). The learned supervisor of \cref{sec:closedloop} is not given the perturbation type, so it matched a lookup with more information. We did not run it against the lookup without the label. The no-image gate, which follows task history and the perturbation type, gains 2.81 points [$-1.22$, 6.85], so this sample does not confirm on its own the gain of the history gate in \cref{tab:live}. With current and other-episode images the gate gains 3.98 [0.64, 7.33] and 4.38 [0.90, 7.85] over the VLA alone. These comparisons cross batches and are descriptive.

\paragraph{Reused states.}
All stored states also occur in the 8{,}000-episode evaluation of the VLA alone, and the 256 starts on the eight held-out tasks restore states that the stall-rule study of \cref{app:controls} also ran. No start shares a task, perturbation and state with the LIBERO-PRO starts of \cref{tab:rounds,tab:roundone}. Of the 1{,}280 starts, 32 restore a state also used in the familiar and held-out comparison and 499 one used in the second rotation (\cref{app:rotationtwo}). Environment and policy seeds are new. The run of the VLA alone and both lookups ran in one batch, the three gate arms in a second, the current-image rerun in a third and the no-image rerun in a fourth, so comparisons between batches are descriptive.

\begin{table}[!htbp]
\caption{\textbf{Changing one input at a time on LIBERO-PRO.} Differences in success in points with 95\% $t$ intervals over tasks. Act: starts on which the two arms execute a different intervention. Same: outcome flips on starts where they execute the same one or none. Rows marked $\dagger$ are the two primary comparisons, fixed before launch. Rerun minus other episode and rerun minus no image were chosen after the outcomes. No interval is adjusted.}
\label{tab:inputs}
\centering\small
\setlength{\tabcolsep}{4pt}
\begin{tabular*}{\textwidth}{@{\extracolsep{\fill}}lrrrrrrl@{}}
\ijRule
Comparison & Starts & Gain & Loss & Act & Same & $\Delta$ & 95\% CI\\
\ijLine
\ijGroup{8}{Images given to the contact judge}
Current $-$ other episode$^\dagger$ & 1{,}280 & 11 & 16 & 72 & 14 & $-0.39$ & [$-1.18$, $0.40$]\\
\quad cells where the judge can be asked & 648 & 11 & 15 & 72 & 13 & $-1.52$ & [$-3.63$, $0.59$]\\
Current $-$ no image & 1{,}280 & 28 & 13 & 67 & 24 & $+1.17$ & [$-0.36$, $2.70$]\\
Other episode $-$ no image & 1{,}280 & 31 & 11 & 70 & 23 & $+1.56$ & [$0.32$, $2.80$]\\
\ijGroup{8}{Rerun of the current-image arm with equal seeds}
Current $-$ rerun & 1{,}280 & 11 & 9 & 35 & 15 & $+0.16$ & [$-0.40$, $0.71$]\\
Rerun $-$ other episode & 1{,}280 & 12 & 19 & 77 & 16 & $-0.55$ & [$-1.29$, $0.20$]\\
\quad cells where the judge can be asked & 648 & 11 & 19 & 77 & 15 & $-1.97$ & [$-3.88$, $-0.06$]\\
Rerun $-$ no image & 1{,}280 & 27 & 14 & 71 & 24 & $+1.02$ & [$-0.31$, $2.34$]\\
\ijGroup{8}{Key of the task lookup}
Task $-$ task and perturbation$^\dagger$ & 1{,}024 & 16 & 51 & 237 & 23 & $-3.42$ & [$-6.11$, $-0.73$]\\
\quad all 40 tasks & 1{,}280 & 17 & 54 & 237 & 27 & $-2.89$ & [$-5.07$, $-0.72$]\\
\ijGroup{8}{Against the VLA alone}
Gate, current images & 1{,}280 & 80 & 29 & 486 & 15 & $+3.98$ & [$0.64$, $7.33$]\\
Gate, images of another episode & 1{,}280 & 87 & 31 & 487 & 12 & $+4.38$ & [$0.90$, $7.85$]\\
Gate, no image & 1{,}280 & 80 & 44 & 501 & 14 & $+2.81$ & [$-1.22$, $6.85$]\\
Lookup by task and perturbation, 32 tasks & 1{,}024 & 75 & 17 & 219 & 20 & $+5.66$ & [$1.93$, $9.40$]\\
Lookup by task, 32 tasks & 1{,}024 & 48 & 25 & 182 & 19 & $+2.25$ & [$-0.84$, $5.33$]\\
\ijRule
\end{tabular*}
\end{table}

\subsection{First round: four controllers}
\label{app:liveprotocol}

The first visual gate asks a frozen Qwen3.5-4B to distinguish useful contact or ongoing progress, an empty grasp with an accessible target, and obstruction or contact with the wrong object. A prediction of useful contact keeps the policy in control, as does an unreadable answer. A query spends one of three opportunities. Only an executed correction spends the single intervention. The stall rule resets at the first query with a positive motion flag. The lookup uses outcomes from earlier trajectories and commits to its decision without inspecting the scene.

\paragraph{LIBERO-PRO.}
Each of 40 base tasks contributes three states under each of four perturbations. We exclude states used for the branching, lookup evaluation and training-set rotation studies. Within each task and perturbation we order the remaining states by a fixed hash and take the first three. The arms share the initial state, environment seed, policy seed and step cap. The eight held-out tasks contribute 96 starts. The other 32 contribute 384. Each arm executes its own rollout, including when the lookup abstains.

A positive lookup entry supplies the initial correction at the first query. The lookup abstains if the entry is absent or if the requested grasp cannot be grounded. The first-round visual gate uses the scene and wrist views, instruction, recent hand motion and gripper command. It checks at the first query, on a stall, or when a positive entry is available. For a missed grasp, it can approach the object when motion has stalled or there is a positive entry. On position and task changes, an open gripper also permits this approach. A jam triggers a reset on a stall or a positive reset entry. The localizer must return a usable target before the robot approaches it.

\paragraph{RoboCasa365.}
Each of 50 kitchen tasks contributes six starts. For zero-based task index $j$ and trial $i\in\{0,\ldots,5\}$ we use environment seed $5007+50j+i$, retaining the benchmark stride. We use the \texttt{pretrain} split. Lookup resets at a stall if the task had more gains than losses under the stall rule in the earlier sample. We estimate this sign from 2{,}487 pairs with matching instructions out of 2{,}500. The sign is positive for 16 tasks.

At a stall Qwen reads both exterior views, the wrist image and the task. It requests a reset for an obstruction. For an empty grasp it resets on tasks with a positive reset history. Otherwise it generates a short instruction for the next manipulation. A valid instruction replaces the goal for up to 160 steps, after which the policy resumes the original task. Filtering uses length and format. The robot receives no additional simulation steps.

Each RoboCasa365 arm also records a control that continues from the state of its first intervention without acting. Against its own control each controller changes success by $+1.00$ point, with intervals [$-2.88$, 4.88] for the stall rule, [$-0.14$, 2.14] for the lookup and [$-1.78$, 3.78] for the visual gate. Against the separate run of the VLA the three change by $-3.67$, $-1.67$ and $-2.00$ points. The two references differ because rerunning the policy changes outcomes.

\paragraph{RoboTwin 2.0.}
The ten tasks each contribute 20 clean and 20 randomized starts. For each task and condition, two scans from seeds $4{,}100{,}000$ and $4{,}200{,}000$ supply ten starts each after the expert check. All four arms share these seeds and the resulting instructions. Lookup uses the sign of the reset gain on each task in the first 2{,}000-start sample (\cref{app:independent}). The first-round visual gate sees the head image and instruction at a stall. An obstruction prompts a reset. For an empty grasp Qwen names the object. A camera localizer, depth projection and motion planner test the approach. When the approach fails these checks, only a positive task prior permits a reset.

\paragraph{What the comparison measures.}
Holding starts and horizons fixed measures the effect of deploying each complete controller. The controllers differ in both timing and available actions. The visual gate uses the base model with prompts and task history. The learned adapters in \cref{sec:learning,sec:signal} answer the complementary question of how training changes the ordering of actions. Outcome flips compare two completed runs. Replaying a policy can itself change outcomes, so we also distinguish flips with and without an executed intervention.

\begin{table}[!htbp]
\caption{\textbf{Where the decision comes from.} All controllers use at most three opportunities and one intervention. The motion tests use the robot's own trajectory. Only the camera-guided approaches need depth.}
\label{tab:liveinputs}
\centering\small
\begin{tabular*}{\textwidth}{@{\extracolsep{\fill}}llll@{}}
\ijRule
Benchmark & Motion window & Visual evidence & Correction menu\\
\ijLine
LIBERO-PRO & 30 steps & Scene and wrist & Reset, approach\\
RoboCasa365 & 48 steps & Two exterior views and wrist & Reset, subgoal\\
RoboTwin 2.0 & 50 steps & Head view & Reset, approach\\
\ijRule
\end{tabular*}
\end{table}

\subsection{Which outcomes change?}
\label{app:pairedchanges}

The figures and tables in \cref{app:pairedchanges,app:taskmatrix} describe the first round (\cref{tab:roundone}).

\begin{figure}[!htbp]
\centering\small
\setlength{\tabcolsep}{3pt}
\renewcommand{\arraystretch}{1.20}
\begin{tabular*}{\textwidth}{@{\extracolsep{\fill}}llrcrr@{}}
\ijRule
Benchmark & Controller & Lost & \textcolor{ijred}{\textbf{Success to failure}}\qquad\textcolor{ijbase}{\textbf{Failure to success}} & Gained & Net\\
\ijLine
LIBERO-PRO & Stall rule & 20 & \makebox[114pt][r]{\textcolor{ijred}{\rule{75.86pt}{7pt}}}\textcolor{black}{\rule{.45pt}{8pt}}\makebox[114pt][l]{\textcolor{ijbase}{\rule{37.93pt}{7pt}}} & 10 & $-10$\\
 & Task lookup & 5 & \makebox[114pt][r]{\textcolor{ijred}{\rule{18.97pt}{7pt}}}\textcolor{black}{\rule{.45pt}{8pt}}\makebox[114pt][l]{\textcolor{ijbase}{\rule{110.00pt}{7pt}}} & 29 & $+24$\\
 & \textbf{Visual gate} & 6 & \makebox[114pt][r]{\textcolor{ijred}{\rule{22.76pt}{7pt}}}\textcolor{black}{\rule{.45pt}{8pt}}\makebox[114pt][l]{\textcolor{ijbase}{\rule{60.69pt}{7pt}}} & 16 & $+10$\\
\ijLine
RoboCasa365 & Stall rule & 28 & \makebox[114pt][r]{\textcolor{ijred}{\rule{106.21pt}{7pt}}}\textcolor{black}{\rule{.45pt}{8pt}}\makebox[114pt][l]{\textcolor{ijbase}{\rule{64.48pt}{7pt}}} & 17 & $-11$\\
 & Task lookup & 24 & \makebox[114pt][r]{\textcolor{ijred}{\rule{91.03pt}{7pt}}}\textcolor{black}{\rule{.45pt}{8pt}}\makebox[114pt][l]{\textcolor{ijbase}{\rule{72.07pt}{7pt}}} & 19 & $-5$\\
 & \textbf{Visual gate} & 28 & \makebox[114pt][r]{\textcolor{ijred}{\rule{106.21pt}{7pt}}}\textcolor{black}{\rule{.45pt}{8pt}}\makebox[114pt][l]{\textcolor{ijbase}{\rule{83.45pt}{7pt}}} & 22 & $-6$\\
\ijLine
RoboTwin 2.0 & Stall rule & 3 & \makebox[114pt][r]{\textcolor{ijred}{\rule{11.38pt}{7pt}}}\textcolor{black}{\rule{.45pt}{8pt}}\makebox[114pt][l]{\textcolor{ijbase}{\rule{34.14pt}{7pt}}} & 9 & $+6$\\
 & Task lookup & 3 & \makebox[114pt][r]{\textcolor{ijred}{\rule{11.38pt}{7pt}}}\textcolor{black}{\rule{.45pt}{8pt}}\makebox[114pt][l]{\textcolor{ijbase}{\rule{22.76pt}{7pt}}} & 6 & $+3$\\
 & \textbf{Visual gate} & 3 & \makebox[114pt][r]{\textcolor{ijred}{\rule{11.38pt}{7pt}}}\textcolor{black}{\rule{.45pt}{8pt}}\makebox[114pt][l]{\textcolor{ijbase}{\rule{22.76pt}{7pt}}} & 6 & $+3$\\
\ijRule
\end{tabular*}
\caption{\textbf{What the net change hides.} Each bar counts outcome flips relative to the same VLA. The two sides use one common scale in episodes. The difference between the right and left bars gives the change in the number of successful starts.}
\label{fig:liveflips}
\end{figure}
\begin{table}[!htbp]
\caption{\textbf{Did the controller actually change the action?} The four outcome columns distinguish paired changes with and without an executed action. A call to the visual gate can end in a decision to continue. The last column counts tasks with higher, tied or lower success than the VLA, with ties defined by equal counts.}
\label{tab:liveflip}
\centering\small
\renewcommand{\arraystretch}{1.13}
\setlength{\tabcolsep}{3pt}
\begin{tabular*}{\textwidth}{@{\extracolsep{\fill}}llrr|rr|rr|c@{}}
\ijRule
& & \multicolumn{2}{c|}{Decisions} & \multicolumn{2}{c|}{Acted} & \multicolumn{2}{c|}{No action} & Tasks\\
Benchmark & Controller & Checks & Act & Gain & Loss & Gain & Loss & $+\,/\,=\,/-$\\
\ijLine
LIBERO-PRO & Stall rule & 920 & 188 & 4 & 18 & 6 & 2 & 3 / 26 / 11\\
 & Task lookup & 884 & 83 & 24 & 2 & 5 & 3 & 11 / 27 / 2\\
 & \textbf{Visual gate} & 978 & 94 & 9 & 2 & 7 & 4 & 8 / 31 / 1\\
\ijLine
RoboCasa365 & Stall rule & 504 & 118 & 9 & 19 & 8 & 9 & 10 / 23 / 17\\
 & Task lookup & 587 & 35 & 5 & 5 & 14 & 19 & 13 / 24 / 13\\
 & \textbf{Visual gate} & 492 & 111 & 12 & 18 & 10 & 10 & 12 / 24 / 14\\
\ijLine
RoboTwin 2.0 & Stall rule & 67 & 67 & 9 & 3 & 0 & 0 & 5 / 5 / 0\\
 & Task lookup & 101 & 45 & 6 & 3 & 0 & 0 & 3 / 7 / 0\\
 & \textbf{Visual gate} & 86 & 61 & 6 & 3 & 0 & 0 & 3 / 7 / 0\\
\ijRule
\end{tabular*}
\end{table}
\paragraph{Opportunity and execution.}
The unit in the Query column of \cref{tab:roundone} is an episode. The Checks column of \cref{tab:liveflip} counts individual decisions, including repeated decisions to continue. We count a motion only after the runner accepts it for execution. On the two benchmarks with camera-guided approaches, a missing or unreachable target can leave control with the VLA.

\paragraph{Repeatability.}
On LIBERO-PRO, 7 of 16 gains and 4 of 6 losses occur without intervention.
On RoboCasa365, 10 of 22 gains and 10 of 28 losses occur without intervention.
On RoboTwin 2.0, 0 of 6 gains and 0 of 3 losses occur without intervention.
We retain every matched start when estimating the effect of deployment. Conditioning on an action selects trajectories using the controller's own decisions.
\subsection{Task-level effects}
\label{app:taskmatrix}

\begin{figure}[!htbp]\centering\small
\begin{minipage}[t]{.488\textwidth}\centering\footnotesize\setlength{\tabcolsep}{1.5pt}\renewcommand{\arraystretch}{1.08}
\begin{tabular*}{\linewidth}{@{\extracolsep{\fill}}lr|rrr@{}}\ijRule
Task & VLA & Rule & Lookup & Visual\\
\ijLine
Long 0 & 5 & \cellcolor[gray]{.96}0 & \cellcolor[gray]{.96}0 & \cellcolor[gray]{.96}0\\
Long 1 & 7 & \cellcolor[gray]{.96}0 & \cellcolor[gray]{.96}0 & \cellcolor[gray]{.96}0\\
Long 2 & 6 & \cellcolor[gray]{.96}0 & \cellcolor[gray]{.96}0 & \cellcolor[rgb]{0.771,0.827,0.888}$+1$\\
Long 3 & 6 & \cellcolor[rgb]{0.949,0.821,0.738}$-1$ & \cellcolor[gray]{.96}0 & \cellcolor[gray]{.96}0\\
Long 4 & 6 & \cellcolor[gray]{.96}0 & \cellcolor[gray]{.96}0 & \cellcolor[gray]{.96}0\\
Long 5 & 8 & \cellcolor[rgb]{0.921,0.723,0.595}$-2$ & \cellcolor[rgb]{0.647,0.733,0.828}$+2$ & \cellcolor[rgb]{0.949,0.821,0.738}$-1$\\
Long 6 & 6 & \cellcolor[gray]{.96}0 & \cellcolor[gray]{.96}0 & \cellcolor[gray]{.96}0\\
Long 7 & 3 & \cellcolor[gray]{.96}0 & \cellcolor[gray]{.96}0 & \cellcolor[gray]{.96}0\\
Long 8 & 3 & \cellcolor[rgb]{0.647,0.733,0.828}$+2$ & \cellcolor[rgb]{0.630,0.721,0.820}$+3$ & \cellcolor[rgb]{0.647,0.733,0.828}$+2$\\
Long 9 & 3 & \cellcolor[gray]{.96}0 & \cellcolor[gray]{.96}0 & \cellcolor[gray]{.96}0\\
Goal 0 & 6 & \cellcolor[gray]{.96}0 & \cellcolor[gray]{.96}0 & \cellcolor[gray]{.96}0\\
Goal 1 & 8 & \cellcolor[gray]{.96}0 & \cellcolor[rgb]{0.949,0.821,0.738}$-1$ & \cellcolor[gray]{.96}0\\
Goal 2 & 6 & \cellcolor[rgb]{0.921,0.723,0.595}$-2$ & \cellcolor[gray]{.96}0 & \cellcolor[gray]{.96}0\\
Goal 3 & 5 & \cellcolor[rgb]{0.771,0.827,0.888}$+1$ & \cellcolor[rgb]{0.630,0.721,0.820}$+4$ & \cellcolor[rgb]{0.647,0.733,0.828}$+2$\\
Goal 4 & 6 & \cellcolor[gray]{.96}0 & \cellcolor[rgb]{0.771,0.827,0.888}$+1$ & \cellcolor[gray]{.96}0\\
Goal 5 & 6 & \cellcolor[gray]{.96}0 & \cellcolor[gray]{.96}0 & \cellcolor[gray]{.96}0\\
Goal 6 & 5 & \cellcolor[rgb]{0.771,0.827,0.888}$+1$ & \cellcolor[gray]{.96}0 & \cellcolor[gray]{.96}0\\
Goal 7 & 12 & \cellcolor[gray]{.96}0 & \cellcolor[gray]{.96}0 & \cellcolor[gray]{.96}0\\
Goal 8 & 9 & \cellcolor[rgb]{0.949,0.821,0.738}$-1$ & \cellcolor[gray]{.96}0 & \cellcolor[gray]{.96}0\\
Goal 9 & 6 & \cellcolor[gray]{.96}0 & \cellcolor[gray]{.96}0 & \cellcolor[gray]{.96}0\\
\ijRule\end{tabular*}\end{minipage}\hfill%
\begin{minipage}[t]{.488\textwidth}\centering\footnotesize\setlength{\tabcolsep}{1.5pt}\renewcommand{\arraystretch}{1.08}
\begin{tabular*}{\linewidth}{@{\extracolsep{\fill}}lr|rrr@{}}\ijRule
Task & VLA & Rule & Lookup & Visual\\
\ijLine
Object 0 & 7 & \cellcolor[rgb]{0.949,0.821,0.738}$-1$ & \cellcolor[gray]{.96}0 & \cellcolor[rgb]{0.771,0.827,0.888}$+1$\\
Object 1 & 12 & \cellcolor[gray]{.96}0 & \cellcolor[gray]{.96}0 & \cellcolor[gray]{.96}0\\
Object 2 & 6 & \cellcolor[rgb]{0.949,0.821,0.738}$-1$ & \cellcolor[gray]{.96}0 & \cellcolor[gray]{.96}0\\
Object 3 & 6 & \cellcolor[rgb]{0.949,0.821,0.738}$-1$ & \cellcolor[rgb]{0.771,0.827,0.888}$+1$ & \cellcolor[rgb]{0.771,0.827,0.888}$+1$\\
Object 4 & 6 & \cellcolor[gray]{.96}0 & \cellcolor[gray]{.96}0 & \cellcolor[gray]{.96}0\\
Object 5 & 6 & \cellcolor[gray]{.96}0 & \cellcolor[rgb]{0.630,0.721,0.820}$+3$ & \cellcolor[gray]{.96}0\\
Object 6 & 9 & \cellcolor[rgb]{0.949,0.821,0.738}$-1$ & \cellcolor[gray]{.96}0 & \cellcolor[gray]{.96}0\\
Object 7 & 6 & \cellcolor[rgb]{0.949,0.821,0.738}$-1$ & \cellcolor[rgb]{0.771,0.827,0.888}$+1$ & \cellcolor[gray]{.96}0\\
Object 8 & 6 & \cellcolor[gray]{.96}0 & \cellcolor[rgb]{0.630,0.721,0.820}$+4$ & \cellcolor[gray]{.96}0\\
Object 9 & 6 & \cellcolor[gray]{.96}0 & \cellcolor[rgb]{0.630,0.721,0.820}$+3$ & \cellcolor[rgb]{0.647,0.733,0.828}$+2$\\
Spatial 0 & 9 & \cellcolor[rgb]{0.921,0.723,0.595}$-2$ & \cellcolor[gray]{.96}0 & \cellcolor[gray]{.96}0\\
Spatial 1 & 10 & \cellcolor[rgb]{0.949,0.821,0.738}$-1$ & \cellcolor[rgb]{0.949,0.821,0.738}$-1$ & \cellcolor[rgb]{0.771,0.827,0.888}$+1$\\
Spatial 2 & 9 & \cellcolor[gray]{.96}0 & \cellcolor[rgb]{0.630,0.721,0.820}$+3$ & \cellcolor[gray]{.96}0\\
Spatial 3 & 6 & \cellcolor[gray]{.96}0 & \cellcolor[gray]{.96}0 & \cellcolor[gray]{.96}0\\
Spatial 4 & 8 & \cellcolor[gray]{.96}0 & \cellcolor[rgb]{0.771,0.827,0.888}$+1$ & \cellcolor[rgb]{0.771,0.827,0.888}$+1$\\
Spatial 5 & 12 & \cellcolor[gray]{.96}0 & \cellcolor[gray]{.96}0 & \cellcolor[gray]{.96}0\\
Spatial 6 & 9 & \cellcolor[gray]{.96}0 & \cellcolor[gray]{.96}0 & \cellcolor[gray]{.96}0\\
Spatial 7 & 9 & \cellcolor[gray]{.96}0 & \cellcolor[gray]{.96}0 & \cellcolor[gray]{.96}0\\
Spatial 8 & 11 & \cellcolor[gray]{.96}0 & \cellcolor[gray]{.96}0 & \cellcolor[gray]{.96}0\\
Spatial 9 & 9 & \cellcolor[gray]{.96}0 & \cellcolor[gray]{.96}0 & \cellcolor[gray]{.96}0\\
\ijRule\end{tabular*}\end{minipage}
\caption{\textbf{LIBERO-PRO.} The VLA column counts successes out of 12 starts per task. Each colored cell gives the change in successes relative to that count. Blue denotes gains and orange denotes losses. The suite name and zero-based task number identify each row. Long denotes LIBERO-10.}\label{fig:matrixlp}\end{figure}
\begin{figure}[!htbp]\centering\small
\begin{minipage}[t]{.488\textwidth}\centering\footnotesize\setlength{\tabcolsep}{1.5pt}\renewcommand{\arraystretch}{1.08}
\begin{tabular*}{\linewidth}{@{\extracolsep{\fill}}lr|rrr@{}}\ijRule
Task & VLA & Rule & Lookup & Visual\\
\ijLine
move stapler pad & 21 & \cellcolor[rgb]{0.821,0.865,0.913}$+2$ & \cellcolor[gray]{.96}0 & \cellcolor[rgb]{0.858,0.893,0.931}$+1$\\
open microwave & 21 & \cellcolor[rgb]{0.858,0.893,0.931}$+1$ & \cellcolor[rgb]{0.858,0.893,0.931}$+1$ & \cellcolor[rgb]{0.858,0.893,0.931}$+1$\\
place A to B left & 32 & \cellcolor[rgb]{0.858,0.893,0.931}$+1$ & \cellcolor[rgb]{0.858,0.893,0.931}$+1$ & \cellcolor[rgb]{0.858,0.893,0.931}$+1$\\
place A to B right & 36 & \cellcolor[rgb]{0.858,0.893,0.931}$+1$ & \cellcolor[rgb]{0.858,0.893,0.931}$+1$ & \cellcolor[gray]{.96}0\\
place burger fries & 40 & \cellcolor[gray]{.96}0 & \cellcolor[gray]{.96}0 & \cellcolor[gray]{.96}0\\
\ijRule\end{tabular*}\end{minipage}\hfill%
\begin{minipage}[t]{.488\textwidth}\centering\footnotesize\setlength{\tabcolsep}{1.5pt}\renewcommand{\arraystretch}{1.08}
\begin{tabular*}{\linewidth}{@{\extracolsep{\fill}}lr|rrr@{}}\ijRule
Task & VLA & Rule & Lookup & Visual\\
\ijLine
place empty cup & 40 & \cellcolor[gray]{.96}0 & \cellcolor[gray]{.96}0 & \cellcolor[gray]{.96}0\\
place mouse pad & 34 & \cellcolor[gray]{.96}0 & \cellcolor[gray]{.96}0 & \cellcolor[gray]{.96}0\\
place phone stand & 36 & \cellcolor[rgb]{0.858,0.893,0.931}$+1$ & \cellcolor[gray]{.96}0 & \cellcolor[gray]{.96}0\\
put bottles dustbin & 31 & \cellcolor[gray]{.96}0 & \cellcolor[gray]{.96}0 & \cellcolor[gray]{.96}0\\
put object cabinet & 37 & \cellcolor[gray]{.96}0 & \cellcolor[gray]{.96}0 & \cellcolor[gray]{.96}0\\
\ijRule\end{tabular*}\end{minipage}
\caption{\textbf{RoboTwin 2.0.} The VLA column counts successes out of 40 starts per task. Each colored cell gives the change in successes relative to that count. Blue denotes gains and orange denotes losses. Each row pools clean and randomized scenes across both seed blocks.}\label{fig:matrixrt}\end{figure}
\paragraph{Interpreting the task contrasts.}
The same net gain can come from a large improvement on one manipulation or small changes on many. We subtract the unaided success count within each task. A column sum is therefore the net episode count in \cref{tab:roundone}. The shade saturates at one sixth of a task's starts for losses and one quarter for gains, and the signed count gives the exact change. Each row uses its own task as the matching unit.

\begin{table}[!htbp]
\caption{\textbf{When does the visual decision displace a useful action?} We group the 480 LIBERO-PRO starts by the entry available before the robot acts. Columns count completed tasks, and the last two columns compare the visual gate with lookup.}
\label{tab:priorbreak}
\centering\small\setlength{\tabcolsep}{3pt}
\begin{tabular*}{\textwidth}{@{\extracolsep{\fill}}lr|rrrr|rr@{}}
\ijRule
Entry & Starts & VLA & Rule & Lookup & Visual gate & Gain & Loss\\
\ijLine
Approach & 66 & 14 & 12 & 35 & 20 & 3 & 18\\
Reset & 21 & 9 & 10 & 10 & 9 & 0 & 1\\
Absent & 393 & 261 & 252 & 263 & 265 & 8 & 6\\
\ijRule
\end{tabular*}\end{table}
\begin{figure}[!htbp]\centering\small
\begin{minipage}[t]{.488\textwidth}\centering\footnotesize\setlength{\tabcolsep}{1.5pt}\renewcommand{\arraystretch}{1.08}
\begin{tabular*}{\linewidth}{@{\extracolsep{\fill}}lr|rrr@{}}\ijRule
Task & VLA & Rule & Lookup & Visual\\
\ijLine
ArrangeBreadBasket & 3 & \cellcolor[rgb]{0.647,0.733,0.828}$+1$ & \cellcolor[rgb]{0.921,0.723,0.595}$-1$ & \cellcolor[rgb]{0.630,0.721,0.820}$+2$\\
ArrangeTea & 5 & \cellcolor[rgb]{0.921,0.723,0.595}$-1$ & \cellcolor[gray]{.96}0 & \cellcolor[gray]{.96}0\\
BreadSelection & 5 & \cellcolor[rgb]{0.921,0.723,0.595}$-2$ & \cellcolor[rgb]{0.921,0.723,0.595}$-2$ & \cellcolor[rgb]{0.921,0.723,0.595}$-4$\\
CategorizeCondiments & 0 & \cellcolor[gray]{.96}0 & \cellcolor[gray]{.96}0 & \cellcolor[gray]{.96}0\\
CloseBlenderLid & 1 & \cellcolor[rgb]{0.630,0.721,0.820}$+2$ & \cellcolor[rgb]{0.630,0.721,0.820}$+2$ & \cellcolor[rgb]{0.647,0.733,0.828}$+1$\\
CloseFridge & 5 & \cellcolor[gray]{.96}0 & \cellcolor[rgb]{0.647,0.733,0.828}$+1$ & \cellcolor[gray]{.96}0\\
CloseTstrOvenDoor & 6 & \cellcolor[gray]{.96}0 & \cellcolor[gray]{.96}0 & \cellcolor[gray]{.96}0\\
CoffeeSetupMug & 2 & \cellcolor[gray]{.96}0 & \cellcolor[rgb]{0.921,0.723,0.595}$-1$ & \cellcolor[gray]{.96}0\\
CuttingToolSelection & 2 & \cellcolor[rgb]{0.647,0.733,0.828}$+1$ & \cellcolor[rgb]{0.647,0.733,0.828}$+1$ & \cellcolor[rgb]{0.647,0.733,0.828}$+1$\\
DeliverStraw & 2 & \cellcolor[gray]{.96}0 & \cellcolor[rgb]{0.921,0.723,0.595}$-2$ & \cellcolor[gray]{.96}0\\
GarnishPancake & 4 & \cellcolor[rgb]{0.647,0.733,0.828}$+1$ & \cellcolor[gray]{.96}0 & \cellcolor[gray]{.96}0\\
GatherTableware & 0 & \cellcolor[gray]{.96}0 & \cellcolor[gray]{.96}0 & \cellcolor[gray]{.96}0\\
GetToastedBread & 3 & \cellcolor[rgb]{0.921,0.723,0.595}$-2$ & \cellcolor[rgb]{0.921,0.723,0.595}$-2$ & \cellcolor[rgb]{0.921,0.723,0.595}$-2$\\
HeatKebabSandwich & 0 & \cellcolor[gray]{.96}0 & \cellcolor[gray]{.96}0 & \cellcolor[gray]{.96}0\\
KettleBoiling & 4 & \cellcolor[gray]{.96}0 & \cellcolor[gray]{.96}0 & \cellcolor[gray]{.96}0\\
LoadDishwasher & 4 & \cellcolor[rgb]{0.647,0.733,0.828}$+1$ & \cellcolor[rgb]{0.921,0.723,0.595}$-1$ & \cellcolor[gray]{.96}0\\
MakeIceLemonade & 3 & \cellcolor[rgb]{0.647,0.733,0.828}$+1$ & \cellcolor[rgb]{0.921,0.723,0.595}$-2$ & \cellcolor[rgb]{0.630,0.721,0.820}$+2$\\
NavigateKitchen & 6 & \cellcolor[gray]{.96}0 & \cellcolor[rgb]{0.921,0.723,0.595}$-1$ & \cellcolor[gray]{.96}0\\
OpenCab. & 5 & \cellcolor[gray]{.96}0 & \cellcolor[gray]{.96}0 & \cellcolor[gray]{.96}0\\
OpenDrawer & 6 & \cellcolor[gray]{.96}0 & \cellcolor[gray]{.96}0 & \cellcolor[gray]{.96}0\\
OpenStandMixerHead & 6 & \cellcolor[gray]{.96}0 & \cellcolor[gray]{.96}0 & \cellcolor[gray]{.96}0\\
PackIdenticalLunches & 0 & \cellcolor[rgb]{0.647,0.733,0.828}$+1$ & \cellcolor[rgb]{0.630,0.721,0.820}$+2$ & \cellcolor[rgb]{0.647,0.733,0.828}$+1$\\
PanTransfer & 0 & \cellcolor[rgb]{0.647,0.733,0.828}$+1$ & \cellcolor[gray]{.96}0 & \cellcolor[gray]{.96}0\\
MoveCtrToCab. & 6 & \cellcolor[rgb]{0.921,0.723,0.595}$-1$ & \cellcolor[gray]{.96}0 & \cellcolor[rgb]{0.921,0.723,0.595}$-1$\\
MoveCtrToStove & 6 & \cellcolor[rgb]{0.921,0.723,0.595}$-1$ & \cellcolor[gray]{.96}0 & \cellcolor[rgb]{0.921,0.723,0.595}$-1$\\
\ijRule\end{tabular*}\end{minipage}\hfill%
\begin{minipage}[t]{.488\textwidth}\centering\footnotesize\setlength{\tabcolsep}{1.5pt}\renewcommand{\arraystretch}{1.08}
\begin{tabular*}{\linewidth}{@{\extracolsep{\fill}}lr|rrr@{}}\ijRule
Task & VLA & Rule & Lookup & Visual\\
\ijLine
MoveDrawerToCtr & 6 & \cellcolor[rgb]{0.921,0.723,0.595}$-1$ & \cellcolor[gray]{.96}0 & \cellcolor[rgb]{0.921,0.723,0.595}$-1$\\
MoveSinkToCtr & 5 & \cellcolor[gray]{.96}0 & \cellcolor[gray]{.96}0 & \cellcolor[gray]{.96}0\\
MoveTstrToCtr & 6 & \cellcolor[gray]{.96}0 & \cellcolor[gray]{.96}0 & \cellcolor[gray]{.96}0\\
PortionHotDogs & 1 & \cellcolor[rgb]{0.647,0.733,0.828}$+1$ & \cellcolor[rgb]{0.647,0.733,0.828}$+1$ & \cellcolor[rgb]{0.647,0.733,0.828}$+1$\\
PreSoakPan & 5 & \cellcolor[rgb]{0.921,0.723,0.595}$-1$ & \cellcolor[rgb]{0.921,0.723,0.595}$-2$ & \cellcolor[rgb]{0.921,0.723,0.595}$-1$\\
PrepareCoffee & 1 & \cellcolor[rgb]{0.921,0.723,0.595}$-1$ & \cellcolor[gray]{.96}0 & \cellcolor[rgb]{0.921,0.723,0.595}$-1$\\
RecycleBottlesByType & 0 & \cellcolor[rgb]{0.647,0.733,0.828}$+1$ & \cellcolor[rgb]{0.630,0.721,0.820}$+2$ & \cellcolor[rgb]{0.647,0.733,0.828}$+1$\\
RinseSinkBasin & 6 & \cellcolor[gray]{.96}0 & \cellcolor[rgb]{0.921,0.723,0.595}$-2$ & \cellcolor[rgb]{0.921,0.723,0.595}$-1$\\
ScrubCuttingBoard & 4 & \cellcolor[rgb]{0.921,0.723,0.595}$-1$ & \cellcolor[gray]{.96}0 & \cellcolor[rgb]{0.921,0.723,0.595}$-1$\\
SearingMeat & 4 & \cellcolor[rgb]{0.921,0.723,0.595}$-2$ & \cellcolor[rgb]{0.921,0.723,0.595}$-3$ & \cellcolor[rgb]{0.921,0.723,0.595}$-2$\\
SeparateFreezerRack & 0 & \cellcolor[gray]{.96}0 & \cellcolor[gray]{.96}0 & \cellcolor[gray]{.96}0\\
SetUpCuttingStation & 4 & \cellcolor[gray]{.96}0 & \cellcolor[rgb]{0.647,0.733,0.828}$+1$ & \cellcolor[gray]{.96}0\\
SlideDishwasherRack & 4 & \cellcolor[gray]{.96}0 & \cellcolor[rgb]{0.647,0.733,0.828}$+1$ & \cellcolor[rgb]{0.647,0.733,0.828}$+1$\\
StackBowlsCab. & 4 & \cellcolor[rgb]{0.921,0.723,0.595}$-1$ & \cellcolor[gray]{.96}0 & \cellcolor[rgb]{0.921,0.723,0.595}$-1$\\
SteamInMicrowave & 4 & \cellcolor[rgb]{0.921,0.723,0.595}$-1$ & \cellcolor[gray]{.96}0 & \cellcolor[rgb]{0.921,0.723,0.595}$-2$\\
StirVegetables & 3 & \cellcolor[rgb]{0.921,0.723,0.595}$-2$ & \cellcolor[gray]{.96}0 & \cellcolor[gray]{.96}0\\
StoreLeftoversInBowl & 4 & \cellcolor[rgb]{0.921,0.723,0.595}$-2$ & \cellcolor[rgb]{0.647,0.733,0.828}$+1$ & \cellcolor[rgb]{0.647,0.733,0.828}$+1$\\
TurnOffStove & 3 & \cellcolor[gray]{.96}0 & \cellcolor[rgb]{0.647,0.733,0.828}$+1$ & \cellcolor[rgb]{0.647,0.733,0.828}$+1$\\
TurnOnElectricKettle & 6 & \cellcolor[gray]{.96}0 & \cellcolor[gray]{.96}0 & \cellcolor[gray]{.96}0\\
TurnOnMicrowave & 4 & \cellcolor[rgb]{0.921,0.723,0.595}$-1$ & \cellcolor[rgb]{0.647,0.733,0.828}$+1$ & \cellcolor[gray]{.96}0\\
TurnOnSinkFaucet & 5 & \cellcolor[gray]{.96}0 & \cellcolor[rgb]{0.647,0.733,0.828}$+1$ & \cellcolor[gray]{.96}0\\
WaffleReheat & 2 & \cellcolor[gray]{.96}0 & \cellcolor[rgb]{0.647,0.733,0.828}$+1$ & \cellcolor[rgb]{0.647,0.733,0.828}$+1$\\
WashFruitColander & 4 & \cellcolor[rgb]{0.921,0.723,0.595}$-1$ & \cellcolor[gray]{.96}0 & \cellcolor[rgb]{0.921,0.723,0.595}$-1$\\
WashLettuce & 4 & \cellcolor[gray]{.96}0 & \cellcolor[rgb]{0.921,0.723,0.595}$-1$ & \cellcolor[rgb]{0.647,0.733,0.828}$+1$\\
WeighIngredients & 2 & \cellcolor[rgb]{0.921,0.723,0.595}$-1$ & \cellcolor[rgb]{0.921,0.723,0.595}$-1$ & \cellcolor[rgb]{0.921,0.723,0.595}$-1$\\
\ijRule\end{tabular*}\end{minipage}
\caption{\textbf{RoboCasa365.} The VLA column counts successes out of 6 starts per task. Each colored cell gives the change in successes relative to that count. Blue denotes gains and orange denotes losses. Move abbreviates PickPlace, Ctr denotes counter, Tstr denotes toaster and Cab. denotes cabinet.}\label{fig:matrixrc}\end{figure}
\begin{table}[!htbp]
\caption{\textbf{The first-round visual gate's choices in closed loop.} Visual judgments classify the scene as useful contact (A), a missed grasp (B) or obstruction (C). A judgment can end without an action. The last four columns count executed interventions by type and episodes without one.}
\label{tab:livejudgment}
\centering\small\setlength{\tabcolsep}{3pt}\renewcommand{\arraystretch}{1.13}
\begin{tabular*}{\textwidth}{@{\extracolsep{\fill}}lr|rrrr|rrrr@{}}
\ijRule
Benchmark & Starts & A & B & C & Invalid & Reset & Approach & Subgoal & No action\\
\ijLine
LIBERO-PRO & 480 & 634 & 91 & 16 & 0 & 12 & 82 & 0 & 386\\
RoboCasa365 & 300 & 0 & 3 & 108 & 0 & 108 & 0 & 3 & 189\\
RoboTwin 2.0 & 400 & 15 & 44 & 27 & 0 & 41 & 20 & 0 & 339\\
\ijRule
\end{tabular*}
\end{table}
\paragraph{Camera judgments and task priors.}
The first-round visual gate evaluates images at selected checkpoints, while the robot computes the motion flag from its own trajectory. In the kitchen, the broad category of obstruction can also describe a policy that has simply stopped. This makes the distinction between a useful grasp and an empty one particularly important. We isolate that decision in the contact experiment below.

\paragraph{Instruction agreement.}
LIBERO-PRO has 480 starts with the same instruction in all four arms, with a paired change of $+2.08$ points for the visual gate over the VLA.
RoboCasa365 has 298 starts with the same instruction in all four arms, with a paired change of $-2.01$ points for the visual gate over the VLA.
RoboTwin 2.0 has 400 starts with the same instruction in all four arms, with a paired change of $+0.75$ points for the visual gate over the VLA.
We compare instruction digests after the rollout. The main comparison keeps the assigned seeds even if an environment samples a different wording.
\subsection{What should a gate do with prior evidence?}
\label{app:contact}
\paragraph{Preserve a successful default.}
On LIBERO-PRO, the task lookup stores a correction only when earlier rollouts favor one. We test a dispatch policy that executes an available entry under the same feasibility checks as lookup, and consults the visual gate on tasks and conditions without an entry. We designed this test after seeing the first-round result on the 480 starts. We draw two additional states for every task and perturbation, disjoint from the 480 original starts. The 320 matched starts below include the same four control conditions.

\paragraph{Separate contact from obstruction.}
In the kitchen the three-way prompt selects obstruction on 108 of 111 visual decisions. We ask two separate questions about the same camera views. Does the hand hold or push a useful object? Does it look empty, off target or caught on the wrong object? A visual vote for resetting requires a negative answer to the first and a positive answer to the second. These prompts omit the motion flag. The flag determines when to ask.

We examine 148 stalled development checkpoints. A closed gripper command with an opening of at least 4.5\,cm before two thirds of the horizon defines the jaw signal. It requests a reset. Otherwise, the joint controller resets only when the two visual answers agree on a miss. The development study uses paired branches, while the deployment study runs the two controllers in the simulator on all 300 kitchen starts. We chose the signal using the development outcomes and inspected the distribution of predicted actions before completing the comparison.
\begin{table}[!htbp]
\caption{\textbf{Dispatch and contact under matched step limits.} Each block compares completed rollouts against its own VLA. Changes are percentage points. The final column compares each row to task lookup.}
\label{tab:livecontrol}
\centering\small\setlength{\tabcolsep}{3pt}\renewcommand{\arraystretch}{1.12}
\begin{tabular*}{\textwidth}{@{\extracolsep{\fill}}lrrr|rrrr|r@{}}
\ijRule
Controller & Starts & Act & Success (\%) & Gain & Loss & $\Delta$ & 95\% CI & vs. lookup\\
\ijLine
\ijGroup{9}{LIBERO-PRO}
VLA & 320 & 0 & 59.69 & -- & -- & -- & -- & $-3.75$\\
Stall rule & 320 & 118 & 56.56 & 4 & 14 & $-3.13$ & $[-6.23, -0.02]$ & $-6.88$\\
Task lookup & 320 & 56 & 63.44 & 18 & 6 & $+3.75$ & $[0.46, 7.04]$ & --\\
\textbf{Dispatch} & 320 & 91 & 63.75 & 20 & 7 & $+4.06$ & $[0.75, 7.37]$ & $+0.31$\\
\ijLine
\ijGroup{9}{RoboCasa365}
VLA & 300 & 0 & 58.33 & -- & -- & -- & -- & $+1.67$\\
Stall rule & 300 & 118 & 54.67 & 17 & 28 & $-3.67$ & $[-8.08, 0.75]$ & $-2.00$\\
Task lookup & 300 & 35 & 56.67 & 19 & 24 & $-1.67$ & $[-6.93, 3.60]$ & --\\
Jaw signal & 300 & 21 & 54.00 & 16 & 29 & $-4.33$ & $[-9.00, 0.34]$ & $-2.67$\\
Jaw + vision & 300 & 75 & 54.00 & 12 & 25 & $-4.33$ & $[-8.37, -0.29]$ & $-2.67$\\
\ijRule\end{tabular*}\end{table}
\paragraph{Where vision changes the decision.}
On the 58 LIBERO-PRO starts with an entry, dispatch gains 1 and loses 1 relative to lookup.
On the 262 LIBERO-PRO starts without an entry, dispatch gains 5 and loses 4 relative to lookup.
Dispatch solves 13 more starts than the VLA. Twelve of them come from the 58 starts with an entry, where it executes the lookup action without a visual decision. On the other 262 starts it queries the visual gate on 260, acts on 35 and solves one more start than the VLA.
In the kitchen, adding the visual vote to the jaw signal gains 20 and loses 20, a change of $0.00$ points $[-4.39, 4.39]$.
\begin{table}[!htbp]
\caption{\textbf{Which reset trigger looks promising in replay?} We apply each trigger to the same 148 kitchen development checkpoints. Value is the unweighted average reset gain over all checkpoints, with zero when the trigger abstains.}
\label{tab:developmentcontact}
\centering\small\setlength{\tabcolsep}{3pt}
\begin{tabular*}{\textwidth}{@{\extracolsep{\fill}}lrrrrr@{}}
\ijRule
Trigger & All stalls & Closed & Visual miss & Jaw signal & Either signal\\
\ijLine
Resets & 148 & 69 & 62 & 19 & 77\\
Value (points) & $+1.01$ & $+3.04$ & $+0.68$ & $+3.38$ & $+4.05$\\
\ijRule
\end{tabular*}\end{table}

\section{Can checkpoint gains predict the value of reaching at a stall?}
\label{app:firstreach}
In the checkpoint study, moving the gripper toward an object increased success by 46.6 points at RoboTwin stalls. How much of that gain survives when the robot must decide during execution? We fixed a test on 2{,}000 fresh starts from ten tasks outside that estimate. Earlier trials on these tasks informed its design.

\paragraph{One opportunity per episode.}
We pair the frozen LingBot policy with two alternatives. At the first stall with at least 100 steps elapsed and 100 left, one policy resets the arm. The other asks for an object phrase from the head camera and instruction, locates the object, and attempts a pregrasp. If it cannot locate the object or plan the approach, it continues. Neither policy gets a second attempt. Each spends the motion steps from the original budget. The three arms share starts, language and deadlines. We kept all assigned starts.

\begin{table}[!htbp]
\caption{\textbf{First-stall decisions on RoboTwin 2.0.} Each task contributes 100 clean and 100 randomized starts. Stalls and executions count episodes in the pregrasp arm. The last three columns count successes, including episodes with no correction.}
\label{tab:firstreach}
\centering \small
\begin{tabular*}{\textwidth}{@{\extracolsep{\fill}}lrrr|rrr@{}}
\ijRule
Task & Starts & Stalls & Executions & VLA alone & Reset & Pregrasp\\
\ijLine
Move stapler pad & 200 & 63 & 48 & 134 & 134 & 141 \\
Open microwave & 200 & 129 & 35 & 103 & 122 & 92 \\
Place a2b left & 200 & 29 & 27 & 165 & 170 & 169 \\
Place a2b right & 200 & 30 & 23 & 161 & 166 & 162 \\
Place burger fries & 200 & 0 & 0 & 196 & 196 & 196 \\
Place empty cup & 200 & 3 & 0 & 197 & 197 & 197 \\
Place mouse pad & 200 & 23 & 17 & 174 & 174 & 179 \\
Place phone stand & 200 & 8 & 3 & 190 & 190 & 190 \\
Put bottles dustbin & 200 & 26 & 4 & 154 & 155 & 154 \\
Put object cabinet & 200 & 32 & 16 & 168 & 172 & 168 \\
\ijLine
Clean & 1000 & 160 & 94 & 837 & 858 & 836 \\
Randomized & 1000 & 183 & 79 & 805 & 818 & 812 \\
\textbf{All starts} & 2000 & 343 & 173 & 1642 & 1676 & 1648 \\
\ijRule
\end{tabular*}
\end{table}
\begin{table}[!htbp]
\caption{\textbf{Paired changes and forecast errors in percentage points.} The first row is the planned primary comparison. The forecast multiplies the checkpoint gain by the execution fraction. The last row excludes the bell task from the source estimate only.}
\label{tab:reachforecast}
\centering\small
\begin{tabular*}{\textwidth}{@{\extracolsep{\fill}}lrrr@{}}
\ijRule
Comparison & Gains & Losses & Change [95\% CI]\\
\ijLine
Pregrasp minus VLA & 21 & 15 & $+0.30$ [$-1.42$, $2.02$]\\
Reset minus VLA & 49 & 15 & $+1.70$ [$-0.41$, $3.81$]\\
Pregrasp minus reset & 22 & 50 & $-1.40$ [$-5.04$, $2.24$]\\
\ijLine
Forecast & Source & Predicted & Observed minus predicted [95\% CI]\\
\ijLine
Pregrasp & 46.6 & $+4.03$ & $-3.73$ [$-6.80$, $-0.66$]\\
Reset & 15.2 & $+2.61$ & $-0.91$ [$-1.99$, $0.18$]\\
Pregrasp without bell & 27.9 & $+2.41$ & $-2.11$ [$-4.37$, $0.14$]\\
\ijRule
\end{tabular*}
\end{table}

\paragraph{The point forecast is too large, but its source is imprecise.}
The pregrasp gained 21 episodes and lost 15, and the sign of its net effect remains uncertain. The checkpoint interval [3.3, 69.7] gives forecasts from 0.3 to 6.0 points at this coverage, so the forecast error in \cref{tab:reachforecast} is conditional on the point estimate. Without the bell task in the source estimate the error is smaller and its interval includes zero. The microwave task contributes 11 net losses for the pregrasp and 19 net gains for the reset.

\paragraph{Most stalled episodes fail with or without the motion.}
The arms are identical until the first stall, so we can split the starts with an action by the outcome of the VLA alone (post hoc). It failed on 157 of the 173 starts with a pregrasp, and 21 of these succeeded with the pregrasp. It succeeded on the other 16, and 15 of these failed with the pregrasp, 11 of them microwave starts. The reset acted on 343 starts. With it, 49 of the 305 that the VLA alone failed succeeded and 15 of the other 38 failed. Runs without an action reproduce the VLA alone in outcome and length, but each start has only one noise sequence. The same run defines the groups and serves as the reference, so ordinary reversals can inflate both kinds of flip (\cref{eq:replay}). The net change, $+6$ episodes in 173 for the pregrasp and $+34$ in 343 for the reset, does not depend on this split. We did not vary the timing, so the test cannot separate the effect of the motion from that of when it runs. In the other 170 stalls no pregrasp ran because planning failed (149), no target box was returned (18) or the located point was implausible (3).

\paragraph{What the intervals cover.}
We average paired changes within task, then report the mean and two-sided 95\% Student intervals over ten tasks. Forecast errors use the same calculation after subtracting the source effect times execution frequency within each task. They hold the source estimates fixed. The first eligible stalls in these tasks can differ from the stalls available for branching.

\paragraph{Screening.}
A disjoint feasibility run used 200 starts. We inspected only its coverage, 14 executions at 33 stalls, and excluded it. Two candidate cabinet scenes, not yet assigned to a policy, produced conflicting expert errors. Before looking at any outcome we added one step to the protocol and repeated the same guarded screen for them in isolation. Both failed it, and we continued in seed order.

\end{document}